\documentclass[11pt,a4paper]{article}

\usepackage[margin=1in]{geometry}

\usepackage{booktabs}
\usepackage{longtable}
\usepackage[section]{placeins}
\usepackage{multirow}
\usepackage{amsmath}
\usepackage{amssymb}
\usepackage{graphicx}
\usepackage{xcolor}
\usepackage{colortbl}
\usepackage{enumitem}
\usepackage{microtype}
\usepackage{url}
\usepackage{xspace}
\usepackage[htt]{hyphenat} 
\usepackage[round,authoryear,sort]{natbib}
\usepackage[colorlinks=true,linkcolor=blue!50!black,citecolor=blue!50!black,urlcolor=blue!50!black]{hyperref}
\newcommand{\Repo}[2]{\href{https://github.com/Deepnar/ice/tree/main/#1}{\texttt{#2}}}

\usepackage{cleveref}
\usepackage{caption}
\usepackage{array}
\usepackage{ragged2e}
\usepackage{float}      
\usepackage{adjustbox}
\usepackage{needspace}
\newcommand{\AiryRows}{\renewcommand{\arraystretch}{1.12}}
\newcommand{\Fit}[1]{\adjustbox{max width=\linewidth}{#1}}
\usepackage{pgfplots}
\pgfplotsset{compat=1.18}
\usepgfplotslibrary{groupplots}
\usetikzlibrary{patterns,arrows.meta,positioning,fit,backgrounds,calc}

\tikzset{
  icebox/.style={draw=blue!40!black, fill=blue!5, rounded corners=2pt,
    align=center, font=\scriptsize, inner sep=3pt, minimum height=6mm},
  icephase/.style={draw=gray!50, fill=gray!8, rounded corners=3pt,
    align=center, font=\scriptsize\bfseries, inner sep=4pt},
  icestore/.style={draw=teal!50!black, fill=teal!8, rounded corners=2pt,
    align=center, font=\scriptsize, inner sep=3pt, minimum width=17mm, minimum height=9mm},
  iceleg/.style={draw=orange!60!black, fill=orange!8, rounded corners=2pt,
    align=center, font=\scriptsize, inner sep=2pt, minimum width=15mm, minimum height=6mm},
  icecore/.style={draw=red!50!black, fill=red!6, rounded corners=2pt,
    align=center, font=\scriptsize\bfseries, inner sep=3pt},
  iceflow/.style={-{Stealth[length=2mm]}, draw=gray!60, thick},
  iceflowd/.style={-{Stealth[length=2mm]}, draw=gray!60, thick, dashed},
}

\newcolumntype{L}[1]{>{\raggedright\arraybackslash}p{#1}}
\newcolumntype{C}[1]{>{\centering\arraybackslash}p{#1}}
\newcolumntype{R}[1]{>{\raggedleft\arraybackslash}p{#1}}

\newcommand{\ByMuse}{Answers: Muse Spark 1.2; judge: Muse Spark 1.3 with LSREP's prompt.}

\newcommand{\Best}[1]{\textbf{#1}}
\newcommand{\OursRow}{\rowcolor{black!8}}
\newcommand{\OursCell}{\cellcolor{black!8}}
\newcommand{\LReg}{\textsuperscript{\textsf{R}}\xspace}   
\newcommand{\LSpec}{\textsuperscript{\textsf{P}}\xspace}  
\newcommand{\LExp}{\textsuperscript{\textsf{E}}\xspace}   

\usepackage{titlesec}
\title{\bfseries Rashomon Recall\\\large What Makes a Memory System Win, Architecture or Benchmark?}

\author{Deepesh Sonar\\[2pt]
  \normalsize Thakur College of Engineering and Technology, Computer Engineering, Mumbai, India\\
  \normalsize\href{mailto:18deepnar@gmail.com}{\texttt{18deepnar@gmail.com}}}

\date{}

\makeatletter
\providecommand{\R}[1]{\ifcsname res@#1\endcsname\csname res@#1\endcsname\else\PackageError{numbers}{Unknown result key `#1'}{Run generate_numbers.py or fix the key.}\fi}
\makeatother
\expandafter\def\csname res@q-syn\endcsname{1{,}044}
\expandafter\def\csname res@acc-syn-ice\endcsname{88.9}
\expandafter\def\csname res@tok-syn-ice\endcsname{26{,}964}
\expandafter\def\csname res@acc-syn-vector\endcsname{87.6}
\expandafter\def\csname res@tok-syn-vector\endcsname{29{,}809}
\expandafter\def\csname res@acc-syn-long\endcsname{85.2}
\expandafter\def\csname res@tok-syn-long\endcsname{112{,}032}
\expandafter\def\csname res@acc-syn-recent\endcsname{25.8}
\expandafter\def\csname res@tok-syn-recent\endcsname{4{,}729}
\expandafter\def\csname res@acc-syn-mem0\endcsname{76.1}
\expandafter\def\csname res@tok-syn-mem0\endcsname{5{,}341}
\expandafter\def\csname res@acc-syn-amem\endcsname{80.9}
\expandafter\def\csname res@tok-syn-amem\endcsname{10{,}309}
\expandafter\def\csname res@acc-syn-graphiti\endcsname{63.9}
\expandafter\def\csname res@tok-syn-graphiti\endcsname{5{,}157}
\expandafter\def\csname res@pt-syn-acc-long-diff\endcsname{+5.7}
\expandafter\def\csname res@pt-syn-acc-long-ci\endcsname{[+3.4, +8.1]}
\expandafter\def\csname res@pt-syn-acc-vector-diff\endcsname{+3.2}
\expandafter\def\csname res@pt-syn-acc-vector-ci\endcsname{[+1.1, +5.3]}
\expandafter\def\csname res@pt-syn-acc-vector-detect\endcsname{3.9}
\expandafter\def\csname res@q-priv\endcsname{346}
\expandafter\def\csname res@acc-priv-ice\endcsname{63.0}
\expandafter\def\csname res@tok-priv-ice\endcsname{28{,}337}
\expandafter\def\csname res@acc-priv-vector\endcsname{51.9}
\expandafter\def\csname res@tok-priv-vector\endcsname{28{,}978}
\expandafter\def\csname res@acc-priv-long\endcsname{57.1}
\expandafter\def\csname res@tok-priv-long\endcsname{208{,}187}
\expandafter\def\csname res@acc-priv-recent\endcsname{7.5}
\expandafter\def\csname res@tok-priv-recent\endcsname{4{,}834}
\expandafter\def\csname res@acc-priv-mem0\endcsname{19.7}
\expandafter\def\csname res@tok-priv-mem0\endcsname{5{,}435}
\expandafter\def\csname res@acc-priv-amem\endcsname{41.3}
\expandafter\def\csname res@tok-priv-amem\endcsname{36{,}184}
\expandafter\def\csname res@acc-priv-graphiti\endcsname{12.8}
\expandafter\def\csname res@tok-priv-graphiti\endcsname{5{,}255}
\expandafter\def\csname res@pt-priv-acc-vector-diff\endcsname{+8.4}
\expandafter\def\csname res@pt-priv-acc-vector-ci\endcsname{[+2.8, +14.1]}
\expandafter\def\csname res@pt-priv-acc-vector-detect\endcsname{8.0}
\expandafter\def\csname res@locomo-j-ice\endcsname{91.0}
\expandafter\def\csname res@locomo-f1-ice\endcsname{4.9}
\expandafter\def\csname res@locomo-tok-ice\endcsname{18{,}479}
\expandafter\def\csname res@locomo-j-vector\endcsname{80.2}
\expandafter\def\csname res@locomo-f1-vector\endcsname{4.5}
\expandafter\def\csname res@locomo-tok-vector\endcsname{25{,}592}
\expandafter\def\csname res@locomo-j-long\endcsname{81.3}
\expandafter\def\csname res@locomo-f1-long\endcsname{4.5}
\expandafter\def\csname res@locomo-tok-long\endcsname{26{,}177}
\expandafter\def\csname res@locomo-j-mem0\endcsname{73.8}
\expandafter\def\csname res@locomo-f1-mem0\endcsname{4.8}
\expandafter\def\csname res@locomo-tok-mem0\endcsname{2{,}365}
\expandafter\def\csname res@locomo-j-amem\endcsname{69.2}
\expandafter\def\csname res@locomo-f1-amem\endcsname{3.7}
\expandafter\def\csname res@locomo-tok-amem\endcsname{6{,}255}
\expandafter\def\csname res@locomo-j-graphiti\endcsname{55.7}
\expandafter\def\csname res@locomo-f1-graphiti\endcsname{4.0}
\expandafter\def\csname res@locomo-tok-graphiti\endcsname{1{,}802}
\expandafter\def\csname res@locomo-j-ice2k\endcsname{88.4}
\expandafter\def\csname res@locomo-f1-ice2k\endcsname{4.8}
\expandafter\def\csname res@locomo-tok-ice2k\endcsname{3{,}274}
\expandafter\def\csname res@beam100k-ice\endcsname{0.744}
\expandafter\def\csname res@beam100k-vector\endcsname{0.776}
\expandafter\def\csname res@beam100k-long\endcsname{0.770}
\expandafter\def\csname res@beam500k-ice\endcsname{0.726}
\expandafter\def\csname res@beam500k-vector\endcsname{0.744}
\expandafter\def\csname res@beam500k-long\endcsname{0.480}
\expandafter\def\csname res@iv-beam100k-vector-diff\endcsname{$-$0.032}
\expandafter\def\csname res@iv-beam100k-vector-ci\endcsname{[$-$0.048, $-$0.015]}
\expandafter\def\csname res@iv-beam500k-vector-diff\endcsname{$-$0.020}
\expandafter\def\csname res@iv-beam500k-vector-ci\endcsname{[$-$0.050, +0.012]}
\expandafter\def\csname res@ctrl-syn-ice-worse\endcsname{53.4}
\expandafter\def\csname res@ctrl-syn-ice-better\endcsname{19.4}
\expandafter\def\csname res@ctrl-syn-ice-fetched\endcsname{86.4}
\expandafter\def\csname res@ctrl-syn-n\endcsname{103}
\expandafter\def\csname res@ctrl-syn-vector-worse\endcsname{39.8}
\expandafter\def\csname res@ctrl-syn-vector-better\endcsname{37.9}
\expandafter\def\csname res@ctrl-syn-vector-fetched\endcsname{95.1}
\expandafter\def\csname res@ctrl-syn-long-worse\endcsname{29.1}
\expandafter\def\csname res@ctrl-syn-long-better\endcsname{47.6}
\expandafter\def\csname res@ctrl-syn-long-fetched\endcsname{95.1}
\expandafter\def\csname res@ctrl-priv-ice-worse\endcsname{54.8}
\expandafter\def\csname res@ctrl-priv-ice-better\endcsname{27.4}
\expandafter\def\csname res@ctrl-priv-ice-fetched\endcsname{93.6}
\expandafter\def\csname res@ctrl-priv-n\endcsname{62}
\expandafter\def\csname res@ctrl-priv-vector-worse\endcsname{48.4}
\expandafter\def\csname res@ctrl-priv-vector-better\endcsname{25.8}
\expandafter\def\csname res@ctrl-priv-vector-fetched\endcsname{100.0}
\expandafter\def\csname res@ctrl-priv-long-worse\endcsname{25.8}
\expandafter\def\csname res@ctrl-priv-long-better\endcsname{43.5}
\expandafter\def\csname res@ctrl-priv-long-fetched\endcsname{100.0}
\expandafter\def\csname res@msr-amem-modelcalls\endcsname{27{,}476}
\expandafter\def\csname res@msr-amem-fallbacks\endcsname{247}
\expandafter\def\csname res@msr-amem-fallbackrate\endcsname{0.9}
\expandafter\def\csname res@msr-graphiti-histories\endcsname{20}
\expandafter\def\csname res@msr-graphiti-skipped\endcsname{1}
\expandafter\def\csname res@msr-graphiti-repairs\endcsname{0}
\expandafter\def\csname res@msr-mem0-skipped\endcsname{0}
\expandafter\def\csname res@lsf1-rag-ice\endcsname{43.9}
\expandafter\def\csname res@lsf1-rag-ice2k\endcsname{44.4}
\expandafter\def\csname res@lsf1-zep-ice\endcsname{59.6}
\expandafter\def\csname res@lsf1-zep-ice2k\endcsname{57.5}
\expandafter\def\csname res@lsf1-zep4omini-ice\endcsname{51.1}
\expandafter\def\csname res@lsf1-zep4omini-ice-multihop\endcsname{37.0}
\expandafter\def\csname res@lsf1-zep4omini-ice-opendomain\endcsname{20.1}
\expandafter\def\csname res@lsf1-zep4omini-ice-singlehop\endcsname{58.0}
\expandafter\def\csname res@lsf1-zep4omini-ice-temporal\endcsname{54.5}
\expandafter\def\csname res@lsf1-zep4omini-ice2k\endcsname{51.8}
\expandafter\def\csname res@lsf1-zep4omini-ice2k-multihop\endcsname{38.0}
\expandafter\def\csname res@lsf1-zep4omini-ice2k-opendomain\endcsname{21.8}
\expandafter\def\csname res@lsf1-zep4omini-ice2k-singlehop\endcsname{58.7}
\expandafter\def\csname res@lsf1-zep4omini-ice2k-temporal\endcsname{55.0}
\expandafter\def\csname res@lmeoff-ice-decided\endcsname{84.0}
\expandafter\def\csname res@lmeoff-ice-tok\endcsname{6{,}690}
\expandafter\def\csname res@lmeoff-ice2k-decided\endcsname{77.0}
\expandafter\def\csname res@lmeoff-ice2k-tok\endcsname{1{,}752}
\expandafter\def\csname res@lmemuse-decided\endcsname{91.0}
\expandafter\def\csname res@c2k-priv-ice2k\endcsname{50.6}
\expandafter\def\csname res@c2k-priv-tok-ice2k\endcsname{6{,}826}
\expandafter\def\csname res@lj-4omini-ice\endcsname{77.2}
\expandafter\def\csname res@lj-4omini-ice-tok\endcsname{15{,}786}
\expandafter\def\csname res@lj-4omini-ice2k\endcsname{77.7}
\expandafter\def\csname res@lj-4omini-ice2k-tok\endcsname{2{,}043}
\expandafter\def\csname res@lj-41mini-ice2k\endcsname{82.0}
\expandafter\def\csname res@lj-41mini-ice2k-tok\endcsname{2{,}043}
\expandafter\def\csname res@lj-muse-ice2k\endcsname{83.3}
\expandafter\def\csname res@lj-muse-ice\endcsname{86.0}
\expandafter\def\csname res@gen-turns\endcsname{4{,}900}
\expandafter\def\csname res@gen-unverified\endcsname{0}
\expandafter\def\csname res@gen-retried\endcsname{1{,}195}
\expandafter\def\csname res@gen-rejected\endcsname{3{,}060}
\expandafter\def\csname res@gen-rollbacks\endcsname{22}
\expandafter\def\csname res@gen-contradiction\endcsname{1{,}035}
\expandafter\def\csname res@gen-invented\endcsname{608}
\expandafter\def\csname res@gen-mechanical\endcsname{908}
\expandafter\def\csname res@mdm-lap-n\endcsname{14}
\expandafter\def\csname res@mdm-s6\endcsname{24.7}
\expandafter\def\csname res@mdm-sw-n\endcsname{20}
\expandafter\def\csname res@lmetok-ice\endcsname{6{,}704}
\expandafter\def\csname res@lmetok-vector\endcsname{8{,}332}
\expandafter\def\csname res@lmetok-fullctx\endcsname{111{,}973}
\expandafter\def\csname res@lmetok-oracle\endcsname{6{,}469}
\expandafter\def\csname res@beam500k-fullhistory\endcsname{0.725}
\expandafter\def\csname res@lme-ice\endcsname{88.0}
\expandafter\def\csname res@lme-vector\endcsname{79.0}
\expandafter\def\csname res@lme-fullctx\endcsname{94.0}
\expandafter\def\csname res@lme-oracle\endcsname{96.0}
\expandafter\def\csname res@human-agree\endcsname{88.0}
\expandafter\def\csname res@human-kappa\endcsname{0.67}
\expandafter\def\csname res@human-n\endcsname{158}
\expandafter\def\csname res@haiku-human-agree\endcsname{82.3}
\expandafter\def\csname res@haiku-human-kappa\endcsname{0.53}
\expandafter\def\csname res@haiku-muse-agree\endcsname{91.8}
\expandafter\def\csname res@flags-decided\endcsname{105}
\expandafter\def\csname res@flags-stated\endcsname{94}
\expandafter\def\csname res@flags-stated-share\endcsname{89.5}
\expandafter\def\csname res@recheck-cleared\endcsname{18}
\expandafter\def\csname res@human-agree-never_said\endcsname{95.0}
\expandafter\def\csname res@human-agree-invented\endcsname{77.1}
\expandafter\def\csname res@human-agree-none\endcsname{90.0}
\expandafter\def\csname res@human-agree-ci\endcsname{[82.9, 93.0]}
\expandafter\def\csname res@accepted-stated\endcsname{250}
\expandafter\def\csname res@accepted-decided\endcsname{251}
\expandafter\def\csname res@flags-real\endcsname{11}
\expandafter\def\csname res@recheck-real-cleared\endcsname{0}
\expandafter\def\csname res@recheck-bar\endcsname{63}
\expandafter\def\csname res@safe-stated-cleared\endcsname{34}
\expandafter\def\csname res@safe-real-cleared\endcsname{1}
\expandafter\def\csname res@p-real-cleared\endcsname{0.042}
\expandafter\def\csname res@p-real-kept\endcsname{0.148}
\expandafter\def\csname res@nli-high\endcsname{0.9}
\expandafter\def\csname res@advice-q\endcsname{47}
\expandafter\def\csname res@negatives-syn\endcsname{88}
\expandafter\def\csname res@acc-noadvice-ice\endcsname{92.2}
\expandafter\def\csname res@declines-recall-ice\endcsname{100.0}
\expandafter\def\csname res@advice2-agree\endcsname{78}
\expandafter\def\csname res@advice2-kappa\endcsname{0.77}
\expandafter\def\csname res@nsrecheck-q\endcsname{48}
\expandafter\def\csname res@nsrecheck-answered\endcsname{9}
\expandafter\def\csname res@acc-priv-nsdrop-ice\endcsname{63.7}
\expandafter\def\csname res@refs-nsanswered\endcsname{5}
\expandafter\def\csname res@refs-drift\endcsname{3}
\expandafter\def\csname res@refs-stale\endcsname{1}
\expandafter\def\csname res@rev21-changed\endcsname{613}
\expandafter\def\csname res@rev21-verdicts\endcsname{13{,}323}
\expandafter\def\csname res@rev21-share\endcsname{4.6}
\expandafter\def\csname res@crossjudge-agree\endcsname{97.9}
\expandafter\def\csname res@crossjudge-agree-other\endcsname{92.1}
\expandafter\def\csname res@crossjudge-n\endcsname{189}
\expandafter\def\csname res@crossjudge-effect\endcsname{+0.5}
\expandafter\def\csname res@crossjudge-effect-ci\endcsname{[$-$3.8, +4.8]}
\expandafter\def\csname res@runtorun-vector-acc\endcsname{+1.5}
\expandafter\def\csname res@runtorun-vector-scajudged\endcsname{+8.5}
\expandafter\def\csname res@runtorun-long-acc\endcsname{$-$0.8}
\expandafter\def\csname res@runtorun-long-scajudged\endcsname{$-$4.7}
\expandafter\def\csname res@runtorun-ice-acc\endcsname{+0.0}
\expandafter\def\csname res@lost-syn-ice\endcsname{6.0}
\expandafter\def\csname res@lost-ci-syn-ice\endcsname{[3.7, 8.6]}
\expandafter\def\csname res@lost-syn-vector\endcsname{4.1}
\expandafter\def\csname res@lost-ci-syn-vector\endcsname{[2.2, 6.1]}
\expandafter\def\csname res@lost-syn-long\endcsname{7.7}
\expandafter\def\csname res@lost-ci-syn-long\endcsname{[5.0, 10.6]}
\expandafter\def\csname res@lost-syn-mem0\endcsname{13.5}
\expandafter\def\csname res@lost-ci-syn-mem0\endcsname{[10.0, 17.2]}
\expandafter\def\csname res@lost-syn-amem\endcsname{12.7}
\expandafter\def\csname res@lost-ci-syn-amem\endcsname{[9.2, 16.2]}
\expandafter\def\csname res@lost-syn-graphiti\endcsname{20.9}
\expandafter\def\csname res@lost-ci-syn-graphiti\endcsname{[16.6, 25.6]}
\expandafter\def\csname res@lost-priv-ice\endcsname{14.3}
\expandafter\def\csname res@lost-ci-priv-ice\endcsname{[7.0, 23.2]}
\expandafter\def\csname res@lost-priv-vector\endcsname{25.8}
\expandafter\def\csname res@lost-ci-priv-vector\endcsname{[15.5, 36.7]}
\expandafter\def\csname res@lost-priv-long\endcsname{34.7}
\expandafter\def\csname res@lost-ci-priv-long\endcsname{[23.8, 45.7]}
\expandafter\def\csname res@lost-priv-mem0\endcsname{25.0}
\expandafter\def\csname res@lost-ci-priv-mem0\endcsname{[5.9, 52.9]}
\expandafter\def\csname res@lost-priv-amem\endcsname{22.2}
\expandafter\def\csname res@lost-ci-priv-amem\endcsname{[11.6, 34.2]}
\expandafter\def\csname res@lost-priv-graphiti\endcsname{60.0}
\expandafter\def\csname res@lost-ci-priv-graphiti\endcsname{[25.0, 90.0]}
\expandafter\def\csname res@flip-ice\endcsname{10.0}
\expandafter\def\csname res@flip-ci-ice\endcsname{[4.3, 17.1]}
\expandafter\def\csname res@flipfloor-ice\endcsname{3.1}
\expandafter\def\csname res@flip-vector\endcsname{4.7}
\expandafter\def\csname res@flip-ci-vector\endcsname{[1.5, 8.3]}
\expandafter\def\csname res@flipfloor-vector\endcsname{3.1}
\expandafter\def\csname res@flip-long\endcsname{4.7}
\expandafter\def\csname res@flip-ci-long\endcsname{[1.5, 8.7]}
\expandafter\def\csname res@flipfloor-long\endcsname{2.3}
\expandafter\def\csname res@flip-pairs\endcsname{130}
\expandafter\def\csname res@ds-s1-turns\endcsname{400}
\expandafter\def\csname res@ds-s1-tokens\endcsname{86K}
\expandafter\def\csname res@ds-s1-days\endcsname{119}
\expandafter\def\csname res@ds-s2-turns\endcsname{300}
\expandafter\def\csname res@ds-s2-tokens\endcsname{191K}
\expandafter\def\csname res@ds-s2-days\endcsname{71}
\expandafter\def\csname res@ds-s3-turns\endcsname{200}
\expandafter\def\csname res@ds-s3-tokens\endcsname{96K}
\expandafter\def\csname res@ds-s3-days\endcsname{60}
\expandafter\def\csname res@ds-s4-turns\endcsname{1{,}200}
\expandafter\def\csname res@ds-s4-tokens\endcsname{376K}
\expandafter\def\csname res@ds-s4-days\endcsname{353}
\expandafter\def\csname res@ds-s5-turns\endcsname{500}
\expandafter\def\csname res@ds-s5-tokens\endcsname{87K}
\expandafter\def\csname res@ds-s5-days\endcsname{126}
\expandafter\def\csname res@ds-s6-turns\endcsname{300}
\expandafter\def\csname res@ds-s6-tokens\endcsname{39K}
\expandafter\def\csname res@ds-s6-days\endcsname{63}
\expandafter\def\csname res@ds-s7-turns\endcsname{600}
\expandafter\def\csname res@ds-s7-tokens\endcsname{172K}
\expandafter\def\csname res@ds-s7-days\endcsname{138}
\expandafter\def\csname res@ds-s8-turns\endcsname{400}
\expandafter\def\csname res@ds-s8-tokens\endcsname{196K}
\expandafter\def\csname res@ds-s8-days\endcsname{119}
\expandafter\def\csname res@ds-s9-turns\endcsname{1{,}000}
\expandafter\def\csname res@ds-s9-tokens\endcsname{295K}
\expandafter\def\csname res@ds-s9-days\endcsname{250}
\expandafter\def\csname res@ds-a-turns\endcsname{290}
\expandafter\def\csname res@ds-a-tokens\endcsname{263K}
\expandafter\def\csname res@ds-a-days\endcsname{28}
\expandafter\def\csname res@ds-sw-turns\endcsname{128}
\expandafter\def\csname res@ds-sw-tokens\endcsname{91K}
\expandafter\def\csname res@ds-sw-days\endcsname{8}
\expandafter\def\csname res@ds-lap-turns\endcsname{101}
\expandafter\def\csname res@ds-lap-tokens\endcsname{98K}
\expandafter\def\csname res@ds-lap-days\endcsname{7}
\expandafter\def\csname res@ds-ice2-turns\endcsname{331}
\expandafter\def\csname res@ds-ice2-tokens\endcsname{1{,}085K}
\expandafter\def\csname res@ds-ice2-days\endcsname{28}
\expandafter\def\csname res@ds-b-turns\endcsname{1{,}119}
\expandafter\def\csname res@ds-b-tokens\endcsname{787K}
\expandafter\def\csname res@ds-b-days\endcsname{90}
\expandafter\def\csname res@tokq1-priv-ice\endcsname{23{,}095}
\expandafter\def\csname res@tokq1-priv-long\endcsname{144{,}275}
\expandafter\def\csname res@tokq4-priv-ice\endcsname{28{,}817}
\expandafter\def\csname res@tokq4-priv-long\endcsname{225{,}695}
\expandafter\def\csname res@accdiff-syn-long\endcsname{+3.9}
\expandafter\def\csname res@accpartdiff-syn-long\endcsname{+3.7}
\expandafter\def\csname res@nsearly-syn-n\endcsname{23}
\expandafter\def\csname res@fam-syn-vector-p\endcsname{0.003}
\expandafter\def\csname res@fam-syn-vector-pq\endcsname{0.146}
\expandafter\def\csname res@fam-syn-long-p\endcsname{$5.0\times10^{-5}$}
\expandafter\def\csname res@loomin-syn-long\endcsname{+3.0}
\expandafter\def\csname res@loomax-syn-long\endcsname{+4.4}
\expandafter\def\csname res@accpart-priv-ice\endcsname{83.4}
\expandafter\def\csname res@accpart-priv-vector\endcsname{71.9}
\expandafter\def\csname res@accdiff-priv-vector\endcsname{+11.1}
\expandafter\def\csname res@accpartdiff-priv-vector\endcsname{+11.7}
\expandafter\def\csname res@nsnever-priv-n\endcsname{24}
\expandafter\def\csname res@nsanswered-scored\endcsname{4}
\expandafter\def\csname res@fam-priv-vector-p\endcsname{0.004}
\expandafter\def\csname res@loomin-priv-vector\endcsname{+10.0}
\expandafter\def\csname res@loomax-priv-vector\endcsname{+13.0}
\expandafter\def\csname res@fam-priv-long-p\endcsname{0.383}
\expandafter\def\csname res@hs-synt-n\endcsname{121}
\expandafter\def\csname res@hs-synt-judge\endcsname{95}
\expandafter\def\csname res@hs-synt-human\endcsname{98}
\expandafter\def\csname res@hs-priv-n\endcsname{37}
\expandafter\def\csname res@hs-priv-judge\endcsname{17}
\expandafter\def\csname res@hs-priv-human\endcsname{31}
\expandafter\def\csname res@hs-partial\endcsname{12}
\expandafter\def\csname res@hs-notcorrect-up\endcsname{18}
\expandafter\def\csname res@hs-correct-down\endcsname{1}
\expandafter\def\csname res@ev-q\endcsname{47}
\expandafter\def\csname res@ev-key\endcsname{31}
\expandafter\def\csname res@ev-answers-ice\endcsname{95.7}
\expandafter\def\csname res@ev-consistent-ice\endcsname{74.5}
\expandafter\def\csname res@ev-fits-ice\endcsname{59.6}
\expandafter\def\csname res@ev-answers-vector\endcsname{91.5}
\expandafter\def\csname res@ev-consistent-vector\endcsname{85.1}
\expandafter\def\csname res@ev-fits-vector\endcsname{74.5}
\expandafter\def\csname res@ev-answers-long\endcsname{93.6}
\expandafter\def\csname res@ev-consistent-long\endcsname{78.7}
\expandafter\def\csname res@ev-fits-long\endcsname{70.2}
\expandafter\def\csname res@ev-answers-recent\endcsname{93.6}
\expandafter\def\csname res@ev-consistent-recent\endcsname{87.2}
\expandafter\def\csname res@ev-fits-recent\endcsname{68.1}
\expandafter\def\csname res@ev-answers-mem0\endcsname{91.5}
\expandafter\def\csname res@ev-consistent-mem0\endcsname{63.8}
\expandafter\def\csname res@ev-fits-mem0\endcsname{53.2}
\expandafter\def\csname res@ev-answers-amem\endcsname{93.6}
\expandafter\def\csname res@ev-consistent-amem\endcsname{72.3}
\expandafter\def\csname res@ev-fits-amem\endcsname{61.7}
\expandafter\def\csname res@ev-answers-graphiti\endcsname{91.5}
\expandafter\def\csname res@ev-consistent-graphiti\endcsname{72.3}
\expandafter\def\csname res@ev-fits-graphiti\endcsname{53.2}
\expandafter\def\csname res@ev-answers-ice2k\endcsname{91.5}
\expandafter\def\csname res@ev-consistent-ice2k\endcsname{66.0}
\expandafter\def\csname res@ev-fits-ice2k\endcsname{55.3}
\expandafter\def\csname res@ev-answers-vector2k\endcsname{87.2}
\expandafter\def\csname res@ev-consistent-vector2k\endcsname{55.3}
\expandafter\def\csname res@ev-fits-vector2k\endcsname{46.8}
\expandafter\def\csname res@ev-agree-h2\endcsname{86.1}
\expandafter\def\csname res@ev-agree-author\endcsname{83.3}
\expandafter\def\csname res@ev-agree-people\endcsname{80.6}
\expandafter\def\csname res@ev-check-n\endcsname{36}
\expandafter\def\csname res@hp-n\endcsname{133}
\expandafter\def\csname res@hp-agree\endcsname{85.7}
\expandafter\def\csname res@hp-advice\endcsname{25}
\expandafter\def\csname res@h2-maint-n\endcsname{48}
\expandafter\def\csname res@h2-maint-agree\endcsname{48}
\expandafter\def\csname res@h2-judge-n\endcsname{50}
\expandafter\def\csname res@h2-judge-agree\endcsname{48}
\expandafter\def\csname res@h2-items\endcsname{50}
\expandafter\def\csname res@h2-flagged-stated\endcsname{27}
\expandafter\def\csname res@h2-flagged-decided\endcsname{33}
\expandafter\def\csname res@human-kappa3\endcsname{0.31}
\expandafter\def\csname res@human-agree3\endcsname{72.2}
\expandafter\def\csname res@cl-rows\endcsname{23{,}756}
\expandafter\def\csname res@cl-own\endcsname{7{,}971}
\expandafter\def\csname res@cl-turns\endcsname{1{,}906}
\expandafter\def\csname res@cl-hit\endcsname{1{,}527}
\expandafter\def\csname res@cl-dropped\endcsname{2{,}789}
\expandafter\def\csname res@cl-public\endcsname{14{,}856}
\expandafter\def\csname res@cl-made\endcsname{929}
\expandafter\def\csname res@cl6-rows\endcsname{33{,}197}
\expandafter\def\csname res@cl6-turns\endcsname{4{,}003}
\expandafter\def\csname res@cl6-q\endcsname{663}
\expandafter\def\csname res@cl6-qhit\endcsname{2}
\expandafter\def\csname res@cl6-qhit-words\endcsname{8}
\expandafter\def\csname res@cl-q\endcsname{615}
\expandafter\def\csname res@cl-qhit\endcsname{0}
\expandafter\def\csname res@cl-retrieve\endcsname{346}
\expandafter\def\csname res@cl-candidates\endcsname{280}
\expandafter\def\csname res@cl-q-without-topic\endcsname{41--42}
\expandafter\def\csname res@cl-q-without-intent\endcsname{152--165}
\expandafter\def\csname res@cl-q-without-creative\endcsname{13--20}
\expandafter\def\csname res@cl-q-without-gate\endcsname{3--5}
\expandafter\def\csname res@cl-q-without-n\endcsname{346}
\expandafter\def\csname res@cl-q-noise-topic\endcsname{7--10}
\expandafter\def\csname res@cl-q-noise-intent\endcsname{63--75}
\expandafter\def\csname res@cl-q-noise-creative\endcsname{1--4}
\expandafter\def\csname res@cl-q-noise-gate\endcsname{0}
\expandafter\def\csname res@cr-without-read\endcsname{408}
\expandafter\def\csname res@cr-without-fetch\endcsname{4}
\expandafter\def\csname res@cr-without-fetchoff\endcsname{2}
\expandafter\def\csname res@cr-without-fetchon\endcsname{2}
\expandafter\def\csname res@cr-without-moved\endcsname{161}
\expandafter\def\csname res@cr-without-evq\endcsname{322}
\expandafter\def\csname res@cr-without-evchanged\endcsname{1}
\expandafter\def\csname res@cr-without-found-diff\endcsname{$-$0.3}
\expandafter\def\csname res@cr-without-found-ci\endcsname{[$-$1.0, +0.0]}
\expandafter\def\csname res@cr-without-first2k-diff\endcsname{+0.0}
\expandafter\def\csname res@cr-noise-fetch\endcsname{0}
\expandafter\def\csname res@cr-noise-moved\endcsname{58}
\expandafter\def\csname res@s19-syn-n\endcsname{1{,}024}
\expandafter\def\csname res@s19-syn-q-ice\endcsname{70.7}
\expandafter\def\csname res@s19-syn-q-vec\endcsname{71.4}
\expandafter\def\csname res@s19-syn-q-diff\endcsname{$-$0.7}
\expandafter\def\csname res@s19-syn-q-ci\endcsname{[$-$3.2, +1.9]}
\expandafter\def\csname res@s19-syn-m-ice\endcsname{85.3}
\expandafter\def\csname res@s19-syn-m-vec\endcsname{84.0}
\expandafter\def\csname res@s19-syn-m-diff\endcsname{+1.3}
\expandafter\def\csname res@s19-syn-m-ci\endcsname{[$-$0.6, +3.1]}
\expandafter\def\csname res@s19-syn-chg\endcsname{$-$2.0}
\expandafter\def\csname res@s19-syn-chgci\endcsname{[$-$5.1, +1.2]}
\expandafter\def\csname res@s19-syn-nt-n\endcsname{961}
\expandafter\def\csname res@s19-syn-nt-q-ice\endcsname{73.4}
\expandafter\def\csname res@s19-syn-nt-q-vec\endcsname{74.1}
\expandafter\def\csname res@s19-syn-nt-q-diff\endcsname{$-$0.7}
\expandafter\def\csname res@s19-syn-nt-q-ci\endcsname{[$-$3.4, +1.8]}
\expandafter\def\csname res@s19-syn-nt-m-ice\endcsname{86.7}
\expandafter\def\csname res@s19-syn-nt-m-vec\endcsname{87.1}
\expandafter\def\csname res@s19-syn-nt-m-diff\endcsname{$-$0.4}
\expandafter\def\csname res@s19-syn-nt-m-ci\endcsname{[$-$2.2, +1.3]}
\expandafter\def\csname res@s19-syn-nt-chg\endcsname{$-$0.3}
\expandafter\def\csname res@s19-syn-nt-chgci\endcsname{[$-$3.5, +2.8]}
\expandafter\def\csname res@s19-priv-n\endcsname{336}
\expandafter\def\csname res@s19-priv-q-ice\endcsname{23.5}
\expandafter\def\csname res@s19-priv-q-vec\endcsname{16.4}
\expandafter\def\csname res@s19-priv-q-diff\endcsname{+7.1}
\expandafter\def\csname res@s19-priv-q-ci\endcsname{[+2.1, +12.4]}
\expandafter\def\csname res@s19-priv-m-ice\endcsname{58.0}
\expandafter\def\csname res@s19-priv-m-vec\endcsname{44.9}
\expandafter\def\csname res@s19-priv-m-diff\endcsname{+13.1}
\expandafter\def\csname res@s19-priv-m-ci\endcsname{[+6.5, +19.8]}
\expandafter\def\csname res@s19-priv-chg\endcsname{$-$6.0}
\expandafter\def\csname res@s19-priv-chgci\endcsname{[$-$13.0, +1.0]}
\expandafter\def\csname res@s19-priv-nt-n\endcsname{276}
\expandafter\def\csname res@s19-priv-nt-q-ice\endcsname{26.4}
\expandafter\def\csname res@s19-priv-nt-q-vec\endcsname{18.8}
\expandafter\def\csname res@s19-priv-nt-q-diff\endcsname{+7.6}
\expandafter\def\csname res@s19-priv-nt-q-ci\endcsname{[+1.8, +13.5]}
\expandafter\def\csname res@s19-priv-nt-m-ice\endcsname{60.9}
\expandafter\def\csname res@s19-priv-nt-m-vec\endcsname{44.2}
\expandafter\def\csname res@s19-priv-nt-m-diff\endcsname{+16.7}
\expandafter\def\csname res@s19-priv-nt-m-ci\endcsname{[+9.1, +24.2]}
\expandafter\def\csname res@s19-priv-nt-chg\endcsname{$-$9.1}
\expandafter\def\csname res@s19-priv-nt-chgci\endcsname{[$-$16.7, $-$1.4]}
\expandafter\def\csname res@s19-six-n\endcsname{1{,}351}
\expandafter\def\csname res@s19-six-q-ice\endcsname{31.2}
\expandafter\def\csname res@s19-six-q-vec\endcsname{25.9}
\expandafter\def\csname res@s19-six-q-diff\endcsname{+5.3}
\expandafter\def\csname res@s19-six-q-ci\endcsname{[+2.3, +8.4]}
\expandafter\def\csname res@s19-six-nt-n\endcsname{1{,}161}
\expandafter\def\csname res@s19-six-nt-q-ice\endcsname{35.2}
\expandafter\def\csname res@s19-six-nt-q-vec\endcsname{29.1}
\expandafter\def\csname res@s19-six-nt-q-diff\endcsname{+6.1}
\expandafter\def\csname res@s19-six-nt-q-ci\endcsname{[+2.6, +9.7]}
\expandafter\def\csname res@s19-real-n\endcsname{1{,}692}
\expandafter\def\csname res@s19-real-q-ice\endcsname{29.7}
\expandafter\def\csname res@s19-real-q-vec\endcsname{23.9}
\expandafter\def\csname res@s19-real-q-diff\endcsname{+5.7}
\expandafter\def\csname res@s19-real-q-ci\endcsname{[+3.1, +8.4]}
\expandafter\def\csname res@s19-real-nt-n\endcsname{1{,}441}
\expandafter\def\csname res@s19-real-nt-q-ice\endcsname{33.5}
\expandafter\def\csname res@s19-real-nt-q-vec\endcsname{27.1}
\expandafter\def\csname res@s19-real-nt-q-diff\endcsname{+6.5}
\expandafter\def\csname res@s19-real-nt-q-ci\endcsname{[+3.5, +9.6]}
\expandafter\def\csname res@s19j-syn-agree-ice\endcsname{94.6}
\expandafter\def\csname res@s19j-syn-agree-vec\endcsname{95.4}
\expandafter\def\csname res@s19j-syn-own-diff\endcsname{+1.3}
\expandafter\def\csname res@s19j-syn-run-diff\endcsname{+1.3}
\expandafter\def\csname res@s19j-priv-agree-ice\endcsname{89.7}
\expandafter\def\csname res@s19j-priv-agree-vec\endcsname{87.1}
\expandafter\def\csname res@s19j-priv-own-diff\endcsname{+11.1}
\expandafter\def\csname res@s19j-priv-run-diff\endcsname{+13.2}
\expandafter\def\csname res@s19j-priv-change-diff\endcsname{+2.1}
\expandafter\def\csname res@s19j-priv-change-ci\endcsname{[$-$2.6, +6.7]}
\expandafter\def\csname res@mj2-answers\endcsname{220}
\expandafter\def\csname res@mj2-verdicts\endcsname{327}
\expandafter\def\csname res@mj2-muse-agree\endcsname{90.5}
\expandafter\def\csname res@mj2-margin\endcsname{5}
\expandafter\def\csname res@mj2-gpt4omini-agree\endcsname{80.7}
\expandafter\def\csname res@mj2-gpt41mini-agree\endcsname{78.3}
\expandafter\def\csname res@mj2-gpt54mini-agree\endcsname{84.1}
\expandafter\def\csname res@mj2-gpt56luna-agree\endcsname{88.9}
\expandafter\def\csname res@mj2-gpt56terra-agree\endcsname{90.8}
\expandafter\def\csname res@mj2-chosen-minusmuse\endcsname{+0.3}
\expandafter\def\csname res@mj2-chosen-minusmuse-ci\endcsname{[$-$1.8, +2.5]}
\expandafter\def\csname res@mj2-chosen-tilt\endcsname{$-$5.7}
\expandafter\def\csname res@mj2-chosen-tilt-ci\endcsname{[$-$14.8, +3.9]}
\expandafter\def\csname res@mj2-chosen-kappa\endcsname{0.77}
\expandafter\def\csname res@write-s6\endcsname{12}
\expandafter\def\csname res@write-a\endcsname{52}
\expandafter\def\csname res@write-ice2\endcsname{146}
\expandafter\def\csname res@u-six-ice\endcsname{61.1}
\expandafter\def\csname res@u-six-vector\endcsname{50.7}
\expandafter\def\csname res@u-six-long\endcsname{44.9}
\expandafter\def\csname res@n-six-all\endcsname{1{,}390}
\expandafter\def\csname res@fam-six-all\endcsname{442}
\expandafter\def\csname res@ud-six-all-vector-diff\endcsname{+10.2}
\expandafter\def\csname res@ud-six-all-vector-ci\endcsname{[+5.9, +14.2]}
\expandafter\def\csname res@ud-six-all-long-diff\endcsname{+16.0}
\expandafter\def\csname res@ud-six-all-long-ci\endcsname{[+12.5, +19.7]}
\expandafter\def\csname res@n-six-in\endcsname{643}
\expandafter\def\csname res@u-six-in-ice\endcsname{65.1}
\expandafter\def\csname res@u-six-in-vector\endcsname{52.4}
\expandafter\def\csname res@u-six-in-long\endcsname{69.8}
\expandafter\def\csname res@ud-six-in-vector-diff\endcsname{+12.5}
\expandafter\def\csname res@ud-six-in-vector-ci\endcsname{[+7.1, +17.6]}
\expandafter\def\csname res@ud-six-in-long-diff\endcsname{$-$4.8}
\expandafter\def\csname res@ud-six-in-long-ci\endcsname{[$-$9.1, $-$0.6]}
\expandafter\def\csname res@n-six-out\endcsname{593}
\expandafter\def\csname res@u-six-out-ice\endcsname{58.4}
\expandafter\def\csname res@u-six-out-vector\endcsname{46.9}
\expandafter\def\csname res@u-six-out-long\endcsname{15.3}
\expandafter\def\csname res@ud-six-out-vector-diff\endcsname{+11.3}
\expandafter\def\csname res@ud-six-out-vector-ci\endcsname{[+5.6, +17.1]}
\expandafter\def\csname res@ud-six-out-long-diff\endcsname{+43.0}
\expandafter\def\csname res@ud-six-out-long-ci\endcsname{[+37.3, +49.0]}
\expandafter\def\csname res@n-six-changed\endcsname{122}
\expandafter\def\csname res@n-six-never\endcsname{154}
\expandafter\def\csname res@fp-six-ice-25\endcsname{67.1}
\expandafter\def\csname res@fpn-six-25\endcsname{76}
\expandafter\def\csname res@fp-six-ice-50\endcsname{66.7}
\expandafter\def\csname res@fpn-six-50\endcsname{150}
\expandafter\def\csname res@fp-six-ice-75\endcsname{60.1}
\expandafter\def\csname res@fpn-six-75\endcsname{288}
\expandafter\def\csname res@fp-six-ice-100\endcsname{55.9}
\expandafter\def\csname res@fpn-six-100\endcsname{417}
\expandafter\def\csname res@fp-six-vector-25\endcsname{60.0}
\expandafter\def\csname res@fp-six-vector-50\endcsname{54.0}
\expandafter\def\csname res@fp-six-vector-75\endcsname{47.9}
\expandafter\def\csname res@fp-six-vector-100\endcsname{47.7}
\expandafter\def\csname res@fp-six-long-25\endcsname{69.7}
\expandafter\def\csname res@fp-six-long-50\endcsname{53.0}
\expandafter\def\csname res@fp-six-long-75\endcsname{37.4}
\expandafter\def\csname res@fp-six-long-100\endcsname{32.1}
\expandafter\def\csname res@u-priv-ice\endcsname{61.8}
\expandafter\def\csname res@u-priv-vector\endcsname{49.8}
\expandafter\def\csname res@u-priv-long\endcsname{49.6}
\expandafter\def\csname res@n-priv-all\endcsname{752}
\expandafter\def\csname res@fam-priv-all\endcsname{233}
\expandafter\def\csname res@ud-priv-all-vector-diff\endcsname{+11.9}
\expandafter\def\csname res@ud-priv-all-vector-ci\endcsname{[+6.2, +17.5]}
\expandafter\def\csname res@ud-priv-all-long-diff\endcsname{+12.1}
\expandafter\def\csname res@ud-priv-all-long-ci\endcsname{[+6.8, +17.2]}
\expandafter\def\csname res@n-priv-in\endcsname{446}
\expandafter\def\csname res@u-priv-in-ice\endcsname{70.0}
\expandafter\def\csname res@u-priv-in-vector\endcsname{56.8}
\expandafter\def\csname res@u-priv-in-long\endcsname{71.6}
\expandafter\def\csname res@ud-priv-in-vector-diff\endcsname{+13.4}
\expandafter\def\csname res@ud-priv-in-vector-ci\endcsname{[+6.6, +20.0]}
\expandafter\def\csname res@ud-priv-in-long-diff\endcsname{$-$1.6}
\expandafter\def\csname res@ud-priv-in-long-ci\endcsname{[$-$7.3, +3.7]}
\expandafter\def\csname res@n-priv-out\endcsname{242}
\expandafter\def\csname res@u-priv-out-ice\endcsname{54.2}
\expandafter\def\csname res@u-priv-out-vector\endcsname{39.0}
\expandafter\def\csname res@u-priv-out-long\endcsname{10.8}
\expandafter\def\csname res@ud-priv-out-vector-diff\endcsname{+15.0}
\expandafter\def\csname res@ud-priv-out-vector-ci\endcsname{[+5.2, +26.1]}
\expandafter\def\csname res@ud-priv-out-long-diff\endcsname{+43.3}
\expandafter\def\csname res@ud-priv-out-long-ci\endcsname{[+34.7, +52.8]}
\expandafter\def\csname res@n-priv-changed\endcsname{90}
\expandafter\def\csname res@n-priv-never\endcsname{64}
\expandafter\def\csname res@fp-priv-ice-25\endcsname{70.6}
\expandafter\def\csname res@fpn-priv-25\endcsname{34}
\expandafter\def\csname res@fp-priv-ice-50\endcsname{61.7}
\expandafter\def\csname res@fpn-priv-50\endcsname{94}
\expandafter\def\csname res@fp-priv-ice-75\endcsname{63.4}
\expandafter\def\csname res@fpn-priv-75\endcsname{164}
\expandafter\def\csname res@fp-priv-ice-100\endcsname{59.3}
\expandafter\def\csname res@fpn-priv-100\endcsname{226}
\expandafter\def\csname res@fp-priv-vector-25\endcsname{66.7}
\expandafter\def\csname res@fp-priv-vector-50\endcsname{48.4}
\expandafter\def\csname res@fp-priv-vector-75\endcsname{51.5}
\expandafter\def\csname res@fp-priv-vector-100\endcsname{47.6}
\expandafter\def\csname res@fp-priv-long-25\endcsname{64.7}
\expandafter\def\csname res@fp-priv-long-50\endcsname{46.3}
\expandafter\def\csname res@fp-priv-long-75\endcsname{48.8}
\expandafter\def\csname res@fp-priv-long-100\endcsname{39.8}
\expandafter\def\csname res@fp-priv-mem0-25\endcsname{26.5}
\expandafter\def\csname res@fp-priv-mem0-50\endcsname{18.9}
\expandafter\def\csname res@fp-priv-mem0-75\endcsname{21.3}
\expandafter\def\csname res@fp-priv-mem0-100\endcsname{22.9}
\expandafter\def\csname res@u-syn-ice\endcsname{90.1}
\expandafter\def\csname res@u-syn-vector\endcsname{91.9}
\expandafter\def\csname res@u-syn-long\endcsname{86.0}
\expandafter\def\csname res@n-syn-all\endcsname{2{,}397}
\expandafter\def\csname res@fam-syn-all\endcsname{645}
\expandafter\def\csname res@ud-syn-all-vector-diff\endcsname{$-$1.8}
\expandafter\def\csname res@ud-syn-all-vector-ci\endcsname{[$-$2.9, $-$0.7]}
\expandafter\def\csname res@ud-syn-all-long-diff\endcsname{+4.1}
\expandafter\def\csname res@ud-syn-all-long-ci\endcsname{[+2.5, +5.7]}
\expandafter\def\csname res@n-syn-in\endcsname{2{,}092}
\expandafter\def\csname res@u-syn-in-ice\endcsname{92.8}
\expandafter\def\csname res@u-syn-in-vector\endcsname{94.3}
\expandafter\def\csname res@u-syn-in-long\endcsname{94.5}
\expandafter\def\csname res@ud-syn-in-vector-diff\endcsname{$-$1.5}
\expandafter\def\csname res@ud-syn-in-vector-ci\endcsname{[$-$2.5, $-$0.6]}
\expandafter\def\csname res@ud-syn-in-long-diff\endcsname{$-$1.7}
\expandafter\def\csname res@ud-syn-in-long-ci\endcsname{[$-$2.9, $-$0.6]}
\expandafter\def\csname res@n-syn-out\endcsname{194}
\expandafter\def\csname res@u-syn-out-ice\endcsname{78.9}
\expandafter\def\csname res@u-syn-out-vector\endcsname{85.6}
\expandafter\def\csname res@u-syn-out-long\endcsname{9.4}
\expandafter\def\csname res@ud-syn-out-vector-diff\endcsname{$-$6.7}
\expandafter\def\csname res@ud-syn-out-vector-ci\endcsname{[$-$13.4, $-$0.5]}
\expandafter\def\csname res@ud-syn-out-long-diff\endcsname{+69.3}
\expandafter\def\csname res@ud-syn-out-long-ci\endcsname{[+61.0, +76.5]}
\expandafter\def\csname res@n-syn-changed\endcsname{451}
\expandafter\def\csname res@u-syn-changed-ice\endcsname{89.8}
\expandafter\def\csname res@u-syn-changed-vector\endcsname{94.0}
\expandafter\def\csname res@u-syn-changed-long\endcsname{93.7}
\expandafter\def\csname res@ud-syn-changed-vector-diff\endcsname{$-$4.2}
\expandafter\def\csname res@ud-syn-changed-vector-ci\endcsname{[$-$7.4, $-$1.4]}
\expandafter\def\csname res@n-syn-never\endcsname{111}
\expandafter\def\csname res@fp-syn-ice-25\endcsname{94.6}
\expandafter\def\csname res@fpn-syn-25\endcsname{166}
\expandafter\def\csname res@fp-syn-ice-50\endcsname{92.8}
\expandafter\def\csname res@fpn-syn-50\endcsname{346}
\expandafter\def\csname res@fp-syn-ice-75\endcsname{90.2}
\expandafter\def\csname res@fpn-syn-75\endcsname{471}
\expandafter\def\csname res@fp-syn-ice-100\endcsname{86.6}
\expandafter\def\csname res@fpn-syn-100\endcsname{642}
\expandafter\def\csname res@fp-syn-vector-25\endcsname{95.2}
\expandafter\def\csname res@fp-syn-vector-50\endcsname{94.0}
\expandafter\def\csname res@fp-syn-vector-75\endcsname{93.8}
\expandafter\def\csname res@fp-syn-vector-100\endcsname{87.6}
\expandafter\def\csname res@fp-syn-long-25\endcsname{95.7}
\expandafter\def\csname res@fp-syn-long-50\endcsname{94.5}
\expandafter\def\csname res@fp-syn-long-75\endcsname{82.9}
\expandafter\def\csname res@fp-syn-long-100\endcsname{74.6}
\expandafter\def\csname res@u-real-in-ice\endcsname{67.1}
\expandafter\def\csname res@u-real-in-vector\endcsname{54.2}
\expandafter\def\csname res@u-real-in-long\endcsname{70.5}
\expandafter\def\csname res@ud-real-in-long-diff\endcsname{$-$3.5}
\expandafter\def\csname res@ud-real-in-long-ci\endcsname{[$-$7.0, $-$0.1]}
\expandafter\def\csname res@u-real-out-ice\endcsname{57.2}
\expandafter\def\csname res@u-real-out-vector\endcsname{44.6}
\expandafter\def\csname res@u-real-out-long\endcsname{14.1}
\expandafter\def\csname res@n-real-never\endcsname{218}
\expandafter\def\csname res@u-real-never-ice\endcsname{48.2}
\expandafter\def\csname res@u-real-never-vector\endcsname{53.7}
\expandafter\def\csname res@u-real-never-long\endcsname{51.1}
\expandafter\def\csname res@u-all-ice\endcsname{76.5}
\expandafter\def\csname res@u-all-ice-tok\endcsname{29{,}398}
\expandafter\def\csname res@u-all-vector\endcsname{72.3}
\expandafter\def\csname res@u-all-long\endcsname{67.3}
\expandafter\def\csname res@u-all-long-tok\endcsname{188{,}045}
\expandafter\def\csname res@n-all-all\endcsname{4{,}539}
\expandafter\def\csname res@fam-all-all\endcsname{1{,}320}
\expandafter\def\csname res@ud-all-all-vector-diff\endcsname{+4.1}
\expandafter\def\csname res@ud-all-all-vector-ci\endcsname{[+2.4, +5.8]}
\expandafter\def\csname res@ud-all-all-long-diff\endcsname{+9.1}
\expandafter\def\csname res@ud-all-all-long-ci\endcsname{[+7.5, +10.7]}
\expandafter\def\csname res@n-all-in\endcsname{3{,}181}
\expandafter\def\csname res@u-all-in-ice\endcsname{84.0}
\expandafter\def\csname res@u-all-in-vector\endcsname{80.6}
\expandafter\def\csname res@u-all-in-long\endcsname{86.3}
\expandafter\def\csname res@ud-all-in-vector-diff\endcsname{+3.4}
\expandafter\def\csname res@ud-all-in-vector-ci\endcsname{[+1.8, +5.0]}
\expandafter\def\csname res@ud-all-in-long-diff\endcsname{$-$2.4}
\expandafter\def\csname res@ud-all-in-long-ci\endcsname{[$-$3.8, $-$1.0]}
\expandafter\def\csname res@n-all-out\endcsname{1{,}029}
\expandafter\def\csname res@u-all-out-ice\endcsname{61.3}
\expandafter\def\csname res@u-all-out-vector\endcsname{52.3}
\expandafter\def\csname res@u-all-out-long\endcsname{13.2}
\expandafter\def\csname res@ud-all-out-vector-diff\endcsname{+8.8}
\expandafter\def\csname res@ud-all-out-vector-ci\endcsname{[+4.3, +13.1]}
\expandafter\def\csname res@ud-all-out-long-diff\endcsname{+48.0}
\expandafter\def\csname res@ud-all-out-long-ci\endcsname{[+43.8, +52.0]}
\expandafter\def\csname res@n-all-changed\endcsname{663}
\expandafter\def\csname res@n-all-never\endcsname{329}
\expandafter\def\csname res@fp-all-ice-25\endcsname{84.1}
\expandafter\def\csname res@fpn-all-25\endcsname{276}
\expandafter\def\csname res@fp-all-ice-50\endcsname{81.2}
\expandafter\def\csname res@fpn-all-50\endcsname{590}
\expandafter\def\csname res@fp-all-ice-75\endcsname{76.1}
\expandafter\def\csname res@fpn-all-75\endcsname{923}
\expandafter\def\csname res@fp-all-ice-100\endcsname{71.8}
\expandafter\def\csname res@fpn-all-100\endcsname{1{,}285}
\expandafter\def\csname res@mv-all-ice-lost\endcsname{116}
\expandafter\def\csname res@mv-all-ice-right\endcsname{1{,}400}
\expandafter\def\csname res@mv-all-ice-regained\endcsname{93}
\expandafter\def\csname res@mv-all-ice-rate\endcsname{8.3}
\expandafter\def\csname res@fp-all-vector-25\endcsname{82.1}
\expandafter\def\csname res@fp-all-vector-50\endcsname{76.6}
\expandafter\def\csname res@fp-all-vector-75\endcsname{71.9}
\expandafter\def\csname res@fp-all-vector-100\endcsname{67.6}
\expandafter\def\csname res@mv-all-vector-lost\endcsname{74}
\expandafter\def\csname res@mv-all-vector-right\endcsname{1{,}329}
\expandafter\def\csname res@mv-all-vector-regained\endcsname{58}
\expandafter\def\csname res@mv-all-vector-rate\endcsname{5.6}
\expandafter\def\csname res@fp-all-long-25\endcsname{84.6}
\expandafter\def\csname res@fp-all-long-50\endcsname{76.2}
\expandafter\def\csname res@fp-all-long-75\endcsname{62.5}
\expandafter\def\csname res@fp-all-long-100\endcsname{54.6}
\expandafter\def\csname res@mv-all-long-lost\endcsname{282}
\expandafter\def\csname res@mv-all-long-right\endcsname{1{,}240}
\expandafter\def\csname res@mv-all-long-regained\endcsname{64}
\expandafter\def\csname res@mv-all-long-rate\endcsname{22.7}
\expandafter\def\csname res@uh-story-out\endcsname{124}
\expandafter\def\csname res@uh-novel-out\endcsname{74}
\expandafter\def\csname res@uh-video-out\endcsname{109}
\expandafter\def\csname res@uh-circuit-out\endcsname{125}
\expandafter\def\csname res@uh-student-out\endcsname{69}
\expandafter\def\csname res@uh-demand-out\endcsname{92}
\expandafter\def\csname res@uh-a-out\endcsname{8}
\expandafter\def\csname res@uh-sw-out\endcsname{0}
\expandafter\def\csname res@uh-lap-out\endcsname{0}
\expandafter\def\csname res@uh-ice2-out\endcsname{153}
\expandafter\def\csname res@uh-b-out\endcsname{81}
\expandafter\def\csname res@uh-s1-out\endcsname{0}
\expandafter\def\csname res@uh-s2-out\endcsname{0}
\expandafter\def\csname res@uh-s3-out\endcsname{0}
\expandafter\def\csname res@uh-s4-out\endcsname{137}
\expandafter\def\csname res@uh-s5-out\endcsname{0}
\expandafter\def\csname res@uh-s6-out\endcsname{0}
\expandafter\def\csname res@uh-s7-out\endcsname{0}
\expandafter\def\csname res@uh-s9-out\endcsname{57}
\expandafter\def\csname res@ungraded-all-ice\endcsname{15}
\expandafter\def\csname res@ungraded-all-vector\endcsname{11}
\expandafter\def\csname res@ungraded-all-long\endcsname{28}
\expandafter\def\csname res@ch-syn-ice-n\endcsname{113}
\expandafter\def\csname res@ch-syn-ice-current\endcsname{108}
\expandafter\def\csname res@ch-syn-ice-old\endcsname{3}
\expandafter\def\csname res@ch-syn-ice-neither\endcsname{2}
\expandafter\def\csname res@ch-syn-vector-current\endcsname{111}
\expandafter\def\csname res@ch-syn-vector-old\endcsname{2}
\expandafter\def\csname res@ch-syn-vector-neither\endcsname{0}
\expandafter\def\csname res@ch-syn-long-current\endcsname{109}
\expandafter\def\csname res@ch-syn-long-old\endcsname{2}
\expandafter\def\csname res@ch-syn-long-neither\endcsname{2}
\expandafter\def\csname res@ch-syn-ice-shared-n\endcsname{58}
\expandafter\def\csname res@ch-syn-ice-shared-current\endcsname{55}
\expandafter\def\csname res@ch-syn-ice-shared-old\endcsname{1}
\expandafter\def\csname res@ch-syn-ice-shared-neither\endcsname{2}
\expandafter\def\csname res@ch-syn-vector-shared-current\endcsname{57}
\expandafter\def\csname res@ch-syn-vector-shared-old\endcsname{1}
\expandafter\def\csname res@ch-syn-vector-shared-neither\endcsname{0}
\expandafter\def\csname res@ch-syn-long-shared-current\endcsname{56}
\expandafter\def\csname res@ch-syn-long-shared-old\endcsname{1}
\expandafter\def\csname res@ch-syn-long-shared-neither\endcsname{1}
\expandafter\def\csname res@ch-syn-mem0-shared-current\endcsname{43}
\expandafter\def\csname res@ch-syn-mem0-shared-old\endcsname{12}
\expandafter\def\csname res@ch-syn-mem0-shared-neither\endcsname{3}
\expandafter\def\csname res@ch-syn-amem-shared-current\endcsname{47}
\expandafter\def\csname res@ch-syn-amem-shared-old\endcsname{7}
\expandafter\def\csname res@ch-syn-amem-shared-neither\endcsname{4}
\expandafter\def\csname res@ch-syn-graphiti-shared-current\endcsname{40}
\expandafter\def\csname res@ch-syn-graphiti-shared-old\endcsname{4}
\expandafter\def\csname res@ch-syn-graphiti-shared-neither\endcsname{14}
\expandafter\def\csname res@ch-six-ice-n\endcsname{54}
\expandafter\def\csname res@ch-six-ice-current\endcsname{24}
\expandafter\def\csname res@ch-six-ice-old\endcsname{17}
\expandafter\def\csname res@ch-six-ice-neither\endcsname{13}
\expandafter\def\csname res@ch-six-vector-current\endcsname{20}
\expandafter\def\csname res@ch-six-vector-old\endcsname{15}
\expandafter\def\csname res@ch-six-vector-neither\endcsname{19}
\expandafter\def\csname res@ch-six-long-current\endcsname{26}
\expandafter\def\csname res@ch-six-long-old\endcsname{12}
\expandafter\def\csname res@ch-six-long-neither\endcsname{16}
\expandafter\def\csname res@ch-priv-ice-n\endcsname{36}
\expandafter\def\csname res@ch-priv-ice-current\endcsname{15}
\expandafter\def\csname res@ch-priv-ice-old\endcsname{9}
\expandafter\def\csname res@ch-priv-ice-neither\endcsname{12}
\expandafter\def\csname res@ch-priv-vector-current\endcsname{18}
\expandafter\def\csname res@ch-priv-vector-old\endcsname{6}
\expandafter\def\csname res@ch-priv-vector-neither\endcsname{12}
\expandafter\def\csname res@ch-priv-long-current\endcsname{21}
\expandafter\def\csname res@ch-priv-long-old\endcsname{3}
\expandafter\def\csname res@ch-priv-long-neither\endcsname{12}
\expandafter\def\csname res@ch-priv-ice-shared-n\endcsname{27}
\expandafter\def\csname res@ch-priv-ice-shared-current\endcsname{13}
\expandafter\def\csname res@ch-priv-ice-shared-old\endcsname{6}
\expandafter\def\csname res@ch-priv-ice-shared-neither\endcsname{8}
\expandafter\def\csname res@ch-priv-vector-shared-current\endcsname{17}
\expandafter\def\csname res@ch-priv-vector-shared-old\endcsname{2}
\expandafter\def\csname res@ch-priv-vector-shared-neither\endcsname{8}
\expandafter\def\csname res@ch-priv-long-shared-current\endcsname{17}
\expandafter\def\csname res@ch-priv-long-shared-old\endcsname{1}
\expandafter\def\csname res@ch-priv-long-shared-neither\endcsname{9}
\expandafter\def\csname res@ch-priv-mem0-shared-current\endcsname{6}
\expandafter\def\csname res@ch-priv-mem0-shared-old\endcsname{7}
\expandafter\def\csname res@ch-priv-mem0-shared-neither\endcsname{14}
\expandafter\def\csname res@ch-priv-amem-shared-current\endcsname{14}
\expandafter\def\csname res@ch-priv-amem-shared-old\endcsname{3}
\expandafter\def\csname res@ch-priv-amem-shared-neither\endcsname{10}
\expandafter\def\csname res@ch-priv-graphiti-shared-current\endcsname{3}
\expandafter\def\csname res@ch-priv-graphiti-shared-old\endcsname{7}
\expandafter\def\csname res@ch-priv-graphiti-shared-neither\endcsname{17}
\expandafter\def\csname res@ds-story-turns\endcsname{880}
\expandafter\def\csname res@ds-story-tokens\endcsname{874K}
\expandafter\def\csname res@ds-story-days\endcsname{17}
\expandafter\def\csname res@ds-novel-turns\endcsname{821}
\expandafter\def\csname res@ds-novel-tokens\endcsname{489K}
\expandafter\def\csname res@ds-novel-days\endcsname{30}
\expandafter\def\csname res@ds-video-turns\endcsname{575}
\expandafter\def\csname res@ds-video-tokens\endcsname{889K}
\expandafter\def\csname res@ds-video-days\endcsname{41}
\expandafter\def\csname res@ds-circuit-turns\endcsname{661}
\expandafter\def\csname res@ds-circuit-tokens\endcsname{897K}
\expandafter\def\csname res@ds-circuit-days\endcsname{41}
\expandafter\def\csname res@ds-student-turns\endcsname{935}
\expandafter\def\csname res@ds-student-tokens\endcsname{735K}
\expandafter\def\csname res@ds-student-days\endcsname{68}
\expandafter\def\csname res@ds-demand-turns\endcsname{447}
\expandafter\def\csname res@ds-demand-tokens\endcsname{622K}
\expandafter\def\csname res@ds-demand-days\endcsname{24}
\expandafter\def\csname res@ds-six-turns\endcsname{4{,}319}
\expandafter\def\csname res@tpr-six-ice\endcsname{50{,}650}
\expandafter\def\csname res@tpr-six-vector\endcsname{63{,}209}
\expandafter\def\csname res@tpr-six-long\endcsname{533{,}625}
\expandafter\def\csname res@uh-story-n\endcsname{267}
\expandafter\def\csname res@uh-story-fam\endcsname{77}
\expandafter\def\csname res@uh-story-ice\endcsname{52.3}
\expandafter\def\csname res@uh-story-vector\endcsname{30.4}
\expandafter\def\csname res@uh-story-long\endcsname{30.0}
\expandafter\def\csname res@uh-story-gap\endcsname{+21.5}
\expandafter\def\csname res@uh-story-gapci\endcsname{[+11.2, +32.1]}
\expandafter\def\csname res@uh-novel-n\endcsname{264}
\expandafter\def\csname res@uh-novel-fam\endcsname{77}
\expandafter\def\csname res@uh-novel-ice\endcsname{71.9}
\expandafter\def\csname res@uh-novel-vector\endcsname{66.7}
\expandafter\def\csname res@uh-novel-long\endcsname{60.2}
\expandafter\def\csname res@uh-novel-gap\endcsname{+4.9}
\expandafter\def\csname res@uh-novel-gapci\endcsname{[$-$1.2, +11.6]}
\expandafter\def\csname res@uh-video-n\endcsname{204}
\expandafter\def\csname res@uh-video-fam\endcsname{76}
\expandafter\def\csname res@uh-video-ice\endcsname{62.6}
\expandafter\def\csname res@uh-video-vector\endcsname{52.9}
\expandafter\def\csname res@uh-video-long\endcsname{37.8}
\expandafter\def\csname res@uh-video-gap\endcsname{+9.4}
\expandafter\def\csname res@uh-video-gapci\endcsname{[$-$1.5, +21.6]}
\expandafter\def\csname res@uh-circuit-n\endcsname{262}
\expandafter\def\csname res@uh-circuit-fam\endcsname{78}
\expandafter\def\csname res@uh-circuit-ice\endcsname{58.0}
\expandafter\def\csname res@uh-circuit-vector\endcsname{58.4}
\expandafter\def\csname res@uh-circuit-long\endcsname{46.7}
\expandafter\def\csname res@uh-circuit-gap\endcsname{$-$0.4}
\expandafter\def\csname res@uh-circuit-gapci\endcsname{[$-$8.6, +7.3]}
\expandafter\def\csname res@uh-student-n\endcsname{180}
\expandafter\def\csname res@uh-student-fam\endcsname{64}
\expandafter\def\csname res@uh-student-ice\endcsname{69.4}
\expandafter\def\csname res@uh-student-vector\endcsname{54.8}
\expandafter\def\csname res@uh-student-long\endcsname{57.8}
\expandafter\def\csname res@uh-student-gap\endcsname{+14.5}
\expandafter\def\csname res@uh-student-gapci\endcsname{[+4.0, +25.7]}
\expandafter\def\csname res@uh-demand-n\endcsname{213}
\expandafter\def\csname res@uh-demand-fam\endcsname{70}
\expandafter\def\csname res@uh-demand-ice\endcsname{54.0}
\expandafter\def\csname res@uh-demand-vector\endcsname{41.3}
\expandafter\def\csname res@uh-demand-long\endcsname{38.2}
\expandafter\def\csname res@uh-demand-gap\endcsname{+12.7}
\expandafter\def\csname res@uh-demand-gapci\endcsname{[+0.5, +24.6]}
\expandafter\def\csname res@loo-six-vector-min\endcsname{+7.5}
\expandafter\def\csname res@loo-six-vector-max\endcsname{+12.6}
\expandafter\def\csname res@ut-six-aggregation-n\endcsname{58}
\expandafter\def\csname res@ut-six-aggregation-ice\endcsname{29.3}
\expandafter\def\csname res@ut-six-aggregation-vector\endcsname{20.7}
\expandafter\def\csname res@ut-six-aggregation-long\endcsname{22.8}
\expandafter\def\csname res@ut-six-cumulative-n\endcsname{84}
\expandafter\def\csname res@ut-six-cumulative-ice\endcsname{27.7}
\expandafter\def\csname res@ut-six-cumulative-vector\endcsname{15.5}
\expandafter\def\csname res@ut-six-cumulative-long\endcsname{14.3}
\expandafter\def\csname res@ut-six-fact_recall-n\endcsname{267}
\expandafter\def\csname res@ut-six-fact_recall-ice\endcsname{80.2}
\expandafter\def\csname res@ut-six-fact_recall-vector\endcsname{64.0}
\expandafter\def\csname res@ut-six-fact_recall-long\endcsname{55.1}
\expandafter\def\csname res@ut-six-messy_variant-n\endcsname{124}
\expandafter\def\csname res@ut-six-messy_variant-ice\endcsname{61.8}
\expandafter\def\csname res@ut-six-messy_variant-vector\endcsname{59.7}
\expandafter\def\csname res@ut-six-messy_variant-long\endcsname{50.8}
\expandafter\def\csname res@ut-six-multi_hop-n\endcsname{121}
\expandafter\def\csname res@ut-six-multi_hop-ice\endcsname{66.1}
\expandafter\def\csname res@ut-six-multi_hop-vector\endcsname{59.5}
\expandafter\def\csname res@ut-six-multi_hop-long\endcsname{49.6}
\expandafter\def\csname res@ut-six-negative-n\endcsname{154}
\expandafter\def\csname res@ut-six-negative-ice\endcsname{54.5}
\expandafter\def\csname res@ut-six-negative-vector\endcsname{58.4}
\expandafter\def\csname res@ut-six-negative-long\endcsname{54.9}
\expandafter\def\csname res@ut-six-preference-n\endcsname{80}
\expandafter\def\csname res@ut-six-preference-ice\endcsname{84.8}
\expandafter\def\csname res@ut-six-preference-vector\endcsname{87.5}
\expandafter\def\csname res@ut-six-preference-long\endcsname{60.0}
\expandafter\def\csname res@ut-six-procedure_advice-n\endcsname{166}
\expandafter\def\csname res@ut-six-procedure_advice-ice\endcsname{75.3}
\expandafter\def\csname res@ut-six-procedure_advice-vector\endcsname{49.4}
\expandafter\def\csname res@ut-six-procedure_advice-long\endcsname{54.8}
\expandafter\def\csname res@ut-six-temporal-n\endcsname{197}
\expandafter\def\csname res@ut-six-temporal-ice\endcsname{52.8}
\expandafter\def\csname res@ut-six-temporal-vector\endcsname{36.5}
\expandafter\def\csname res@ut-six-temporal-long\endcsname{25.9}
\expandafter\def\csname res@ut-six-update-n\endcsname{139}
\expandafter\def\csname res@ut-six-update-ice\endcsname{41.0}
\expandafter\def\csname res@ut-six-update-vector\endcsname{35.2}
\expandafter\def\csname res@ut-six-update-long\endcsname{38.9}
\expandafter\def\csname res@uh-a-n\endcsname{201}
\expandafter\def\csname res@uh-a-fam\endcsname{64}
\expandafter\def\csname res@uh-a-ice\endcsname{63.0}
\expandafter\def\csname res@uh-a-vector\endcsname{46.0}
\expandafter\def\csname res@uh-a-long\endcsname{67.5}
\expandafter\def\csname res@uh-a-gap\endcsname{+16.6}
\expandafter\def\csname res@uh-a-gapci\endcsname{[+6.5, +26.8]}
\expandafter\def\csname res@uh-sw-n\endcsname{44}
\expandafter\def\csname res@uh-sw-fam\endcsname{20}
\expandafter\def\csname res@uh-sw-ice\endcsname{84.1}
\expandafter\def\csname res@uh-sw-vector\endcsname{86.4}
\expandafter\def\csname res@uh-sw-long\endcsname{84.1}
\expandafter\def\csname res@uh-sw-gap\endcsname{$-$2.3}
\expandafter\def\csname res@uh-sw-gapci\endcsname{[$-$13.2, +5.9]}
\expandafter\def\csname res@uh-lap-n\endcsname{26}
\expandafter\def\csname res@uh-lap-fam\endcsname{14}
\expandafter\def\csname res@uh-lap-ice\endcsname{84.0}
\expandafter\def\csname res@uh-lap-vector\endcsname{65.4}
\expandafter\def\csname res@uh-lap-long\endcsname{73.1}
\expandafter\def\csname res@uh-lap-gap\endcsname{+20.0}
\expandafter\def\csname res@uh-lap-gapci\endcsname{[+0.0, +45.8]}
\expandafter\def\csname res@uh-ice2-n\endcsname{241}
\expandafter\def\csname res@uh-ice2-fam\endcsname{72}
\expandafter\def\csname res@uh-ice2-ice\endcsname{51.4}
\expandafter\def\csname res@uh-ice2-vector\endcsname{39.8}
\expandafter\def\csname res@uh-ice2-long\endcsname{31.8}
\expandafter\def\csname res@uh-ice2-gap\endcsname{+11.6}
\expandafter\def\csname res@uh-ice2-gapci\endcsname{[+1.4, +22.8]}
\expandafter\def\csname res@uh-b-n\endcsname{240}
\expandafter\def\csname res@uh-b-fam\endcsname{63}
\expandafter\def\csname res@uh-b-ice\endcsname{64.7}
\expandafter\def\csname res@uh-b-vector\endcsname{54.6}
\expandafter\def\csname res@uh-b-long\endcsname{43.5}
\expandafter\def\csname res@uh-b-gap\endcsname{+10.1}
\expandafter\def\csname res@uh-b-gapci\endcsname{[$-$0.4, +20.9]}
\expandafter\def\csname res@ut-priv-aggregation-n\endcsname{20}
\expandafter\def\csname res@ut-priv-aggregation-ice\endcsname{20.0}
\expandafter\def\csname res@ut-priv-aggregation-vector\endcsname{15.0}
\expandafter\def\csname res@ut-priv-aggregation-long\endcsname{15.0}
\expandafter\def\csname res@ut-priv-cumulative-n\endcsname{36}
\expandafter\def\csname res@ut-priv-cumulative-ice\endcsname{14.7}
\expandafter\def\csname res@ut-priv-cumulative-vector\endcsname{2.9}
\expandafter\def\csname res@ut-priv-cumulative-long\endcsname{8.6}
\expandafter\def\csname res@ut-priv-fact_recall-n\endcsname{131}
\expandafter\def\csname res@ut-priv-fact_recall-ice\endcsname{94.6}
\expandafter\def\csname res@ut-priv-fact_recall-vector\endcsname{67.9}
\expandafter\def\csname res@ut-priv-fact_recall-long\endcsname{73.3}
\expandafter\def\csname res@ut-priv-messy_variant-n\endcsname{105}
\expandafter\def\csname res@ut-priv-messy_variant-ice\endcsname{69.2}
\expandafter\def\csname res@ut-priv-messy_variant-vector\endcsname{51.4}
\expandafter\def\csname res@ut-priv-messy_variant-long\endcsname{51.4}
\expandafter\def\csname res@ut-priv-multi_hop-n\endcsname{30}
\expandafter\def\csname res@ut-priv-multi_hop-ice\endcsname{63.3}
\expandafter\def\csname res@ut-priv-multi_hop-vector\endcsname{53.3}
\expandafter\def\csname res@ut-priv-multi_hop-long\endcsname{46.7}
\expandafter\def\csname res@ut-priv-negative-n\endcsname{64}
\expandafter\def\csname res@ut-priv-negative-ice\endcsname{32.8}
\expandafter\def\csname res@ut-priv-negative-vector\endcsname{42.2}
\expandafter\def\csname res@ut-priv-negative-long\endcsname{42.2}
\expandafter\def\csname res@ut-priv-preference-n\endcsname{25}
\expandafter\def\csname res@ut-priv-preference-ice\endcsname{88.0}
\expandafter\def\csname res@ut-priv-preference-vector\endcsname{100.0}
\expandafter\def\csname res@ut-priv-preference-long\endcsname{64.0}
\expandafter\def\csname res@ut-priv-procedure_advice-n\endcsname{117}
\expandafter\def\csname res@ut-priv-procedure_advice-ice\endcsname{66.7}
\expandafter\def\csname res@ut-priv-procedure_advice-vector\endcsname{41.4}
\expandafter\def\csname res@ut-priv-procedure_advice-long\endcsname{51.3}
\expandafter\def\csname res@ut-priv-temporal-n\endcsname{124}
\expandafter\def\csname res@ut-priv-temporal-ice\endcsname{53.2}
\expandafter\def\csname res@ut-priv-temporal-vector\endcsname{42.7}
\expandafter\def\csname res@ut-priv-temporal-long\endcsname{40.6}
\expandafter\def\csname res@ut-priv-update-n\endcsname{100}
\expandafter\def\csname res@ut-priv-update-ice\endcsname{52.0}
\expandafter\def\csname res@ut-priv-update-vector\endcsname{57.6}
\expandafter\def\csname res@ut-priv-update-long\endcsname{49.0}
\expandafter\def\csname res@uh-s1-n\endcsname{271}
\expandafter\def\csname res@uh-s1-fam\endcsname{57}
\expandafter\def\csname res@uh-s1-ice\endcsname{94.1}
\expandafter\def\csname res@uh-s1-vector\endcsname{95.9}
\expandafter\def\csname res@uh-s1-long\endcsname{96.3}
\expandafter\def\csname res@uh-s1-gap\endcsname{$-$1.8}
\expandafter\def\csname res@uh-s1-gapci\endcsname{[$-$4.2, +0.4]}
\expandafter\def\csname res@uh-s2-n\endcsname{221}
\expandafter\def\csname res@uh-s2-fam\endcsname{68}
\expandafter\def\csname res@uh-s2-ice\endcsname{92.7}
\expandafter\def\csname res@uh-s2-vector\endcsname{92.8}
\expandafter\def\csname res@uh-s2-long\endcsname{93.6}
\expandafter\def\csname res@uh-s2-gap\endcsname{+0.0}
\expandafter\def\csname res@uh-s2-gapci\endcsname{[$-$2.6, +2.5]}
\expandafter\def\csname res@uh-s3-n\endcsname{143}
\expandafter\def\csname res@uh-s3-fam\endcsname{51}
\expandafter\def\csname res@uh-s3-ice\endcsname{93.0}
\expandafter\def\csname res@uh-s3-vector\endcsname{92.3}
\expandafter\def\csname res@uh-s3-long\endcsname{92.3}
\expandafter\def\csname res@uh-s3-gap\endcsname{+0.7}
\expandafter\def\csname res@uh-s3-gapci\endcsname{[$-$3.1, +4.1]}
\expandafter\def\csname res@uh-s4-n\endcsname{381}
\expandafter\def\csname res@uh-s4-fam\endcsname{91}
\expandafter\def\csname res@uh-s4-ice\endcsname{82.9}
\expandafter\def\csname res@uh-s4-vector\endcsname{88.4}
\expandafter\def\csname res@uh-s4-long\endcsname{58.5}
\expandafter\def\csname res@uh-s4-gap\endcsname{$-$5.5}
\expandafter\def\csname res@uh-s4-gapci\endcsname{[$-$10.1, $-$1.0]}
\expandafter\def\csname res@uh-s5-n\endcsname{253}
\expandafter\def\csname res@uh-s5-fam\endcsname{70}
\expandafter\def\csname res@uh-s5-ice\endcsname{94.1}
\expandafter\def\csname res@uh-s5-vector\endcsname{96.0}
\expandafter\def\csname res@uh-s5-long\endcsname{94.9}
\expandafter\def\csname res@uh-s5-gap\endcsname{$-$2.0}
\expandafter\def\csname res@uh-s5-gapci\endcsname{[$-$5.7, +1.5]}
\expandafter\def\csname res@uh-s6-n\endcsname{156}
\expandafter\def\csname res@uh-s6-fam\endcsname{39}
\expandafter\def\csname res@uh-s6-ice\endcsname{88.3}
\expandafter\def\csname res@uh-s6-vector\endcsname{90.8}
\expandafter\def\csname res@uh-s6-long\endcsname{91.2}
\expandafter\def\csname res@uh-s6-gap\endcsname{$-$2.7}
\expandafter\def\csname res@uh-s6-gapci\endcsname{[$-$6.7, +0.7]}
\expandafter\def\csname res@uh-s7-n\endcsname{310}
\expandafter\def\csname res@uh-s7-fam\endcsname{71}
\expandafter\def\csname res@uh-s7-ice\endcsname{97.7}
\expandafter\def\csname res@uh-s7-vector\endcsname{97.7}
\expandafter\def\csname res@uh-s7-long\endcsname{98.0}
\expandafter\def\csname res@uh-s7-gap\endcsname{+0.0}
\expandafter\def\csname res@uh-s7-gapci\endcsname{[+0.0, +0.0]}
\expandafter\def\csname res@uh-s9-n\endcsname{662}
\expandafter\def\csname res@uh-s9-fam\endcsname{198}
\expandafter\def\csname res@uh-s9-ice\endcsname{86.4}
\expandafter\def\csname res@uh-s9-vector\endcsname{87.8}
\expandafter\def\csname res@uh-s9-long\endcsname{83.5}
\expandafter\def\csname res@uh-s9-gap\endcsname{$-$1.4}
\expandafter\def\csname res@uh-s9-gapci\endcsname{[$-$3.2, +0.5]}
\expandafter\def\csname res@ut-syn-attribution-n\endcsname{158}
\expandafter\def\csname res@ut-syn-attribution-ice\endcsname{98.1}
\expandafter\def\csname res@ut-syn-attribution-vector\endcsname{98.7}
\expandafter\def\csname res@ut-syn-attribution-long\endcsname{98.7}
\expandafter\def\csname res@ut-syn-fact_recall-n\endcsname{1{,}072}
\expandafter\def\csname res@ut-syn-fact_recall-ice\endcsname{91.8}
\expandafter\def\csname res@ut-syn-fact_recall-vector\endcsname{93.0}
\expandafter\def\csname res@ut-syn-fact_recall-long\endcsname{81.9}
\expandafter\def\csname res@ut-syn-hypothetical-n\endcsname{66}
\expandafter\def\csname res@ut-syn-hypothetical-ice\endcsname{98.5}
\expandafter\def\csname res@ut-syn-hypothetical-vector\endcsname{98.5}
\expandafter\def\csname res@ut-syn-hypothetical-long\endcsname{95.5}
\expandafter\def\csname res@ut-syn-negative-n\endcsname{88}
\expandafter\def\csname res@ut-syn-negative-ice\endcsname{58.0}
\expandafter\def\csname res@ut-syn-negative-vector\endcsname{57.5}
\expandafter\def\csname res@ut-syn-negative-long\endcsname{56.8}
\expandafter\def\csname res@ut-syn-preference-n\endcsname{226}
\expandafter\def\csname res@ut-syn-preference-ice\endcsname{91.1}
\expandafter\def\csname res@ut-syn-preference-vector\endcsname{96.4}
\expandafter\def\csname res@ut-syn-preference-long\endcsname{91.7}
\expandafter\def\csname res@ut-syn-temporal-n\endcsname{194}
\expandafter\def\csname res@ut-syn-temporal-ice\endcsname{79.9}
\expandafter\def\csname res@ut-syn-temporal-vector\endcsname{80.4}
\expandafter\def\csname res@ut-syn-temporal-long\endcsname{76.2}
\expandafter\def\csname res@ut-syn-update-n\endcsname{593}
\expandafter\def\csname res@ut-syn-update-ice\endcsname{91.7}
\expandafter\def\csname res@ut-syn-update-vector\endcsname{94.4}
\expandafter\def\csname res@ut-syn-update-long\endcsname{94.2}
\expandafter\def\csname res@people-vector-diff\endcsname{+10.4}
\expandafter\def\csname res@people-vector-ci\endcsname{[+2.4, +18.5]}
\expandafter\def\csname res@datok-syn-vector\endcsname{29{,}844}
\expandafter\def\csname res@datok-syn-long\endcsname{125{,}030}
\expandafter\def\csname res@datok-priv-vector\endcsname{28{,}639}
\expandafter\def\csname res@datok-priv-long\endcsname{211{,}449}
\expandafter\def\csname res@datok-priv-vector2k\endcsname{6{,}766}
\expandafter\def\csname res@ef-six-ice\endcsname{89.2}
\expandafter\def\csname res@ef-six-vector\endcsname{70.8}
\expandafter\def\csname res@ef-six-ice2k\endcsname{63.5}
\expandafter\def\csname res@ef-six-vector2k\endcsname{38.1}
\expandafter\def\csname res@ef-six-mem0\endcsname{50.5}
\expandafter\def\csname res@ef-six-amem\endcsname{49.9}
\expandafter\def\csname res@ef-six-graphiti\endcsname{29.0}
\expandafter\def\csname res@ef-priv-ice\endcsname{89.3}
\expandafter\def\csname res@ef-priv-vector\endcsname{70.8}
\expandafter\def\csname res@ef-priv-ice2k\endcsname{72.5}
\expandafter\def\csname res@ef-priv-vector2k\endcsname{40.4}
\expandafter\def\csname res@ef-priv-mem0\endcsname{51.9}
\expandafter\def\csname res@ef-priv-amem\endcsname{48.8}
\expandafter\def\csname res@ef-priv-graphiti\endcsname{38.5}
\expandafter\def\csname res@ef-syn-ice\endcsname{94.7}
\expandafter\def\csname res@ef-syn-ice-top10\endcsname{83.2}
\expandafter\def\csname res@ef-syn-vector\endcsname{97.8}
\expandafter\def\csname res@ef-syn-vector-top10\endcsname{76.7}
\expandafter\def\csname res@ef-syn-ice2k\endcsname{83.8}
\expandafter\def\csname res@ef-syn-ice2k-top10\endcsname{82.3}
\expandafter\def\csname res@ef-syn-vector2k\endcsname{80.0}
\expandafter\def\csname res@ef-syn-vector2k-top10\endcsname{74.8}
\expandafter\def\csname res@ef-syn-mem0\endcsname{65.9}
\expandafter\def\csname res@ef-syn-mem0-top10\endcsname{65.9}
\expandafter\def\csname res@ef-syn-amem\endcsname{73.6}
\expandafter\def\csname res@ef-syn-amem-top10\endcsname{69.1}
\expandafter\def\csname res@ef-syn-graphiti\endcsname{60.7}
\expandafter\def\csname res@ef-syn-graphiti-top10\endcsname{60.7}
\expandafter\def\csname res@ef-real-ice-top10\endcsname{64.4}
\expandafter\def\csname res@ef-real-vector-top10\endcsname{36.8}
\expandafter\def\csname res@ef-real-ice2k-top10\endcsname{63.7}
\expandafter\def\csname res@ef-real-vector2k-top10\endcsname{31.9}
\expandafter\def\csname res@ef-real-mem0-top10\endcsname{51.0}
\expandafter\def\csname res@ef-real-amem-top10\endcsname{42.7}
\expandafter\def\csname res@ef-real-graphiti-top10\endcsname{32.4}
\expandafter\def\csname res@ef-all-n\endcsname{4{,}210}
\expandafter\def\csname res@ef-all-ice\endcsname{92.2}
\expandafter\def\csname res@ef-all-ice-pieces\endcsname{74}
\expandafter\def\csname res@ef-all-vector\endcsname{85.5}
\expandafter\def\csname res@ef-all-vector-pieces\endcsname{160}
\expandafter\def\csname res@ef-all-ice2k\endcsname{76.0}
\expandafter\def\csname res@ef-all-ice2k-pieces\endcsname{10}
\expandafter\def\csname res@ef-all-vector2k\endcsname{61.2}
\expandafter\def\csname res@ef-all-vector2k-pieces\endcsname{15}
\expandafter\def\csname res@ef-all-mem0\endcsname{59.1}
\expandafter\def\csname res@ef-all-mem0-pieces\endcsname{10}
\expandafter\def\csname res@ef-all-amem\endcsname{62.6}
\expandafter\def\csname res@ef-all-amem-pieces\endcsname{15}
\expandafter\def\csname res@ef-all-graphiti\endcsname{47.8}
\expandafter\def\csname res@ef-all-graphiti-pieces\endcsname{10}
\expandafter\def\csname res@da-syn-vector-dated\endcsname{90.3}
\expandafter\def\csname res@da-syn-vector-undated\endcsname{87.6}
\expandafter\def\csname res@da-syn-vector-diff\endcsname{+2.7}
\expandafter\def\csname res@da-syn-vector-ci\endcsname{[+1.1, +4.3]}
\expandafter\def\csname res@da-syn-long-dated\endcsname{88.9}
\expandafter\def\csname res@da-syn-long-undated\endcsname{85.2}
\expandafter\def\csname res@da-syn-long-diff\endcsname{+3.7}
\expandafter\def\csname res@da-syn-long-ci\endcsname{[+2.2, +5.3]}
\expandafter\def\csname res@da-syn-vector2k-dated\endcsname{84.3}
\expandafter\def\csname res@da-priv-vector-dated\endcsname{50.9}
\expandafter\def\csname res@da-priv-vector-undated\endcsname{52.0}
\expandafter\def\csname res@da-priv-vector-diff\endcsname{$-$1.2}
\expandafter\def\csname res@da-priv-vector-ci\endcsname{[$-$4.8, +2.4]}
\expandafter\def\csname res@da-priv-long-dated\endcsname{57.0}
\expandafter\def\csname res@da-priv-long-undated\endcsname{57.3}
\expandafter\def\csname res@da-priv-long-diff\endcsname{$-$0.3}
\expandafter\def\csname res@da-priv-long-ci\endcsname{[$-$3.9, +3.4]}
\expandafter\def\csname res@da-priv-vector2k-dated\endcsname{30.3}
\expandafter\def\csname res@py-syn-tok\endcsname{28{,}709}
\expandafter\def\csname res@py-syn-recent\endcsname{4{,}190}
\expandafter\def\csname res@py-syn-recent-share\endcsname{14.6}
\expandafter\def\csname res@py-syn-memory\endcsname{24{,}153}
\expandafter\def\csname res@py-syn-memory-share\endcsname{84.1}
\expandafter\def\csname res@py-syn-system\endcsname{270}
\expandafter\def\csname res@py-syn-system-share\endcsname{0.9}
\expandafter\def\csname res@py-syn-slots\endcsname{76}
\expandafter\def\csname res@py-syn-slots-share\endcsname{0.3}
\expandafter\def\csname res@py-syn-bm25-tok\endcsname{7{,}534}
\expandafter\def\csname res@py-syn-bm25-prompt\endcsname{26.2}
\expandafter\def\csname res@py-syn-bm25-reach\endcsname{15.7}
\expandafter\def\csname res@py-syn-bm25-only\endcsname{15.6}
\expandafter\def\csname res@py-syn-bm25vector-tok\endcsname{8{,}579}
\expandafter\def\csname res@py-syn-bm25vector-prompt\endcsname{29.9}
\expandafter\def\csname res@py-syn-bm25vector-reach\endcsname{66.1}
\expandafter\def\csname res@py-syn-bm25vector-only\endcsname{65.0}
\expandafter\def\csname res@py-syn-cold-tok\endcsname{78}
\expandafter\def\csname res@py-syn-cold-prompt\endcsname{0.3}
\expandafter\def\csname res@py-syn-cold-reach\endcsname{1.3}
\expandafter\def\csname res@py-syn-cold-only\endcsname{1.3}
\expandafter\def\csname res@py-syn-facts-tok\endcsname{988}
\expandafter\def\csname res@py-syn-facts-prompt\endcsname{3.4}
\expandafter\def\csname res@py-syn-facts-reach\endcsname{8.4}
\expandafter\def\csname res@py-syn-facts-only\endcsname{3.2}
\expandafter\def\csname res@py-syn-vector-tok\endcsname{6{,}939}
\expandafter\def\csname res@py-syn-vector-prompt\endcsname{24.2}
\expandafter\def\csname res@py-syn-vector-reach\endcsname{8.4}
\expandafter\def\csname res@py-syn-vector-only\endcsname{4.4}
\expandafter\def\csname res@py-real-tok\endcsname{30{,}162}
\expandafter\def\csname res@py-real-recent\endcsname{2{,}915}
\expandafter\def\csname res@py-real-recent-share\endcsname{9.7}
\expandafter\def\csname res@py-real-memory\endcsname{26{,}889}
\expandafter\def\csname res@py-real-memory-share\endcsname{89.1}
\expandafter\def\csname res@py-real-system\endcsname{270}
\expandafter\def\csname res@py-real-system-share\endcsname{0.9}
\expandafter\def\csname res@py-real-slots\endcsname{64}
\expandafter\def\csname res@py-real-slots-share\endcsname{0.2}
\expandafter\def\csname res@py-real-bm25-tok\endcsname{8{,}741}
\expandafter\def\csname res@py-real-bm25-prompt\endcsname{29.0}
\expandafter\def\csname res@py-real-bm25-reach\endcsname{18.2}
\expandafter\def\csname res@py-real-bm25-only\endcsname{13.8}
\expandafter\def\csname res@py-real-bm25vector-tok\endcsname{9{,}638}
\expandafter\def\csname res@py-real-bm25vector-prompt\endcsname{31.9}
\expandafter\def\csname res@py-real-bm25vector-reach\endcsname{35.7}
\expandafter\def\csname res@py-real-bm25vector-only\endcsname{34.1}
\expandafter\def\csname res@py-real-cold-tok\endcsname{4}
\expandafter\def\csname res@py-real-cold-prompt\endcsname{0.0}
\expandafter\def\csname res@py-real-cold-reach\endcsname{0.1}
\expandafter\def\csname res@py-real-cold-only\endcsname{0.1}
\expandafter\def\csname res@py-real-facts-tok\endcsname{1{,}376}
\expandafter\def\csname res@py-real-facts-prompt\endcsname{4.6}
\expandafter\def\csname res@py-real-facts-reach\endcsname{30.9}
\expandafter\def\csname res@py-real-facts-only\endcsname{5.3}
\expandafter\def\csname res@py-real-vector-tok\endcsname{7{,}095}
\expandafter\def\csname res@py-real-vector-prompt\endcsname{23.5}
\expandafter\def\csname res@py-real-vector-reach\endcsname{30.9}
\expandafter\def\csname res@py-real-vector-only\endcsname{10.3}
\expandafter\def\csname res@py-real2k-facts-memory\endcsname{27.4}
\expandafter\def\csname res@py-real2k-facts-reach\endcsname{36.1}
\expandafter\def\csname res@py-real2k-facts-only\endcsname{21.1}
\expandafter\def\csname res@py-real2k-vector-memory\endcsname{35.1}
\expandafter\def\csname res@py-real2k-vector-reach\endcsname{21.2}
\expandafter\def\csname res@py-real2k-vector-only\endcsname{8.0}
\expandafter\def\csname res@kd-asks\endcsname{34}
\expandafter\def\csname res@kd-questions\endcsname{16}
\expandafter\def\csname res@kd-changed-ice\endcsname{93.2}
\expandafter\def\csname res@kd-changed-vector\endcsname{96.9}
\expandafter\def\csname res@kd-changed-long\endcsname{96.9}
\expandafter\def\csname res@rf39-four-checked\endcsname{980}
\expandafter\def\csname res@rf39-four-newer\endcsname{39}
\expandafter\def\csname res@rf39-own-checked\endcsname{390}
\expandafter\def\csname res@rf39-own-newer\endcsname{9}
\expandafter\def\csname res@lcp-diff\endcsname{+5.8}
\expandafter\def\csname res@lcp-ci\endcsname{[+4.2, +7.3]}
\expandafter\def\csname res@lmev-dated\endcsname{90.0}
\expandafter\def\csname res@lmev-undated\endcsname{76.0}
\expandafter\def\csname res@lmev-dated2k\endcsname{87.9}
\expandafter\def\csname res@lmev-undated2k\endcsname{79.0}
\expandafter\def\csname res@lcv-dated-j\endcsname{71.9}
\expandafter\def\csname res@lcv-dated-f1\endcsname{48.8}
\expandafter\def\csname res@lcv-undated-j\endcsname{64.3}
\expandafter\def\csname res@lcv-undated-f1\endcsname{41.4}
\expandafter\def\csname res@lmep-diff\endcsname{$-$6.0}
\expandafter\def\csname res@lmep-ci\endcsname{[$-$13.0, +1.0]}
\expandafter\def\csname res@su-six-ice-judged\endcsname{18.8}
\expandafter\def\csname res@su-six-ice-safe\endcsname{25.8}
\expandafter\def\csname res@su-six-ice-estimate\endcsname{51.6}
\expandafter\def\csname res@su-six-ice-core\endcsname{61.1}
\expandafter\def\csname res@su-six-vector-judged\endcsname{14.9}
\expandafter\def\csname res@su-six-vector-safe\endcsname{21.2}
\expandafter\def\csname res@su-six-vector-estimate\endcsname{42.5}
\expandafter\def\csname res@su-six-vector-core\endcsname{50.7}
\expandafter\def\csname res@su-six-long-judged\endcsname{10.2}
\expandafter\def\csname res@su-six-long-safe\endcsname{14.2}
\expandafter\def\csname res@su-six-long-estimate\endcsname{35.5}
\expandafter\def\csname res@su-six-long-core\endcsname{44.9}
\expandafter\def\csname res@su-priv-ice-judged\endcsname{22.1}
\expandafter\def\csname res@su-priv-ice-safe\endcsname{31.7}
\expandafter\def\csname res@su-priv-ice-estimate\endcsname{54.2}
\expandafter\def\csname res@su-priv-ice-core\endcsname{61.8}
\expandafter\def\csname res@su-priv-vector-judged\endcsname{13.8}
\expandafter\def\csname res@su-priv-vector-safe\endcsname{21.6}
\expandafter\def\csname res@su-priv-vector-estimate\endcsname{42.2}
\expandafter\def\csname res@su-priv-vector-core\endcsname{49.8}
\expandafter\def\csname res@su-priv-long-judged\endcsname{11.2}
\expandafter\def\csname res@su-priv-long-safe\endcsname{18.3}
\expandafter\def\csname res@su-priv-long-estimate\endcsname{40.0}
\expandafter\def\csname res@su-priv-long-core\endcsname{49.6}
\expandafter\def\csname res@su-priv-mem0-judged\endcsname{6.4}
\expandafter\def\csname res@su-priv-mem0-safe\endcsname{8.5}
\expandafter\def\csname res@su-priv-mem0-estimate\endcsname{17.9}
\expandafter\def\csname res@su-priv-mem0-core\endcsname{20.7}
\expandafter\def\csname res@su-syn-ice-judged\endcsname{34.4}
\expandafter\def\csname res@su-syn-ice-safe\endcsname{50.1}
\expandafter\def\csname res@su-syn-ice-estimate\endcsname{80.2}
\expandafter\def\csname res@su-syn-ice-core\endcsname{90.1}
\expandafter\def\csname res@su-syn-vector-judged\endcsname{37.0}
\expandafter\def\csname res@su-syn-vector-safe\endcsname{52.8}
\expandafter\def\csname res@su-syn-vector-estimate\endcsname{82.2}
\expandafter\def\csname res@su-syn-vector-core\endcsname{91.9}
\expandafter\def\csname res@su-syn-long-judged\endcsname{26.0}
\expandafter\def\csname res@su-syn-long-safe\endcsname{42.9}
\expandafter\def\csname res@su-syn-long-estimate\endcsname{74.8}
\expandafter\def\csname res@su-syn-long-core\endcsname{86.0}
\expandafter\def\csname res@su-all-ice-judged\endcsname{27.6}
\expandafter\def\csname res@su-all-ice-safe\endcsname{39.6}
\expandafter\def\csname res@su-all-ice-estimate\endcsname{67.1}
\expandafter\def\csname res@su-all-ice-core\endcsname{76.5}
\expandafter\def\csname res@su-all-vector-judged\endcsname{26.4}
\expandafter\def\csname res@su-all-vector-safe\endcsname{38.0}
\expandafter\def\csname res@su-all-vector-estimate\endcsname{63.4}
\expandafter\def\csname res@su-all-vector-core\endcsname{72.3}
\expandafter\def\csname res@su-all-long-judged\endcsname{18.7}
\expandafter\def\csname res@su-all-long-safe\endcsname{30.0}
\expandafter\def\csname res@su-all-long-estimate\endcsname{56.9}
\expandafter\def\csname res@su-all-long-core\endcsname{67.3}
\expandafter\def\csname res@h6-g1-n\endcsname{60}
\expandafter\def\csname res@h6-g1-kappa\endcsname{0.83}
\expandafter\def\csname res@h6-g1-up\endcsname{2}
\expandafter\def\csname res@h6-g1-down\endcsname{3}
\expandafter\def\csname res@h6-g1-never\endcsname{19}
\expandafter\def\csname res@h6-g1-stated\endcsname{22}
\expandafter\def\csname res@h6-g2-kappa\endcsname{0.82}
\expandafter\def\csname res@h6-g2-up\endcsname{4}
\expandafter\def\csname res@h6-g2-down\endcsname{1}
\expandafter\def\csname res@h6-g2-never\endcsname{21}
\expandafter\def\csname res@h6-g2-stated\endcsname{20}
\expandafter\def\csname res@h6-g2-decided\endcsname{28}
\expandafter\def\csname res@h6-never-n\endcsname{21}
\expandafter\def\csname res@h6-flags\endcsname{56}
\expandafter\def\csname res@h6-ice-n\endcsname{20}
\expandafter\def\csname res@sp-six-user-n\endcsname{330}
\expandafter\def\csname res@sp-six-user-ice\endcsname{69.0}
\expandafter\def\csname res@sp-six-user-vector\endcsname{67.0}
\expandafter\def\csname res@sp-six-user-long\endcsname{47.9}
\expandafter\def\csname res@sp-six-user-vector-gap\endcsname{+1.8}
\expandafter\def\csname res@sp-six-user-vector-gapci\endcsname{[$-$6.3, +9.6]}
\expandafter\def\csname res@sp-six-user-found-ice\endcsname{86.1}
\expandafter\def\csname res@sp-six-user-found-vector\endcsname{76.7}
\expandafter\def\csname res@sp-six-assistant-n\endcsname{736}
\expandafter\def\csname res@sp-six-assistant-ice\endcsname{60.9}
\expandafter\def\csname res@sp-six-assistant-vector\endcsname{43.5}
\expandafter\def\csname res@sp-six-assistant-long\endcsname{44.3}
\expandafter\def\csname res@sp-six-assistant-vector-gap\endcsname{+17.2}
\expandafter\def\csname res@sp-six-assistant-vector-gapci\endcsname{[+11.4, +23.3]}
\expandafter\def\csname res@sp-six-assistant-found-ice\endcsname{90.7}
\expandafter\def\csname res@sp-six-assistant-found-vector\endcsname{67.3}
\expandafter\def\csname res@sp-six-both-n\endcsname{170}
\expandafter\def\csname res@sp-six-both-ice\endcsname{52.3}
\expandafter\def\csname res@sp-six-both-vector\endcsname{43.5}
\expandafter\def\csname res@sp-six-both-long\endcsname{32.5}
\expandafter\def\csname res@sp-six-both-vector-gap\endcsname{+8.8}
\expandafter\def\csname res@sp-six-both-vector-gapci\endcsname{[$-$3.6, +20.9]}
\expandafter\def\csname res@sp-six-both-found-ice\endcsname{88.7}
\expandafter\def\csname res@sp-six-both-found-vector\endcsname{74.9}
\expandafter\def\csname res@fo-six-n\endcsname{65}
\expandafter\def\csname res@fo-six-ice-25\endcsname{69.2}
\expandafter\def\csname res@fo-six-ice-50\endcsname{76.9}
\expandafter\def\csname res@fo-six-ice-75\endcsname{72.3}
\expandafter\def\csname res@fo-six-ice-100\endcsname{66.1}
\expandafter\def\csname res@fo-six-vector-25\endcsname{61.5}
\expandafter\def\csname res@fo-six-vector-50\endcsname{60.0}
\expandafter\def\csname res@fo-six-vector-75\endcsname{58.5}
\expandafter\def\csname res@fo-six-vector-100\endcsname{58.5}
\expandafter\def\csname res@fo-six-long-25\endcsname{70.8}
\expandafter\def\csname res@fo-six-long-50\endcsname{50.8}
\expandafter\def\csname res@fo-six-long-75\endcsname{23.1}
\expandafter\def\csname res@fo-six-long-100\endcsname{21.5}
\expandafter\def\csname res@sp-priv-user-n\endcsname{173}
\expandafter\def\csname res@sp-priv-assistant-n\endcsname{394}
\expandafter\def\csname res@sp-priv-both-n\endcsname{121}
\expandafter\def\csname res@fo-priv-n\endcsname{31}
\expandafter\def\csname res@fo-priv-ice-25\endcsname{74.2}
\expandafter\def\csname res@fo-priv-ice-50\endcsname{64.5}
\expandafter\def\csname res@fo-priv-ice-75\endcsname{61.3}
\expandafter\def\csname res@fo-priv-ice-100\endcsname{58.1}
\expandafter\def\csname res@fo-priv-vector-25\endcsname{64.5}
\expandafter\def\csname res@fo-priv-vector-50\endcsname{61.3}
\expandafter\def\csname res@fo-priv-vector-75\endcsname{58.1}
\expandafter\def\csname res@fo-priv-vector-100\endcsname{58.1}
\expandafter\def\csname res@fo-priv-long-25\endcsname{71.0}
\expandafter\def\csname res@fo-priv-long-50\endcsname{29.0}
\expandafter\def\csname res@fo-priv-long-75\endcsname{32.3}
\expandafter\def\csname res@fo-priv-long-100\endcsname{22.6}
\expandafter\def\csname res@fo-priv-mem0-25\endcsname{25.8}
\expandafter\def\csname res@fo-priv-mem0-50\endcsname{29.0}
\expandafter\def\csname res@fo-priv-mem0-75\endcsname{29.0}
\expandafter\def\csname res@fo-priv-mem0-100\endcsname{38.7}
\expandafter\def\csname res@sf-real-from-32-n\endcsname{32}
\expandafter\def\csname res@sf-real-from-32-ice\endcsname{77.4}
\expandafter\def\csname res@sf-real-from-32-vector\endcsname{68.8}
\expandafter\def\csname res@sf-real-from-32-long\endcsname{75.0}
\expandafter\def\csname res@sf-real-from-32-vector-gap\endcsname{+9.7}
\expandafter\def\csname res@sf-real-from-32-vector-gapci\endcsname{[$-$6.5, +25.8]}
\expandafter\def\csname res@sf-real-from-32-found-ice\endcsname{96.7}
\expandafter\def\csname res@sf-real-from-32-found-vector\endcsname{98.3}
\expandafter\def\csname res@sf-real-from-64-n\endcsname{142}
\expandafter\def\csname res@sf-real-from-64-ice\endcsname{78.9}
\expandafter\def\csname res@sf-real-from-64-vector\endcsname{66.0}
\expandafter\def\csname res@sf-real-from-64-long\endcsname{74.7}
\expandafter\def\csname res@sf-real-from-64-vector-gap\endcsname{+12.8}
\expandafter\def\csname res@sf-real-from-64-vector-gapci\endcsname{[+5.2, +20.8]}
\expandafter\def\csname res@sf-real-from-64-found-ice\endcsname{96.8}
\expandafter\def\csname res@sf-real-from-64-found-vector\endcsname{87.6}
\expandafter\def\csname res@sf-real-from-128-n\endcsname{267}
\expandafter\def\csname res@sf-real-from-128-ice\endcsname{68.0}
\expandafter\def\csname res@sf-real-from-128-vector\endcsname{56.6}
\expandafter\def\csname res@sf-real-from-128-long\endcsname{71.4}
\expandafter\def\csname res@sf-real-from-128-vector-gap\endcsname{+11.4}
\expandafter\def\csname res@sf-real-from-128-vector-gapci\endcsname{[+3.9, +18.7]}
\expandafter\def\csname res@sf-real-from-128-found-ice\endcsname{96.0}
\expandafter\def\csname res@sf-real-from-128-found-vector\endcsname{83.9}
\expandafter\def\csname res@sf-real-from-256-n\endcsname{664}
\expandafter\def\csname res@sf-real-from-256-ice\endcsname{64.6}
\expandafter\def\csname res@sf-real-from-256-vector\endcsname{54.2}
\expandafter\def\csname res@sf-real-from-256-long\endcsname{54.2}
\expandafter\def\csname res@sf-real-from-256-vector-gap\endcsname{+10.3}
\expandafter\def\csname res@sf-real-from-256-vector-gapci\endcsname{[+5.6, +14.9]}
\expandafter\def\csname res@sf-real-from-256-found-ice\endcsname{91.8}
\expandafter\def\csname res@sf-real-from-256-found-vector\endcsname{76.4}
\expandafter\def\csname res@sf-real-over-512-n\endcsname{1{,}029}
\expandafter\def\csname res@sf-real-over-512-ice\endcsname{54.3}
\expandafter\def\csname res@sf-real-over-512-vector\endcsname{43.3}
\expandafter\def\csname res@sf-real-over-512-long\endcsname{30.0}
\expandafter\def\csname res@sf-real-over-512-vector-gap\endcsname{+10.8}
\expandafter\def\csname res@sf-real-over-512-vector-gapci\endcsname{[+6.7, +14.8]}
\expandafter\def\csname res@sf-real-over-512-found-ice\endcsname{84.3}
\expandafter\def\csname res@sf-real-over-512-found-vector\endcsname{60.2}
\expandafter\def\csname res@sp-real-user-n\endcsname{503}
\expandafter\def\csname res@sp-real-user-ice\endcsname{69.5}
\expandafter\def\csname res@sp-real-user-vector\endcsname{68.0}
\expandafter\def\csname res@sp-real-user-long\endcsname{47.8}
\expandafter\def\csname res@sp-real-user-vector-gap\endcsname{+1.4}
\expandafter\def\csname res@sp-real-user-vector-gapci\endcsname{[$-$5.4, +8.6]}
\expandafter\def\csname res@sp-real-user-found-ice\endcsname{89.0}
\expandafter\def\csname res@sp-real-user-found-vector\endcsname{77.5}
\expandafter\def\csname res@sp-real-assistant-n\endcsname{1{,}130}
\expandafter\def\csname res@sp-real-assistant-ice\endcsname{64.1}
\expandafter\def\csname res@sp-real-assistant-vector\endcsname{45.5}
\expandafter\def\csname res@sp-real-assistant-long\endcsname{48.5}
\expandafter\def\csname res@sp-real-assistant-vector-gap\endcsname{+18.5}
\expandafter\def\csname res@sp-real-assistant-vector-gapci\endcsname{[+13.6, +23.2]}
\expandafter\def\csname res@sp-real-assistant-found-ice\endcsname{90.0}
\expandafter\def\csname res@sp-real-assistant-found-vector\endcsname{67.8}
\expandafter\def\csname res@sp-real-both-n\endcsname{291}
\expandafter\def\csname res@sp-real-both-ice\endcsname{46.2}
\expandafter\def\csname res@sp-real-both-vector\endcsname{36.5}
\expandafter\def\csname res@sp-real-both-long\endcsname{33.1}
\expandafter\def\csname res@sp-real-both-vector-gap\endcsname{+9.4}
\expandafter\def\csname res@sp-real-both-vector-gapci\endcsname{[+1.5, +17.6]}
\expandafter\def\csname res@sp-real-both-found-ice\endcsname{86.5}
\expandafter\def\csname res@sp-real-both-found-vector\endcsname{70.9}
\expandafter\def\csname res@ov-real-every-n\endcsname{212}
\expandafter\def\csname res@ov-real-every-ice\endcsname{28.8}
\expandafter\def\csname res@ov-real-every-vector\endcsname{21.7}
\expandafter\def\csname res@ov-real-every-vector-gap\endcsname{+7.1}
\expandafter\def\csname res@ov-real-every-vector-gapci\endcsname{[+0.9, +13.5]}
\expandafter\def\csname res@sf-syn-under-32-n\endcsname{221}
\expandafter\def\csname res@sf-syn-under-32-ice\endcsname{95.9}
\expandafter\def\csname res@sf-syn-under-32-vector\endcsname{97.3}
\expandafter\def\csname res@sf-syn-under-32-long\endcsname{97.7}
\expandafter\def\csname res@sf-syn-under-32-vector-gap\endcsname{$-$1.4}
\expandafter\def\csname res@sf-syn-under-32-vector-gapci\endcsname{[$-$3.9, +0.9]}
\expandafter\def\csname res@sf-syn-under-32-found-ice\endcsname{88.7}
\expandafter\def\csname res@sf-syn-under-32-found-vector\endcsname{97.7}
\expandafter\def\csname res@sf-syn-from-32-n\endcsname{414}
\expandafter\def\csname res@sf-syn-from-32-ice\endcsname{91.8}
\expandafter\def\csname res@sf-syn-from-32-vector\endcsname{93.7}
\expandafter\def\csname res@sf-syn-from-32-long\endcsname{93.4}
\expandafter\def\csname res@sf-syn-from-32-vector-gap\endcsname{$-$1.9}
\expandafter\def\csname res@sf-syn-from-32-vector-gapci\endcsname{[$-$3.9, +0.0]}
\expandafter\def\csname res@sf-syn-from-32-found-ice\endcsname{94.7}
\expandafter\def\csname res@sf-syn-from-32-found-vector\endcsname{98.5}
\expandafter\def\csname res@sf-syn-from-64-n\endcsname{599}
\expandafter\def\csname res@sf-syn-from-64-ice\endcsname{92.8}
\expandafter\def\csname res@sf-syn-from-64-vector\endcsname{93.3}
\expandafter\def\csname res@sf-syn-from-64-long\endcsname{94.0}
\expandafter\def\csname res@sf-syn-from-64-vector-gap\endcsname{$-$0.5}
\expandafter\def\csname res@sf-syn-from-64-vector-gapci\endcsname{[$-$2.2, +1.2]}
\expandafter\def\csname res@sf-syn-from-64-found-ice\endcsname{96.7}
\expandafter\def\csname res@sf-syn-from-64-found-vector\endcsname{98.1}
\expandafter\def\csname res@sf-syn-from-128-n\endcsname{738}
\expandafter\def\csname res@sf-syn-from-128-ice\endcsname{89.8}
\expandafter\def\csname res@sf-syn-from-128-vector\endcsname{91.1}
\expandafter\def\csname res@sf-syn-from-128-long\endcsname{91.4}
\expandafter\def\csname res@sf-syn-from-128-vector-gap\endcsname{$-$1.2}
\expandafter\def\csname res@sf-syn-from-128-vector-gapci\endcsname{[$-$2.9, +0.5]}
\expandafter\def\csname res@sf-syn-from-128-found-ice\endcsname{97.1}
\expandafter\def\csname res@sf-syn-from-128-found-vector\endcsname{98.5}
\expandafter\def\csname res@sf-syn-from-256-n\endcsname{425}
\expandafter\def\csname res@sf-syn-from-256-ice\endcsname{82.1}
\expandafter\def\csname res@sf-syn-from-256-vector\endcsname{86.8}
\expandafter\def\csname res@sf-syn-from-256-long\endcsname{51.9}
\expandafter\def\csname res@sf-syn-from-256-vector-gap\endcsname{$-$4.7}
\expandafter\def\csname res@sf-syn-from-256-vector-gapci\endcsname{[$-$8.3, $-$1.1]}
\expandafter\def\csname res@sf-syn-from-256-found-ice\endcsname{90.8}
\expandafter\def\csname res@sf-syn-from-256-found-vector\endcsname{95.3}
\expandafter\def\csname res@sp-syn-user-n\endcsname{2{,}130}
\expandafter\def\csname res@sp-syn-user-ice\endcsname{91.1}
\expandafter\def\csname res@sp-syn-user-vector\endcsname{93.2}
\expandafter\def\csname res@sp-syn-user-long\endcsname{86.5}
\expandafter\def\csname res@sp-syn-user-vector-gap\endcsname{$-$2.1}
\expandafter\def\csname res@sp-syn-user-vector-gapci\endcsname{[$-$3.3, $-$0.9]}
\expandafter\def\csname res@sp-syn-user-found-ice\endcsname{94.4}
\expandafter\def\csname res@sp-syn-user-found-vector\endcsname{97.7}
\expandafter\def\csname res@sp-syn-assistant-n\endcsname{156}
\expandafter\def\csname res@sp-syn-assistant-ice\endcsname{98.7}
\expandafter\def\csname res@sp-syn-assistant-vector\endcsname{99.4}
\expandafter\def\csname res@sp-syn-assistant-long\endcsname{99.4}
\expandafter\def\csname res@sp-syn-assistant-vector-gap\endcsname{$-$0.6}
\expandafter\def\csname res@sp-syn-assistant-vector-gapci\endcsname{[$-$3.9, +1.8]}
\expandafter\def\csname res@sp-syn-assistant-found-ice\endcsname{98.7}
\expandafter\def\csname res@sp-syn-assistant-found-vector\endcsname{98.7}
\expandafter\def\csname res@fo-syn-n\endcsname{155}
\expandafter\def\csname res@fo-syn-ice-25\endcsname{94.2}
\expandafter\def\csname res@fo-syn-ice-50\endcsname{87.7}
\expandafter\def\csname res@fo-syn-ice-75\endcsname{91.6}
\expandafter\def\csname res@fo-syn-ice-100\endcsname{94.8}
\expandafter\def\csname res@fo-syn-vector-25\endcsname{94.8}
\expandafter\def\csname res@fo-syn-vector-50\endcsname{93.5}
\expandafter\def\csname res@fo-syn-vector-75\endcsname{93.5}
\expandafter\def\csname res@fo-syn-vector-100\endcsname{94.2}
\expandafter\def\csname res@fo-syn-long-25\endcsname{95.5}
\expandafter\def\csname res@fo-syn-long-50\endcsname{94.8}
\expandafter\def\csname res@fo-syn-long-75\endcsname{76.8}
\expandafter\def\csname res@fo-syn-long-100\endcsname{69.0}
\expandafter\def\csname res@un-syn-ci\endcsname{[$-$3.2, +0.1]}
\expandafter\def\csname res@sp-all-user-n\endcsname{2{,}633}
\expandafter\def\csname res@sp-all-assistant-n\endcsname{1{,}286}
\expandafter\def\csname res@sp-all-both-n\endcsname{291}
\expandafter\def\csname res@fo-all-n\endcsname{251}
\expandafter\def\csname res@fo-all-ice-25\endcsname{85.3}
\expandafter\def\csname res@fo-all-ice-50\endcsname{82.1}
\expandafter\def\csname res@fo-all-ice-75\endcsname{82.9}
\expandafter\def\csname res@fo-all-ice-100\endcsname{82.9}
\expandafter\def\csname res@fo-all-vector-25\endcsname{82.5}
\expandafter\def\csname res@fo-all-vector-50\endcsname{80.9}
\expandafter\def\csname res@fo-all-vector-75\endcsname{80.1}
\expandafter\def\csname res@fo-all-vector-100\endcsname{80.5}
\expandafter\def\csname res@fo-all-long-25\endcsname{86.1}
\expandafter\def\csname res@fo-all-long-50\endcsname{75.3}
\expandafter\def\csname res@fo-all-long-75\endcsname{57.4}
\expandafter\def\csname res@fo-all-long-100\endcsname{51.0}
\expandafter\def\csname res@mk-all-ice-lost-same\endcsname{97}
\expandafter\def\csname res@pc-ice-mean\endcsname{340}
\expandafter\def\csname res@pc-vector-mean\endcsname{178}
\expandafter\def\csname res@pc-mem0-mean\endcsname{54}
\expandafter\def\csname res@pc-amem-mean\endcsname{819}
\expandafter\def\csname res@pc-graphiti-mean\endcsname{32}
\expandafter\def\csname res@pc-vector-user-real\endcsname{87.3}
\expandafter\def\csname res@es-syn-vector-undated-q\endcsname{+3.2}
\expandafter\def\csname res@es-syn-vector-undated-q-ci\endcsname{[+1.1, +5.3]}
\expandafter\def\csname res@es-syn-vector-dated-q\endcsname{$-$0.5}
\expandafter\def\csname res@es-syn-vector-dated-q-ci\endcsname{[$-$2.1, +1.0]}
\expandafter\def\csname res@es-syn-long-dated-q\endcsname{+0.4}
\expandafter\def\csname res@es-syn-long-dated-q-ci\endcsname{[$-$1.6, +2.2]}
\expandafter\def\csname res@es-priv-vector-dated-q\endcsname{+9.2}
\expandafter\def\csname res@es-priv-vector-dated-q-ci\endcsname{[+2.9, +15.4]}
\expandafter\def\csname res@qb-story-entries\endcsname{7,895}
\expandafter\def\csname res@qb-story-agreed\endcsname{5,538}
\expandafter\def\csname res@qb-story-keptbycode\endcsname{88}
\expandafter\def\csname res@qb-story-rejectedbycode\endcsname{11}
\expandafter\def\csname res@qb-story-droppedinreview\endcsname{11}
\expandafter\def\csname res@qb-novel-entries\endcsname{3,029}
\expandafter\def\csname res@qb-novel-agreed\endcsname{2,113}
\expandafter\def\csname res@qb-novel-keptbycode\endcsname{91}
\expandafter\def\csname res@qb-novel-rejectedbycode\endcsname{6}
\expandafter\def\csname res@qb-novel-droppedinreview\endcsname{12}
\expandafter\def\csname res@qb-video-entries\endcsname{3,543}
\expandafter\def\csname res@qb-video-agreed\endcsname{2,671}
\expandafter\def\csname res@qb-video-keptbycode\endcsname{86}
\expandafter\def\csname res@qb-video-rejectedbycode\endcsname{15}
\expandafter\def\csname res@qb-video-droppedinreview\endcsname{10}
\expandafter\def\csname res@qb-circuit-entries\endcsname{3,823}
\expandafter\def\csname res@qb-circuit-agreed\endcsname{2,754}
\expandafter\def\csname res@qb-circuit-keptbycode\endcsname{89}
\expandafter\def\csname res@qb-circuit-rejectedbycode\endcsname{17}
\expandafter\def\csname res@qb-circuit-droppedinreview\endcsname{10}
\expandafter\def\csname res@qb-student-entries\endcsname{5,398}
\expandafter\def\csname res@qb-student-agreed\endcsname{4,653}
\expandafter\def\csname res@qb-student-keptbycode\endcsname{85}
\expandafter\def\csname res@qb-student-rejectedbycode\endcsname{17}
\expandafter\def\csname res@qb-student-droppedinreview\endcsname{21}
\expandafter\def\csname res@qb-demand-entries\endcsname{1,122}
\expandafter\def\csname res@qb-demand-agreed\endcsname{893}
\expandafter\def\csname res@qb-demand-keptbycode\endcsname{87}
\expandafter\def\csname res@qb-demand-rejectedbycode\endcsname{17}
\expandafter\def\csname res@qb-demand-droppedinreview\endcsname{16}
\expandafter\def\csname res@qb-a-entries\endcsname{3,275}
\expandafter\def\csname res@qb-a-agreed\endcsname{2,192}
\expandafter\def\csname res@qb-a-keptbycode\endcsname{76}
\expandafter\def\csname res@qb-a-rejectedbycode\endcsname{17}
\expandafter\def\csname res@qb-a-droppedinreview\endcsname{10}
\expandafter\def\csname res@qb-sw-entries\endcsname{635}
\expandafter\def\csname res@qb-sw-agreed\endcsname{414}
\expandafter\def\csname res@qb-sw-keptbycode\endcsname{30}
\expandafter\def\csname res@qb-sw-rejectedbycode\endcsname{6}
\expandafter\def\csname res@qb-sw-droppedinreview\endcsname{9}
\expandafter\def\csname res@qb-lap-entries\endcsname{979}
\expandafter\def\csname res@qb-lap-agreed\endcsname{720}
\expandafter\def\csname res@qb-lap-keptbycode\endcsname{24}
\expandafter\def\csname res@qb-lap-rejectedbycode\endcsname{6}
\expandafter\def\csname res@qb-lap-droppedinreview\endcsname{10}
\expandafter\def\csname res@qb-ice2-entries\endcsname{4,400}
\expandafter\def\csname res@qb-ice2-agreed\endcsname{3,251}
\expandafter\def\csname res@qb-ice2-keptbycode\endcsname{92}
\expandafter\def\csname res@qb-ice2-rejectedbycode\endcsname{20}
\expandafter\def\csname res@qb-ice2-droppedinreview\endcsname{16}
\expandafter\def\csname res@qb-b-entries\endcsname{8,513}
\expandafter\def\csname res@qb-b-agreed\endcsname{6,927}
\expandafter\def\csname res@qb-b-keptbycode\endcsname{181}
\expandafter\def\csname res@qb-b-rejectedbycode\endcsname{47}
\expandafter\def\csname res@qb-b-droppedinreview\endcsname{18}
\expandafter\def\csname res@bwreg-syn\endcsname{21}
\expandafter\def\csname res@bwreg-priv\endcsname{60}
\expandafter\def\csname res@sp-real-assistant-share\endcsname{58.7}
\expandafter\def\csname res@sp-syn-assistant-share\endcsname{6.8}
\expandafter\def\csname res@ha-all-answers\endcsname{220}
\expandafter\def\csname res@ha-all-verdicts\endcsname{327}
\expandafter\def\csname res@ha-all-withheld\endcsname{25}
\expandafter\def\csname res@ha-all-gave\endcsname{6}
\expandafter\def\csname res@ha-all-pct\endcsname{90.5}
\expandafter\def\csname res@ha-all-ci\endcsname{[86.9, 93.8]}
\expandafter\def\csname res@ha-all-kappa\endcsname{0.76}
\expandafter\def\csname res@ha-syn-answers\endcsname{123}
\expandafter\def\csname res@ha-syn-verdicts\endcsname{171}
\expandafter\def\csname res@ha-syn-withheld\endcsname{5}
\expandafter\def\csname res@ha-syn-gave\endcsname{2}
\expandafter\def\csname res@ha-syn-pct\endcsname{95.9}
\expandafter\def\csname res@ha-syn-ci\endcsname{[91.8, 98.9]}
\expandafter\def\csname res@ha-syn-kappa\endcsname{0.84}
\expandafter\def\csname res@ha-priv-answers\endcsname{37}
\expandafter\def\csname res@ha-priv-verdicts\endcsname{37}
\expandafter\def\csname res@ha-priv-withheld\endcsname{14}
\expandafter\def\csname res@ha-priv-gave\endcsname{0}
\expandafter\def\csname res@ha-priv-pct\endcsname{62.2}
\expandafter\def\csname res@ha-priv-ci\endcsname{[46.0, 78.4]}
\expandafter\def\csname res@ha-priv-kappa\endcsname{0.28}
\expandafter\def\csname res@ha-six-answers\endcsname{60}
\expandafter\def\csname res@ha-six-verdicts\endcsname{119}
\expandafter\def\csname res@ha-six-withheld\endcsname{6}
\expandafter\def\csname res@ha-six-gave\endcsname{4}
\expandafter\def\csname res@ha-six-pct\endcsname{91.6}
\expandafter\def\csname res@ha-six-ci\endcsname{[86.4, 96.6]}
\expandafter\def\csname res@ha-six-kappa\endcsname{0.83}
\expandafter\def\csname res@ha-ice-answers\endcsname{72}
\expandafter\def\csname res@ha-ice-verdicts\endcsname{107}
\expandafter\def\csname res@ha-ice-withheld\endcsname{9}
\expandafter\def\csname res@ha-ice-gave\endcsname{0}
\expandafter\def\csname res@ha-ice-pct\endcsname{91.6}
\expandafter\def\csname res@ha-ice-ci\endcsname{[85.9, 96.4]}
\expandafter\def\csname res@ha-ice-kappa\endcsname{0.76}
\expandafter\def\csname res@ha-vector-answers\endcsname{74}
\expandafter\def\csname res@ha-vector-verdicts\endcsname{112}
\expandafter\def\csname res@ha-vector-withheld\endcsname{7}
\expandafter\def\csname res@ha-vector-gave\endcsname{5}
\expandafter\def\csname res@ha-vector-pct\endcsname{89.3}
\expandafter\def\csname res@ha-vector-ci\endcsname{[81.8, 95.5]}
\expandafter\def\csname res@ha-vector-kappa\endcsname{0.75}
\expandafter\def\csname res@ha-long-answers\endcsname{74}
\expandafter\def\csname res@ha-long-verdicts\endcsname{108}
\expandafter\def\csname res@ha-long-withheld\endcsname{9}
\expandafter\def\csname res@ha-long-gave\endcsname{1}
\expandafter\def\csname res@ha-long-pct\endcsname{90.7}
\expandafter\def\csname res@ha-long-ci\endcsname{[84.8, 95.6]}
\expandafter\def\csname res@ha-long-kappa\endcsname{0.77}
\expandafter\def\csname res@ha-between-n\endcsname{107}
\expandafter\def\csname res@ha-between-same\endcsname{99}
\expandafter\def\csname res@su6-g1-ice\endcsname{28.1}
\expandafter\def\csname res@su6-g1-vector\endcsname{22.7}
\expandafter\def\csname res@su6-g1-vector-gap\endcsname{+5.3}
\expandafter\def\csname res@su6-g1-vector-gapci\endcsname{[+2.1, +8.5]}
\expandafter\def\csname res@su6-g1-long\endcsname{16.0}
\expandafter\def\csname res@su6-g2-ice\endcsname{39.2}
\expandafter\def\csname res@su6-g2-vector\endcsname{31.9}
\expandafter\def\csname res@su6-g2-vector-gap\endcsname{+7.1}
\expandafter\def\csname res@su6-g2-vector-gapci\endcsname{[+3.6, +10.5]}
\expandafter\def\csname res@su6-g2-long\endcsname{24.4}
\expandafter\def\csname res@ep-six-followed\endcsname{60}
\expandafter\def\csname res@ep-six-n-25\endcsname{69}
\expandafter\def\csname res@ep-six-ice-25\endcsname{92.8}
\expandafter\def\csname res@eq-six-ice-25\endcsname{93.3}
\expandafter\def\csname res@ep-six-vector-25\endcsname{85.6}
\expandafter\def\csname res@eq-six-vector-25\endcsname{83.5}
\expandafter\def\csname res@ep-six-ice2k-25\endcsname{76.7}
\expandafter\def\csname res@eq-six-ice2k-25\endcsname{74.9}
\expandafter\def\csname res@ep-six-vector2k-25\endcsname{60.3}
\expandafter\def\csname res@eq-six-vector2k-25\endcsname{59.3}
\expandafter\def\csname res@ep-six-mem0-25\endcsname{75.2}
\expandafter\def\csname res@eq-six-mem0-25\endcsname{76.5}
\expandafter\def\csname res@ep-six-amem-25\endcsname{66.3}
\expandafter\def\csname res@eq-six-amem-25\endcsname{66.2}
\expandafter\def\csname res@ep-six-graphiti-25\endcsname{39.4}
\expandafter\def\csname res@eq-six-graphiti-25\endcsname{36.9}
\expandafter\def\csname res@ep-six-n-50\endcsname{133}
\expandafter\def\csname res@ep-six-ice-50\endcsname{94.9}
\expandafter\def\csname res@eq-six-ice-50\endcsname{96.4}
\expandafter\def\csname res@ep-six-vector-50\endcsname{82.1}
\expandafter\def\csname res@eq-six-vector-50\endcsname{81.8}
\expandafter\def\csname res@ep-six-ice2k-50\endcsname{71.6}
\expandafter\def\csname res@eq-six-ice2k-50\endcsname{72.4}
\expandafter\def\csname res@ep-six-vector2k-50\endcsname{50.8}
\expandafter\def\csname res@eq-six-vector2k-50\endcsname{53.9}
\expandafter\def\csname res@ep-six-mem0-50\endcsname{56.9}
\expandafter\def\csname res@eq-six-mem0-50\endcsname{60.1}
\expandafter\def\csname res@ep-six-amem-50\endcsname{58.8}
\expandafter\def\csname res@eq-six-amem-50\endcsname{59.3}
\expandafter\def\csname res@ep-six-graphiti-50\endcsname{28.5}
\expandafter\def\csname res@eq-six-graphiti-50\endcsname{32.5}
\expandafter\def\csname res@ep-six-n-75\endcsname{254}
\expandafter\def\csname res@ep-six-ice-75\endcsname{87.8}
\expandafter\def\csname res@eq-six-ice-75\endcsname{90.3}
\expandafter\def\csname res@ep-six-vector-75\endcsname{67.4}
\expandafter\def\csname res@eq-six-vector-75\endcsname{79.3}
\expandafter\def\csname res@ep-six-ice2k-75\endcsname{64.4}
\expandafter\def\csname res@eq-six-ice2k-75\endcsname{72.4}
\expandafter\def\csname res@ep-six-vector2k-75\endcsname{35.4}
\expandafter\def\csname res@eq-six-vector2k-75\endcsname{50.3}
\expandafter\def\csname res@ep-six-mem0-75\endcsname{47.7}
\expandafter\def\csname res@eq-six-mem0-75\endcsname{65.4}
\expandafter\def\csname res@ep-six-amem-75\endcsname{49.4}
\expandafter\def\csname res@eq-six-amem-75\endcsname{60.1}
\expandafter\def\csname res@ep-six-graphiti-75\endcsname{27.7}
\expandafter\def\csname res@eq-six-graphiti-75\endcsname{29.4}
\expandafter\def\csname res@ep-six-n-100\endcsname{357}
\expandafter\def\csname res@ep-six-ice-100\endcsname{85.1}
\expandafter\def\csname res@eq-six-ice-100\endcsname{88.9}
\expandafter\def\csname res@ep-six-vector-100\endcsname{64.2}
\expandafter\def\csname res@eq-six-vector-100\endcsname{76.0}
\expandafter\def\csname res@ep-six-ice2k-100\endcsname{55.7}
\expandafter\def\csname res@eq-six-ice2k-100\endcsname{66.0}
\expandafter\def\csname res@ep-six-vector2k-100\endcsname{29.6}
\expandafter\def\csname res@eq-six-vector2k-100\endcsname{50.3}
\expandafter\def\csname res@ep-six-mem0-100\endcsname{44.4}
\expandafter\def\csname res@eq-six-mem0-100\endcsname{64.3}
\expandafter\def\csname res@ep-six-amem-100\endcsname{43.2}
\expandafter\def\csname res@eq-six-amem-100\endcsname{57.6}
\expandafter\def\csname res@ep-six-graphiti-100\endcsname{27.5}
\expandafter\def\csname res@eq-six-graphiti-100\endcsname{26.1}
\expandafter\def\csname res@ep-priv-followed\endcsname{29}
\expandafter\def\csname res@ep-priv-n-25\endcsname{29}
\expandafter\def\csname res@ep-priv-ice-25\endcsname{94.8}
\expandafter\def\csname res@eq-priv-ice-25\endcsname{94.8}
\expandafter\def\csname res@ep-priv-vector-25\endcsname{82.2}
\expandafter\def\csname res@eq-priv-vector-25\endcsname{82.2}
\expandafter\def\csname res@ep-priv-ice2k-25\endcsname{81.0}
\expandafter\def\csname res@eq-priv-ice2k-25\endcsname{81.0}
\expandafter\def\csname res@ep-priv-vector2k-25\endcsname{42.5}
\expandafter\def\csname res@eq-priv-vector2k-25\endcsname{42.5}
\expandafter\def\csname res@ep-priv-mem0-25\endcsname{54.0}
\expandafter\def\csname res@eq-priv-mem0-25\endcsname{54.0}
\expandafter\def\csname res@ep-priv-amem-25\endcsname{60.3}
\expandafter\def\csname res@eq-priv-amem-25\endcsname{60.3}
\expandafter\def\csname res@ep-priv-graphiti-25\endcsname{26.4}
\expandafter\def\csname res@eq-priv-graphiti-25\endcsname{26.4}
\expandafter\def\csname res@ep-priv-n-50\endcsname{85}
\expandafter\def\csname res@ep-priv-ice-50\endcsname{90.4}
\expandafter\def\csname res@eq-priv-ice-50\endcsname{89.7}
\expandafter\def\csname res@ep-priv-vector-50\endcsname{73.4}
\expandafter\def\csname res@eq-priv-vector-50\endcsname{80.5}
\expandafter\def\csname res@ep-priv-ice2k-50\endcsname{71.7}
\expandafter\def\csname res@eq-priv-ice2k-50\endcsname{75.9}
\expandafter\def\csname res@ep-priv-vector2k-50\endcsname{41.0}
\expandafter\def\csname res@eq-priv-vector2k-50\endcsname{40.8}
\expandafter\def\csname res@ep-priv-mem0-50\endcsname{53.8}
\expandafter\def\csname res@eq-priv-mem0-50\endcsname{47.1}
\expandafter\def\csname res@ep-priv-amem-50\endcsname{56.2}
\expandafter\def\csname res@eq-priv-amem-50\endcsname{56.9}
\expandafter\def\csname res@ep-priv-graphiti-50\endcsname{40.6}
\expandafter\def\csname res@eq-priv-graphiti-50\endcsname{24.7}
\expandafter\def\csname res@ep-priv-n-75\endcsname{153}
\expandafter\def\csname res@ep-priv-ice-75\endcsname{88.4}
\expandafter\def\csname res@eq-priv-ice-75\endcsname{86.2}
\expandafter\def\csname res@ep-priv-vector-75\endcsname{70.4}
\expandafter\def\csname res@eq-priv-vector-75\endcsname{66.7}
\expandafter\def\csname res@ep-priv-ice2k-75\endcsname{70.7}
\expandafter\def\csname res@eq-priv-ice2k-75\endcsname{59.8}
\expandafter\def\csname res@ep-priv-vector2k-75\endcsname{41.0}
\expandafter\def\csname res@eq-priv-vector2k-75\endcsname{40.8}
\expandafter\def\csname res@ep-priv-mem0-75\endcsname{54.8}
\expandafter\def\csname res@eq-priv-mem0-75\endcsname{47.1}
\expandafter\def\csname res@ep-priv-amem-75\endcsname{48.6}
\expandafter\def\csname res@eq-priv-amem-75\endcsname{50.6}
\expandafter\def\csname res@ep-priv-graphiti-75\endcsname{39.0}
\expandafter\def\csname res@eq-priv-graphiti-75\endcsname{27.0}
\expandafter\def\csname res@ep-priv-n-100\endcsname{206}
\expandafter\def\csname res@ep-priv-ice-100\endcsname{86.8}
\expandafter\def\csname res@eq-priv-ice-100\endcsname{89.7}
\expandafter\def\csname res@ep-priv-vector-100\endcsname{63.9}
\expandafter\def\csname res@eq-priv-vector-100\endcsname{59.8}
\expandafter\def\csname res@ep-priv-ice2k-100\endcsname{70.3}
\expandafter\def\csname res@eq-priv-ice2k-100\endcsname{63.2}
\expandafter\def\csname res@ep-priv-vector2k-100\endcsname{40.8}
\expandafter\def\csname res@eq-priv-vector2k-100\endcsname{40.8}
\expandafter\def\csname res@ep-priv-mem0-100\endcsname{51.6}
\expandafter\def\csname res@eq-priv-mem0-100\endcsname{43.7}
\expandafter\def\csname res@ep-priv-amem-100\endcsname{44.1}
\expandafter\def\csname res@eq-priv-amem-100\endcsname{50.6}
\expandafter\def\csname res@ep-priv-graphiti-100\endcsname{33.8}
\expandafter\def\csname res@eq-priv-graphiti-100\endcsname{30.5}
\expandafter\def\csname res@eq-real-ice-25\endcsname{93.8}
\expandafter\def\csname res@eq-real-vector-25\endcsname{83.0}
\expandafter\def\csname res@eq-real-ice-100\endcsname{89.1}
\expandafter\def\csname res@eq-real-vector-100\endcsname{70.7}
\expandafter\def\csname res@ep-syn-followed\endcsname{164}
\expandafter\def\csname res@ep-syn-n-25\endcsname{164}
\expandafter\def\csname res@ep-syn-ice-25\endcsname{93.6}
\expandafter\def\csname res@eq-syn-ice-25\endcsname{93.6}
\expandafter\def\csname res@ep-syn-vector-25\endcsname{97.9}
\expandafter\def\csname res@eq-syn-vector-25\endcsname{97.9}
\expandafter\def\csname res@ep-syn-ice2k-25\endcsname{83.2}
\expandafter\def\csname res@eq-syn-ice2k-25\endcsname{83.2}
\expandafter\def\csname res@ep-syn-vector2k-25\endcsname{88.7}
\expandafter\def\csname res@eq-syn-vector2k-25\endcsname{88.7}
\expandafter\def\csname res@ep-syn-mem0-25\endcsname{74.7}
\expandafter\def\csname res@eq-syn-mem0-25\endcsname{74.7}
\expandafter\def\csname res@ep-syn-amem-25\endcsname{83.5}
\expandafter\def\csname res@eq-syn-amem-25\endcsname{83.5}
\expandafter\def\csname res@ep-syn-graphiti-25\endcsname{67.7}
\expandafter\def\csname res@eq-syn-graphiti-25\endcsname{67.7}
\expandafter\def\csname res@ep-syn-n-50\endcsname{348}
\expandafter\def\csname res@ep-syn-ice-50\endcsname{95.0}
\expandafter\def\csname res@eq-syn-ice-50\endcsname{92.4}
\expandafter\def\csname res@ep-syn-vector-50\endcsname{97.9}
\expandafter\def\csname res@eq-syn-vector-50\endcsname{97.9}
\expandafter\def\csname res@ep-syn-ice2k-50\endcsname{86.1}
\expandafter\def\csname res@eq-syn-ice2k-50\endcsname{80.6}
\expandafter\def\csname res@ep-syn-vector2k-50\endcsname{81.3}
\expandafter\def\csname res@eq-syn-vector2k-50\endcsname{80.0}
\expandafter\def\csname res@ep-syn-mem0-50\endcsname{66.9}
\expandafter\def\csname res@eq-syn-mem0-50\endcsname{64.9}
\expandafter\def\csname res@ep-syn-amem-50\endcsname{75.4}
\expandafter\def\csname res@eq-syn-amem-50\endcsname{76.7}
\expandafter\def\csname res@ep-syn-graphiti-50\endcsname{60.9}
\expandafter\def\csname res@eq-syn-graphiti-50\endcsname{57.4}
\expandafter\def\csname res@ep-syn-n-75\endcsname{468}
\expandafter\def\csname res@ep-syn-ice-75\endcsname{94.9}
\expandafter\def\csname res@eq-syn-ice-75\endcsname{94.5}
\expandafter\def\csname res@ep-syn-vector-75\endcsname{98.0}
\expandafter\def\csname res@eq-syn-vector-75\endcsname{99.4}
\expandafter\def\csname res@ep-syn-ice2k-75\endcsname{84.0}
\expandafter\def\csname res@eq-syn-ice2k-75\endcsname{80.8}
\expandafter\def\csname res@ep-syn-vector2k-75\endcsname{77.8}
\expandafter\def\csname res@eq-syn-vector2k-75\endcsname{77.6}
\expandafter\def\csname res@ep-syn-mem0-75\endcsname{64.6}
\expandafter\def\csname res@eq-syn-mem0-75\endcsname{61.7}
\expandafter\def\csname res@ep-syn-amem-75\endcsname{72.8}
\expandafter\def\csname res@eq-syn-amem-75\endcsname{71.5}
\expandafter\def\csname res@ep-syn-graphiti-75\endcsname{61.2}
\expandafter\def\csname res@eq-syn-graphiti-75\endcsname{55.5}
\expandafter\def\csname res@ep-syn-n-100\endcsname{556}
\expandafter\def\csname res@ep-syn-ice-100\endcsname{93.5}
\expandafter\def\csname res@eq-syn-ice-100\endcsname{90.3}
\expandafter\def\csname res@ep-syn-vector-100\endcsname{96.9}
\expandafter\def\csname res@eq-syn-vector-100\endcsname{99.1}
\expandafter\def\csname res@ep-syn-ice2k-100\endcsname{82.3}
\expandafter\def\csname res@eq-syn-ice2k-100\endcsname{76.3}
\expandafter\def\csname res@ep-syn-vector2k-100\endcsname{75.1}
\expandafter\def\csname res@eq-syn-vector2k-100\endcsname{75.9}
\expandafter\def\csname res@ep-syn-mem0-100\endcsname{63.4}
\expandafter\def\csname res@eq-syn-mem0-100\endcsname{55.2}
\expandafter\def\csname res@ep-syn-amem-100\endcsname{70.9}
\expandafter\def\csname res@eq-syn-amem-100\endcsname{67.9}
\expandafter\def\csname res@ep-syn-graphiti-100\endcsname{59.3}
\expandafter\def\csname res@eq-syn-graphiti-100\endcsname{54.0}
\expandafter\def\csname res@sm-prompt-before\endcsname{44.0}
\expandafter\def\csname res@sm-prompt-after\endcsname{59.6}
\expandafter\def\csname res@sm-prompt-diff\endcsname{+15.6}
\expandafter\def\csname res@sm-prompt-ci\endcsname{[+13.0, +18.7]}
\expandafter\def\csname res@sm-readerj-before\endcsname{77.3}
\expandafter\def\csname res@sm-readerj-after\endcsname{86.0}
\expandafter\def\csname res@sm-readerj-diff\endcsname{+8.6}
\expandafter\def\csname res@sm-readerj-ci\endcsname{[+6.6, +10.5]}
\expandafter\def\csname res@sm-judge-before\endcsname{88.0}
\expandafter\def\csname res@sm-judge-after\endcsname{91.0}
\expandafter\def\csname res@sm-judge-diff\endcsname{+3.0}
\expandafter\def\csname res@sm-judge-ci\endcsname{[+0.0, +7.0]}
\expandafter\def\csname res@sm-datelme-before\endcsname{76.0}
\expandafter\def\csname res@sm-datelme-after\endcsname{90.0}
\expandafter\def\csname res@sm-datelme-diff\endcsname{+14.0}
\expandafter\def\csname res@sm-datelme-ci\endcsname{[+7.0, +22.0]}
\expandafter\def\csname res@sm-dateloco-before\endcsname{64.3}
\expandafter\def\csname res@sm-dateloco-after\endcsname{71.9}
\expandafter\def\csname res@sm-dateloco-diff\endcsname{+7.6}
\expandafter\def\csname res@sm-dateloco-ci\endcsname{[+5.4, +10.5]}
\expandafter\def\csname res@so-loco-amem-mem0-diff\endcsname{$-$4.6}
\expandafter\def\csname res@so-loco-amem-mem0-ci\endcsname{[$-$8.6, $-$0.8]}
\expandafter\def\csname res@so-syn-amem-mem0-diff\endcsname{+4.8}
\expandafter\def\csname res@so-syn-amem-mem0-ci\endcsname{[+2.0, +7.7]}
\expandafter\def\csname res@so-priv-amem-mem0-diff\endcsname{+21.7}
\expandafter\def\csname res@so-priv-amem-mem0-ci\endcsname{[+15.3, +28.4]}
\expandafter\def\csname res@pr-mem0-f1\endcsname{45.1}
\expandafter\def\csname res@pr-mem0-j\endcsname{66.9}
\expandafter\def\csname res@pr-mem0-jhead\endcsname{62.14}
\expandafter\def\csname res@pr-mem0-jdata\endcsname{66.88}
\expandafter\def\csname res@pr-mem0-tok\endcsname{1{,}764}
\expandafter\def\csname res@pr-mem0g-f1\endcsname{46.1}
\expandafter\def\csname res@pr-mem0g-j\endcsname{68.4}
\expandafter\def\csname res@pr-mem0g-tok\endcsname{3{,}616}
\expandafter\def\csname res@pr-zep-f1\endcsname{43.6}
\expandafter\def\csname res@pr-zep-j\endcsname{66.0}
\expandafter\def\csname res@pr-zep-tok\endcsname{3{,}911}
\expandafter\def\csname res@pr-langmem-f1\endcsname{36.9}
\expandafter\def\csname res@pr-openai-f1\endcsname{31.9}
\expandafter\def\csname res@pr-amemre-f1\endcsname{30.0}
\expandafter\def\csname res@pr-amemre-j\endcsname{48.4}
\expandafter\def\csname res@pr-amemre-tok\endcsname{2{,}520}
\expandafter\def\csname res@pr-amem-f1\endcsname{39.6}
\expandafter\def\csname res@pr-amem-tok\endcsname{2{,}520}
\expandafter\def\csname res@pr-amemfull-f1\endcsname{31.2}
\expandafter\def\csname res@pr-amemfull-tok\endcsname{16{,}910}
\expandafter\def\csname res@pr-full-j\endcsname{72.9}
\expandafter\def\csname res@pr-full-tok\endcsname{26{,}031}
\expandafter\def\csname res@who-lme-assistant\endcsname{10.7}
\expandafter\def\csname res@who-lme-marked\endcsname{479}
\expandafter\def\csname res@wl-real-user\endcsname{34}
\expandafter\def\csname res@wl-real-assistant\endcsname{426}
\expandafter\def\csname res@wl-syn-assistant\endcsname{76}
\expandafter\def\csname res@lcv-time-undated\endcsname{35.2}
\expandafter\def\csname res@lcv-rest-undated\endcsname{71.9}
\expandafter\def\csname res@lcv-time-dated\endcsname{71.0}
\expandafter\def\csname res@lcv-rest-dated\endcsname{72.1}
\expandafter\def\csname res@lmev-time-undated\endcsname{52.0}
\expandafter\def\csname res@lmev-time-dated\endcsname{92.0}
\expandafter\def\csname res@lmev-time-n\endcsname{25}
\expandafter\def\csname res@ww-real-ice-n\endcsname{713}
\expandafter\def\csname res@ww-real-ice-all\endcsname{64}
\expandafter\def\csname res@ww-real-ice-part\endcsname{24}
\expandafter\def\csname res@ww-real-ice-none\endcsname{12}
\expandafter\def\csname res@ww-real-ice-lost\endcsname{60}
\expandafter\def\csname res@ww-real-ice-lostthere\endcsname{39}
\expandafter\def\csname res@ww-real-ice-lostfell\endcsname{14}
\expandafter\def\csname res@ww-real-vector-n\endcsname{959}
\expandafter\def\csname res@ww-real-vector-all\endcsname{44}
\expandafter\def\csname res@ww-real-vector-part\endcsname{22}
\expandafter\def\csname res@ww-real-vector-none\endcsname{34}
\expandafter\def\csname res@ww-real-vector-lost\endcsname{36}
\expandafter\def\csname res@ww-real-vector-lostthere\endcsname{20}
\expandafter\def\csname res@ww-real-vector-lostfell\endcsname{9}
\expandafter\def\csname res@ww-real-long-n\endcsname{1{,}036}
\expandafter\def\csname res@ww-real-long-all\endcsname{31}
\expandafter\def\csname res@ww-real-long-part\endcsname{12}
\expandafter\def\csname res@ww-real-long-none\endcsname{57}
\expandafter\def\csname res@ww-real-long-lost\endcsname{171}
\expandafter\def\csname res@ww-real-long-lostthere\endcsname{10}
\expandafter\def\csname res@ww-real-long-lostfell\endcsname{145}
\expandafter\def\csname res@ww-six-ice-all\endcsname{68}
\expandafter\def\csname res@ww-syn-ice-n\endcsname{191}
\expandafter\def\csname res@ww-syn-ice-all\endcsname{70}
\expandafter\def\csname res@ww-syn-ice-part\endcsname{0}
\expandafter\def\csname res@ww-syn-ice-none\endcsname{30}
\expandafter\def\csname res@ww-syn-ice-lost\endcsname{35}
\expandafter\def\csname res@ww-syn-ice-lostthere\endcsname{20}
\expandafter\def\csname res@ww-syn-ice-lostfell\endcsname{11}
\expandafter\def\csname res@ww-syn-vector-n\endcsname{146}
\expandafter\def\csname res@ww-syn-vector-all\endcsname{84}
\expandafter\def\csname res@ww-syn-vector-part\endcsname{0}
\expandafter\def\csname res@ww-syn-vector-none\endcsname{16}
\expandafter\def\csname res@ww-syn-vector-lost\endcsname{22}
\expandafter\def\csname res@ww-syn-vector-lostthere\endcsname{20}
\expandafter\def\csname res@ww-syn-vector-lostfell\endcsname{2}
\expandafter\def\csname res@ww-syn-long-n\endcsname{287}
\expandafter\def\csname res@ww-syn-long-all\endcsname{39}
\expandafter\def\csname res@ww-syn-long-part\endcsname{0}
\expandafter\def\csname res@ww-syn-long-none\endcsname{61}
\expandafter\def\csname res@ww-syn-long-lost\endcsname{95}
\expandafter\def\csname res@ww-syn-long-lostthere\endcsname{12}
\expandafter\def\csname res@ww-syn-long-lostfell\endcsname{82}
\expandafter\def\csname res@ly-real-three-old\endcsname{147}
\expandafter\def\csname res@ly-real-three-both-old\endcsname{100}
\expandafter\def\csname res@or-real-three-diff\endcsname{+1.2}
\expandafter\def\csname res@or-real-three-ci\endcsname{[$-$8.6, +10.9]}
\expandafter\def\csname res@or-six-three-both\endcsname{33.9}
\expandafter\def\csname res@or-six-three-rest\endcsname{21.0}
\expandafter\def\csname res@or-six-three-diff\endcsname{+12.9}
\expandafter\def\csname res@or-six-three-ci\endcsname{[+1.0, +25.0]}
\expandafter\def\csname res@fk-priv-n\endcsname{315}
\expandafter\def\csname res@fp-priv-mem0-amem-n\endcsname{80}
\expandafter\def\csname res@fp-priv-mem0-amem-diff\endcsname{$-$52.5}
\expandafter\def\csname res@fp-priv-mem0-amem-ci\endcsname{[$-$65.3, $-$39.2]}
\expandafter\def\csname res@fk-priv-ice-found\endcsname{90.6}
\expandafter\def\csname res@fk-priv-ice-right\endcsname{65.4}
\expandafter\def\csname res@fk-priv-ice-rightall-n\endcsname{263}
\expandafter\def\csname res@fk-priv-ice-rightall\endcsname{76.0}
\expandafter\def\csname res@fk-priv-ice-rightall-ci\endcsname{[69.7, 82.2]}
\expandafter\def\csname res@fk-priv-ice-old\endcsname{6}
\expandafter\def\csname res@fk-priv-ice-oldthere\endcsname{6}
\expandafter\def\csname res@fk-priv-vector-found\endcsname{75.5}
\expandafter\def\csname res@fk-priv-vector-right\endcsname{51.7}
\expandafter\def\csname res@fk-priv-vector-rightall-n\endcsname{215}
\expandafter\def\csname res@fk-priv-vector-rightall\endcsname{67.4}
\expandafter\def\csname res@fk-priv-vector-rightall-ci\endcsname{[59.7, 75.0]}
\expandafter\def\csname res@fk-priv-vector-old\endcsname{3}
\expandafter\def\csname res@fk-priv-vector-oldthere\endcsname{1}
\expandafter\def\csname res@fk-priv-long-found\endcsname{84.5}
\expandafter\def\csname res@fk-priv-long-right\endcsname{58.7}
\expandafter\def\csname res@fk-priv-long-rightall-n\endcsname{254}
\expandafter\def\csname res@fk-priv-long-rightall\endcsname{70.1}
\expandafter\def\csname res@fk-priv-long-rightall-ci\endcsname{[63.3, 76.6]}
\expandafter\def\csname res@fk-priv-long-old\endcsname{1}
\expandafter\def\csname res@fk-priv-long-oldthere\endcsname{1}
\expandafter\def\csname res@fk-priv-mem0-found\endcsname{52.3}
\expandafter\def\csname res@fk-priv-mem0-right\endcsname{18.1}
\expandafter\def\csname res@fk-priv-mem0-rightall-n\endcsname{126}
\expandafter\def\csname res@fk-priv-mem0-rightall\endcsname{29.4}
\expandafter\def\csname res@fk-priv-mem0-rightall-ci\endcsname{[20.5, 39.4]}
\expandafter\def\csname res@fk-priv-mem0-old\endcsname{8}
\expandafter\def\csname res@fk-priv-mem0-oldthere\endcsname{4}
\expandafter\def\csname res@fk-priv-amem-found\endcsname{50.1}
\expandafter\def\csname res@fk-priv-amem-right\endcsname{40.9}
\expandafter\def\csname res@fk-priv-amem-rightall-n\endcsname{127}
\expandafter\def\csname res@fk-priv-amem-rightall\endcsname{79.5}
\expandafter\def\csname res@fk-priv-amem-rightall-ci\endcsname{[71.9, 86.7]}
\expandafter\def\csname res@fk-priv-amem-old\endcsname{3}
\expandafter\def\csname res@fk-priv-amem-oldthere\endcsname{1}
\expandafter\def\csname res@fk-priv-graphiti-found\endcsname{43.4}
\expandafter\def\csname res@fk-priv-graphiti-right\endcsname{9.2}
\expandafter\def\csname res@fk-priv-graphiti-rightall-n\endcsname{111}
\expandafter\def\csname res@fk-priv-graphiti-rightall\endcsname{12.6}
\expandafter\def\csname res@fk-priv-graphiti-rightall-ci\endcsname{[5.6, 21.1]}
\expandafter\def\csname res@fk-priv-graphiti-old\endcsname{7}
\expandafter\def\csname res@fk-priv-graphiti-oldthere\endcsname{4}
\expandafter\def\csname res@fk-syn-n\endcsname{923}
\expandafter\def\csname res@fk-syn-changed\endcsname{155}
\expandafter\def\csname res@fk-syn-ice-found\endcsname{96.0}
\expandafter\def\csname res@fk-syn-ice-right\endcsname{92.5}
\expandafter\def\csname res@fk-syn-ice-rightall-n\endcsname{886}
\expandafter\def\csname res@fk-syn-ice-rightall\endcsname{94.0}
\expandafter\def\csname res@fk-syn-ice-rightall-ci\endcsname{[92.2, 95.8]}
\expandafter\def\csname res@fk-syn-ice-old\endcsname{5}
\expandafter\def\csname res@fk-syn-ice-oldthere\endcsname{3}
\expandafter\def\csname res@fk-syn-vector-found\endcsname{98.3}
\expandafter\def\csname res@fk-syn-vector-right\endcsname{94.3}
\expandafter\def\csname res@fk-syn-vector-rightall-n\endcsname{907}
\expandafter\def\csname res@fk-syn-vector-rightall\endcsname{94.9}
\expandafter\def\csname res@fk-syn-vector-rightall-ci\endcsname{[93.4, 96.5]}
\expandafter\def\csname res@fk-syn-vector-old\endcsname{3}
\expandafter\def\csname res@fk-syn-vector-oldthere\endcsname{3}
\expandafter\def\csname res@fk-syn-long-found\endcsname{97.7}
\expandafter\def\csname res@fk-syn-long-right\endcsname{92.5}
\expandafter\def\csname res@fk-syn-long-rightall-n\endcsname{902}
\expandafter\def\csname res@fk-syn-long-rightall\endcsname{94.7}
\expandafter\def\csname res@fk-syn-long-rightall-ci\endcsname{[92.8, 96.2]}
\expandafter\def\csname res@fk-syn-long-old\endcsname{3}
\expandafter\def\csname res@fk-syn-long-oldthere\endcsname{3}
\expandafter\def\csname res@fk-syn-mem0-found\endcsname{68.5}
\expandafter\def\csname res@fk-syn-mem0-right\endcsname{78.2}
\expandafter\def\csname res@fk-syn-mem0-rightall-n\endcsname{632}
\expandafter\def\csname res@fk-syn-mem0-rightall\endcsname{87.7}
\expandafter\def\csname res@fk-syn-mem0-rightall-ci\endcsname{[84.8, 90.3]}
\expandafter\def\csname res@fk-syn-mem0-old\endcsname{22}
\expandafter\def\csname res@fk-syn-mem0-oldthere\endcsname{3}
\expandafter\def\csname res@fk-syn-amem-found\endcsname{75.2}
\expandafter\def\csname res@fk-syn-amem-right\endcsname{83.3}
\expandafter\def\csname res@fk-syn-amem-rightall-n\endcsname{694}
\expandafter\def\csname res@fk-syn-amem-rightall\endcsname{95.4}
\expandafter\def\csname res@fk-syn-amem-rightall-ci\endcsname{[93.7, 96.9]}
\expandafter\def\csname res@fk-syn-amem-old\endcsname{19}
\expandafter\def\csname res@fk-syn-amem-oldthere\endcsname{1}
\expandafter\def\csname res@fk-syn-graphiti-found\endcsname{62.6}
\expandafter\def\csname res@fk-syn-graphiti-right\endcsname{64.6}
\expandafter\def\csname res@fk-syn-graphiti-rightall-n\endcsname{578}
\expandafter\def\csname res@fk-syn-graphiti-rightall\endcsname{79.1}
\expandafter\def\csname res@fk-syn-graphiti-rightall-ci\endcsname{[75.2, 82.8]}
\expandafter\def\csname res@fk-syn-graphiti-old\endcsname{11}
\expandafter\def\csname res@fk-syn-graphiti-oldthere\endcsname{3}
\expandafter\def\csname res@fk-syn-raw-old\endcsname{11}
\expandafter\def\csname res@fk-syn-raw-oldthere\endcsname{9}
\expandafter\def\csname res@fk-syn-kept-old\endcsname{52}
\expandafter\def\csname res@fk-syn-kept-oldthere\endcsname{7}
\expandafter\def\csname res@mix-asasked\endcsname{+13.2}
\expandafter\def\csname res@mix-asasked-ci\endcsname{[+9.2, +17.3]}
\expandafter\def\csname res@mix-syntheticmix\endcsname{+2.6}
\expandafter\def\csname res@mix-syntheticmix-ci\endcsname{[$-$3.8, +9.1]}
\expandafter\def\csname res@mix-between\endcsname{+17.1}
\expandafter\def\csname res@mix-between-ci\endcsname{[+8.7, +25.7]}
\expandafter\def\csname res@vm-real-assistant-turn\endcsname{67.8}
\expandafter\def\csname res@vm-real-assistant-message\endcsname{35.4}
\expandafter\def\csname res@wf-real-assistant-ice\endcsname{80.7}
\expandafter\def\csname res@wf-real-assistant-vector\endcsname{42.4}
\expandafter\def\csname res@lmeb-2k-diff\endcsname{$-$11.1}
\expandafter\def\csname res@lmeb-2k-ci\endcsname{[$-$21.2, $-$2.0]}
\expandafter\def\csname res@tc-n\endcsname{193}
\expandafter\def\csname res@tc-ice\endcsname{24.9}
\expandafter\def\csname res@tc-vector\endcsname{15.0}
\expandafter\def\csname res@tc-long\endcsname{16.1}
\expandafter\def\csname res@ag-weighted\endcsname{85.0}
\expandafter\def\csname res@pr-cat-single\endcsname{841}
\expandafter\def\csname res@pr-cat-multi\endcsname{282}
\expandafter\def\csname res@pr-cat-single-turns\endcsname{1.1}
\expandafter\def\csname res@pr-cat-multi-turns\endcsname{3.1}
\expandafter\def\csname res@vl-real-25\endcsname{$-$8.3}
\expandafter\def\csname res@vl-real-25-ci\endcsname{[$-$16.7, +0.0]}
\expandafter\def\csname res@vl-real-100\endcsname{+36.5}
\expandafter\def\csname res@vl-real-100-ci\endcsname{[+26.0, +46.9]}
\expandafter\def\csname res@qm-six-words\endcsname{14}
\expandafter\def\csname res@qm-six-most\endcsname{6}
\expandafter\def\csname res@qm-six-items\endcsname{1.7}
\expandafter\def\csname res@qm-six-turns\endcsname{1.8}
\expandafter\def\csname res@qm-six-times\endcsname{3.1}
\expandafter\def\csname res@qm-six-several\endcsname{37.9}
\expandafter\def\csname res@pb-six-fixed\endcsname{293}
\expandafter\def\csname res@pb-six-recent\endcsname{2{,}166}
\expandafter\def\csname res@pb-six-memory\endcsname{28{,}479}
\expandafter\def\csname res@qm-priv-words\endcsname{16}
\expandafter\def\csname res@qm-priv-most\endcsname{6}
\expandafter\def\csname res@qm-priv-items\endcsname{1.8}
\expandafter\def\csname res@qm-priv-turns\endcsname{1.6}
\expandafter\def\csname res@qm-priv-times\endcsname{3.2}
\expandafter\def\csname res@qm-priv-several\endcsname{37.2}
\expandafter\def\csname res@pb-priv-fixed\endcsname{296}
\expandafter\def\csname res@pb-priv-recent\endcsname{4{,}300}
\expandafter\def\csname res@pb-priv-memory\endcsname{24{,}132}
\expandafter\def\csname res@qm-syn-words\endcsname{11}
\expandafter\def\csname res@qm-syn-most\endcsname{9}
\expandafter\def\csname res@qm-syn-items\endcsname{1.0}
\expandafter\def\csname res@qm-syn-turns\endcsname{1.2}
\expandafter\def\csname res@qm-syn-times\endcsname{3.7}
\expandafter\def\csname res@qm-syn-several\endcsname{19.7}
\expandafter\def\csname res@pb-syn-fixed\endcsname{290}
\expandafter\def\csname res@pb-syn-recent\endcsname{4{,}190}
\expandafter\def\csname res@pb-syn-memory\endcsname{24{,}229}
\expandafter\def\csname res@qm-all-words\endcsname{13}
\expandafter\def\csname res@qm-all-most\endcsname{9}
\expandafter\def\csname res@qm-all-items\endcsname{1.3}
\expandafter\def\csname res@qm-all-turns\endcsname{1.4}
\expandafter\def\csname res@qm-all-times\endcsname{3.4}
\expandafter\def\csname res@qm-all-several\endcsname{27.9}
\expandafter\def\csname res@pb-all-fixed\endcsname{292}
\expandafter\def\csname res@pb-all-recent\endcsname{3{,}588}
\expandafter\def\csname res@pb-all-memory\endcsname{25{,}514}
\expandafter\def\csname res@pa-asks\endcsname{260}
\expandafter\def\csname res@pa-full\endcsname{90.3}
\expandafter\def\csname res@pa-full-tok\endcsname{30{,}603}
\expandafter\def\csname res@pa-full-found\endcsname{99.2}
\expandafter\def\csname res@pa-full-top10\endcsname{89.1}
\expandafter\def\csname res@pa-loorerank\endcsname{81.5}
\expandafter\def\csname res@pa-loorerank-tok\endcsname{28{,}542}
\expandafter\def\csname res@pa-loorerank-found\endcsname{90.4}
\expandafter\def\csname res@pa-loorerank-top10\endcsname{73.6}
\expandafter\def\csname res@pa-loorerank-diff\endcsname{$-$8.9}
\expandafter\def\csname res@pa-loorerank-diffci\endcsname{[$-$13.0, $-$5.3]}
\expandafter\def\csname res@pa-loobm25\endcsname{88.8}
\expandafter\def\csname res@pa-loobm25-tok\endcsname{30{,}306}
\expandafter\def\csname res@pa-loobm25-found\endcsname{98.7}
\expandafter\def\csname res@pa-loobm25-top10\endcsname{88.7}
\expandafter\def\csname res@pa-loobm25-diff\endcsname{$-$1.6}
\expandafter\def\csname res@pa-loobm25-diffci\endcsname{[$-$4.2, +0.8]}
\expandafter\def\csname res@pa-loocodex\endcsname{89.6}
\expandafter\def\csname res@pa-loocodex-tok\endcsname{33{,}064}
\expandafter\def\csname res@pa-loocodex-found\endcsname{98.7}
\expandafter\def\csname res@pa-loocodex-top10\endcsname{90.4}
\expandafter\def\csname res@pa-loocodex-diff\endcsname{$-$0.8}
\expandafter\def\csname res@pa-loocodex-diffci\endcsname{[$-$3.0, +1.2]}
\expandafter\def\csname res@pa-loogate\endcsname{90.7}
\expandafter\def\csname res@pa-loogate-tok\endcsname{31{,}151}
\expandafter\def\csname res@pa-loogate-found\endcsname{99.2}
\expandafter\def\csname res@pa-loogate-top10\endcsname{89.1}
\expandafter\def\csname res@pa-loogate-diff\endcsname{+0.4}
\expandafter\def\csname res@pa-loogate-diffci\endcsname{[+0.0, +1.2]}
\expandafter\def\csname res@pa-lootemporal\endcsname{90.7}
\expandafter\def\csname res@pa-lootemporal-tok\endcsname{30{,}603}
\expandafter\def\csname res@pa-lootemporal-found\endcsname{99.6}
\expandafter\def\csname res@pa-lootemporal-top10\endcsname{89.1}
\expandafter\def\csname res@pa-lootemporal-diff\endcsname{+0.4}
\expandafter\def\csname res@pa-lootemporal-diffci\endcsname{[+0.0, +1.2]}
\expandafter\def\csname res@pa-loomaintenance\endcsname{90.7}
\expandafter\def\csname res@pa-loomaintenance-tok\endcsname{30{,}521}
\expandafter\def\csname res@pa-loomaintenance-found\endcsname{99.2}
\expandafter\def\csname res@pa-loomaintenance-top10\endcsname{89.1}
\expandafter\def\csname res@pa-loomaintenance-diff\endcsname{+0.4}
\expandafter\def\csname res@pa-loomaintenance-diffci\endcsname{[$-$2.3, +3.4]}
\expandafter\def\csname res@pa-addbacksummaries\endcsname{90.8}
\expandafter\def\csname res@pa-addbacksummaries-tok\endcsname{30{,}751}
\expandafter\def\csname res@pa-addbacksummaries-found\endcsname{99.2}
\expandafter\def\csname res@pa-addbacksummaries-top10\endcsname{88.3}
\expandafter\def\csname res@pa-addbacksummaries-diff\endcsname{+0.4}
\expandafter\def\csname res@pa-addbacksummaries-diffci\endcsname{[$-$2.1, +3.0]}
\expandafter\def\csname res@pa-instrrelevance\endcsname{90.7}
\expandafter\def\csname res@pa-instrrelevance-tok\endcsname{30{,}664}
\expandafter\def\csname res@pa-instrrelevance-found\endcsname{99.2}
\expandafter\def\csname res@pa-instrrelevance-top10\endcsname{89.1}
\expandafter\def\csname res@pa-instrrelevance-diff\endcsname{+0.4}
\expandafter\def\csname res@pa-instrrelevance-diffci\endcsname{[$-$2.7, +3.6]}
\expandafter\def\csname res@pa-fulldefault\endcsname{90.7}
\expandafter\def\csname res@pa-fulldefault-tok\endcsname{30{,}676}
\expandafter\def\csname res@pa-fulldefault-found\endcsname{99.2}
\expandafter\def\csname res@pa-fulldefault-top10\endcsname{89.1}
\expandafter\def\csname res@pa-fulldefault-diff\endcsname{+0.4}
\expandafter\def\csname res@pa-fulldefault-diffci\endcsname{[$-$2.4, +3.1]}
\expandafter\def\csname res@pa-warmvector\endcsname{88.8}
\expandafter\def\csname res@pa-warmvector-tok\endcsname{31{,}376}
\expandafter\def\csname res@pa-warmvector-found\endcsname{98.3}
\expandafter\def\csname res@pa-warmvector-top10\endcsname{90.8}
\expandafter\def\csname res@pa-warmvector-diff\endcsname{$-$1.6}
\expandafter\def\csname res@pa-warmvector-diffci\endcsname{[$-$4.5, +1.2]}
\expandafter\def\csname res@pa-add1bm25\endcsname{89.6}
\expandafter\def\csname res@pa-add1bm25-tok\endcsname{33{,}665}
\expandafter\def\csname res@pa-add1bm25-found\endcsname{99.2}
\expandafter\def\csname res@pa-add1bm25-top10\endcsname{81.6}
\expandafter\def\csname res@pa-add1bm25-diff\endcsname{$-$0.8}
\expandafter\def\csname res@pa-add1bm25-diffci\endcsname{[$-$4.0, +2.4]}
\expandafter\def\csname res@pa-add2rerank\endcsname{91.5}
\expandafter\def\csname res@pa-add2rerank-tok\endcsname{33{,}617}
\expandafter\def\csname res@pa-add2rerank-found\endcsname{99.6}
\expandafter\def\csname res@pa-add2rerank-top10\endcsname{90.8}
\expandafter\def\csname res@pa-add2rerank-diff\endcsname{+1.2}
\expandafter\def\csname res@pa-add2rerank-diffci\endcsname{[$-$1.5, +4.0]}
\expandafter\def\csname res@pa-add3codex\endcsname{91.5}
\expandafter\def\csname res@pa-add3codex-tok\endcsname{31{,}069}
\expandafter\def\csname res@pa-add3codex-found\endcsname{99.6}
\expandafter\def\csname res@pa-add3codex-top10\endcsname{89.1}
\expandafter\def\csname res@pa-add3codex-diff\endcsname{+1.2}
\expandafter\def\csname res@pa-add3codex-diffci\endcsname{[$-$1.5, +4.0]}
\expandafter\def\csname res@pa-add7gate\endcsname{91.1}
\expandafter\def\csname res@pa-add7gate-tok\endcsname{30{,}521}
\expandafter\def\csname res@pa-add7gate-found\endcsname{99.6}
\expandafter\def\csname res@pa-add7gate-top10\endcsname{89.1}
\expandafter\def\csname res@pa-add7gate-diff\endcsname{+0.8}
\expandafter\def\csname res@pa-add7gate-diffci\endcsname{[$-$2.0, +3.8]}
\expandafter\def\csname res@pa-add9temporal\endcsname{90.7}
\expandafter\def\csname res@pa-add9temporal-tok\endcsname{30{,}521}
\expandafter\def\csname res@pa-add9temporal-found\endcsname{99.2}
\expandafter\def\csname res@pa-add9temporal-top10\endcsname{89.1}
\expandafter\def\csname res@pa-add9temporal-diff\endcsname{+0.4}
\expandafter\def\csname res@pa-add9temporal-diffci\endcsname{[$-$2.3, +3.4]}
\expandafter\def\csname res@pa-barevector\endcsname{86.9}
\expandafter\def\csname res@pa-barevector-tok\endcsname{34{,}002}
\expandafter\def\csname res@pa-barevector-diff\endcsname{$-$3.5}
\expandafter\def\csname res@pa-barevector-diffci\endcsname{[$-$6.8, $-$0.8]}
\expandafter\def\csname res@pa-longcontext\endcsname{87.2}
\expandafter\def\csname res@pa-longcontext-tok\endcsname{167{,}128}
\expandafter\def\csname res@pa-longcontext-diff\endcsname{$-$3.5}
\expandafter\def\csname res@pa-longcontext-diffci\endcsname{[$-$6.5, $-$0.8]}
\expandafter\def\csname res@pa-recentonly\endcsname{10.4}
\expandafter\def\csname res@pa-recentonly-tok\endcsname{4{,}133}
\expandafter\def\csname res@pa-recentonly-diff\endcsname{$-$79.9}
\expandafter\def\csname res@pa-recentonly-diffci\endcsname{[$-$85.2, $-$74.3]}
\expandafter\def\csname res@s2-syn-dated-ice\endcsname{85.6}
\expandafter\def\csname res@s2-syn-dated-vector\endcsname{84.3}
\expandafter\def\csname res@s2-syn-dated-diff\endcsname{+1.2}
\expandafter\def\csname res@s2-syn-dated-ci\endcsname{[$-$0.8, +3.5]}
\expandafter\def\csname res@s2-priv-dated-ice\endcsname{50.6}
\expandafter\def\csname res@s2-priv-dated-vector\endcsname{30.3}
\expandafter\def\csname res@s2-priv-dated-diff\endcsname{+20.2}
\expandafter\def\csname res@s2-priv-dated-ci\endcsname{[+13.0, +27.7]}
\expandafter\def\csname res@lmep2k-p\endcsname{0.043}
\expandafter\def\csname res@lmep2k-n\endcsname{99}
\expandafter\def\csname res@dv-b-jc-agree\endcsname{208}
\expandafter\def\csname res@dv-b-jc-n\endcsname{230}
\expandafter\def\csname res@dv-b-bu-barevector\endcsname{60.7}
\expandafter\def\csname res@dv-b-bu-full\endcsname{52.0}
\expandafter\def\csname res@dv-b-bu-warmvector\endcsname{48.6}
\expandafter\def\csname res@dv-b-add-keywordsearchinrerankeroff-diff\endcsname{+10.4}
\expandafter\def\csname res@dv-b-add-keywordsearchinrerankeroff-ci\endcsname{[+2.2, +18.6]}
\expandafter\def\csname res@dv-b-add-reranker-diff\endcsname{+5.2}
\expandafter\def\csname res@dv-b-add-reranker-ci\endcsname{[$-$0.6, +11.4]}
\expandafter\def\csname res@dv-b-add-facts-diff\endcsname{+0.0}
\expandafter\def\csname res@dv-b-add-facts-ci\endcsname{[$-$4.4, +4.7]}
\expandafter\def\csname res@dv-b-add-turnsummaries-diff\endcsname{$-$5.8}
\expandafter\def\csname res@dv-b-add-turnsummaries-ci\endcsname{[$-$12.0, +0.0]}
\expandafter\def\csname res@dv-b-add-conversationnotes-diff\endcsname{$-$2.3}
\expandafter\def\csname res@dv-b-add-conversationnotes-ci\endcsname{[$-$7.1, +2.4]}
\expandafter\def\csname res@dv-b-add-procedures-diff\endcsname{+1.7}
\expandafter\def\csname res@dv-b-add-procedures-ci\endcsname{[$-$3.5, +7.0]}
\expandafter\def\csname res@dv-b-add-sourcecheckfaultfixedlater-diff\endcsname{$-$4.6}
\expandafter\def\csname res@dv-b-add-sourcecheckfaultfixedlater-ci\endcsname{[$-$8.6, $-$1.2]}
\expandafter\def\csname res@dv-b-add-clusters-diff\endcsname{+0.0}
\expandafter\def\csname res@dv-b-add-clusters-ci\endcsname{[+0.0, +0.0]}
\expandafter\def\csname res@dv-b-add-timeleg-diff\endcsname{+0.0}
\expandafter\def\csname res@dv-b-add-timeleg-ci\endcsname{[+0.0, +0.0]}
\expandafter\def\csname res@dv-b-add-maintenance-diff\endcsname{$-$1.2}
\expandafter\def\csname res@dv-b-add-maintenance-ci\endcsname{[$-$5.0, +3.0]}
\expandafter\def\csname res@dv-b-rm-keywordsearch-diff\endcsname{+0.0}
\expandafter\def\csname res@dv-b-rm-keywordsearch-ci\endcsname{[$-$4.9, +4.8]}
\expandafter\def\csname res@dv-b-rm-reranker-diff\endcsname{$-$1.7}
\expandafter\def\csname res@dv-b-rm-reranker-ci\endcsname{[$-$7.1, +3.0]}
\expandafter\def\csname res@dv-b-rm-facts-diff\endcsname{$-$1.7}
\expandafter\def\csname res@dv-b-rm-facts-ci\endcsname{[$-$6.0, +2.3]}
\expandafter\def\csname res@dv-b-rm-turnsummaries-diff\endcsname{$-$4.6}
\expandafter\def\csname res@dv-b-rm-turnsummaries-ci\endcsname{[$-$10.9, +1.7]}
\expandafter\def\csname res@dv-b-rm-conversationnotes-diff\endcsname{$-$1.2}
\expandafter\def\csname res@dv-b-rm-conversationnotes-ci\endcsname{[$-$5.5, +2.9]}
\expandafter\def\csname res@dv-b-rm-procedures-diff\endcsname{+0.6}
\expandafter\def\csname res@dv-b-rm-procedures-ci\endcsname{[$-$2.9, +3.9]}
\expandafter\def\csname res@dv-b-rm-maintenance-diff\endcsname{$-$1.2}
\expandafter\def\csname res@dv-b-rm-maintenance-ci\endcsname{[$-$5.0, +3.0]}
\expandafter\def\csname res@dv-b-addj-keywordsearchinrerankeroff-diff\endcsname{+6.4}
\expandafter\def\csname res@dv-b-addj-keywordsearchinrerankeroff-ci\endcsname{[$-$2.4, +14.7]}
\expandafter\def\csname res@dv-b-addj-reranker-diff\endcsname{+1.2}
\expandafter\def\csname res@dv-b-addj-reranker-ci\endcsname{[$-$5.7, +8.8]}
\expandafter\def\csname res@dv-b-addj-facts-diff\endcsname{$-$2.3}
\expandafter\def\csname res@dv-b-addj-facts-ci\endcsname{[$-$7.4, +2.8]}
\expandafter\def\csname res@dv-b-addj-turnsummaries-diff\endcsname{$-$2.3}
\expandafter\def\csname res@dv-b-addj-turnsummaries-ci\endcsname{[$-$9.4, +4.4]}
\expandafter\def\csname res@dv-b-addj-conversationnotes-diff\endcsname{$-$5.8}
\expandafter\def\csname res@dv-b-addj-conversationnotes-ci\endcsname{[$-$12.4, +0.6]}
\expandafter\def\csname res@dv-b-addj-procedures-diff\endcsname{+6.4}
\expandafter\def\csname res@dv-b-addj-procedures-ci\endcsname{[+0.0, +12.8]}
\expandafter\def\csname res@dv-b-addj-maintenance-diff\endcsname{$-$2.3}
\expandafter\def\csname res@dv-b-addj-maintenance-ci\endcsname{[$-$9.2, +4.4]}
\expandafter\def\csname res@dv-b-rt-retestc256nosummaries\endcsname{68.2}
\expandafter\def\csname res@dv-b-rt-retestcand256\endcsname{61.3}
\expandafter\def\csname res@dv-b-rt-retestc256nosummaries-diff\endcsname{+7.0}
\expandafter\def\csname res@dv-b-rt-retestc256nosummaries-ci\endcsname{[+0.0, +13.8]}
\expandafter\def\csname res@dv-b-r7-barevector\endcsname{56.9}
\expandafter\def\csname res@dv-b-r7-r7frozen\endcsname{69.0}
\expandafter\def\csname res@dv-b-r7-recentonly\endcsname{9.8}
\expandafter\def\csname res@dv-b-r7-r7frozen-diff\endcsname{+12.1}
\expandafter\def\csname res@dv-b-r7-r7frozen-ci\endcsname{[+5.7, +19.6]}
\expandafter\def\csname res@dv-b-pool-retestcand128\endcsname{85.5}
\expandafter\def\csname res@dv-b-pool-retestcand256\endcsname{90.8}
\expandafter\def\csname res@dv-b-q-secondjudge\endcsname{82.3}
\expandafter\def\csname res@dv-b-q-turnsummary-faithful-yes\endcsname{95}
\expandafter\def\csname res@dv-b-q-turnsummary-faithful-n\endcsname{100}
\expandafter\def\csname res@dv-b-q-turnsummary-complete-yes\endcsname{63}
\expandafter\def\csname res@dv-b-q-turnsummary-complete-n\endcsname{100}
\expandafter\def\csname res@dv-b-q-conversationnote-faithful-yes\endcsname{91}
\expandafter\def\csname res@dv-b-q-conversationnote-faithful-n\endcsname{100}
\expandafter\def\csname res@dv-b-q-conversationnote-complete-yes\endcsname{30}
\expandafter\def\csname res@dv-b-q-conversationnote-complete-n\endcsname{100}
\expandafter\def\csname res@dv-b-q-procedural-faithful-yes\endcsname{74}
\expandafter\def\csname res@dv-b-q-procedural-faithful-n\endcsname{100}
\expandafter\def\csname res@dv-b-q-sessionsummary-faithful-yes\endcsname{8}
\expandafter\def\csname res@dv-b-q-sessionsummary-faithful-n\endcsname{44}
\expandafter\def\csname res@dv-b-q-sessionsummary-complete-yes\endcsname{0}
\expandafter\def\csname res@dv-b-q-sessionsummary-complete-n\endcsname{44}
\expandafter\def\csname res@dv-b-q-codexfact-faithful-yes\endcsname{99}
\expandafter\def\csname res@dv-b-q-codexfact-faithful-n\endcsname{100}
\expandafter\def\csname res@dv-c-jc-agree\endcsname{48}
\expandafter\def\csname res@dv-c-jc-n\endcsname{52}
\expandafter\def\csname res@dv-c-bu-barevector\endcsname{30.7}
\expandafter\def\csname res@dv-c-bu-full\endcsname{45.3}
\expandafter\def\csname res@dv-c-bu-warmvector\endcsname{46.7}
\expandafter\def\csname res@dv-c-add-keywordsearchinrerankeroff-diff\endcsname{$-$5.4}
\expandafter\def\csname res@dv-c-add-keywordsearchinrerankeroff-ci\endcsname{[$-$16.2, +4.4]}
\expandafter\def\csname res@dv-c-add-reranker-diff\endcsname{+4.0}
\expandafter\def\csname res@dv-c-add-reranker-ci\endcsname{[$-$6.9, +15.3]}
\expandafter\def\csname res@dv-c-add-facts-diff\endcsname{$-$5.3}
\expandafter\def\csname res@dv-c-add-facts-ci\endcsname{[$-$11.2, $-$1.3]}
\expandafter\def\csname res@dv-c-add-turnsummaries-diff\endcsname{+6.7}
\expandafter\def\csname res@dv-c-add-turnsummaries-ci\endcsname{[$-$1.4, +15.1]}
\expandafter\def\csname res@dv-c-add-conversationnotes-diff\endcsname{+1.3}
\expandafter\def\csname res@dv-c-add-conversationnotes-ci\endcsname{[$-$5.7, +7.9]}
\expandafter\def\csname res@dv-c-add-procedures-diff\endcsname{+0.0}
\expandafter\def\csname res@dv-c-add-procedures-ci\endcsname{[+0.0, +0.0]}
\expandafter\def\csname res@dv-c-add-sourcecheckfaultfixedlater-diff\endcsname{$-$2.7}
\expandafter\def\csname res@dv-c-add-sourcecheckfaultfixedlater-ci\endcsname{[$-$6.9, +0.0]}
\expandafter\def\csname res@dv-c-add-clusters-diff\endcsname{+0.0}
\expandafter\def\csname res@dv-c-add-clusters-ci\endcsname{[+0.0, +0.0]}
\expandafter\def\csname res@dv-c-add-timeleg-diff\endcsname{+0.0}
\expandafter\def\csname res@dv-c-add-timeleg-ci\endcsname{[+0.0, +0.0]}
\expandafter\def\csname res@dv-c-add-maintenance-diff\endcsname{+0.0}
\expandafter\def\csname res@dv-c-add-maintenance-ci\endcsname{[$-$5.5, +5.6]}
\expandafter\def\csname res@dv-c-rm-keywordsearch-diff\endcsname{+2.7}
\expandafter\def\csname res@dv-c-rm-keywordsearch-ci\endcsname{[$-$6.0, +12.5]}
\expandafter\def\csname res@dv-c-rm-reranker-diff\endcsname{+9.3}
\expandafter\def\csname res@dv-c-rm-reranker-ci\endcsname{[$-$1.3, +19.2]}
\expandafter\def\csname res@dv-c-rm-facts-diff\endcsname{+2.7}
\expandafter\def\csname res@dv-c-rm-facts-ci\endcsname{[$-$5.6, +11.0]}
\expandafter\def\csname res@dv-c-rm-turnsummaries-diff\endcsname{+5.3}
\expandafter\def\csname res@dv-c-rm-turnsummaries-ci\endcsname{[$-$2.4, +12.7]}
\expandafter\def\csname res@dv-c-rm-conversationnotes-diff\endcsname{+0.0}
\expandafter\def\csname res@dv-c-rm-conversationnotes-ci\endcsname{[$-$6.6, +6.5]}
\expandafter\def\csname res@dv-c-rm-procedures-diff\endcsname{+0.0}
\expandafter\def\csname res@dv-c-rm-procedures-ci\endcsname{[+0.0, +0.0]}
\expandafter\def\csname res@dv-c-rm-maintenance-diff\endcsname{+0.0}
\expandafter\def\csname res@dv-c-rm-maintenance-ci\endcsname{[$-$5.5, +5.6]}
\expandafter\def\csname res@dv-c-addj-keywordsearchinrerankeroff-diff\endcsname{$-$2.7}
\expandafter\def\csname res@dv-c-addj-keywordsearchinrerankeroff-ci\endcsname{[$-$11.0, +4.7]}
\expandafter\def\csname res@dv-c-addj-reranker-diff\endcsname{+5.4}
\expandafter\def\csname res@dv-c-addj-reranker-ci\endcsname{[$-$2.8, +14.1]}
\expandafter\def\csname res@dv-c-addj-facts-diff\endcsname{$-$1.3}
\expandafter\def\csname res@dv-c-addj-facts-ci\endcsname{[$-$9.7, +5.6]}
\expandafter\def\csname res@dv-c-addj-turnsummaries-diff\endcsname{+5.3}
\expandafter\def\csname res@dv-c-addj-turnsummaries-ci\endcsname{[$-$4.0, +15.7]}
\expandafter\def\csname res@dv-c-addj-conversationnotes-diff\endcsname{$-$1.3}
\expandafter\def\csname res@dv-c-addj-conversationnotes-ci\endcsname{[$-$10.0, +7.3]}
\expandafter\def\csname res@dv-c-addj-procedures-diff\endcsname{+0.0}
\expandafter\def\csname res@dv-c-addj-procedures-ci\endcsname{[+0.0, +0.0]}
\expandafter\def\csname res@dv-c-addj-maintenance-diff\endcsname{$-$1.3}
\expandafter\def\csname res@dv-c-addj-maintenance-ci\endcsname{[$-$8.1, +5.5]}
\expandafter\def\csname res@dv-c-rt-retestc256nosummaries\endcsname{52.0}
\expandafter\def\csname res@dv-c-rt-retestcand256\endcsname{50.0}
\expandafter\def\csname res@dv-c-rt-retestc256nosummaries-diff\endcsname{+2.7}
\expandafter\def\csname res@dv-c-rt-retestc256nosummaries-ci\endcsname{[$-$4.3, +10.3]}
\expandafter\def\csname res@dv-c-r7-barevector\endcsname{26.7}
\expandafter\def\csname res@dv-c-r7-r7frozen\endcsname{52.0}
\expandafter\def\csname res@dv-c-r7-recentonly\endcsname{13.5}
\expandafter\def\csname res@dv-c-r7-r7frozen-diff\endcsname{+25.3}
\expandafter\def\csname res@dv-c-r7-r7frozen-ci\endcsname{[+14.1, +37.5]}
\expandafter\def\csname res@dv-c-q-secondjudge\endcsname{78.7}
\expandafter\def\csname res@dv-c-q-turnsummary-faithful-yes\endcsname{85}
\expandafter\def\csname res@dv-c-q-turnsummary-faithful-n\endcsname{100}
\expandafter\def\csname res@dv-c-q-turnsummary-complete-yes\endcsname{62}
\expandafter\def\csname res@dv-c-q-turnsummary-complete-n\endcsname{100}
\expandafter\def\csname res@dv-c-q-conversationnote-faithful-yes\endcsname{76}
\expandafter\def\csname res@dv-c-q-conversationnote-faithful-n\endcsname{99}
\expandafter\def\csname res@dv-c-q-conversationnote-complete-yes\endcsname{48}
\expandafter\def\csname res@dv-c-q-conversationnote-complete-n\endcsname{93}
\expandafter\def\csname res@dv-c-q-procedural-faithful-yes\endcsname{35}
\expandafter\def\csname res@dv-c-q-procedural-faithful-n\endcsname{38}
\expandafter\def\csname res@dv-c-q-sessionsummary-faithful-yes\endcsname{3}
\expandafter\def\csname res@dv-c-q-sessionsummary-faithful-n\endcsname{12}
\expandafter\def\csname res@dv-c-q-codexfact-faithful-yes\endcsname{99}
\expandafter\def\csname res@dv-c-q-codexfact-faithful-n\endcsname{100}
\expandafter\def\csname res@dv-cl-055-out\endcsname{19}
\expandafter\def\csname res@dv-cl-055-gold\endcsname{108}
\expandafter\def\csname res@su-real-all-questions\endcsname{1{,}924}
\expandafter\def\csname res@su-real-all-ice-turn\endcsname{89.2}
\expandafter\def\csname res@su-real-all-ice-words\endcsname{80.9}
\expandafter\def\csname res@su-real-all-ice-whole\endcsname{82.2}
\expandafter\def\csname res@su-real-all-ice-pieces\endcsname{56}
\expandafter\def\csname res@su-real-all-ice-tokens\endcsname{26{,}863}
\expandafter\def\csname res@su-real-all-exchangecosineown-turn\endcsname{54.8}
\expandafter\def\csname res@su-real-all-exchangecosineown-words\endcsname{59.6}
\expandafter\def\csname res@su-real-all-exchangecosineown-iceminusitwords-diff\endcsname{+21.3}
\expandafter\def\csname res@su-real-all-exchangecosineown-iceminusitwords-ci\endcsname{[+17.5, +25.2]}
\expandafter\def\csname res@su-real-all-exchangecosineown-whole\endcsname{45.6}
\expandafter\def\csname res@su-real-all-exchangecosineown-pieces\endcsname{23}
\expandafter\def\csname res@su-real-all-exchangecosineown-tokens\endcsname{27{,}715}
\expandafter\def\csname res@su-real-all-exchangererankedown-turn\endcsname{71.8}
\expandafter\def\csname res@su-real-all-exchangererankedown-words\endcsname{75.9}
\expandafter\def\csname res@su-real-all-exchangererankedown-iceminusitwords-diff\endcsname{+5.0}
\expandafter\def\csname res@su-real-all-exchangererankedown-iceminusitwords-ci\endcsname{[+2.3, +7.9]}
\expandafter\def\csname res@su-real-all-exchangererankedown-whole\endcsname{63.4}
\expandafter\def\csname res@su-real-all-exchangererankedown-pieces\endcsname{22}
\expandafter\def\csname res@su-real-all-exchangererankedown-tokens\endcsname{27{,}499}
\expandafter\def\csname res@su-real-all-messagecosineown-turn\endcsname{71.4}
\expandafter\def\csname res@su-real-all-messagecosineown-words\endcsname{55.8}
\expandafter\def\csname res@su-real-all-messagecosineown-iceminusitwords-diff\endcsname{+25.1}
\expandafter\def\csname res@su-real-all-messagecosineown-iceminusitwords-ci\endcsname{[+21.3, +29.0]}
\expandafter\def\csname res@su-real-all-messagecosineown-whole\endcsname{63.8}
\expandafter\def\csname res@su-real-all-messagecosineown-pieces\endcsname{76}
\expandafter\def\csname res@su-real-all-messagecosineown-tokens\endcsname{27{,}749}
\expandafter\def\csname res@su-real-all-messagererankedown-turn\endcsname{71.2}
\expandafter\def\csname res@su-real-all-messagererankedown-words\endcsname{59.5}
\expandafter\def\csname res@su-real-all-messagererankedown-iceminusitwords-diff\endcsname{+21.5}
\expandafter\def\csname res@su-real-all-messagererankedown-iceminusitwords-ci\endcsname{[+17.6, +25.2]}
\expandafter\def\csname res@su-real-all-messagererankedown-whole\endcsname{62.9}
\expandafter\def\csname res@su-real-all-messagererankedown-pieces\endcsname{68}
\expandafter\def\csname res@su-real-all-messagererankedown-tokens\endcsname{21{,}897}
\expandafter\def\csname res@su-real-all-windowcosineown-turn\endcsname{81.2}
\expandafter\def\csname res@su-real-all-windowcosineown-words\endcsname{59.0}
\expandafter\def\csname res@su-real-all-windowcosineown-iceminusitwords-diff\endcsname{+22.0}
\expandafter\def\csname res@su-real-all-windowcosineown-iceminusitwords-ci\endcsname{[+18.3, +25.8]}
\expandafter\def\csname res@su-real-all-windowcosineown-whole\endcsname{73.3}
\expandafter\def\csname res@su-real-all-windowcosineown-pieces\endcsname{102}
\expandafter\def\csname res@su-real-all-windowcosineown-tokens\endcsname{27{,}749}
\expandafter\def\csname res@su-real-all-ice2k-turn\endcsname{66.7}
\expandafter\def\csname res@su-real-all-ice2k-words\endcsname{47.6}
\expandafter\def\csname res@su-real-all-ice2k-whole\endcsname{55.8}
\expandafter\def\csname res@su-real-all-ice2k-pieces\endcsname{11}
\expandafter\def\csname res@su-real-all-exchangecosine2k-turn\endcsname{22.8}
\expandafter\def\csname res@su-real-all-exchangecosine2k-words\endcsname{24.8}
\expandafter\def\csname res@su-real-all-exchangecosine2k-iceminusitwords-diff\endcsname{+22.8}
\expandafter\def\csname res@su-real-all-exchangecosine2k-iceminusitwords-ci\endcsname{[+19.2, +26.7]}
\expandafter\def\csname res@su-real-all-exchangecosine2k-whole\endcsname{17.9}
\expandafter\def\csname res@su-real-all-exchangecosine2k-pieces\endcsname{4}
\expandafter\def\csname res@su-real-all-exchangereranked2k-turn\endcsname{34.1}
\expandafter\def\csname res@su-real-all-exchangereranked2k-words\endcsname{37.3}
\expandafter\def\csname res@su-real-all-exchangereranked2k-iceminusitwords-diff\endcsname{+10.3}
\expandafter\def\csname res@su-real-all-exchangereranked2k-iceminusitwords-ci\endcsname{[+7.1, +13.6]}
\expandafter\def\csname res@su-real-all-exchangereranked2k-whole\endcsname{26.9}
\expandafter\def\csname res@su-real-all-exchangereranked2k-pieces\endcsname{3}
\expandafter\def\csname res@su-real-all-messagecosine2k-turn\endcsname{38.9}
\expandafter\def\csname res@su-real-all-messagecosine2k-words\endcsname{26.9}
\expandafter\def\csname res@su-real-all-messagecosine2k-iceminusitwords-diff\endcsname{+20.7}
\expandafter\def\csname res@su-real-all-messagecosine2k-iceminusitwords-ci\endcsname{[+16.6, +25.1]}
\expandafter\def\csname res@su-real-all-messagecosine2k-whole\endcsname{31.8}
\expandafter\def\csname res@su-real-all-messagecosine2k-pieces\endcsname{16}
\expandafter\def\csname res@su-real-all-messagereranked2k-turn\endcsname{46.4}
\expandafter\def\csname res@su-real-all-messagereranked2k-words\endcsname{39.5}
\expandafter\def\csname res@su-real-all-messagereranked2k-iceminusitwords-diff\endcsname{+8.1}
\expandafter\def\csname res@su-real-all-messagereranked2k-iceminusitwords-ci\endcsname{[+4.2, +11.9]}
\expandafter\def\csname res@su-real-all-messagereranked2k-whole\endcsname{37.6}
\expandafter\def\csname res@su-real-all-messagereranked2k-pieces\endcsname{8}
\expandafter\def\csname res@su-real-all-windowcosine2k-turn\endcsname{42.9}
\expandafter\def\csname res@su-real-all-windowcosine2k-words\endcsname{31.2}
\expandafter\def\csname res@su-real-all-windowcosine2k-iceminusitwords-diff\endcsname{+16.4}
\expandafter\def\csname res@su-real-all-windowcosine2k-iceminusitwords-ci\endcsname{[+12.1, +20.5]}
\expandafter\def\csname res@su-real-all-windowcosine2k-whole\endcsname{35.4}
\expandafter\def\csname res@su-real-all-windowcosine2k-pieces\endcsname{14}
\expandafter\def\csname res@prs-sixpeople-questions\endcsname{380}
\expandafter\def\csname res@prs-sixpeople-versions-fulldefault-found\endcsname{85.5}
\expandafter\def\csname res@prs-sixpeople-versions-fulldefault-top10\endcsname{51.9}
\expandafter\def\csname res@prs-sixpeople-versions-fulldefault-first2k\endcsname{43.3}
\expandafter\def\csname res@prs-sixpeople-versions-warmvector-found\endcsname{70.1}
\expandafter\def\csname res@prs-sixpeople-versions-warmvector-top10\endcsname{54.4}
\expandafter\def\csname res@prs-sixpeople-versions-warmvector-first2k\endcsname{40.6}
\expandafter\def\csname res@prs-sixpeople-versions-add1bm25-found\endcsname{52.4}
\expandafter\def\csname res@prs-sixpeople-versions-add1bm25-top10\endcsname{35.3}
\expandafter\def\csname res@prs-sixpeople-versions-add1bm25-first2k\endcsname{14.0}
\expandafter\def\csname res@prs-sixpeople-versions-add2rerank-found\endcsname{82.5}
\expandafter\def\csname res@prs-sixpeople-versions-add2rerank-top10\endcsname{61.4}
\expandafter\def\csname res@prs-sixpeople-versions-add2rerank-first2k\endcsname{41.0}
\expandafter\def\csname res@prs-sixpeople-versions-add2rerank-foundminuswhole-diff\endcsname{$-$2.9}
\expandafter\def\csname res@prs-sixpeople-versions-add2rerank-foundminuswhole-ci\endcsname{[$-$5.2, $-$0.7]}
\expandafter\def\csname res@prs-sixpeople-versions-liveloorerank-found\endcsname{57.0}
\expandafter\def\csname res@prs-sixpeople-versions-liveloorerankfetch-found\endcsname{65.2}
\expandafter\def\csname res@prs-sixpeople-versions-liveloorerankfetch-top10\endcsname{33.5}
\expandafter\def\csname res@prs-sixpeople-versions-liveloorerankfetch-first2k\endcsname{31.2}
\expandafter\def\csname res@prs-sixpeople-versions-baredated-found\endcsname{64.0}
\expandafter\def\csname res@prs-sixpeople-versions-baredated-top10\endcsname{28.0}
\expandafter\def\csname res@prs-sixpeople-versions-baredated-first2k\endcsname{29.8}
\expandafter\def\csname res@prs-sixpeople-real2kplainminuswhole-neg\endcsname{+26.9}
\expandafter\def\csname res@prs-sixpeople-real2kplainminuswhole-negci\endcsname{[+22.0, +31.6]}
\expandafter\def\csname res@prs-sixpeople-rerankeronmeaning-found-diff\endcsname{+26.0}
\expandafter\def\csname res@prs-sixpeople-rerankeronmeaning-found-ci\endcsname{[+22.0, +30.1]}
\expandafter\def\csname res@prs-abouttheuserswords-versions-fulldefault-found\endcsname{78.3}
\expandafter\def\csname res@prs-abouttheuserswords-versions-warmvector-found\endcsname{72.8}
\expandafter\def\csname res@prs-abouttheuserswords-versions-add1bm25-found\endcsname{54.3}
\expandafter\def\csname res@prs-abouttheuserswords-versions-add2rerank-found\endcsname{79.0}
\expandafter\def\csname res@prs-abouttheuserswords-versions-liveloorerank-found\endcsname{51.4}
\expandafter\def\csname res@prs-abouttheuserswords-versions-liveloorerankfetch-found\endcsname{64.2}
\expandafter\def\csname res@prs-abouttheuserswords-versions-baredated-found\endcsname{71.9}
\expandafter\def\csname res@prs-abouttheuserswords-real2kplainminuswhole-neg\endcsname{+16.7}
\expandafter\def\csname res@prs-abouttheassistantswords-versions-fulldefault-found\endcsname{88.3}
\expandafter\def\csname res@prs-abouttheassistantswords-versions-warmvector-found\endcsname{68.5}
\expandafter\def\csname res@prs-abouttheassistantswords-versions-add1bm25-found\endcsname{51.9}
\expandafter\def\csname res@prs-abouttheassistantswords-versions-add2rerank-found\endcsname{84.0}
\expandafter\def\csname res@prs-abouttheassistantswords-versions-liveloorerank-found\endcsname{58.4}
\expandafter\def\csname res@prs-abouttheassistantswords-versions-liveloorerankfetch-found\endcsname{66.0}
\expandafter\def\csname res@prs-abouttheassistantswords-versions-baredated-found\endcsname{59.1}
\expandafter\def\csname res@prs-abouttheassistantswords-real2kplainminuswhole-neg\endcsname{+32.3}
\expandafter\def\csname res@prs-novel-versions-fulldefault-found\endcsname{97.2}
\expandafter\def\csname res@prs-novel-versions-warmvector-found\endcsname{74.9}
\expandafter\def\csname res@prs-novel-versions-add1bm25-found\endcsname{59.3}
\expandafter\def\csname res@prs-novel-versions-add2rerank-found\endcsname{93.0}
\expandafter\def\csname res@prs-novel-versions-liveloorerank-found\endcsname{66.1}
\expandafter\def\csname res@prs-novel-versions-liveloorerankfetch-found\endcsname{73.7}
\expandafter\def\csname res@prs-novel-versions-baredated-found\endcsname{72.5}
\expandafter\def\csname res@prs-student-versions-fulldefault-found\endcsname{80.4}
\expandafter\def\csname res@prs-student-versions-warmvector-found\endcsname{61.2}
\expandafter\def\csname res@prs-student-versions-add1bm25-found\endcsname{34.7}
\expandafter\def\csname res@prs-student-versions-add2rerank-found\endcsname{71.3}
\expandafter\def\csname res@prs-student-versions-liveloorerank-found\endcsname{38.0}
\expandafter\def\csname res@prs-student-versions-liveloorerankfetch-found\endcsname{56.8}
\expandafter\def\csname res@prs-student-versions-baredated-found\endcsname{67.3}
\expandafter\def\csname res@prs-demand-versions-fulldefault-found\endcsname{85.5}
\expandafter\def\csname res@prs-demand-versions-warmvector-found\endcsname{75.3}
\expandafter\def\csname res@prs-demand-versions-add1bm25-found\endcsname{55.1}
\expandafter\def\csname res@prs-demand-versions-add2rerank-found\endcsname{86.8}
\expandafter\def\csname res@prs-demand-versions-liveloorerank-found\endcsname{37.4}
\expandafter\def\csname res@prs-demand-versions-liveloorerankfetch-found\endcsname{53.3}
\expandafter\def\csname res@prs-demand-versions-baredated-found\endcsname{66.5}
\expandafter\def\csname res@prs-story-versions-fulldefault-found\endcsname{93.0}
\expandafter\def\csname res@prs-story-versions-warmvector-found\endcsname{80.0}
\expandafter\def\csname res@prs-story-versions-add1bm25-found\endcsname{71.8}
\expandafter\def\csname res@prs-story-versions-add2rerank-found\endcsname{88.5}
\expandafter\def\csname res@prs-story-versions-liveloorerank-found\endcsname{77.2}
\expandafter\def\csname res@prs-story-versions-liveloorerankfetch-found\endcsname{80.3}
\expandafter\def\csname res@prs-story-versions-baredated-found\endcsname{56.6}
\expandafter\def\csname res@prs-circuit-versions-fulldefault-found\endcsname{77.2}
\expandafter\def\csname res@prs-circuit-versions-warmvector-found\endcsname{71.6}
\expandafter\def\csname res@prs-circuit-versions-add1bm25-found\endcsname{57.9}
\expandafter\def\csname res@prs-circuit-versions-add2rerank-found\endcsname{78.5}
\expandafter\def\csname res@prs-circuit-versions-liveloorerank-found\endcsname{66.7}
\expandafter\def\csname res@prs-circuit-versions-liveloorerankfetch-found\endcsname{71.1}
\expandafter\def\csname res@prs-circuit-versions-baredated-found\endcsname{62.5}
\expandafter\def\csname res@prs-video-versions-fulldefault-found\endcsname{78.7}
\expandafter\def\csname res@prs-video-versions-warmvector-found\endcsname{56.2}
\expandafter\def\csname res@prs-video-versions-add1bm25-found\endcsname{32.5}
\expandafter\def\csname res@prs-video-versions-add2rerank-found\endcsname{75.4}
\expandafter\def\csname res@prs-video-versions-liveloorerank-found\endcsname{52.0}
\expandafter\def\csname res@prs-video-versions-liveloorerankfetch-found\endcsname{53.6}
\expandafter\def\csname res@prs-video-versions-baredated-found\endcsname{59.4}
\expandafter\def\csname res@prs-curve-fulldefault-500\endcsname{23.8}
\expandafter\def\csname res@prs-curve-fulldefault-1000\endcsname{35.9}
\expandafter\def\csname res@prs-curve-add2rerank-500\endcsname{16.3}
\expandafter\def\csname res@prs-curve-add2rerank-1000\endcsname{29.1}
\expandafter\def\csname res@prs-fetchcheck-identical\endcsname{18}
\expandafter\def\csname res@prs-fetchcheck-compared\endcsname{18}
\expandafter\def\csname res@prs-switchedoff-empty\endcsname{49}
\expandafter\def\csname res@prs-switchedoff-read\endcsname{380}
\expandafter\def\csname res@plm-questions\endcsname{95}
\expandafter\def\csname res@plm-versions-full-found\endcsname{90.9}
\expandafter\def\csname res@plm-versions-full-top10\endcsname{85.5}
\expandafter\def\csname res@plm-versions-full-first2k\endcsname{74.4}
\expandafter\def\csname res@plm-versions-warmvector-found\endcsname{89.2}
\expandafter\def\csname res@plm-versions-warmvector-top10\endcsname{86.3}
\expandafter\def\csname res@plm-versions-warmvector-first2k\endcsname{72.3}
\expandafter\def\csname res@plm-versions-add1bm25-found\endcsname{93.6}
\expandafter\def\csname res@plm-versions-add1bm25-top10\endcsname{87.3}
\expandafter\def\csname res@plm-versions-add1bm25-first2k\endcsname{63.0}
\expandafter\def\csname res@plm-versions-add2rerank-found\endcsname{96.7}
\expandafter\def\csname res@plm-versions-add2rerank-top10\endcsname{92.3}
\expandafter\def\csname res@plm-versions-add2rerank-first2k\endcsname{77.8}
\expandafter\def\csname res@plm-versions-add2rerank-foundminuswhole-diff\endcsname{+5.8}
\expandafter\def\csname res@plm-versions-add2rerank-foundminuswhole-ci\endcsname{[+2.0, +10.4]}
\expandafter\def\csname res@plm-versions-liveloorerank-found\endcsname{65.0}
\expandafter\def\csname res@plm-versions-liveloorerankfetch-found\endcsname{90.1}
\expandafter\def\csname res@plm-versions-liveloorerankfetch-top10\endcsname{81.3}
\expandafter\def\csname res@plm-versions-liveloorerankfetch-first2k\endcsname{61.4}
\expandafter\def\csname res@plm-versions-barevector-found\endcsname{99.3}
\expandafter\def\csname res@plm-versions-barevector-top10\endcsname{88.4}
\expandafter\def\csname res@plm-versions-barevector-first2k\endcsname{95.9}
\expandafter\def\csname res@plm-rerankeronmeaning-found-diff\endcsname{+8.6}
\expandafter\def\csname res@plm-rerankeronmeaning-found-ci\endcsname{[+3.8, +14.1]}
\expandafter\def\csname res@plm-real2kplainminuswhole-neg\endcsname{$-$25.1}
\expandafter\def\csname res@plm-real2kplainminuswhole-negci\endcsname{[$-$32.4, $-$17.7]}
\expandafter\def\csname res@plc-tenconversations-questions\endcsname{1{,}532}
\expandafter\def\csname res@plc-tenconversations-versions-fulldefault-found\endcsname{92.9}
\expandafter\def\csname res@plc-tenconversations-versions-fulldefault-top10\endcsname{83.5}
\expandafter\def\csname res@plc-tenconversations-versions-fulldefault-first2k\endcsname{86.4}
\expandafter\def\csname res@plc-tenconversations-versions-warmvector-found\endcsname{82.1}
\expandafter\def\csname res@plc-tenconversations-versions-warmvector-top10\endcsname{76.2}
\expandafter\def\csname res@plc-tenconversations-versions-warmvector-first2k\endcsname{78.0}
\expandafter\def\csname res@plc-tenconversations-versions-add1bm25-found\endcsname{93.5}
\expandafter\def\csname res@plc-tenconversations-versions-add1bm25-top10\endcsname{46.9}
\expandafter\def\csname res@plc-tenconversations-versions-add1bm25-first2k\endcsname{55.7}
\expandafter\def\csname res@plc-tenconversations-versions-add2rerank-found\endcsname{93.5}
\expandafter\def\csname res@plc-tenconversations-versions-add2rerank-top10\endcsname{84.4}
\expandafter\def\csname res@plc-tenconversations-versions-add2rerank-first2k\endcsname{86.9}
\expandafter\def\csname res@plc-tenconversations-versions-add2rerank-foundminuswhole-diff\endcsname{+0.7}
\expandafter\def\csname res@plc-tenconversations-versions-add2rerank-foundminuswhole-ci\endcsname{[$-$0.0, +1.4]}
\expandafter\def\csname res@plc-tenconversations-versions-liveloorerankfetch-found\endcsname{94.3}
\expandafter\def\csname res@plc-tenconversations-versions-liveloorerankfetch-top10\endcsname{45.6}
\expandafter\def\csname res@plc-tenconversations-versions-liveloorerankfetch-first2k\endcsname{53.9}
\expandafter\def\csname res@plc-tenconversations-versions-barevector-found\endcsname{97.3}
\expandafter\def\csname res@plc-tenconversations-versions-barevector-top10\endcsname{67.4}
\expandafter\def\csname res@plc-tenconversations-versions-barevector-first2k\endcsname{84.8}
\expandafter\def\csname res@plc-tenconversations-rerankeronmeaning-found-diff\endcsname{+0.0}
\expandafter\def\csname res@plc-tenconversations-rerankeronmeaning-first2k-diff\endcsname{+31.9}
\expandafter\def\csname res@plc-tenconversations-real2kplainminuswhole-neg\endcsname{+1.7}
\expandafter\def\csname res@plc-tenconversations-real2kplainminuswhole-negci\endcsname{[+0.2, +3.1]}
\expandafter\def\csname res@plc-multihopquestions-versions-fulldefault-first2k\endcsname{74.1}
\expandafter\def\csname res@plc-multihopquestions-versions-warmvector-first2k\endcsname{63.6}
\expandafter\def\csname res@plc-multihopquestions-versions-add1bm25-first2k\endcsname{41.1}
\expandafter\def\csname res@plc-multihopquestions-versions-add2rerank-first2k\endcsname{74.1}
\expandafter\def\csname res@plc-multihopquestions-versions-liveloorerank-first2k\endcsname{18.8}
\expandafter\def\csname res@plc-multihopquestions-versions-liveloorerankfetch-first2k\endcsname{40.0}
\expandafter\def\csname res@plc-multihopquestions-versions-barevector-first2k\endcsname{73.3}
\expandafter\def\csname res@plc-opendomainquestions-versions-fulldefault-first2k\endcsname{54.5}
\expandafter\def\csname res@plc-opendomainquestions-versions-warmvector-first2k\endcsname{48.6}
\expandafter\def\csname res@plc-opendomainquestions-versions-add1bm25-first2k\endcsname{30.5}
\expandafter\def\csname res@plc-opendomainquestions-versions-add2rerank-first2k\endcsname{61.8}
\expandafter\def\csname res@plc-opendomainquestions-versions-liveloorerank-first2k\endcsname{9.6}
\expandafter\def\csname res@plc-opendomainquestions-versions-liveloorerankfetch-first2k\endcsname{32.9}
\expandafter\def\csname res@plc-opendomainquestions-versions-barevector-first2k\endcsname{64.3}
\expandafter\def\csname res@plc-singlehopquestions-versions-fulldefault-first2k\endcsname{93.4}
\expandafter\def\csname res@plc-singlehopquestions-versions-warmvector-first2k\endcsname{85.2}
\expandafter\def\csname res@plc-singlehopquestions-versions-add1bm25-first2k\endcsname{61.1}
\expandafter\def\csname res@plc-singlehopquestions-versions-add2rerank-first2k\endcsname{93.2}
\expandafter\def\csname res@plc-singlehopquestions-versions-liveloorerank-first2k\endcsname{33.4}
\expandafter\def\csname res@plc-singlehopquestions-versions-liveloorerankfetch-first2k\endcsname{58.5}
\expandafter\def\csname res@plc-singlehopquestions-versions-barevector-first2k\endcsname{89.7}
\expandafter\def\csname res@plc-temporalquestions-versions-fulldefault-first2k\endcsname{87.5}
\expandafter\def\csname res@plc-temporalquestions-versions-warmvector-first2k\endcsname{80.1}
\expandafter\def\csname res@plc-temporalquestions-versions-add1bm25-first2k\endcsname{61.7}
\expandafter\def\csname res@plc-temporalquestions-versions-add2rerank-first2k\endcsname{88.7}
\expandafter\def\csname res@plc-temporalquestions-versions-liveloorerank-first2k\endcsname{38.2}
\expandafter\def\csname res@plc-temporalquestions-versions-liveloorerankfetch-first2k\endcsname{59.9}
\expandafter\def\csname res@plc-temporalquestions-versions-barevector-first2k\endcsname{87.6}
\expandafter\def\csname res@plc-fetchcheck-identical\endcsname{30}
\expandafter\def\csname res@plc-fetchcheck-compared\endcsname{30}
\expandafter\def\csname res@plc-switchedoff-empty\endcsname{696}
\expandafter\def\csname res@plc-switchedoff-read\endcsname{1{,}532}
\expandafter\def\csname res@sa-sixpeople-ice-questions\endcsname{1{,}236}
\expandafter\def\csname res@sa-sixpeople-ice-returned\endcsname{82.1}
\expandafter\def\csname res@sa-sixpeople-ice-returned-ci\endcsname{[78.5, 85.5]}
\expandafter\def\csname res@sa-sixpeople-ice-returnedtop10\endcsname{48.7}
\expandafter\def\csname res@sa-sixpeople-ice-kept\endcsname{70.6}
\expandafter\def\csname res@sa-sixpeople-ice-right\endcsname{61.9}
\expandafter\def\csname res@sa-sixpeople-vector-returned\endcsname{62.9}
\expandafter\def\csname res@sa-sixpeople-vector-returned-ci\endcsname{[58.0, 67.8]}
\expandafter\def\csname res@sa-sixpeople-vector-returnedtop10\endcsname{29.2}
\expandafter\def\csname res@sa-sixpeople-vector-kept\endcsname{46.3}
\expandafter\def\csname res@sa-sixpeople-vector-right\endcsname{49.8}
\expandafter\def\csname res@sa-sixpeople-amem-written\endcsname{100.0}
\expandafter\def\csname res@sa-sixpeople-amem-returned\endcsname{40.2}
\expandafter\def\csname res@sa-sixpeople-amem-returned-ci\endcsname{[35.0, 45.4]}
\expandafter\def\csname res@sa-sixpeople-amem-returnedtop10\endcsname{35.0}
\expandafter\def\csname res@sa-sixpeople-amem-kept\endcsname{36.7}
\expandafter\def\csname res@sa-sixpeople-mem0-written\endcsname{94.1}
\expandafter\def\csname res@sa-sixpeople-mem0-returned\endcsname{41.9}
\expandafter\def\csname res@sa-sixpeople-mem0-returned-ci\endcsname{[36.8, 47.1]}
\expandafter\def\csname res@sa-sixpeople-mem0-returnedtop10\endcsname{41.9}
\expandafter\def\csname res@sa-sixpeople-mem0-kept\endcsname{0.8}
\expandafter\def\csname res@sa-sixpeople-graphiti-written\endcsname{63.3}
\expandafter\def\csname res@sa-sixpeople-graphiti-returned\endcsname{22.5}
\expandafter\def\csname res@sa-sixpeople-graphiti-returned-ci\endcsname{[18.3, 27.2]}
\expandafter\def\csname res@sa-sixpeople-graphiti-returnedtop10\endcsname{22.5}
\expandafter\def\csname res@sa-sixpeople-graphiti-kept\endcsname{0.2}
\expandafter\def\csname res@sa-theauthors-ice-questions\endcsname{688}
\expandafter\def\csname res@sa-theauthors-ice-returned\endcsname{82.3}
\expandafter\def\csname res@sa-theauthors-ice-returnedtop10\endcsname{61.3}
\expandafter\def\csname res@sa-theauthors-ice-kept\endcsname{71.1}
\expandafter\def\csname res@sa-theauthors-ice-right\endcsname{64.5}
\expandafter\def\csname res@sa-theauthors-vector-returned\endcsname{64.1}
\expandafter\def\csname res@sa-theauthors-vector-returnedtop10\endcsname{31.2}
\expandafter\def\csname res@sa-theauthors-vector-kept\endcsname{49.0}
\expandafter\def\csname res@sa-theauthors-vector-right\endcsname{50.5}
\expandafter\def\csname res@sa-theauthors-amem-written\endcsname{100.0}
\expandafter\def\csname res@sa-theauthors-amem-returned\endcsname{39.1}
\expandafter\def\csname res@sa-theauthors-amem-returnedtop10\endcsname{32.1}
\expandafter\def\csname res@sa-theauthors-amem-kept\endcsname{35.2}
\expandafter\def\csname res@sa-theauthors-amem-right\endcsname{40.7}
\expandafter\def\csname res@sa-theauthors-mem0-written\endcsname{92.9}
\expandafter\def\csname res@sa-theauthors-mem0-returned\endcsname{40.3}
\expandafter\def\csname res@sa-theauthors-mem0-returnedtop10\endcsname{40.3}
\expandafter\def\csname res@sa-theauthors-mem0-kept\endcsname{0.4}
\expandafter\def\csname res@sa-theauthors-mem0-right\endcsname{17.9}
\expandafter\def\csname res@sa-theauthors-graphiti-written\endcsname{88.4}
\expandafter\def\csname res@sa-theauthors-graphiti-returned\endcsname{30.2}
\expandafter\def\csname res@sa-theauthors-graphiti-returnedtop10\endcsname{30.2}
\expandafter\def\csname res@sa-theauthors-graphiti-kept\endcsname{0.0}
\expandafter\def\csname res@sa-theauthors-graphiti-right\endcsname{9.0}
\expandafter\def\csname res@sa-synthetic-ice-questions\endcsname{2{,}286}
\expandafter\def\csname res@sa-synthetic-ice-returned\endcsname{94.4}
\expandafter\def\csname res@sa-synthetic-ice-returnedtop10\endcsname{82.5}
\expandafter\def\csname res@sa-synthetic-ice-right\endcsname{91.6}
\expandafter\def\csname res@sa-synthetic-vector-returned\endcsname{97.3}
\expandafter\def\csname res@sa-synthetic-vector-returnedtop10\endcsname{76.0}
\expandafter\def\csname res@sa-synthetic-vector-right\endcsname{93.6}
\expandafter\def\csname res@sa-synthetic-amem-written\endcsname{100.0}
\expandafter\def\csname res@sa-synthetic-amem-returned\endcsname{73.0}
\expandafter\def\csname res@sa-synthetic-amem-returnedtop10\endcsname{68.6}
\expandafter\def\csname res@sa-synthetic-amem-right\endcsname{83.5}
\expandafter\def\csname res@sa-synthetic-mem0-written\endcsname{99.1}
\expandafter\def\csname res@sa-synthetic-mem0-returned\endcsname{65.6}
\expandafter\def\csname res@sa-synthetic-mem0-returnedtop10\endcsname{65.6}
\expandafter\def\csname res@sa-synthetic-mem0-right\endcsname{78.3}
\expandafter\def\csname res@sa-synthetic-graphiti-written\endcsname{88.8}
\expandafter\def\csname res@sa-synthetic-graphiti-returned\endcsname{60.7}
\expandafter\def\csname res@sa-synthetic-graphiti-returnedtop10\endcsname{60.7}
\expandafter\def\csname res@sa-synthetic-graphiti-right\endcsname{64.7}
\expandafter\def\csname res@sa-locomo-ice-session\endcsname{95.6}
\expandafter\def\csname res@sa-locomo-ice-session-n\endcsname{1{,}492}
\expandafter\def\csname res@sa-locomo-ice-turn\endcsname{90.2}
\expandafter\def\csname res@sa-locomo-ice-words\endcsname{69.2}
\expandafter\def\csname res@sa-locomo-ice-right\endcsname{91.3}
\expandafter\def\csname res@sa-locomo-ice-rightifsession\endcsname{92.4}
\expandafter\def\csname res@sa-locomo-ice-atk-1\endcsname{63.2}
\expandafter\def\csname res@sa-locomo-ice-atk-10\endcsname{87.1}
\expandafter\def\csname res@sa-locomo-ice2k-session\endcsname{89.5}
\expandafter\def\csname res@sa-locomo-ice2k-turn\endcsname{81.6}
\expandafter\def\csname res@sa-locomo-ice2k-words\endcsname{59.8}
\expandafter\def\csname res@sa-locomo-ice2k-right\endcsname{88.5}
\expandafter\def\csname res@sa-locomo-ice2k-rightifsession\endcsname{92.0}
\expandafter\def\csname res@sa-locomo-ice2k-atk-1\endcsname{62.3}
\expandafter\def\csname res@sa-locomo-ice2k-atk-10\endcsname{86.8}
\expandafter\def\csname res@sa-locomo-vector-session\endcsname{97.0}
\expandafter\def\csname res@sa-locomo-vector-turn\endcsname{96.9}
\expandafter\def\csname res@sa-locomo-vector-words\endcsname{69.5}
\expandafter\def\csname res@sa-locomo-vector-right\endcsname{80.0}
\expandafter\def\csname res@sa-locomo-vector-rightifsession\endcsname{79.6}
\expandafter\def\csname res@sa-locomo-vector-atk-1\endcsname{47.2}
\expandafter\def\csname res@sa-locomo-vector-atk-10\endcsname{78.8}
\expandafter\def\csname res@sa-locomo-amem-session\endcsname{82.4}
\expandafter\def\csname res@sa-locomo-amem-turn\endcsname{61.1}
\expandafter\def\csname res@sa-locomo-amem-words\endcsname{44.7}
\expandafter\def\csname res@sa-locomo-amem-right\endcsname{69.0}
\expandafter\def\csname res@sa-locomo-amem-rightifsession\endcsname{77.1}
\expandafter\def\csname res@sa-locomo-amem-atk-1\endcsname{40.6}
\expandafter\def\csname res@sa-locomo-amem-atk-10\endcsname{68.4}
\expandafter\def\csname res@sa-locomo-mem0-session\endcsname{77.1}
\expandafter\def\csname res@sa-locomo-mem0-words\endcsname{45.9}
\expandafter\def\csname res@sa-locomo-mem0-right\endcsname{74.0}
\expandafter\def\csname res@sa-locomo-mem0-rightifsession\endcsname{85.6}
\expandafter\def\csname res@sa-locomo-mem0-atk-1\endcsname{41.0}
\expandafter\def\csname res@sa-locomo-mem0-atk-10\endcsname{69.6}
\expandafter\def\csname res@sa-locomo-graphiti-session\endcsname{71.0}
\expandafter\def\csname res@sa-locomo-graphiti-words\endcsname{31.2}
\expandafter\def\csname res@sa-locomo-graphiti-right\endcsname{55.8}
\expandafter\def\csname res@sa-locomo-graphiti-rightifsession\endcsname{67.1}
\expandafter\def\csname res@sa-locomo-graphiti-atk-1\endcsname{40.1}
\expandafter\def\csname res@sa-locomo-graphiti-atk-10\endcsname{71.0}
\expandafter\def\csname res@nw-ownbudget-vectorgap-diff\endcsname{+12.8}
\expandafter\def\csname res@nw-ownbudget-vectorgap-ci\endcsname{[+6.5, +19.6]}
\expandafter\def\csname res@nw-twok-diff\endcsname{+25.7}
\expandafter\def\csname res@nw-twok-ci\endcsname{[+17.8, +34.1]}
\expandafter\def\csname res@sg-newlyempty\endcsname{21}
\expandafter\def\csname res@dq-six-ice-correct\endcsname{60.1}
\expandafter\def\csname res@dq-six-ice-ungraded\endcsname{2}
\expandafter\def\csname res@dq-six-vectorsearch-correct\endcsname{47.4}
\expandafter\def\csname res@dq-six-vectorsearch-ungraded\endcsname{1}
\expandafter\def\csname res@dq-six-amem-correct\endcsname{42.4}
\expandafter\def\csname res@dq-six-amem-ungraded\endcsname{0}
\expandafter\def\csname res@dq-six-mem0-correct\endcsname{30.7}
\expandafter\def\csname res@dq-six-mem0-ungraded\endcsname{1}
\expandafter\def\csname res@dq-six-graphiti-correct\endcsname{16.1}
\expandafter\def\csname res@dq-six-graphiti-ungraded\endcsname{1}
\expandafter\def\csname res@dq-sixbyperson-story-ice\endcsname{59.8}
\expandafter\def\csname res@dq-sixbyperson-story-vectorsearch\endcsname{32.2}
\expandafter\def\csname res@dq-sixbyperson-story-amem\endcsname{39.3}
\expandafter\def\csname res@dq-sixbyperson-story-mem0\endcsname{22.9}
\expandafter\def\csname res@dq-sixbyperson-story-graphiti\endcsname{13.1}
\expandafter\def\csname res@dq-sixbyperson-novel-ice\endcsname{67.4}
\expandafter\def\csname res@dq-sixbyperson-novel-vectorsearch\endcsname{61.0}
\expandafter\def\csname res@dq-sixbyperson-novel-amem\endcsname{55.3}
\expandafter\def\csname res@dq-sixbyperson-novel-mem0\endcsname{38.6}
\expandafter\def\csname res@dq-sixbyperson-novel-graphiti\endcsname{24.2}
\expandafter\def\csname res@dq-sixbyperson-video-ice\endcsname{58.8}
\expandafter\def\csname res@dq-sixbyperson-video-vectorsearch\endcsname{43.8}
\expandafter\def\csname res@dq-sixbyperson-video-amem\endcsname{38.2}
\expandafter\def\csname res@dq-sixbyperson-video-mem0\endcsname{28.1}
\expandafter\def\csname res@dq-sixbyperson-video-graphiti\endcsname{18.2}
\expandafter\def\csname res@dq-sixbyperson-circuit-ice\endcsname{56.9}
\expandafter\def\csname res@dq-sixbyperson-circuit-vectorsearch\endcsname{55.3}
\expandafter\def\csname res@dq-sixbyperson-circuit-amem\endcsname{43.5}
\expandafter\def\csname res@dq-sixbyperson-circuit-mem0\endcsname{40.1}
\expandafter\def\csname res@dq-sixbyperson-circuit-graphiti\endcsname{14.1}
\expandafter\def\csname res@dq-sixbyperson-student-ice\endcsname{66.5}
\expandafter\def\csname res@dq-sixbyperson-student-vectorsearch\endcsname{50.0}
\expandafter\def\csname res@dq-sixbyperson-student-amem\endcsname{38.9}
\expandafter\def\csname res@dq-sixbyperson-student-mem0\endcsname{31.1}
\expandafter\def\csname res@dq-sixbyperson-student-graphiti\endcsname{14.4}
\expandafter\def\csname res@dq-sixbyperson-demand-ice\endcsname{51.2}
\expandafter\def\csname res@dq-sixbyperson-demand-vectorsearch\endcsname{40.8}
\expandafter\def\csname res@dq-sixbyperson-demand-amem\endcsname{35.7}
\expandafter\def\csname res@dq-sixbyperson-demand-mem0\endcsname{21.1}
\expandafter\def\csname res@dq-sixbyperson-demand-graphiti\endcsname{11.7}
\expandafter\def\csname res@dq-sixspeaker-theuser-diff\endcsname{+3.6}
\expandafter\def\csname res@dq-sixspeaker-theuser-ci\endcsname{[$-$4.0, +11.5]}
\expandafter\def\csname res@dq-sixspeaker-theuser-n\endcsname{330}
\expandafter\def\csname res@dq-sixspeaker-theassistant-diff\endcsname{+20.4}
\expandafter\def\csname res@dq-sixspeaker-theassistant-ci\endcsname{[+14.7, +26.5]}
\expandafter\def\csname res@dq-replication-icevectormusemuse-diff\endcsname{+10.3}
\expandafter\def\csname res@dq-replication-icevectormusemuse-ci\endcsname{[+6.1, +14.4]}
\expandafter\def\csname res@dq-replication-icevectormusemuse-n\endcsname{1{,}382}
\expandafter\def\csname res@dq-replication-icevectorperpersonmusemuse-circuit\endcsname{-0.4}
\expandafter\def\csname res@dq-replication-icevectorqwen4glm-diff\endcsname{+12.5}
\expandafter\def\csname res@dq-replication-icevectorqwen4glm-ci\endcsname{[+8.6, +16.5]}
\expandafter\def\csname res@dq-replication-icevectorperpersonqwen4glm-circuit\endcsname{1.5}
\expandafter\def\csname res@dq-fourpoints-iceqwen4glm-25\endcsname{64.5}
\expandafter\def\csname res@dq-fourpoints-iceqwen4glm-25-n\endcsname{76}
\expandafter\def\csname res@dq-fourpoints-iceqwen4glm-50\endcsname{63.3}
\expandafter\def\csname res@dq-fourpoints-iceqwen4glm-50-n\endcsname{150}
\expandafter\def\csname res@dq-fourpoints-iceqwen4glm-75\endcsname{58.3}
\expandafter\def\csname res@dq-fourpoints-iceqwen4glm-75-n\endcsname{290}
\expandafter\def\csname res@dq-fourpoints-iceqwen4glm-100\endcsname{55.9}
\expandafter\def\csname res@dq-fourpoints-iceqwen4glm-100-n\endcsname{417}
\expandafter\def\csname res@dq-fourpoints-vectorsearchqwen4glm-25\endcsname{57.9}
\expandafter\def\csname res@dq-fourpoints-vectorsearchqwen4glm-50\endcsname{52.7}
\expandafter\def\csname res@dq-fourpoints-vectorsearchqwen4glm-75\endcsname{45.7}
\expandafter\def\csname res@dq-fourpoints-vectorsearchqwen4glm-100\endcsname{43.2}
\expandafter\def\csname res@dq-fourpoints-amemqwen4glm-25\endcsname{55.3}
\expandafter\def\csname res@dq-fourpoints-amemqwen4glm-50\endcsname{47.3}
\expandafter\def\csname res@dq-fourpoints-amemqwen4glm-75\endcsname{43.1}
\expandafter\def\csname res@dq-fourpoints-amemqwen4glm-100\endcsname{40.3}
\expandafter\def\csname res@dq-fourpoints-mem0qwen4glm-25\endcsname{30.3}
\expandafter\def\csname res@dq-fourpoints-mem0qwen4glm-50\endcsname{39.3}
\expandafter\def\csname res@dq-fourpoints-mem0qwen4glm-75\endcsname{29.3}
\expandafter\def\csname res@dq-fourpoints-mem0qwen4glm-100\endcsname{29.5}
\expandafter\def\csname res@dq-fourpoints-graphitiqwen4glm-25\endcsname{9.2}
\expandafter\def\csname res@dq-fourpoints-graphitiqwen4glm-50\endcsname{16.7}
\expandafter\def\csname res@dq-fourpoints-graphitiqwen4glm-75\endcsname{18.0}
\expandafter\def\csname res@dq-fourpoints-graphitiqwen4glm-100\endcsname{19.4}
\expandafter\def\csname res@dq-fourpoints-icevectorat25qwen4glm-diff\endcsname{+6.6}
\expandafter\def\csname res@dq-fourpoints-icevectorat25qwen4glm-ci\endcsname{[$-$4.0, +17.1]}
\expandafter\def\csname res@dq-fourpoints-icevectorat25qwen4glm-n\endcsname{76}
\expandafter\def\csname res@dq-fourpoints-icevectorat100qwen4glm-diff\endcsname{+12.7}
\expandafter\def\csname res@dq-fourpoints-iceat2kqwen4glm-25\endcsname{65.8}
\expandafter\def\csname res@dq-fourpoints-iceat2kqwen4glm-50\endcsname{56.2}
\expandafter\def\csname res@dq-fourpoints-iceat2kqwen4glm-75\endcsname{49.5}
\expandafter\def\csname res@dq-fourpoints-iceat2kqwen4glm-100\endcsname{42.9}
\expandafter\def\csname res@dq-fourpoints-vectorsearchat2kqwen4glm-25\endcsname{48.0}
\expandafter\def\csname res@dq-fourpoints-vectorsearchat2kqwen4glm-50\endcsname{37.8}
\expandafter\def\csname res@dq-fourpoints-vectorsearchat2kqwen4glm-75\endcsname{31.7}
\expandafter\def\csname res@dq-fourpoints-vectorsearchat2kqwen4glm-100\endcsname{28.0}
\expandafter\def\csname res@dq-fourpoints-nomemoryrecentturnsonlyqwen4glm-25\endcsname{8.1}
\expandafter\def\csname res@dq-fourpoints-nomemoryrecentturnsonlyqwen4glm-50\endcsname{12.7}
\expandafter\def\csname res@dq-fourpoints-nomemoryrecentturnsonlyqwen4glm-75\endcsname{12.6}
\expandafter\def\csname res@dq-fourpoints-nomemoryrecentturnsonlyqwen4glm-100\endcsname{13.1}
\expandafter\def\csname res@dq-fourpoints-ice2kvector2kat25qwen4glm-diff\endcsname{+17.3}
\expandafter\def\csname res@dq-fourpoints-ice2kvector2kat100qwen4glm-diff\endcsname{+15.0}
\expandafter\def\csname res@dq-unitsquare-cells-messagesnotreranked-correct\endcsname{20.9}
\expandafter\def\csname res@dq-unitsquare-cells-messagesnotreranked-correct-ci\endcsname{[17.0, 25.2]}
\expandafter\def\csname res@dq-unitsquare-cells-messagesreranked-correct\endcsname{33.2}
\expandafter\def\csname res@dq-unitsquare-cells-messagesreranked-correct-ci\endcsname{[28.4, 37.9]}
\expandafter\def\csname res@dq-unitsquare-steps-thererankeronmessages-diff\endcsname{+12.5}
\expandafter\def\csname res@dq-unitsquare-steps-thererankeronmessages-ci\endcsname{[+8.2, +16.7]}
\expandafter\def\csname res@dq-unitsquare-steps-exchangesagainstmessagesnotreranked-diff\endcsname{$-$6.9}
\expandafter\def\csname res@dq-unitsquare-steps-exchangesagainstmessagesnotreranked-ci\endcsname{[$-$11.4, $-$2.6]}
\expandafter\def\csname res@dq-unitsquare-steps-exchangesagainstmessagesreranked-diff\endcsname{+1.3}
\expandafter\def\csname res@dq-unitsquare-steps-exchangesagainstmessagesreranked-ci\endcsname{[$-$3.7, +6.3]}
\expandafter\def\csname res@dq-unitsquare-steps-iceasshippedagainstmessagesreranked-diff\endcsname{+6.0}
\expandafter\def\csname res@dq-unitsquare-steps-iceasshippedagainstmessagesreranked-ci\endcsname{[+1.1, +11.1]}
\expandafter\def\csname res@dq-parts2k-iceasshipped-correct\endcsname{39.2}
\expandafter\def\csname res@dq-parts2k-iceasshipped-correct-ci\endcsname{[34.5, 44.2]}
\expandafter\def\csname res@dq-parts2k-iceasshipped-correct-n\endcsname{380}
\expandafter\def\csname res@dq-parts2k-meaningsearchreranked-correct\endcsname{34.6}
\expandafter\def\csname res@dq-parts2k-meaningsearchreranked-correct-ci\endcsname{[29.8, 39.3]}
\expandafter\def\csname res@dq-parts2k-meaningsearchnotreranked-correct\endcsname{14.0}
\expandafter\def\csname res@dq-parts2k-meaningsearchnotreranked-correct-ci\endcsname{[10.5, 17.6]}
\expandafter\def\csname res@dq-parts2k-meaningkeywordsnotreranked-correct\endcsname{19.2}
\expandafter\def\csname res@dq-parts2k-meaningkeywordsnotreranked-correct-ci\endcsname{[15.3, 23.2]}
\expandafter\def\csname res@dq-parts2k-smallversionmeaningkeywordsreranker-correct\endcsname{38.3}
\expandafter\def\csname res@dq-parts2k-smallversionmeaningkeywordsreranker-correct-ci\endcsname{[33.5, 43.3]}
\expandafter\def\csname res@dq-parts2k-smallfactscodex-correct\endcsname{39.6}
\expandafter\def\csname res@dq-parts2k-smallfactscodex-correct-ci\endcsname{[34.6, 44.6]}
\expandafter\def\csname res@dq-parts2k-smallfetchdecision-correct\endcsname{38.3}
\expandafter\def\csname res@dq-parts2k-smallfetchdecision-correct-ci\endcsname{[33.5, 43.3]}
\expandafter\def\csname res@dq-parts2k-smalltimesearch-correct\endcsname{38.3}
\expandafter\def\csname res@dq-parts2k-smalltimesearch-correct-ci\endcsname{[33.5, 43.3]}
\expandafter\def\csname res@dq-parts2k-smallstandingnotesandmerges-correct\endcsname{38.2}
\expandafter\def\csname res@dq-parts2k-smallstandingnotesandmerges-correct-ci\endcsname{[33.4, 43.2]}
\expandafter\def\csname res@dq-parts2k-smalleverything-correct\endcsname{41.8}
\expandafter\def\csname res@dq-parts2k-smalleverything-correct-ci\endcsname{[36.8, 46.8]}
\expandafter\def\csname res@dq-parts2ksteps-meaningsearchrerankedmeaningsearchnotreranked-diff\endcsname{+20.6}
\expandafter\def\csname res@dq-parts2ksteps-meaningsearchrerankedmeaningsearchnotreranked-ci\endcsname{[+15.8, +25.3]}
\expandafter\def\csname res@dq-parts2ksteps-meaningsearchrerankedmeaningsearchnotreranked-n\endcsname{379}
\expandafter\def\csname res@dq-parts2ksteps-meaningkeywordsnotrerankedmeaningsearchnotreranked-diff\endcsname{+5.3}
\expandafter\def\csname res@dq-parts2ksteps-meaningkeywordsnotrerankedmeaningsearchnotreranked-ci\endcsname{[+1.8, +8.7]}
\expandafter\def\csname res@dq-parts2ksteps-smallversionmeaningkeywordsrerankermeaningsearchreranked-diff\endcsname{+3.7}
\expandafter\def\csname res@dq-parts2ksteps-smallversionmeaningkeywordsrerankermeaningsearchreranked-ci\endcsname{[+1.1, +6.6]}
\expandafter\def\csname res@dq-parts2ksteps-smallfactscodexsmallversionmeaningkeywordsreranker-diff\endcsname{+1.3}
\expandafter\def\csname res@dq-parts2ksteps-smallfactscodexsmallversionmeaningkeywordsreranker-ci\endcsname{[$-$2.6, +5.3]}
\expandafter\def\csname res@dq-parts2ksteps-smallfetchdecisionsmallversionmeaningkeywordsreranker-sameprompt\endcsname{379}
\expandafter\def\csname res@dq-parts2ksteps-smalltimesearchsmallversionmeaningkeywordsreranker-sameprompt\endcsname{377}
\expandafter\def\csname res@dq-parts2ksteps-smallstandingnotesandmergessmallversionmeaningkeywordsreranker-diff\endcsname{+0.0}
\expandafter\def\csname res@dq-parts2ksteps-smallstandingnotesandmergessmallversionmeaningkeywordsreranker-ci\endcsname{[$-$3.2, +2.9]}
\expandafter\def\csname res@dq-parts2ksteps-smalleverythingsmallversionmeaningkeywordsreranker-diff\endcsname{+3.7}
\expandafter\def\csname res@dq-parts2ksteps-smalleverythingsmallversionmeaningkeywordsreranker-ci\endcsname{[$-$0.5, +7.9]}
\expandafter\def\csname res@dq-parts2ksteps-iceasshippedsmallversionmeaningkeywordsreranker-diff\endcsname{+1.1}
\expandafter\def\csname res@dq-parts2ksteps-iceasshippedsmallversionmeaningkeywordsreranker-ci\endcsname{[$-$3.4, +5.5]}
\expandafter\def\csname res@dq-parts2kdetectable-low\endcsname{4.0}
\expandafter\def\csname res@dq-parts2kdetectable-median\endcsname{5.7}
\expandafter\def\csname res@dq-parts2kdetectable-high\endcsname{7.3}
\expandafter\def\csname res@dq-s9-whole\endcsname{82.7}
\expandafter\def\csname res@dq-s9-fixed\endcsname{82.6}
\expandafter\def\csname res@dq-s9-all-diff\endcsname{+0.0}
\expandafter\def\csname res@dq-s9-all-ci\endcsname{[$-$4.0, +3.9]}
\expandafter\def\csname res@dq-samebudget-icefullbudget-correct\endcsname{60.1}
\expandafter\def\csname res@dq-samebudget-icefullbudget-correct-ci\endcsname{[55.9, 64.2]}
\expandafter\def\csname res@dq-samebudget-icefullbudget-credited\endcsname{79.7}
\expandafter\def\csname res@dq-samebudget-icefullbudget-tokens\endcsname{31{,}548}
\expandafter\def\csname res@dq-samebudget-vectorsearchfullbudget-correct\endcsname{47.4}
\expandafter\def\csname res@dq-samebudget-vectorsearchfullbudget-correct-ci\endcsname{[42.9, 51.9]}
\expandafter\def\csname res@dq-samebudget-vectorsearchfullbudget-credited\endcsname{65.8}
\expandafter\def\csname res@dq-samebudget-vectorsearchfullbudget-tokens\endcsname{32{,}504}
\expandafter\def\csname res@dq-samebudget-iceat2k-correct\endcsname{49.5}
\expandafter\def\csname res@dq-samebudget-iceat2k-correct-ci\endcsname{[45.2, 53.8]}
\expandafter\def\csname res@dq-samebudget-iceat2k-credited\endcsname{69.6}
\expandafter\def\csname res@dq-samebudget-iceat2k-tokens\endcsname{4{,}537}
\expandafter\def\csname res@dq-samebudget-vectorsearchat2k-correct\endcsname{31.8}
\expandafter\def\csname res@dq-samebudget-vectorsearchat2k-correct-ci\endcsname{[27.6, 36.1]}
\expandafter\def\csname res@dq-samebudget-vectorsearchat2k-credited\endcsname{45.6}
\expandafter\def\csname res@dq-samebudget-vectorsearchat2k-tokens\endcsname{4{,}870}
\expandafter\def\csname res@dq-samebudget-amem-correct\endcsname{42.4}
\expandafter\def\csname res@dq-samebudget-amem-correct-ci\endcsname{[37.8, 47.0]}
\expandafter\def\csname res@dq-samebudget-amem-credited\endcsname{60.7}
\expandafter\def\csname res@dq-samebudget-amem-tokens\endcsname{17{,}735}
\expandafter\def\csname res@dq-samebudget-mem0-correct\endcsname{30.7}
\expandafter\def\csname res@dq-samebudget-mem0-correct-ci\endcsname{[26.6, 34.9]}
\expandafter\def\csname res@dq-samebudget-mem0-credited\endcsname{54.5}
\expandafter\def\csname res@dq-samebudget-mem0-tokens\endcsname{3{,}460}
\expandafter\def\csname res@dq-samebudget-graphiti-correct\endcsname{16.1}
\expandafter\def\csname res@dq-samebudget-graphiti-correct-ci\endcsname{[13.1, 19.3]}
\expandafter\def\csname res@dq-samebudget-graphiti-credited\endcsname{29.7}
\expandafter\def\csname res@dq-samebudget-graphiti-tokens\endcsname{3{,}263}
\expandafter\def\csname res@dq-samebudget-nomemoryrecentturnsonly-correct\endcsname{11.2}
\expandafter\def\csname res@dq-samebudget-nomemoryrecentturnsonly-correct-ci\endcsname{[8.6, 13.9]}
\expandafter\def\csname res@dq-samebudget-nomemoryrecentturnsonly-credited\endcsname{14.0}
\expandafter\def\csname res@dq-samebudget-nomemoryrecentturnsonly-tokens\endcsname{2{,}840}
\expandafter\def\csname res@dq-samebudgetpaired-iceat2kvectorsearchat2k-diff\endcsname{+17.4}
\expandafter\def\csname res@dq-samebudgetpaired-iceat2kvectorsearchat2k-ci\endcsname{[+13.5, +21.4]}
\expandafter\def\csname res@dq-samebudgetpaired-iceat2kvectorsearchat2k-perperson-novel\endcsname{23.9}
\expandafter\def\csname res@dq-samebudgetpaired-iceat2kvectorsearchat2k-perperson-demand\endcsname{12.2}
\expandafter\def\csname res@dq-samebudgetpaired-icefullbudgetvectorsearchfullbudget-diff\endcsname{+12.7}
\expandafter\def\csname res@dq-samebudgetpaired-iceat2kicefullbudget-diff\endcsname{$-$10.8}
\expandafter\def\csname res@dq-samebudgetpaired-vectorsearchat2kvectorsearchfullbudget-diff\endcsname{$-$15.6}
\expandafter\def\csname res@dq-samebudgetpaired-iceat2kamem-diff\endcsname{+7.0}
\expandafter\def\csname res@dq-samebudgetpaired-iceat2kamem-ci\endcsname{[+2.9, +11.1]}
\expandafter\def\csname res@dq-samebudgetpaired-iceat2kmem0-diff\endcsname{+18.7}
\expandafter\def\csname res@dq-samebudgetpaired-iceat2kmem0-ci\endcsname{[+14.4, +23.0]}
\expandafter\def\csname res@dq-samebudgetpaired-iceat2kgraphiti-diff\endcsname{+33.4}
\expandafter\def\csname res@dq-samebudgetpaired-iceat2kgraphiti-ci\endcsname{[+28.8, +38.0]}
\expandafter\def\csname res@dq-samebudgetpaired-vectorsearchat2kmem0-diff\endcsname{+1.1}
\expandafter\def\csname res@dq-samebudgetpaired-vectorsearchat2kmem0-ci\endcsname{[$-$3.0, +5.2]}
\expandafter\def\csname res@dq-samebudgetpaired-icefullbudgetnomemoryrecentturnsonly-diff\endcsname{+49.0}
\expandafter\def\csname res@dq-samebudgetpaired-icefullbudgetnomemoryrecentturnsonly-ci\endcsname{[+44.3, +53.7]}
\expandafter\def\csname res@dq-samebudgetpaired-graphitinomemoryrecentturnsonly-diff\endcsname{+4.5}
\expandafter\def\csname res@dq-samebudgetpaired-graphitinomemoryrecentturnsonly-ci\endcsname{[+2.4, +6.8]}
\expandafter\def\csname res@mk-sixpeople-mem0-words\endcsname{0.8}
\expandafter\def\csname res@mk-sixpeople-mem0-meaning\endcsname{5.3}
\expandafter\def\csname res@mk-controls-positive\endcsname{41.0}
\expandafter\def\csname res@mk-controls-negative\endcsname{11.0}
\expandafter\def\csname res@mj-glm-answers\endcsname{183}
\expandafter\def\csname res@mj-glm-verdicts\endcsname{290}
\expandafter\def\csname res@mj-glm-agree\endcsname{92.1}
\expandafter\def\csname res@mj-glm-kappa\endcsname{0.79}
\expandafter\def\csname res@mj-muse-agree\endcsname{94.1}
\expandafter\def\csname res@mj-glm-minusmuse-diff\endcsname{$-$2.1}
\expandafter\def\csname res@mj-glm-minusmuse-ci\endcsname{[$-$5.2, +0.7]}
\expandafter\def\csname res@mj-margin\endcsname{5}
\expandafter\def\csname res@c6-ice-n\endcsname{195}
\expandafter\def\csname res@c6-ice-better\endcsname{36.9}
\expandafter\def\csname res@c6-ice-better-ci\endcsname{[+30.3, +43.6]}
\expandafter\def\csname res@c6-ice-worse\endcsname{26.7}
\expandafter\def\csname res@c6-ice-worse-ci\endcsname{[+20.5, +32.8]}
\expandafter\def\csname res@c6-ice-net\endcsname{+10.3}
\expandafter\def\csname res@c6-ice-net-ci\endcsname{[$-$1.0, +21.0]}
\expandafter\def\csname res@c6-vectorsearch-n\endcsname{196}
\expandafter\def\csname res@c6-vectorsearch-better\endcsname{31.6}
\expandafter\def\csname res@c6-vectorsearch-better-ci\endcsname{[+25.0, +38.3]}
\expandafter\def\csname res@c6-vectorsearch-worse\endcsname{30.1}
\expandafter\def\csname res@c6-vectorsearch-worse-ci\endcsname{[+24.0, +36.7]}
\expandafter\def\csname res@c6-vectorsearch-net\endcsname{+1.5}
\expandafter\def\csname res@c6-vectorsearch-net-ci\endcsname{[$-$9.7, +12.2]}
\expandafter\def\csname res@c6-amem-n\endcsname{197}
\expandafter\def\csname res@c6-amem-better\endcsname{36.0}
\expandafter\def\csname res@c6-amem-better-ci\endcsname{[+29.4, +42.6]}
\expandafter\def\csname res@c6-amem-worse\endcsname{27.4}
\expandafter\def\csname res@c6-amem-worse-ci\endcsname{[+21.3, +34.0]}
\expandafter\def\csname res@c6-amem-net\endcsname{+8.6}
\expandafter\def\csname res@c6-amem-net-ci\endcsname{[$-$2.5, +19.3]}
\expandafter\def\csname res@c6-mem0-n\endcsname{197}
\expandafter\def\csname res@c6-mem0-better\endcsname{26.9}
\expandafter\def\csname res@c6-mem0-better-ci\endcsname{[+20.8, +33.0]}
\expandafter\def\csname res@c6-mem0-worse\endcsname{32.0}
\expandafter\def\csname res@c6-mem0-worse-ci\endcsname{[+25.4, +38.6]}
\expandafter\def\csname res@c6-mem0-net\endcsname{$-$5.1}
\expandafter\def\csname res@c6-mem0-net-ci\endcsname{[$-$16.2, +5.6]}
\expandafter\def\csname res@c6-graphiti-n\endcsname{196}
\expandafter\def\csname res@c6-graphiti-better\endcsname{20.4}
\expandafter\def\csname res@c6-graphiti-better-ci\endcsname{[+14.8, +26.0]}
\expandafter\def\csname res@c6-graphiti-worse\endcsname{42.9}
\expandafter\def\csname res@c6-graphiti-worse-ci\endcsname{[+36.2, +50.0]}
\expandafter\def\csname res@c6-graphiti-net\endcsname{$-$22.4}
\expandafter\def\csname res@c6-graphiti-net-ci\endcsname{[$-$33.2, $-$11.7]}
\expandafter\def\csname res@c6-iceat2k-n\endcsname{196}
\expandafter\def\csname res@c6-iceat2k-better\endcsname{29.1}
\expandafter\def\csname res@c6-iceat2k-better-ci\endcsname{[+23.0, +35.7]}
\expandafter\def\csname res@c6-iceat2k-worse\endcsname{34.2}
\expandafter\def\csname res@c6-iceat2k-worse-ci\endcsname{[+27.6, +40.8]}
\expandafter\def\csname res@c6-iceat2k-net\endcsname{$-$5.1}
\expandafter\def\csname res@c6-iceat2k-net-ci\endcsname{[$-$15.8, +6.1]}
\expandafter\def\csname res@c6-vectorsearchat2k-n\endcsname{194}
\expandafter\def\csname res@c6-vectorsearchat2k-better\endcsname{24.2}
\expandafter\def\csname res@c6-vectorsearchat2k-better-ci\endcsname{[+18.6, +30.4]}
\expandafter\def\csname res@c6-vectorsearchat2k-worse\endcsname{32.0}
\expandafter\def\csname res@c6-vectorsearchat2k-worse-ci\endcsname{[+25.8, +38.7]}
\expandafter\def\csname res@c6-vectorsearchat2k-net\endcsname{$-$7.7}
\expandafter\def\csname res@c6-vectorsearchat2k-net-ci\endcsname{[$-$18.6, +2.6]}
\expandafter\def\csname res@c6p-iceminusmem0-net\endcsname{+15.5}
\expandafter\def\csname res@c6p-iceminusmem0-net-ci\endcsname{[+3.1, +27.8]}
\expandafter\def\csname res@c6p-iceminusgraphiti-net\endcsname{+33.5}
\expandafter\def\csname res@c6p-iceminusgraphiti-net-ci\endcsname{[+20.6, +46.4]}
\expandafter\def\csname res@c6-icefetched\endcsname{152}
\expandafter\def\csname res@c6-icecontrols\endcsname{199}
\expandafter\def\csname res@cs-preal\endcsname{12.2}
\expandafter\def\csname res@cs-vector-calibrated\endcsname{11.3}
\expandafter\def\csname res@cs-ice-calibrated\endcsname{7.8}
\expandafter\def\csname res@cs-mem0-calibrated\endcsname{11.2}
\expandafter\def\csname res@cs-amem-calibrated\endcsname{10.7}
\expandafter\def\csname res@cs-graphiti-calibrated\endcsname{15.3}
\expandafter\def\csname res@op-mem0-base\endcsname{66.88}
\expandafter\def\csname res@op-mem0-graph\endcsname{68.44}
\expandafter\def\csname res@op-mem0-base-tok\endcsname{1{,}764}
\expandafter\def\csname res@op-mem0-graph-tok\endcsname{3{,}616}
\expandafter\def\csname res@op-mem0-full\endcsname{72.90}
\expandafter\def\csname res@op-mem0-rag\endcsname{60.97}
\expandafter\def\csname res@op-amem-mh-full\endcsname{27.02}
\expandafter\def\csname res@op-amem-mh-none\endcsname{9.65}
\expandafter\def\csname res@op-amem-sh-full\endcsname{44.65}
\expandafter\def\csname res@op-amem-sh-none\endcsname{13.28}
\expandafter\def\csname res@op-lychee-full\endcsname{89.22}
\expandafter\def\csname res@op-lychee-nofusion\endcsname{66.62}
\expandafter\def\csname res@op-lychee-vectoronly\endcsname{81.75}
\expandafter\def\csname res@op-lychee-summaries\endcsname{80.78}
\expandafter\def\csname res@op-evermem-own\endcsname{89.16}
\expandafter\def\csname res@op-evermem-fixed\endcsname{88.05}
\expandafter\def\csname res@op-mempp-full-locomo\endcsname{85.7}
\expandafter\def\csname res@op-mempp-full-lme\endcsname{87.9}
\expandafter\def\csname res@op-mempp-novector-locomo\endcsname{76.7}
\expandafter\def\csname res@op-mempp-novector-lme\endcsname{11.9}
\expandafter\def\csname res@op-mempp-nolexical-locomo\endcsname{85.2}
\expandafter\def\csname res@op-mempp-nolexical-lme\endcsname{88.7}
\expandafter\def\csname res@op-mempp-consolidation-locomo\endcsname{85.4}
\expandafter\def\csname res@op-mempp-consolidation-lme\endcsname{86.9}
\expandafter\def\csname res@op-mempp-facts-locomo\endcsname{83.1}
\expandafter\def\csname res@op-engram-full\endcsname{77.55}
\expandafter\def\csname res@op-engram-onestore\endcsname{46.56}
\expandafter\def\csname res@op-memmachine-memory\endcsname{90.5}
\expandafter\def\csname res@op-memmachine-agent\endcsname{90.2}
\expandafter\def\csname res@op-memmachine-full\endcsname{91.7}
\expandafter\def\csname res@op-rawrag\endcsname{89.07}
\expandafter\def\csname res@op-rawrag-full\endcsname{72.30}
\expandafter\def\csname res@op-rawrag-mem0\endcsname{66.88}
\expandafter\def\csname res@op-rawrag-mem0-addonly\endcsname{69.42}
\expandafter\def\csname res@op-rawrag-mem0-policy\endcsname{67.36}
\expandafter\def\csname res@op-yuan-raw\endcsname{81.1}
\expandafter\def\csname res@op-yuan-facts\endcsname{77.3}
\expandafter\def\csname res@op-yuan-episodes\endcsname{73.3}
\expandafter\def\csname res@op-yuan-raw-cosine\endcsname{77.9}
\expandafter\def\csname res@op-yuan-raw-bm25\endcsname{59.2}
\expandafter\def\csname res@op-wu-contriever\endcsname{40.33}
\expandafter\def\csname res@op-wu-amem\endcsname{40.81}
\expandafter\def\csname res@op-wu-hippo\endcsname{45.62}
\expandafter\def\csname res@op-wu-own\endcsname{48.84}
\expandafter\def\csname res@op-rk-flat\endcsname{.611}
\expandafter\def\csname res@op-rk-set\endcsname{.620}
\expandafter\def\csname res@op-rk-diff\endcsname{+.009}
\expandafter\def\csname res@op-rk-ci\endcsname{[$-$.058, .074]}
\expandafter\def\csname res@op-zep-full\endcsname{55.4}
\expandafter\def\csname res@op-zep-zep\endcsname{63.8}
\expandafter\def\csname res@op-zep-ssa-full\endcsname{81.8}
\expandafter\def\csname res@op-zep-ssa-zep\endcsname{75.0}
\expandafter\def\csname res@pj-amem-low\endcsname{48.4}
\expandafter\def\csname res@pj-amem-high\endcsname{65.7}
\expandafter\def\csname res@pj-rag-low\endcsname{49.7}
\expandafter\def\csname res@pj-rag-high\endcsname{78.3}
\expandafter\def\csname res@pj-own-papers\endcsname{9}
\expandafter\def\csname res@ir-six-sec-median\endcsname{46}
\expandafter\def\csname res@ir-priv-sec-median\endcsname{19}
\expandafter\def\csname res@ir-syn-sec-median\endcsname{7}
\expandafter\def\csname res@ve-ice\endcsname{44{,}979}
\expandafter\def\csname res@ve-ice2k\endcsname{13{,}490}
\expandafter\def\csname res@tr-classifier-p\endcsname{5}
\expandafter\def\csname res@tr-rule-p\endcsname{62}
\expandafter\def\csname res@tr-history-tokens\endcsname{378{,}847}
\expandafter\def\csname res@tr-reranked\endcsname{171}
\expandafter\def\csname res@tr-selected\endcsname{120}
\expandafter\def\csname res@tr-memory-budget\endcsname{32{,}531}
\expandafter\def\csname res@tr-memory-tokens\endcsname{31{,}906}
\expandafter\def\csname res@tr-recent-tokens\endcsname{3{,}659}
\expandafter\def\csname res@tr-prompt-tokens\endcsname{35{,}929}
\expandafter\def\csname res@tr-facts\endcsname{64}
\expandafter\def\csname res@tr-facts-rank\endcsname{1}
\expandafter\def\csname res@tr-keywords\endcsname{7}
\expandafter\def\csname res@tr-keywords-rank\endcsname{6}
\expandafter\def\csname res@tr-meaning\endcsname{102}
\expandafter\def\csname res@tr-archive\endcsname{5}
\providecommand{\RA}[1]{\ifcsname abs@#1\endcsname\csname abs@#1\endcsname\else\PackageError{numbers}{No unsigned key `#1'}{Only signed differences have one.}\fi}
\expandafter\def\csname abs@pt-syn-acc-long-diff\endcsname{5.7}
\expandafter\def\csname abs@pt-syn-acc-vector-diff\endcsname{3.2}
\expandafter\def\csname abs@pt-priv-acc-vector-diff\endcsname{8.4}
\expandafter\def\csname abs@iv-beam100k-vector-diff\endcsname{0.032}
\expandafter\def\csname abs@iv-beam500k-vector-diff\endcsname{0.020}
\expandafter\def\csname abs@crossjudge-effect\endcsname{0.5}
\expandafter\def\csname abs@runtorun-vector-acc\endcsname{1.5}
\expandafter\def\csname abs@runtorun-vector-scajudged\endcsname{8.5}
\expandafter\def\csname abs@runtorun-long-acc\endcsname{0.8}
\expandafter\def\csname abs@runtorun-long-scajudged\endcsname{4.7}
\expandafter\def\csname abs@runtorun-ice-acc\endcsname{0.0}
\expandafter\def\csname abs@accdiff-syn-long\endcsname{3.9}
\expandafter\def\csname abs@accpartdiff-syn-long\endcsname{3.7}
\expandafter\def\csname abs@loomin-syn-long\endcsname{3.0}
\expandafter\def\csname abs@loomax-syn-long\endcsname{4.4}
\expandafter\def\csname abs@accdiff-priv-vector\endcsname{11.1}
\expandafter\def\csname abs@accpartdiff-priv-vector\endcsname{11.7}
\expandafter\def\csname abs@loomin-priv-vector\endcsname{10.0}
\expandafter\def\csname abs@loomax-priv-vector\endcsname{13.0}
\expandafter\def\csname abs@cr-without-found-diff\endcsname{0.3}
\expandafter\def\csname abs@cr-without-first2k-diff\endcsname{0.0}
\expandafter\def\csname abs@s19-syn-q-diff\endcsname{0.7}
\expandafter\def\csname abs@s19-syn-m-diff\endcsname{1.3}
\expandafter\def\csname abs@s19-syn-chg\endcsname{2.0}
\expandafter\def\csname abs@s19-syn-nt-q-diff\endcsname{0.7}
\expandafter\def\csname abs@s19-syn-nt-m-diff\endcsname{0.4}
\expandafter\def\csname abs@s19-syn-nt-chg\endcsname{0.3}
\expandafter\def\csname abs@s19-priv-q-diff\endcsname{7.1}
\expandafter\def\csname abs@s19-priv-m-diff\endcsname{13.1}
\expandafter\def\csname abs@s19-priv-chg\endcsname{6.0}
\expandafter\def\csname abs@s19-priv-nt-q-diff\endcsname{7.6}
\expandafter\def\csname abs@s19-priv-nt-m-diff\endcsname{16.7}
\expandafter\def\csname abs@s19-priv-nt-chg\endcsname{9.1}
\expandafter\def\csname abs@s19-six-q-diff\endcsname{5.3}
\expandafter\def\csname abs@s19-six-nt-q-diff\endcsname{6.1}
\expandafter\def\csname abs@s19-real-q-diff\endcsname{5.7}
\expandafter\def\csname abs@s19-real-nt-q-diff\endcsname{6.5}
\expandafter\def\csname abs@s19j-syn-own-diff\endcsname{1.3}
\expandafter\def\csname abs@s19j-syn-run-diff\endcsname{1.3}
\expandafter\def\csname abs@s19j-priv-own-diff\endcsname{11.1}
\expandafter\def\csname abs@s19j-priv-run-diff\endcsname{13.2}
\expandafter\def\csname abs@s19j-priv-change-diff\endcsname{2.1}
\expandafter\def\csname abs@mj2-chosen-minusmuse\endcsname{0.3}
\expandafter\def\csname abs@mj2-chosen-tilt\endcsname{5.7}
\expandafter\def\csname abs@ud-six-all-vector-diff\endcsname{10.2}
\expandafter\def\csname abs@ud-six-all-long-diff\endcsname{16.0}
\expandafter\def\csname abs@ud-six-in-vector-diff\endcsname{12.5}
\expandafter\def\csname abs@ud-six-in-long-diff\endcsname{4.8}
\expandafter\def\csname abs@ud-six-out-vector-diff\endcsname{11.3}
\expandafter\def\csname abs@ud-six-out-long-diff\endcsname{43.0}
\expandafter\def\csname abs@ud-priv-all-vector-diff\endcsname{11.9}
\expandafter\def\csname abs@ud-priv-all-long-diff\endcsname{12.1}
\expandafter\def\csname abs@ud-priv-in-vector-diff\endcsname{13.4}
\expandafter\def\csname abs@ud-priv-in-long-diff\endcsname{1.6}
\expandafter\def\csname abs@ud-priv-out-vector-diff\endcsname{15.0}
\expandafter\def\csname abs@ud-priv-out-long-diff\endcsname{43.3}
\expandafter\def\csname abs@ud-syn-all-vector-diff\endcsname{1.8}
\expandafter\def\csname abs@ud-syn-all-long-diff\endcsname{4.1}
\expandafter\def\csname abs@ud-syn-in-vector-diff\endcsname{1.5}
\expandafter\def\csname abs@ud-syn-in-long-diff\endcsname{1.7}
\expandafter\def\csname abs@ud-syn-out-vector-diff\endcsname{6.7}
\expandafter\def\csname abs@ud-syn-out-long-diff\endcsname{69.3}
\expandafter\def\csname abs@ud-syn-changed-vector-diff\endcsname{4.2}
\expandafter\def\csname abs@ud-real-in-long-diff\endcsname{3.5}
\expandafter\def\csname abs@ud-all-all-vector-diff\endcsname{4.1}
\expandafter\def\csname abs@ud-all-all-long-diff\endcsname{9.1}
\expandafter\def\csname abs@ud-all-in-vector-diff\endcsname{3.4}
\expandafter\def\csname abs@ud-all-in-long-diff\endcsname{2.4}
\expandafter\def\csname abs@ud-all-out-vector-diff\endcsname{8.8}
\expandafter\def\csname abs@ud-all-out-long-diff\endcsname{48.0}
\expandafter\def\csname abs@uh-story-gap\endcsname{21.5}
\expandafter\def\csname abs@uh-novel-gap\endcsname{4.9}
\expandafter\def\csname abs@uh-video-gap\endcsname{9.4}
\expandafter\def\csname abs@uh-circuit-gap\endcsname{0.4}
\expandafter\def\csname abs@uh-student-gap\endcsname{14.5}
\expandafter\def\csname abs@uh-demand-gap\endcsname{12.7}
\expandafter\def\csname abs@loo-six-vector-min\endcsname{7.5}
\expandafter\def\csname abs@loo-six-vector-max\endcsname{12.6}
\expandafter\def\csname abs@uh-a-gap\endcsname{16.6}
\expandafter\def\csname abs@uh-sw-gap\endcsname{2.3}
\expandafter\def\csname abs@uh-lap-gap\endcsname{20.0}
\expandafter\def\csname abs@uh-ice2-gap\endcsname{11.6}
\expandafter\def\csname abs@uh-b-gap\endcsname{10.1}
\expandafter\def\csname abs@uh-s1-gap\endcsname{1.8}
\expandafter\def\csname abs@uh-s2-gap\endcsname{0.0}
\expandafter\def\csname abs@uh-s3-gap\endcsname{0.7}
\expandafter\def\csname abs@uh-s4-gap\endcsname{5.5}
\expandafter\def\csname abs@uh-s5-gap\endcsname{2.0}
\expandafter\def\csname abs@uh-s6-gap\endcsname{2.7}
\expandafter\def\csname abs@uh-s7-gap\endcsname{0.0}
\expandafter\def\csname abs@uh-s9-gap\endcsname{1.4}
\expandafter\def\csname abs@people-vector-diff\endcsname{10.4}
\expandafter\def\csname abs@da-syn-vector-diff\endcsname{2.7}
\expandafter\def\csname abs@da-syn-long-diff\endcsname{3.7}
\expandafter\def\csname abs@da-priv-vector-diff\endcsname{1.2}
\expandafter\def\csname abs@da-priv-long-diff\endcsname{0.3}
\expandafter\def\csname abs@lcp-diff\endcsname{5.8}
\expandafter\def\csname abs@lmep-diff\endcsname{6.0}
\expandafter\def\csname abs@sp-six-user-vector-gap\endcsname{1.8}
\expandafter\def\csname abs@sp-six-assistant-vector-gap\endcsname{17.2}
\expandafter\def\csname abs@sp-six-both-vector-gap\endcsname{8.8}
\expandafter\def\csname abs@sf-real-from-32-vector-gap\endcsname{9.7}
\expandafter\def\csname abs@sf-real-from-64-vector-gap\endcsname{12.8}
\expandafter\def\csname abs@sf-real-from-128-vector-gap\endcsname{11.4}
\expandafter\def\csname abs@sf-real-from-256-vector-gap\endcsname{10.3}
\expandafter\def\csname abs@sf-real-over-512-vector-gap\endcsname{10.8}
\expandafter\def\csname abs@sp-real-user-vector-gap\endcsname{1.4}
\expandafter\def\csname abs@sp-real-assistant-vector-gap\endcsname{18.5}
\expandafter\def\csname abs@sp-real-both-vector-gap\endcsname{9.4}
\expandafter\def\csname abs@ov-real-every-vector-gap\endcsname{7.1}
\expandafter\def\csname abs@sf-syn-under-32-vector-gap\endcsname{1.4}
\expandafter\def\csname abs@sf-syn-from-32-vector-gap\endcsname{1.9}
\expandafter\def\csname abs@sf-syn-from-64-vector-gap\endcsname{0.5}
\expandafter\def\csname abs@sf-syn-from-128-vector-gap\endcsname{1.2}
\expandafter\def\csname abs@sf-syn-from-256-vector-gap\endcsname{4.7}
\expandafter\def\csname abs@sp-syn-user-vector-gap\endcsname{2.1}
\expandafter\def\csname abs@sp-syn-assistant-vector-gap\endcsname{0.6}
\expandafter\def\csname abs@es-syn-vector-undated-q\endcsname{3.2}
\expandafter\def\csname abs@es-syn-vector-dated-q\endcsname{0.5}
\expandafter\def\csname abs@es-syn-long-dated-q\endcsname{0.4}
\expandafter\def\csname abs@es-priv-vector-dated-q\endcsname{9.2}
\expandafter\def\csname abs@su6-g1-vector-gap\endcsname{5.3}
\expandafter\def\csname abs@su6-g2-vector-gap\endcsname{7.1}
\expandafter\def\csname abs@sm-prompt-diff\endcsname{15.6}
\expandafter\def\csname abs@sm-readerj-diff\endcsname{8.6}
\expandafter\def\csname abs@sm-judge-diff\endcsname{3.0}
\expandafter\def\csname abs@sm-datelme-diff\endcsname{14.0}
\expandafter\def\csname abs@sm-dateloco-diff\endcsname{7.6}
\expandafter\def\csname abs@so-loco-amem-mem0-diff\endcsname{4.6}
\expandafter\def\csname abs@so-syn-amem-mem0-diff\endcsname{4.8}
\expandafter\def\csname abs@so-priv-amem-mem0-diff\endcsname{21.7}
\expandafter\def\csname abs@or-real-three-diff\endcsname{1.2}
\expandafter\def\csname abs@or-six-three-diff\endcsname{12.9}
\expandafter\def\csname abs@fp-priv-mem0-amem-diff\endcsname{52.5}
\expandafter\def\csname abs@mix-asasked\endcsname{13.2}
\expandafter\def\csname abs@mix-syntheticmix\endcsname{2.6}
\expandafter\def\csname abs@mix-between\endcsname{17.1}
\expandafter\def\csname abs@lmeb-2k-diff\endcsname{11.1}
\expandafter\def\csname abs@vl-real-25\endcsname{8.3}
\expandafter\def\csname abs@vl-real-100\endcsname{36.5}
\expandafter\def\csname abs@pa-loorerank-diff\endcsname{8.9}
\expandafter\def\csname abs@pa-loobm25-diff\endcsname{1.6}
\expandafter\def\csname abs@pa-loocodex-diff\endcsname{0.8}
\expandafter\def\csname abs@pa-loogate-diff\endcsname{0.4}
\expandafter\def\csname abs@pa-lootemporal-diff\endcsname{0.4}
\expandafter\def\csname abs@pa-loomaintenance-diff\endcsname{0.4}
\expandafter\def\csname abs@pa-addbacksummaries-diff\endcsname{0.4}
\expandafter\def\csname abs@pa-instrrelevance-diff\endcsname{0.4}
\expandafter\def\csname abs@pa-fulldefault-diff\endcsname{0.4}
\expandafter\def\csname abs@pa-warmvector-diff\endcsname{1.6}
\expandafter\def\csname abs@pa-add1bm25-diff\endcsname{0.8}
\expandafter\def\csname abs@pa-add2rerank-diff\endcsname{1.2}
\expandafter\def\csname abs@pa-add3codex-diff\endcsname{1.2}
\expandafter\def\csname abs@pa-add7gate-diff\endcsname{0.8}
\expandafter\def\csname abs@pa-add9temporal-diff\endcsname{0.4}
\expandafter\def\csname abs@pa-barevector-diff\endcsname{3.5}
\expandafter\def\csname abs@pa-longcontext-diff\endcsname{3.5}
\expandafter\def\csname abs@pa-recentonly-diff\endcsname{79.9}
\expandafter\def\csname abs@s2-syn-dated-diff\endcsname{1.2}
\expandafter\def\csname abs@s2-priv-dated-diff\endcsname{20.2}
\expandafter\def\csname abs@dv-b-add-facts-diff\endcsname{0.0}
\expandafter\def\csname abs@dv-b-add-conversationnotes-diff\endcsname{2.3}
\expandafter\def\csname abs@dv-b-add-procedures-diff\endcsname{1.7}
\expandafter\def\csname abs@dv-b-rm-keywordsearch-diff\endcsname{0.0}
\expandafter\def\csname abs@dv-b-rm-reranker-diff\endcsname{1.7}
\expandafter\def\csname abs@dv-b-rm-facts-diff\endcsname{1.7}
\expandafter\def\csname abs@dv-b-rm-turnsummaries-diff\endcsname{4.6}
\expandafter\def\csname abs@dv-b-rm-conversationnotes-diff\endcsname{1.2}
\expandafter\def\csname abs@dv-b-rm-procedures-diff\endcsname{0.6}
\expandafter\def\csname abs@dv-b-rm-maintenance-diff\endcsname{1.2}
\expandafter\def\csname abs@dv-b-addj-keywordsearchinrerankeroff-diff\endcsname{6.4}
\expandafter\def\csname abs@dv-b-addj-reranker-diff\endcsname{1.2}
\expandafter\def\csname abs@dv-b-addj-facts-diff\endcsname{2.3}
\expandafter\def\csname abs@dv-b-addj-turnsummaries-diff\endcsname{2.3}
\expandafter\def\csname abs@dv-b-addj-conversationnotes-diff\endcsname{5.8}
\expandafter\def\csname abs@dv-b-addj-procedures-diff\endcsname{6.4}
\expandafter\def\csname abs@dv-b-addj-maintenance-diff\endcsname{2.3}
\expandafter\def\csname abs@dv-b-rt-retestc256nosummaries-diff\endcsname{7.0}
\expandafter\def\csname abs@dv-b-r7-r7frozen-diff\endcsname{12.1}
\expandafter\def\csname abs@dv-c-add-conversationnotes-diff\endcsname{1.3}
\expandafter\def\csname abs@dv-c-add-procedures-diff\endcsname{0.0}
\expandafter\def\csname abs@dv-c-rm-keywordsearch-diff\endcsname{2.7}
\expandafter\def\csname abs@dv-c-rm-reranker-diff\endcsname{9.3}
\expandafter\def\csname abs@dv-c-rm-facts-diff\endcsname{2.7}
\expandafter\def\csname abs@dv-c-rm-turnsummaries-diff\endcsname{5.3}
\expandafter\def\csname abs@dv-c-rm-conversationnotes-diff\endcsname{0.0}
\expandafter\def\csname abs@dv-c-rm-procedures-diff\endcsname{0.0}
\expandafter\def\csname abs@dv-c-rm-maintenance-diff\endcsname{0.0}
\expandafter\def\csname abs@dv-c-addj-keywordsearchinrerankeroff-diff\endcsname{2.7}
\expandafter\def\csname abs@dv-c-addj-reranker-diff\endcsname{5.4}
\expandafter\def\csname abs@dv-c-addj-facts-diff\endcsname{1.3}
\expandafter\def\csname abs@dv-c-addj-turnsummaries-diff\endcsname{5.3}
\expandafter\def\csname abs@dv-c-addj-conversationnotes-diff\endcsname{1.3}
\expandafter\def\csname abs@dv-c-addj-procedures-diff\endcsname{0.0}
\expandafter\def\csname abs@dv-c-addj-maintenance-diff\endcsname{1.3}
\expandafter\def\csname abs@dv-c-rt-retestc256nosummaries-diff\endcsname{2.7}
\expandafter\def\csname abs@dv-c-r7-r7frozen-diff\endcsname{25.3}
\expandafter\def\csname abs@su-real-all-exchangecosineown-iceminusitwords-diff\endcsname{21.3}
\expandafter\def\csname abs@su-real-all-exchangererankedown-iceminusitwords-diff\endcsname{5.0}
\expandafter\def\csname abs@su-real-all-messagecosineown-iceminusitwords-diff\endcsname{25.1}
\expandafter\def\csname abs@su-real-all-messagererankedown-iceminusitwords-diff\endcsname{21.5}
\expandafter\def\csname abs@su-real-all-windowcosineown-iceminusitwords-diff\endcsname{22.0}
\expandafter\def\csname abs@su-real-all-exchangecosine2k-iceminusitwords-diff\endcsname{22.8}
\expandafter\def\csname abs@su-real-all-exchangereranked2k-iceminusitwords-diff\endcsname{10.3}
\expandafter\def\csname abs@su-real-all-messagecosine2k-iceminusitwords-diff\endcsname{20.7}
\expandafter\def\csname abs@su-real-all-messagereranked2k-iceminusitwords-diff\endcsname{8.1}
\expandafter\def\csname abs@su-real-all-windowcosine2k-iceminusitwords-diff\endcsname{16.4}
\expandafter\def\csname abs@prs-sixpeople-versions-add2rerank-foundminuswhole-diff\endcsname{2.9}
\expandafter\def\csname abs@prs-sixpeople-real2kplainminuswhole-neg\endcsname{26.9}
\expandafter\def\csname abs@prs-sixpeople-rerankeronmeaning-found-diff\endcsname{26.0}
\expandafter\def\csname abs@prs-abouttheuserswords-real2kplainminuswhole-neg\endcsname{16.7}
\expandafter\def\csname abs@prs-abouttheassistantswords-real2kplainminuswhole-neg\endcsname{32.3}
\expandafter\def\csname abs@plm-versions-add2rerank-foundminuswhole-diff\endcsname{5.8}
\expandafter\def\csname abs@plm-rerankeronmeaning-found-diff\endcsname{8.6}
\expandafter\def\csname abs@plm-real2kplainminuswhole-neg\endcsname{25.1}
\expandafter\def\csname abs@plc-tenconversations-versions-add2rerank-foundminuswhole-diff\endcsname{0.7}
\expandafter\def\csname abs@plc-tenconversations-rerankeronmeaning-found-diff\endcsname{0.0}
\expandafter\def\csname abs@plc-tenconversations-rerankeronmeaning-first2k-diff\endcsname{31.9}
\expandafter\def\csname abs@plc-tenconversations-real2kplainminuswhole-neg\endcsname{1.7}
\expandafter\def\csname abs@nw-ownbudget-vectorgap-diff\endcsname{12.8}
\expandafter\def\csname abs@nw-twok-diff\endcsname{25.7}
\expandafter\def\csname abs@dq-sixspeaker-theuser-diff\endcsname{3.6}
\expandafter\def\csname abs@dq-sixspeaker-theassistant-diff\endcsname{20.4}
\expandafter\def\csname abs@dq-replication-icevectormusemuse-diff\endcsname{10.3}
\expandafter\def\csname abs@dq-replication-icevectorperpersonmusemuse-circuit\endcsname{0.4}
\expandafter\def\csname abs@dq-replication-icevectorqwen4glm-diff\endcsname{12.5}
\expandafter\def\csname abs@dq-fourpoints-icevectorat25qwen4glm-diff\endcsname{6.6}
\expandafter\def\csname abs@dq-fourpoints-icevectorat100qwen4glm-diff\endcsname{12.7}
\expandafter\def\csname abs@dq-fourpoints-ice2kvector2kat25qwen4glm-diff\endcsname{17.3}
\expandafter\def\csname abs@dq-fourpoints-ice2kvector2kat100qwen4glm-diff\endcsname{15.0}
\expandafter\def\csname abs@dq-unitsquare-steps-thererankeronmessages-diff\endcsname{12.5}
\expandafter\def\csname abs@dq-unitsquare-steps-exchangesagainstmessagesnotreranked-diff\endcsname{6.9}
\expandafter\def\csname abs@dq-unitsquare-steps-exchangesagainstmessagesreranked-diff\endcsname{1.3}
\expandafter\def\csname abs@dq-unitsquare-steps-iceasshippedagainstmessagesreranked-diff\endcsname{6.0}
\expandafter\def\csname abs@dq-s9-all-diff\endcsname{0.0}
\expandafter\def\csname abs@dq-samebudgetpaired-iceat2kvectorsearchat2k-diff\endcsname{17.4}
\expandafter\def\csname abs@dq-samebudgetpaired-icefullbudgetvectorsearchfullbudget-diff\endcsname{12.7}
\expandafter\def\csname abs@dq-samebudgetpaired-iceat2kicefullbudget-diff\endcsname{10.8}
\expandafter\def\csname abs@dq-samebudgetpaired-vectorsearchat2kvectorsearchfullbudget-diff\endcsname{15.6}
\expandafter\def\csname abs@dq-samebudgetpaired-iceat2kamem-diff\endcsname{7.0}
\expandafter\def\csname abs@dq-samebudgetpaired-iceat2kmem0-diff\endcsname{18.7}
\expandafter\def\csname abs@dq-samebudgetpaired-iceat2kgraphiti-diff\endcsname{33.4}
\expandafter\def\csname abs@dq-samebudgetpaired-vectorsearchat2kmem0-diff\endcsname{1.1}
\expandafter\def\csname abs@dq-samebudgetpaired-icefullbudgetnomemoryrecentturnsonly-diff\endcsname{49.0}
\expandafter\def\csname abs@dq-samebudgetpaired-graphitinomemoryrecentturnsonly-diff\endcsname{4.5}
\expandafter\def\csname abs@mj-glm-minusmuse-diff\endcsname{2.1}
\expandafter\def\csname abs@c6-ice-net\endcsname{10.3}
\expandafter\def\csname abs@c6-vectorsearch-net\endcsname{1.5}
\expandafter\def\csname abs@c6-amem-net\endcsname{8.6}
\expandafter\def\csname abs@c6-mem0-net\endcsname{5.1}
\expandafter\def\csname abs@c6-graphiti-net\endcsname{22.4}
\expandafter\def\csname abs@c6-iceat2k-net\endcsname{5.1}
\expandafter\def\csname abs@c6-vectorsearchat2k-net\endcsname{7.7}
\expandafter\def\csname abs@c6p-iceminusmem0-net\endcsname{15.5}
\expandafter\def\csname abs@c6p-iceminusgraphiti-net\endcsname{33.5}
\expandafter\def\csname abs@op-rk-diff\endcsname{.009}

\begin{document}
\maketitle
\thispagestyle{empty}


\newcommand{\Six}[2]{\R{prs-sixpeople-versions-#1-#2}}
\newcommand{\Loc}[2]{\R{plc-tenconversations-versions-#1-#2}}
\newcommand{\Lme}[2]{\R{plm-versions-#1-#2}}
\newcommand{\SU}[2]{\R{su-real-all-#1-#2}}
\newcommand{\Dv}[2]{\R{dv-#1-add-#2-diff} {\scriptsize\R{dv-#1-add-#2-ci}}}
\newcommand{\Au}[3]{\R{sa-#1-#2-#3}}
\newcommand{\Pk}[1]{\R{dq-parts2k-#1-correct}}
\newcommand{\Pkc}[1]{\R{dq-parts2k-#1-correct-ci}}
\newcommand{\Ps}[1]{\R{dq-parts2ksteps-#1-diff}}
\newcommand{\Psc}[1]{\R{dq-parts2ksteps-#1-ci}}

\begin{abstract}
The same conversational memory, unchanged, wins on one benchmark and loses on another. With a 2,000-token memory, plain vector search
with dates is \RA{lmeb-2k-diff} points ahead of ICE, a memory we built, on LongMemEval, and ICE is
\RA{dq-samebudgetpaired-iceat2kvectorsearchat2k-diff} points ahead on six people's real chat histories; counting only the evidence each memory
puts in the prompt, with no answering model and no judge, the sign flips the same way. We ask what makes a memory system win, its
architecture or the benchmark, by taking one memory apart and one test apart: ICE has a switch for every part, and LSREP replays a
conversation through a memory and asks each question again as the history grows, against keys that change when a fact does. Across 19
histories, three public benchmarks, five memories and two answering-and-judging set-ups, in a pre-registered study with every revision
dated, we find that (i) the sign is set mostly by whose words a question asks about: on the user's words ICE and vector search cannot be
told apart, on the assistant's ICE leads by \RA{sp-real-assistant-vector-gap} accuracy points, because a search over single messages finds the
short question and not the long reply, and tests differ widely in how often they ask about replies; (ii) who wins depends on the test, and
the order of other memories moves too; (iii) on long real chats at a 2,000-token budget one part carries ICE's lead, a reranker, and nothing
ICE adds beyond two searches and a reranker was shown to change accuracy; and (iv) a wrong answer has three causes, not found, not kept,
or misread, which one score adds up. We release the harness, the synthetic suite and the means to rebuild the six public histories.
\end{abstract}

\section{Introduction}\label{sec:intro}
A person who works with an assistant for months builds a history that no context window holds. Reading as much of it as fits is one
answer, but models use long inputs unevenly~\citep{liu2024lost,hsieh2024ruler}, pay for every token, and cannot read what lies outside the
window. The other answer is a memory, and memories have grown: they page context in and out~\citep{packer2023memgpt}, let entries fade~\citep{zhong2024memorybank},
extract and update facts~\citep{chhikara2025mem0}, build temporal graphs~\citep{rasmussen2025zep} and link notes~\citep{xu2025amem}. They are
compared by one number from a benchmark: a long conversation is read, questions are asked at its end, and answers are checked against a
fixed key~\citep{maharana2024locomo,wu2025longmemeval,tavakoli2026beam}.

The case every memory is built for is a fact said once and asked about a thousand turns later (\cref{fig:poet}). Long context cannot see it,
and both a memory and plain vector search can. Which of them is better is what benchmarks are for, and here they disagree. \textbf{The same
memory, unchanged, wins on one test and loses on another}: with a 2,000-token (2K) memory, plain vector search with dates is
\RA{lmeb-2k-diff} points ahead of ICE on LongMemEval, and ICE is \RA{dq-samebudgetpaired-iceat2kvectorsearchat2k-diff} points ahead on six
people's real conversations. With no answering model and no judge, counting only the evidence a 2K memory holds, the sign flips the same
way: \R{plm-real2kplainminuswhole-neg} points of evidence found on LongMemEval, \R{prs-sixpeople-real2kplainminuswhole-neg} on the six people.

We call this \emph{Rashomon recall}. In Kurosawa's film \emph{Rashomon} (1950), witnesses give conflicting accounts of one event, each
truthful from where it stands; here each benchmark gives a faithful account of the same memory under its own conditions, and the accounts conflict. \emph{Recall} is
both what a memory does and how retrieval is scored. The question of the title follows: when a memory system wins, is it its architecture
or the benchmark? We answer it by taking one memory apart and one test apart.

This paper builds on the study that introduced LSREP~\citep{sonar2026lsrep}, a protocol that replays a conversation through a
memory and asks the same questions again as it grows, against keys that change when a fact does. That study ran four histories of one
person through ICE's second version and one baseline. It found no detectable difference on three, a decisive loss on LongMemEval, and,
through an audit of what actually ran, that several of ICE's mechanisms never fired. ICE's third version was rebuilt after that audit, with
a switch for every part. Here LSREP runs at full scale: 19 histories, six of them public logs of other
people~\citep{zhao2024wildchat}, five memories, long context and a no-memory floor, each question asked at four points of its history, beside LoCoMo,
LongMemEval and BEAM in their own scoring and under two separate answering-and-judging set-ups. We find:
\begin{itemize}[nosep]
\item \textbf{Whose words a question asks about sets the sign} (\cref{sec:why}). On the user's words ICE and vector search cannot be told
apart; on the assistant's, ICE leads by \RA{sp-real-assistant-vector-gap} accuracy points, because a search over single messages finds the
short question and not the long reply. Tests differ widely in how often they ask about replies, and weighting our real questions as the
synthetic suite does removes most of ICE's lead.
\item \textbf{Who wins depends on the test} (\cref{sec:who}). Plain vector search scores higher on LongMemEval, BEAM and LSREP's synthetic
histories; ICE scores higher on LoCoMo at a small budget and on the real histories. Mem0 and A-Mem swap places between LoCoMo and LSREP.
How far back the answer lies, the baseline's dates, the prompt and the answering model move scores by as much as the gaps papers report.
\item \textbf{On long real chats, one part carries the architecture} (\cref{sec:parts}). At 2K a reranker adds
\R{dq-unitsquare-steps-thererankeronmessages-diff} accuracy points to plain vector search and \Ps{meaningsearchrerankedmeaningsearchnotreranked} to ICE's search;
nothing ICE adds past two searches and a reranker was shown to pay. On S9, a synthetic history built to need every part, the reranker's
apparent worth was another part's lost job.
\item \textbf{A wrong answer has three causes} (\cref{sec:layers}): not found, found and not kept, or read and misread. Most of ICE's wrong
answers on real histories had all the needed text in the prompt.
\item \textbf{The checks of the instrument} (\cref{sec:trust}): what the home field can and cannot explain, judges against people, a second
set-up, a second answering model, and the faults we found in our own questions.
\end{itemize}
Real long histories are what this test adds: none of LoCoMo, BEAM or LongMemEval follows a real person's history as it grows. ICE and
LSREP were built by the same author (\cref{sec:lsrep} lists every role; \cref{sec:trust} tests what that could explain).

\section{Related work}\label{sec:related}
Memories keep adding parts, simple baselines keep matching them, and benchmarks disagree about which wins; we ask why.
\textbf{Memory systems} keep growing parts. Retrieval-augmented generation reads from a fixed corpus~\citep{lewis2020rag,guu2020realm,izacard2021fid,shi2024replug,gao2023ragsurvey},
and graph-based variants organise that corpus first~\citep{edge2024graphrag,gutierrez2024hipporag}. A conversational memory differs in
that its corpus is written as it is read and its facts change, which is what LSREP tests. Beyond the memories above, newer systems consolidate segments~\citep{li2026lycheememory}, organise
memory into scenes~\citep{hu2026evermemos}, keep raw text beside facts~\citep{yehia2026mempp,wang2026memmachine}, route between typed
stores~\citep{patel2025engram}, go back for evidence a first search missed~\citep{feng2026mempursuit} or rewrite their own
program~\citep{liu2026mempro}. Each is tested on the benchmarks below and shows its parts pay against weaker versions of itself
(\cref{sec:others}). ICE shares several ingredients, more than one search, fading, facts with validity times, and differs in returning the
raw exchange first and in having a switch for every part, so that it can be taken apart on any test.

\textbf{Simple baselines are strong, and nothing wins everywhere.} Plain retrieval over the raw conversation, set up with care, matches or
beats many memory systems~\citep{bao2026rawrag}; on LoCoMo the choice of search moved accuracy far more than the choice of what to
store~\citep{yuan2026diagnosing}; turn-level retrieval with a filter passes several memories~\citep{wu2026backtobasics}; and in a fixed
harness no single kind of store wins across tasks and models~\citep{huang2026harness}. Rankings themselves move: they invert with the length
of the history~\citep{spencer2026groundtruth}. We measure that movement on one memory across seven tests, show that it survives without any model,
and trace it to what the tests ask.

\textbf{How memory is tested.} Multi-session chat data~\citep{xu2022msc,jang2023chronicles} and LoCoMo's long generated
conversations~\citep{maharana2024locomo} made long-term memory measurable; LongMemEval hides evidence among unrelated chats and types its
questions by ability~\citep{wu2025longmemeval}; BEAM generates coherent conversations of up to 10M tokens~\citep{tavakoli2026beam};
MemoryAgentBench tests agents through incremental interactions~\citep{hu2025memoryagentbench}; each asks a question against one key. Change over time is tested by penalising obsolete memory~\citep{uddin2026memora}, by facts with validity intervals
asked as of a date~\citep{spencer2026groundtruth}, and by marked operations probed one by one, with the conclusion that the final answer does
not show where a system failed~\citep{hao2026memops}; another study adds unrelated sessions around fixed evidence~\citep{shao2026stored}.
Corrections in long human--LLM conversations have been studied directly from transcripts~\citep{wojewodzka2026hcis}, and
AlpsBench takes real users' conversations and notes that synthetic ones differ~\citep{xiao2026alpsbench}; ConvoMem has a category for what
the assistant said~\citep{pakhomov2025convomem}; we measure how much that category moves a verdict. None follows one real person's history as it grows, where the key itself moves and the
added text is that person's next month, which is what LSREP does.

\textbf{What a score depends on.} An audit of LoCoMo finds 6.4\% of its keys wrong and its judge accepting 62.81\% of deliberately wrong
answers~\citep{dial4812026locomoaudit}; changing only the answer prompt moves LoCoMo's J (the share of answers a judge model accepts) by up to 9.3 points and the judge by up to
7.2~\citep{jha2026locomoscore}; one system's LongMemEval score rises from 81.0 to 88.6 when only the answering model
changes~\citep{madhu2026hanumem}; and LoCoMo's paper and code already name its categories differently~\citep{zheng2025sumer}. EvalMem
attributes LoCoMo's failures to writing, searching and answering, and finds searching the largest~\citep{liu2026evalmem}; following evidence
through a pipeline, another study finds more of it lost at the final cut than in ranking~\citep{roshchupkin2026evidence}. Memory can also
bring up the user where it does not belong~\citep{hu2026opbench}. Judges agree well with people on many tasks~\citep{zheng2023judging,liu2023geval}
but can be biased~\citep{wang2024unfair}. We make these changes on one stored memory, add dates and whose words, and check our own judges
against people.

\section{The memories under test}\label{sec:memories}
A conversational memory does three things: it \emph{stores} pieces of a conversation (chunks, in retrieval terms), \emph{retrieves} some of them when a message
arrives, and \emph{places} the retrieved pieces in the prompt in some order. Every memory we test does these three things differently.
We take one of them apart: ICE (Infinite Context Engine), whose second version was evaluated where LSREP was introduced~\citep{sonar2026lsrep}, and whose third
version, frozen before the pre-registered run, is the one tested here. This section describes it in enough detail to rebuild it; \cref{app:ice}
gives the settings, the formulas and one question traced step by step (\cref{tab:trace}).

\begin{figure*}[t]\centering
\resizebox{\linewidth}{!}{
\begin{tikzpicture}[node distance=3.2mm and 3.4mm, font=\scriptsize]
\node[icebox] (msg) {message};
\node[icebox, right=of msg] (cls) {classifier\\27 outputs};
\node[icecore, right=of cls] (dec) {memory\\needed?};
\node[iceleg, right=9mm of dec, yshift=11.1mm] (l1) {facts};
\node[iceleg, below=1.2mm of l1] (l2) {keywords};
\node[iceleg, below=1.2mm of l2] (l3) {meaning $\times$ fading};
\node[iceleg, below=1.2mm of l3] (l4) {archive};
\node[icebox, anchor=west] (rrf) at ([xshift=9mm]dec.east -| l3.east) {rank\\fusion};
\node[icebox, right=of rrf] (rer) {reranker\\0.6B};
\node[icebox, right=of rer] (bud) {token\\budget};
\node[icebox, right=of bud] (pro) {prompt:\\notes, recent turns,\\memory, message};
\node[icebox, right=of pro] (ans) {answering\\model};
\draw[iceflow] (msg)--(cls); \draw[iceflow] (cls)--(dec);
\foreach \l in {l1,l2,l3,l4} {\draw[iceflow] (dec.east) -- (\l.west); \draw[iceflow] (\l.east) -- (rrf.west);}
\draw[iceflow] (rrf)--(rer); \draw[iceflow] (rer)--(bud); \draw[iceflow] (bud)--(pro); \draw[iceflow] (pro)--(ans);
\draw[iceflowd] (rer.north) to[out=110,in=70] node[above, font=\scriptsize] {if ``no'': searched anyway, kept only if the best piece scores at least even odds} (dec.north);
\node[icestore, below=11mm of l4, xshift=-38mm] (s1) {exchanges\\(word for word)};
\node[icestore, right=6mm of s1] (s2) {facts\\(sentence, quote,\\validity)};
\node[icestore, right=6mm of s2] (s3) {entities};
\node[icestore, right=6mm of s3] (s4) {standing\\notes};
\node[icestore, right=6mm of s4] (s5) {archive};
\begin{scope}[on background layer]
\node[draw=teal!50!black, dashed, rounded corners=3pt, inner sep=4pt, fit=(s1)(s5), ] (db) {};
\node[font=\scriptsize, teal!50!black, anchor=south east, inner sep=2pt] at (db.north east) {one PostgreSQL database on the user's machine};
\end{scope}
\draw[iceflowd] (db.north -| l3) -- (l4.south) node[midway, left, font=\scriptsize] {each search reads its own stores};
\node[icebox, below=12mm of s1, xshift=-2mm] (w1) {store turn};
\node[icebox, right=5mm of w1] (w2) {propose facts\\(background model)};
\node[icebox, right=5mm of w2] (w3) {quote and\\entailment check};
\node[icecore, right=5mm of w3] (w4) {reconcile: same /\\replaces / both};
\node[icebox, right=6mm of w4] (m) {upkeep: fading,\\clustering, reflection, agent};
\draw[iceflowd] (w1)--(w2); \draw[iceflowd] (w2)--(w3); \draw[iceflowd] (w3)--(w4);
\draw[iceflowd] (w1.north) -- (w1.north |- s1.south); \draw[iceflowd] (w4.north) -- ++(0,3.2mm) -| (s2.south);
\draw[iceflowd] (m.north) |- (db.east);
\draw[iceflowd] (ans.east) -- ++(3mm,0) |- ([yshift=-5mm]w2.south) -| (w1.south);
\node[font=\scriptsize\bfseries, gray!70!black, above=12mm of msg.north west, anchor=west] {Read path: before the answer};
\node[font=\scriptsize\bfseries, gray!70!black, anchor=west] at ([yshift=-3mm, xshift=10mm]w1.south west) {Write path: after the reply has streamed, in the background};
\end{tikzpicture}}
\caption{\textbf{ICE as tested.} Solid arrows: the path of one message. Dashed arrows: background or conditional work.}\label{fig:ice}
\end{figure*}
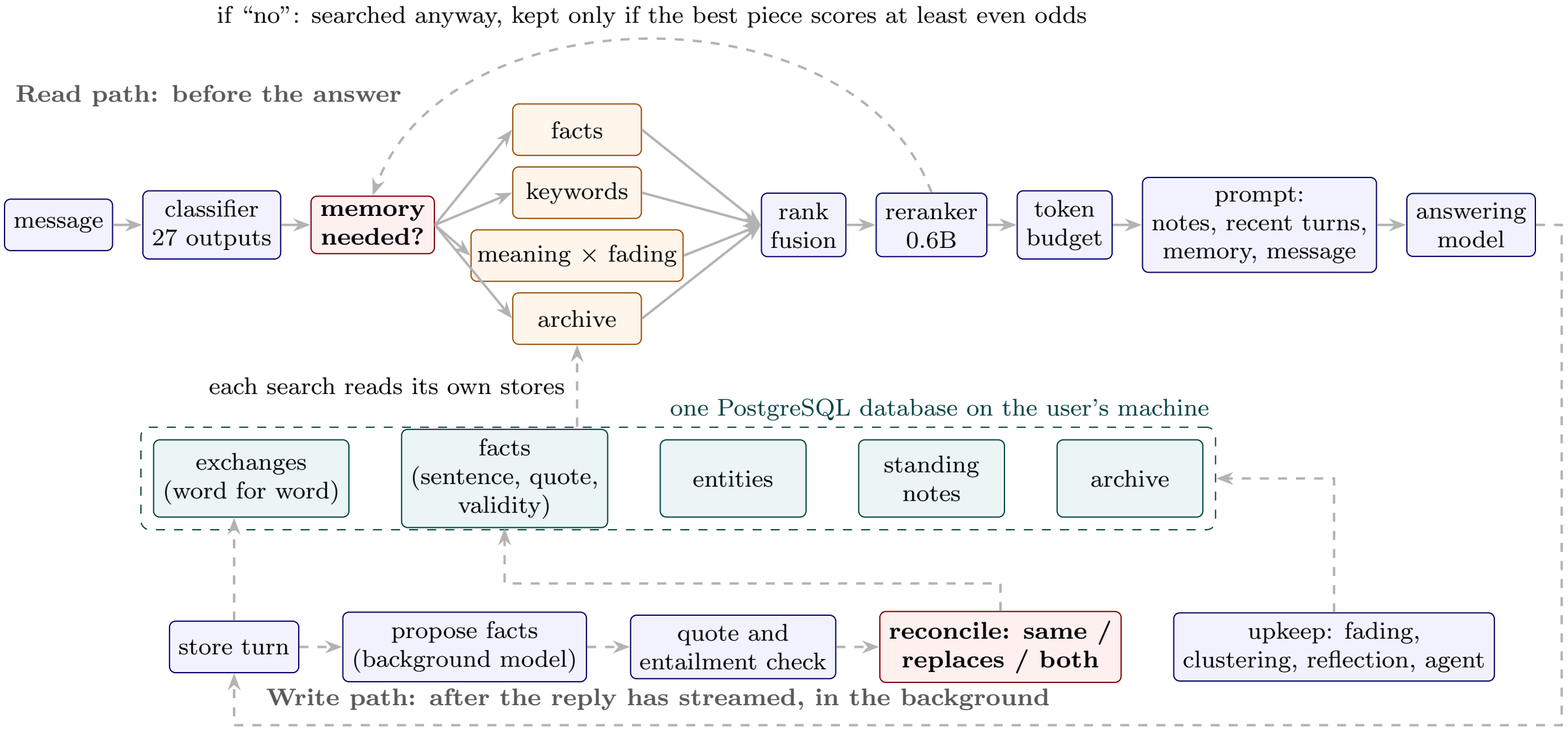

\paragraph{Where it sits.} ICE is middleware between an OpenAI-compatible chat client and a model server (\cref{fig:ice}). Each request
passes through it twice. Before the answering model is called, ICE decides whether memory is needed and builds the prompt. After the reply
has streamed, it writes the exchange into memory in the background. Three small local models do all memory work: an embedding model and a
cross-encoder reranker~\citep{nogueira2019passage}, Qwen3-Embedding and Qwen3-Reranker of 0.6B parameters each~\citep{zhang2025qwen3embedding}, and a background LLM (Gemma~4 E4B). Any model can answer. The design follows one
decision: \textbf{keep the conversation's own words, and spend the effort on choosing among them.}

\paragraph{How it works.} ICE stores each \emph{exchange}, a user message with the reply to it, verbatim, with its date, an embedding and a
salience that decays with age; long exchanges are also split into excerpts. The background LLM writes \emph{facts}: single sentences, each
grounded in a quote and checked by an NLI model, with a validity interval; a newer fact can close an older one, and no fact replaces the
exchange behind it. To read, a classifier head decides whether a message needs memory (in a long conversation nearly always); four
retrievers run in parallel (BM25 over exchanges, dense retrieval over exchanges and excerpts, facts, and an archive of faded exchanges);
reciprocal rank fusion picks 256 candidates; a cross-encoder reranker orders them; and pieces enter the prompt in that order, each with its
date, until the memory budget is full: three quarters of the answering model's window up to a ceiling that grows with the history
(\cref{app:ice}; ICE's prompts average \R{dq-samebudget-icefullbudget-tokens} tokens on the six people), or a fixed 2,000 tokens (\emph{2K}). Every part has a
switch (\cref{tab:partsmap}). The versions we compare are \emph{whole ICE} (every part on in the pre-registered run), \emph{meaning search}
(dense retrieval over exchanges), reranked or not, and the \emph{small version}: meaning and keyword search, fused and reranked
(every step: \cref{app:icemain}; settings: \cref{app:ice}).

\paragraph{The other memories.} All answer through the same answering model and prompt, with the recent turns in every prompt.
\emph{Plain vector search} stores every message, the user's and the assistant's apart, and returns those most similar to the question, with
ICE's embedding model and up to ICE's budget; it prints each message's date unless a table says otherwise. \emph{Long context} reads the
newest 256K tokens of the history. \emph{Mem0}~\citep{chhikara2025mem0}, \emph{A-Mem}~\citep{xu2025amem} and
\emph{Graphiti}~\citep{rasmussen2025zep}, the open-source engine behind Zep, write and search their own stores. Each runs in its documented
local set-up, so that it is tested as it ships: its own embedder (nomic-embed-text; all-MiniLM-L6-v2 for A-Mem; both smaller than ICE's)
and its top ten results. Only the writer is held constant: ICE's, Gemma~4 E4B, not the larger models of their papers, to compare
local-first memories at one model size; \cref{app:systems} discusses what that costs them. \emph{No memory} gives the recent turns alone: the floor to clear.

\section{LSREP: the test, and how it is graded}\label{sec:lsrep}
LSREP (Longitudinal State-Replay Evaluation Protocol) was introduced on the histories of one person~\citep{sonar2026lsrep}. Here it runs
at full scale, with five memories, long context and a no-memory floor, and three public benchmarks in their own scoring beside it.

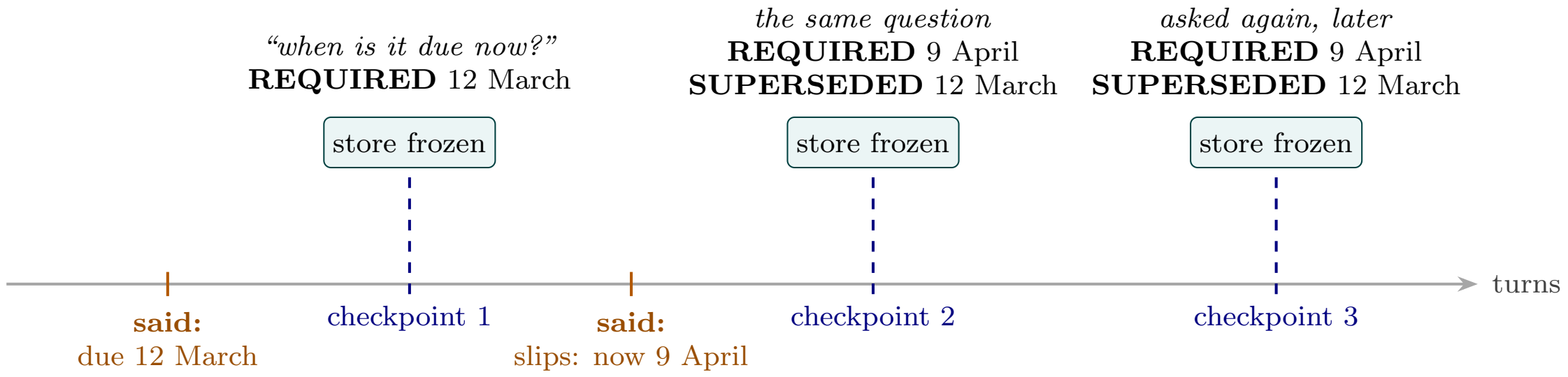
\begin{figure}[tbp]\centering
\resizebox{0.94\linewidth}{!}{
\begin{tikzpicture}[font=\scriptsize, x=1cm, y=1cm]
\draw[-{Stealth[length=2mm]}, thick, gray!70] (0,0) -- (14.6,0) node[right, gray!50!black] {turns};
\foreach \x/\t in {1.6/{due 12 March}, 6.2/{slips: now 9 April}} {\draw[thick, orange!70!black] (\x,-0.12)--(\x,0.12); \node[below, orange!60!black, align=center, font=\scriptsize] at (\x,-0.14) {\textbf{said:}\\\t};}
\foreach \x/\n in {4/1, 8.6/2, 12.6/3} {
  \draw[thick, blue!50!black, dashed] (\x,-0.1) -- (\x,1.15); \node[icestore, above, minimum height=5mm, minimum width=17mm, inner sep=1.5pt, font=\scriptsize] at (\x,1.15) {store frozen};
  \node[blue!50!black, font=\scriptsize] at (\x,-0.34) {checkpoint \n};}
\node[align=center, font=\scriptsize, above] at (4,1.75) {\textit{``when is it due now?''}\\\textbf{REQUIRED} 12 March};
\node[align=center, font=\scriptsize, above] at (8.6,1.75) {\textit{the same question}\\\textbf{REQUIRED} 9 April\\\textbf{SUPERSEDED} 12 March};
\node[align=center, font=\scriptsize, above] at (12.6,1.75) {\textit{asked again, later}\\\textbf{REQUIRED} 9 April\\\textbf{SUPERSEDED} 12 March};
\end{tikzpicture}}
\caption{\textbf{One question across a replay.} The replay stops at checkpoints, freezes the store and asks; the key is the one valid at that moment.}\label{fig:replay}
\end{figure}

\paragraph{The idea.} Most memory benchmarks ask about a fixed conversation against a fixed answer key. A memory in use faces something else:
facts change, and the right answer is the one that holds \emph{when the question is asked}. LSREP therefore replays a recorded history into
the memory turn by turn, with the memory's own writing and upkeep running as in use, and stops at \emph{checkpoints} to ask
(\cref{fig:replay}). At a checkpoint the store is frozen and every memory answers from that same state. A question never sees a later turn,
never writes to memory, and is graded against the key valid at its checkpoint.

\paragraph{The histories.} Eight are synthetic (S1--S7, S9), each written from a plan of a persona and every fact with the turns where
it is introduced or changed, so that the key is computed from the plan. Five are the author's own conversations with assistants; their text
is not published. Six are other people's: each the log of one WildChat user~\citep{zhao2024wildchat}, \R{ds-six-turns} turns in all, each
longer than 256K tokens. They were added after the pre-registered results were opened, because the author's histories, where ICE led,
are one person's and that person built ICE: the six test whether that lead was the author's home field, and they can be released in full.
The selection rule, the questions' counts and the comparisons to report were fixed before any memory read them. We call the six
people and the author's five the \emph{real} histories; each has a name, such as FICTION, CIRCUIT or WORLD (\cref{tab:histories}).

\paragraph{Questions and measures.} For a real history, two LLM families independently list every lasting fact, decision and change with
the turns that state it, and only what both list becomes a question; no model of the answering or judging family writes a key. A key
holds what is required at its checkpoint, the superseded values, and the turns that state them. Each question is asked at its own
checkpoints and again at \emph{four points}, the checkpoints nearest 25, 50, 75 and 100\% of the history: \R{n-six-all} asks on the six
people, \R{n-priv-all} on the author's histories and \R{n-syn-all} on the synthetic ones. The main score is \textbf{accuracy (ACC)}, the
share of answers judged fully correct; an old value given as current is wrong. Because keys cite turns we also count \emph{evidence
found}, the share of cited turns that reached the prompt, which needs no answering model and no judge; a turn is found when any
selected piece comes from it, which favours a search over single messages. Beside LSREP we run LoCoMo,
LongMemEval-S (100 questions) and BEAM in their own scoring.

\paragraph{Two set-ups, never mixed.} In the \emph{Muse set-up}, on every history, Muse Spark 1.2 answers and Muse Spark 1.3 judges, both
at temperature 0. In the \emph{Qwen set-up}, on
the six people, Qwen4 35B A3B answers and GLM~5.3 Flash judges through OpenRouter; that judge was chosen on human verdicts before it graded
anything (\cref{sec:trust}). The judge sees the question, the answer, the key and the cited turns, never the memory's name.

\paragraph{Statistics.} Every interval is a 95\% bootstrap over question families (all asks of one question, resampled whole); differences
are paired, tested with McNemar's exact test~\citep{mcnemar1947}, and called \emph{firm} when their interval excludes zero. Each table is
marked \LReg\ pre-registered, \LSpec\ pre-specified (decided before its own data were seen) or \LExp\ exploratory. The author built ICE and
LSREP, chose the six people and gave two thirds of the human verdicts. Every change to the plan after its freeze, dated, and every
planned run not finished are listed (\cref{tab:revisions,tab:notrun}); the full protocol is in \cref{app:lsrepmain,app:lsrep}.

\section{Who wins depends on the test}\label{sec:who}
\subsection{One memory, opposite verdicts}\label{sec:verdicts}
\begin{table}[tbp]\centering\footnotesize
\Fit{
\begin{tabular}{@{}lrrrrll@{}}
\toprule
Test & Questions & \OursCell ICE & Vector & Long context & ICE minus vector & No model: found at 2K \\
\midrule
LongMemEval-S$^{b}$ & 100 & \OursCell \R{lmeoff-ice-decided} & \Best{\R{lmev-dated}} & -- & \R{lmep-diff} \R{lmep-ci} & \R{plm-real2kplainminuswhole-neg} \R{plm-real2kplainminuswhole-negci} \\
LoCoMo (J), 2K memory$^{b}$ & 1{,}540 & \OursCell \Best{\R{lj-4omini-ice2k}} & \R{lcv-dated-j} & -- & \R{lcp-diff} \R{lcp-ci} & \R{plc-tenconversations-real2kplainminuswhole-neg} \R{plc-tenconversations-real2kplainminuswhole-negci} \\
BEAM, 100K tokens$^{c}$ & 400 & \OursCell \R{beam100k-ice} & \Best{\R{beam100k-vector}} & \R{beam100k-long} & \R{iv-beam100k-vector-diff} \R{iv-beam100k-vector-ci} & -- \\
BEAM, 500K tokens$^{c}$ & 100 & \OursCell \R{beam500k-ice} & \Best{\R{beam500k-vector}} & \R{beam500k-long} & \R{iv-beam500k-vector-diff} \R{iv-beam500k-vector-ci} & -- \\
LSREP, synthetic & \R{n-syn-all} & \OursCell \R{u-syn-ice} & \Best{\R{u-syn-vector}} & \R{u-syn-long} & \R{ud-syn-all-vector-diff} \R{ud-syn-all-vector-ci} & -- \\
\midrule
LSREP, author's & \R{n-priv-all} & \OursCell \Best{\R{u-priv-ice}} & \R{u-priv-vector} & \R{u-priv-long} & \R{ud-priv-all-vector-diff} \R{ud-priv-all-vector-ci} & -- \\
LSREP, six people & \R{n-six-all} & \OursCell \Best{\R{u-six-ice}} & \R{u-six-vector} & \R{u-six-long} & \R{ud-six-all-vector-diff} \R{ud-six-all-vector-ci} & \R{prs-sixpeople-real2kplainminuswhole-neg} \R{prs-sixpeople-real2kplainminuswhole-negci} \\
\bottomrule
\end{tabular}}
\caption{\textbf{ICE, plain vector search and long context on every test.} \LSpec. LSREP rows: every question at every point it was asked, a set fixed after the pre-registered run
(\cref{app:lsrep}); vector search with dates except on BEAM. $^b$~GPT-4o-mini answers; LongMemEval's official judge, Mem0's J for LoCoMo. $^c$~BEAM's own 0--1 score.}\label{tab:who}
\end{table}
\Cref{tab:who} sets ICE beside plain vector search, and long context where it was run, on all seven tests. \textbf{The verdict changes sign
with the test.} On LongMemEval-S plain vector search with dates scores \R{lmev-dated}\% and ICE \R{lmeoff-ice-decided}\% on 100 of its 500 questions
(not firm), and at a 2K budget the gap is firm in vector search's favour (\RA{lmeb-2k-diff} points; exact sign test, $p=\R{lmep2k-p}$). On BEAM at 100K tokens vector search is ahead
by \RA{iv-beam100k-vector-diff} (\R{iv-beam100k-vector-ci}), and on LSREP's synthetic histories it scores \R{u-syn-vector}\% against
\R{u-syn-ice}\%. On LoCoMo at a 2K budget ICE is ahead by \R{lcp-diff} J (\R{lcp-ci}). On the author's histories ICE scores
\R{u-priv-ice}\% against \R{u-priv-vector}\%, and on the six people \R{u-six-ice}\% against \R{u-six-vector}\%
(\R{ud-six-all-vector-diff} points, \R{ud-six-all-vector-ci}). Long context, capped at 256K tokens, is below both on the real histories taken together (\cref{tab:byhistory}).

\textbf{The flip needs no answering model and no judge.} An answered score depends on the answering model and the judge as well as on the memory. Evidence found
depends on neither: it counts the cited turns that reached the prompt. With a 2K memory budget, ICE minus plain vector search in evidence
found is \R{plm-real2kplainminuswhole-neg} points on LongMemEval (\R{plm-real2kplainminuswhole-negci}),
\R{plc-tenconversations-real2kplainminuswhole-neg} on LoCoMo (\R{plc-tenconversations-real2kplainminuswhole-negci}) and
\R{prs-sixpeople-real2kplainminuswhole-neg} on the six people (\R{prs-sixpeople-real2kplainminuswhole-negci}; paired, on their
questions at the last point, while \cref{tab:found} counts every point). The test sets the sign
before any model reads the prompt (last column of \cref{tab:who}). \Cref{sec:why} shows what in a test decides it.

\textbf{The order of the other memories moves too.} Under one answering model, judge and prompt, Mem0 is above A-Mem on LoCoMo (A-Mem
minus Mem0: \R{so-loco-amem-mem0-diff} J, \R{so-loco-amem-mem0-ci}) and below it on LSREP's synthetic histories (\R{so-syn-amem-mem0-diff},
\R{so-syn-amem-mem0-ci}); with undated baselines ICE is first and Graphiti last on both, and with dates plain vector search is ahead of ICE on
the synthetic histories (\cref{tab:two,tab:dates}).

\subsection{Six people, five memories}\label{sec:six}
\begin{table}[tbp]\centering\footnotesize\AiryRows
\Fit{\begin{tabular}{@{}lrlrl@{}}\toprule
Memory & Prompt tokens & \% correct (95\% CI) & \% correct or partial & Paired with ICE at 2K\\\midrule
\OursRow ICE, own budget & \R{dq-samebudget-icefullbudget-tokens} & \R{dq-samebudget-icefullbudget-correct} \R{dq-samebudget-icefullbudget-correct-ci} & \R{dq-samebudget-icefullbudget-credited} & \\
Plain vector search, own budget & \R{dq-samebudget-vectorsearchfullbudget-tokens} & \R{dq-samebudget-vectorsearchfullbudget-correct} \R{dq-samebudget-vectorsearchfullbudget-correct-ci} & \R{dq-samebudget-vectorsearchfullbudget-credited} & \\
A-Mem & \R{dq-samebudget-amem-tokens} & \R{dq-samebudget-amem-correct} \R{dq-samebudget-amem-correct-ci} & \R{dq-samebudget-amem-credited} & \R{dq-samebudgetpaired-iceat2kamem-diff} \R{dq-samebudgetpaired-iceat2kamem-ci}\\
Mem0 & \R{dq-samebudget-mem0-tokens} & \R{dq-samebudget-mem0-correct} \R{dq-samebudget-mem0-correct-ci} & \R{dq-samebudget-mem0-credited} & \R{dq-samebudgetpaired-iceat2kmem0-diff} \R{dq-samebudgetpaired-iceat2kmem0-ci}\\
Graphiti & \R{dq-samebudget-graphiti-tokens} & \R{dq-samebudget-graphiti-correct} \R{dq-samebudget-graphiti-correct-ci} & \R{dq-samebudget-graphiti-credited} & \R{dq-samebudgetpaired-iceat2kgraphiti-diff} \R{dq-samebudgetpaired-iceat2kgraphiti-ci}\\\midrule
\OursRow ICE at 2K & \R{dq-samebudget-iceat2k-tokens} & \R{dq-samebudget-iceat2k-correct} \R{dq-samebudget-iceat2k-correct-ci} & \R{dq-samebudget-iceat2k-credited} & \\
Plain vector search at 2K & \R{dq-samebudget-vectorsearchat2k-tokens} & \R{dq-samebudget-vectorsearchat2k-correct} \R{dq-samebudget-vectorsearchat2k-correct-ci} & \R{dq-samebudget-vectorsearchat2k-credited} & \R{dq-samebudgetpaired-iceat2kvectorsearchat2k-diff} \R{dq-samebudgetpaired-iceat2kvectorsearchat2k-ci}\\
No memory (recent turns only) & \R{dq-samebudget-nomemoryrecentturnsonly-tokens} & \R{dq-samebudget-nomemoryrecentturnsonly-correct} \R{dq-samebudget-nomemoryrecentturnsonly-correct-ci} & \R{dq-samebudget-nomemoryrecentturnsonly-credited} & \\\bottomrule
\end{tabular}}
\caption{\textbf{The six people: every memory at its own size, ICE and vector search also at 2K, and no memory} (Qwen set-up:
Qwen4 35B A3B answering, GLM~5.3 Flash judging) \LSpec. Last column: ICE at 2K minus the row, in points, on the same asks. Mem0, A-Mem
and Graphiti search with their own, smaller embedders and return their top ten results (\cref{sec:memories}).}\label{tab:six}
\end{table}
The six people are the fullest test bed we can release: every memory, every question, all four points. \Cref{tab:six} gives every memory on
their \R{n-six-all} questions in the Qwen set-up. ICE answers \R{dq-samebudget-icefullbudget-correct}\%, plain vector search
\R{dq-samebudget-vectorsearchfullbudget-correct}\%, A-Mem \R{dq-samebudget-amem-correct}\%, Mem0 \R{dq-samebudget-mem0-correct}\% and Graphiti
\R{dq-samebudget-graphiti-correct}\%. In this set-up ICE is ahead of every other memory for every one of the six people; its smallest lead is over vector
search on CIRCUIT (\R{dq-replication-icevectorperpersonqwen4glm-circuit} points), which in the Muse set-up is a tie
(\R{dq-replication-icevectorperpersonmusemuse-circuit}). Every memory person by person, and at
every point: \cref{tab:sixperson,tab:sixpoints}.

\textbf{ICE's lead over vector search does not depend on who answers and judges.} The \R{dq-replication-icevectormusemuse-n} of the
\R{n-six-all} questions with a grade for both memories in both set-ups were answered and judged in the Muse set-up too. ICE minus vector search is \R{dq-replication-icevectormusemuse-diff} points
(\R{dq-replication-icevectormusemuse-ci}) under Muse and \R{dq-replication-icevectorqwen4glm-diff} (\R{dq-replication-icevectorqwen4glm-ci})
under Qwen4 and GLM.

\textbf{At the same budget ICE's lead grows} (\cref{sec:budget}). Cut to 2K, ICE answers \R{dq-samebudget-iceat2k-correct}\% and vector
search \R{dq-samebudget-vectorsearchat2k-correct}\% (\R{dq-samebudgetpaired-iceat2kvectorsearchat2k-diff},
\R{dq-samebudgetpaired-iceat2kvectorsearchat2k-ci}), positive for every person; ICE at 2K answers about as many questions as vector search
at its full budget with about a seventh of the prompt (\R{dq-samebudget-iceat2k-tokens} tokens against
\R{dq-samebudget-vectorsearchfullbudget-tokens}). On the Muse set-up's histories the same cut leaves ICE ahead on the author's
(\R{s2-priv-dated-diff}, \R{s2-priv-dated-ci}), level on the synthetic ones, and behind on LongMemEval. Every memory clears the no-memory
floor of \R{dq-samebudget-nomemoryrecentturnsonly-correct}\%, Graphiti barely (\R{dq-samebudgetpaired-graphitinomemoryrecentturnsonly-diff}).
\textbf{Over the length of a history} (\cref{sec:points}), long context falls steeply once the history outgrows its window and the searching
memories fall less; on the six people ICE is ahead of vector search at every point, firmly from 50\% on.

\section{Why the verdict moves}\label{sec:why}
The same memory wins one test and loses another. This section asks what in a test decides the sign. Unless a table says otherwise, the numbers here are the Muse set-up's, on LSREP's histories.

\subsection{Whose words}\label{sec:speaker}
\begin{table}[tbp]\centering\footnotesize
\Fit{
\begin{tabular}{@{}lrrrrlrr@{}}
\toprule
 & & \multicolumn{3}{c}{ACC (\%)} & & \multicolumn{2}{c}{Evidence found (\%)} \\
\cmidrule(lr){3-5}\cmidrule(l){7-8}
The evidence is in & Questions & ICE & Vector & Long & ICE minus vector (points) & ICE & Vector \\
\midrule
\multicolumn{8}{@{}l}{\emph{Real conversations (11)}} \\
\quad the user's own message & \R{sp-real-user-n} & \OursCell \Best{\R{sp-real-user-ice}} & \R{sp-real-user-vector} & \R{sp-real-user-long} & \R{sp-real-user-vector-gap} \R{sp-real-user-vector-gapci} & \Best{\R{sp-real-user-found-ice}} & \R{sp-real-user-found-vector} \\
\quad the assistant's reply & \R{sp-real-assistant-n} & \OursCell \Best{\R{sp-real-assistant-ice}} & \R{sp-real-assistant-vector} & \R{sp-real-assistant-long} & \R{sp-real-assistant-vector-gap} \R{sp-real-assistant-vector-gapci} & \Best{\R{sp-real-assistant-found-ice}} & \R{sp-real-assistant-found-vector} \\
\quad both & \R{sp-real-both-n} & \OursCell \Best{\R{sp-real-both-ice}} & \R{sp-real-both-vector} & \R{sp-real-both-long} & \R{sp-real-both-vector-gap} \R{sp-real-both-vector-gapci} & \Best{\R{sp-real-both-found-ice}} & \R{sp-real-both-found-vector} \\
\multicolumn{8}{@{}l}{\emph{Of these, the six people}} \\
\quad the user's own message & \R{sp-six-user-n} & \OursCell \Best{\R{sp-six-user-ice}} & \R{sp-six-user-vector} & \R{sp-six-user-long} & \R{sp-six-user-vector-gap} \R{sp-six-user-vector-gapci} & \Best{\R{sp-six-user-found-ice}} & \R{sp-six-user-found-vector} \\
\bottomrule
\end{tabular}}
\caption{\textbf{By who said what the question asks about} (Muse set-up) \LExp. Never-said questions have no evidence and are left out.}\label{tab:speaker}
\end{table}
A question can be about either side of a chat: ``What budget did I give you?'' asks for the user's words; ``what did you say
about balancing the special weapons general?'' asks for the assistant's (\cref{fig:balancing}). \Cref{tab:speaker} splits the questions this way. \textbf{When the answer is in the
user's words, ICE and vector search cannot be told apart} on real histories: \R{sp-real-user-ice}\% against \R{sp-real-user-vector}\%
(gap \R{sp-real-user-vector-gapci}). \textbf{When it is in the assistant's reply, vector search drops to \R{sp-real-assistant-vector}\% and
ICE to \R{sp-real-assistant-ice}\%,} a gap of \RA{sp-real-assistant-vector-gap} points (\R{sp-real-assistant-vector-gapci}), larger than the
first by \RA{mix-between} (\R{mix-between-ci}). The six people split the same way in the Qwen set-up: ICE minus vector search is
\R{dq-sixspeaker-theuser-diff} points on the user's words (\R{dq-sixspeaker-theuser-ci}, \R{dq-sixspeaker-theuser-n} questions) and
\R{dq-sixspeaker-theassistant-diff} on the assistant's (\R{dq-sixspeaker-theassistant-ci}).

\textbf{Vector search brings back the wrong half of the right exchange.} A user's message has \R{wl-real-user} words in the median, the
reply \R{wl-real-assistant}; a short question resembles the message, and \R{pc-vector-user-real}\% of what vector search returns is the
user's own. On questions about the assistant's words the very words a key quotes are in ICE's prompt \R{wf-real-assistant-ice}\% of the time
and in vector search's \R{wf-real-assistant-vector}\%. \textbf{So a test's verdict depends on how many such questions it holds:}
\R{sp-real-assistant-share}\% of our real questions with evidence rest on a reply, \R{sp-syn-assistant-share}\% of our synthetic ones and
\R{who-lme-assistant}\% of LongMemEval's marked ones, and LoCoMo has no assistant. Weighted as the synthetic suite weights them, ICE's lead
on real questions falls from \RA{mix-asasked} to \RA{mix-syntheticmix} points (\cref{sec:whose}). The evidence count, with no model, splits
the same way: ICE minus vector search is \R{prs-abouttheuserswords-real2kplainminuswhole-neg} points of evidence found at 2K on the user's
words and \R{prs-abouttheassistantswords-real2kplainminuswhole-neg} on the assistant's (\cref{app:speaker}).

\subsection{Whose conversation, and how far back}
On the synthetic histories vector search is ahead (\R{ud-syn-all-vector-diff}, \R{ud-syn-all-vector-ci}; not firmly when each history
counts once, \R{un-syn-ci}), and most of that is the mix of questions above. People differ too: with the six people as the unit ICE's
lead is \RA{people-vector-diff} points (\R{people-vector-ci}), leaving out any one person keeps it between \RA{loo-six-vector-min} and
\RA{loo-six-vector-max}, and three of the six per-person intervals include zero. \textbf{Where long context's prompt holds the evidence, reading everything
is best}: inside its 256K window on real histories it answers \R{u-real-in-long}\% against ICE's \R{u-real-in-ice}\%
(\R{ud-real-in-long-diff}, \R{ud-real-in-long-ci}); beyond it, \R{u-real-out-long}\% against \R{u-real-out-ice}\%. On the synthetic
histories plain vector search is ahead of ICE beyond the window (\R{ud-syn-out-vector-diff}, \R{ud-syn-out-vector-ci}). Long context leads vector search by \RA{vl-real-25} points a quarter of the way through the real
histories and trails it by \RA{vl-real-100} at the end (\cref{sec:far}).

\subsection{Found, kept, read: where an answer is lost}\label{sec:layers}
\begin{table}[tbp]\centering\footnotesize
\Fit{
\begin{tabular}{@{}lrlrrr@{}}
\toprule
System & Found (\%) & Right once all found (\%) & Questions & Right overall (\%) & Update there when old value given \\
\midrule
\multicolumn{6}{@{}l}{\emph{The author's histories, \R{fk-priv-n} questions}} \\
\OursRow \quad ICE & \Best{\R{fk-priv-ice-found}} & \R{fk-priv-ice-rightall} \R{fk-priv-ice-rightall-ci} & \R{fk-priv-ice-rightall-n} & \Best{\R{fk-priv-ice-right}} & \R{fk-priv-ice-oldthere} of \R{fk-priv-ice-old} \\
\quad Plain vector & \R{fk-priv-vector-found} & \R{fk-priv-vector-rightall} \R{fk-priv-vector-rightall-ci} & \R{fk-priv-vector-rightall-n} & \R{fk-priv-vector-right} & \R{fk-priv-vector-oldthere} of \R{fk-priv-vector-old} \\
\quad Long context & \R{fk-priv-long-found} & \R{fk-priv-long-rightall} \R{fk-priv-long-rightall-ci} & \R{fk-priv-long-rightall-n} & \R{fk-priv-long-right} & \R{fk-priv-long-oldthere} of \R{fk-priv-long-old} \\
\quad A-Mem & \R{fk-priv-amem-found} & \Best{\R{fk-priv-amem-rightall}} \R{fk-priv-amem-rightall-ci} & \R{fk-priv-amem-rightall-n} & \R{fk-priv-amem-right} & \R{fk-priv-amem-oldthere} of \R{fk-priv-amem-old} \\
\quad Mem0 & \R{fk-priv-mem0-found} & \R{fk-priv-mem0-rightall} \R{fk-priv-mem0-rightall-ci} & \R{fk-priv-mem0-rightall-n} & \R{fk-priv-mem0-right} & \R{fk-priv-mem0-oldthere} of \R{fk-priv-mem0-old} \\
\quad Graphiti & \R{fk-priv-graphiti-found} & \R{fk-priv-graphiti-rightall} \R{fk-priv-graphiti-rightall-ci} & \R{fk-priv-graphiti-rightall-n} & \R{fk-priv-graphiti-right} & \R{fk-priv-graphiti-oldthere} of \R{fk-priv-graphiti-old} \\
\bottomrule
\end{tabular}}
\caption{\textbf{Found, kept, read} on the questions every system was graded on (Muse set-up) \LExp. \emph{Right once all found}: ACC
where every needed turn reached the prompt, on the number of such questions in \emph{Questions}. \emph{Update there}: answers giving a replaced value that had the new value's turn.}\label{tab:kept}
\end{table}
A wrong answer can mean that the memory did not find the text, that it found it and did not keep what was asked, or that the text was in
the prompt and the model did not use it. The faults differ and so do the repairs; an accuracy score adds them up. Because LSREP's keys cite
turns and every prompt is saved, they can be told apart.

\textbf{Finding is not keeping} (\cref{tab:kept}). On the author's histories, when everything needed was found, A-Mem is right on
\R{fk-priv-amem-rightall}\% of questions, ICE on \R{fk-priv-ice-rightall}\%, Mem0 on \R{fk-priv-mem0-rightall}\% and Graphiti on
\R{fk-priv-graphiti-rightall}\%; on the \R{fp-priv-mem0-amem-n} questions where Mem0 and A-Mem both found everything, Mem0 is
\RA{fp-priv-mem0-amem-diff} points behind (\R{fp-priv-mem0-amem-ci}). A-Mem keeps each message's text; Mem0 and Graphiti keep short
statements, and a question about what a reply contained needs the words. On the synthetic histories, whose questions ask for short facts,
the statements do much better (\R{fk-syn-mem0-rightall} and \R{fk-syn-graphiti-rightall}\%). Hence the reversal of \cref{tab:two}: Mem0's
statements suit LoCoMo's three-word keys.

\textbf{The memories that use a model when writing lose most at the search, and Mem0 and Graphiti lose the words} (\cref{tab:audit}). Their short statements
point to the right turn but hold the key's quoted words for \Au{sixpeople}{mem0}{kept} and \Au{sixpeople}{graphiti}{kept}\% of the six people's questions.
\textbf{Found and not used:} all the needed text was in the prompt for \R{ww-real-ice-all}\% of ICE's wrong answers on real histories and
\R{ww-real-vector-all}\% of vector search's, so ICE's next point of accuracy is in reading, not retrieval. \textbf{Facts that change are a palimpsest}: of \R{ly-real-three-old} answers giving a replaced
value from the memories that keep raw text, \R{ly-real-three-both-old} had both values' turns in the prompt, dated; ICE's facts, which carry validity intervals for this case, did not help: ICE gives old values
more often than vector search (\R{ov-real-every-vector-gap}, \R{ov-real-every-vector-gapci}) and on changed facts is behind it on the
author's histories (\R{ut-priv-update-ice} against \R{ut-priv-update-vector}\%) and the synthetic ones. The memories that keep extracted statements fail the other way, without the new value in the prompt (\cref{app:layers}).

\textbf{Asked again, answers are lost.} From one point to the next, \R{mv-all-ice-rate}\% of ICE's right answers turn wrong, against
\R{mv-all-vector-rate}\% for vector search and \R{mv-all-long-rate}\% for long context, mostly while the key had not changed
(\cref{sec:points}): a failure no single-ask test can see. Dates, the answer prompt and the answering model each move a score as much as
the gaps papers report, and on LongMemEval, under the Muse set-up, the whole history in the prompt answers \R{lme-fullctx}\% against ICE's \R{lme-ice}\%
(\cref{sec:notasked,sec:moves}).

\section{Which parts earn their place}\label{sec:parts}
ICE wins on long real chats and loses on two of the three public benchmarks, and \cref{sec:why} showed what in a test decides that. This section
asks which of ICE's parts produce its lead on long real chats: if one part does it all, the rest is cost.

\label{sec:buildup}\begin{table}[tbp]\centering\footnotesize\AiryRows
\Fit{\begin{tabular}{@{}lrlrl@{}}\toprule
Version, each at a 2K budget & \% correct & 95\% CI & Step & Change (95\% CI)\\\midrule
Plain vector search (messages), not reranked & \R{dq-unitsquare-cells-messagesnotreranked-correct} & \R{dq-unitsquare-cells-messagesnotreranked-correct-ci} & & \\
Plain vector search, reranked & \R{dq-unitsquare-cells-messagesreranked-correct} & \R{dq-unitsquare-cells-messagesreranked-correct-ci} & + reranker & \R{dq-unitsquare-steps-thererankeronmessages-diff} \R{dq-unitsquare-steps-thererankeronmessages-ci}\\\addlinespace
Meaning search, not reranked & \Pk{meaningsearchnotreranked} & \Pkc{meaningsearchnotreranked} & & \\
Meaning search, reranked & \Pk{meaningsearchreranked} & \Pkc{meaningsearchreranked} & + reranker & \Ps{meaningsearchrerankedmeaningsearchnotreranked} \Psc{meaningsearchrerankedmeaningsearchnotreranked}\\
Meaning + keywords, not reranked & \Pk{meaningkeywordsnotreranked} & \Pkc{meaningkeywordsnotreranked} & + keywords & \Ps{meaningkeywordsnotrerankedmeaningsearchnotreranked} \Psc{meaningkeywordsnotrerankedmeaningsearchnotreranked}\\
\textbf{Small version}: meaning + keywords, reranked & \Pk{smallversionmeaningkeywordsreranker} & \Pkc{smallversionmeaningkeywordsreranker} & + keywords & \Ps{smallversionmeaningkeywordsrerankermeaningsearchreranked} \Psc{smallversionmeaningkeywordsrerankermeaningsearchreranked}\\\addlinespace
Small + facts & \Pk{smallfactscodex} & \Pkc{smallfactscodex} & + facts & \Ps{smallfactscodexsmallversionmeaningkeywordsreranker} \Psc{smallfactscodexsmallversionmeaningkeywordsreranker}\\
Small + fetch decision & \Pk{smallfetchdecision} & \Pkc{smallfetchdecision} & & same prompt$^a$\\
Small + time search & \Pk{smalltimesearch} & \Pkc{smalltimesearch} & & same prompt$^a$\\
Small + standing notes and merges & \Pk{smallstandingnotesandmerges} & \Pkc{smallstandingnotesandmerges} & & \Ps{smallstandingnotesandmergessmallversionmeaningkeywordsreranker} \Psc{smallstandingnotesandmergessmallversionmeaningkeywordsreranker}\\
Small + everything & \Pk{smalleverything} & \Pkc{smalleverything} & & \Ps{smalleverythingsmallversionmeaningkeywordsreranker} \Psc{smalleverythingsmallversionmeaningkeywordsreranker}\\
\OursRow ICE as shipped & \Pk{iceasshipped} & \Pkc{iceasshipped} & vs small & \Ps{iceasshippedsmallversionmeaningkeywordsreranker} \Psc{iceasshippedsmallversionmeaningkeywordsreranker}\\\bottomrule
\end{tabular}}
\caption{\textbf{ICE built up from one search, answered at a 2K budget} (six people, \R{dq-parts2k-iceasshipped-correct-n} questions at
the last point only, graded for every version, so the levels differ from \cref{tab:six}, which counts every point; Qwen set-up) \LSpec. The first two rows are plain vector search's own 2K prompts, the second with its 100 nearest messages put in the reranker's order. Change: paired, against the row the step starts from; each \emph{Small +} row, and ICE as shipped, against the small version. $^a$~Prompt identical to the small version on
\R{dq-parts2ksteps-smallfetchdecisionsmallversionmeaningkeywordsreranker-sameprompt} and
\R{dq-parts2ksteps-smalltimesearchsmallversionmeaningkeywordsreranker-sameprompt} of the \R{dq-parts2ksteps-meaningsearchrerankedmeaningsearchnotreranked-n} questions both versions were graded on. \emph{Everything}: every part ICE ships, without fading, which is all that separates it from ICE as shipped.}\label{tab:parts2k}
\end{table}
\Cref{tab:parts2k} starts from a single search by meaning and adds ICE's parts in the order a builder would, each version answering the
six people's last-point questions from a 2K memory. \textbf{On long real chats at 2K, one part carries ICE's lead: the reranker.} Reranking the meaning search, which returns whole exchanges, lifts it
from \Pk{meaningsearchnotreranked}\% to \Pk{meaningsearchreranked}\% (\Ps{meaningsearchrerankedmeaningsearchnotreranked} points,
\Psc{meaningsearchrerankedmeaningsearchnotreranked}), and the same reranker lifts plain vector search over single messages from
\R{dq-unitsquare-cells-messagesnotreranked-correct}\% to \R{dq-unitsquare-cells-messagesreranked-correct}\% (\R{dq-unitsquare-steps-thererankeronmessages-diff}, \R{dq-unitsquare-steps-thererankeronmessages-ci}).
Unreranked, the exchange is the worse unit (\R{dq-unitsquare-steps-exchangesagainstmessagesnotreranked-diff}, \R{dq-unitsquare-steps-exchangesagainstmessagesnotreranked-ci});
reranked, the two units are level (\R{dq-unitsquare-steps-exchangesagainstmessagesreranked-diff}, \R{dq-unitsquare-steps-exchangesagainstmessagesreranked-ci}).
Whole ICE is \R{dq-unitsquare-steps-iceasshippedagainstmessagesreranked-diff} points above reranked plain vector search (\R{dq-unitsquare-steps-iceasshippedagainstmessagesreranked-ci}); keyword search adds \Ps{meaningkeywordsnotrerankedmeaningsearchnotreranked} without
the reranker and \Ps{smallversionmeaningkeywordsrerankermeaningsearchreranked} with it. That small version, two searches and a reranker,
answers \Pk{smallversionmeaningkeywordsreranker}\%; ICE as shipped answers \Pk{iceasshipped}\%, a difference we cannot tell from zero
(\Ps{iceasshippedsmallversionmeaningkeywordsreranker}, \Psc{iceasshippedsmallversionmeaningkeywordsreranker}). Facts add
\Ps{smallfactscodexsmallversionmeaningkeywordsreranker} (\Psc{smallfactscodexsmallversionmeaningkeywordsreranker}), and all the remaining
parts together \Ps{smalleverythingsmallversionmeaningkeywordsreranker} (\Psc{smalleverythingsmallversionmeaningkeywordsreranker}), neither
firm. Two parts do not act on these questions at all: the fetch decision leaves every prompt as it was, and the time search, built for
questions that name a date, changes two.

\textbf{The rest of the evidence.} Read as evidence found on three tests, the small version is close to whole ICE, firmly behind it on the
six people and ahead on LongMemEval, and without the reranker a second search finds more and ranks it worse (\cref{sec:found-parts}). On S9,
the pre-registered parts test, taking the reranker out cost \RA{pa-loorerank-diff} points, but mostly because the fetch decision's rescue (a step that brings memory back to a question the decision skipped, when the
reranker's best score says memory holds the answer) lost its score; with memory always fetched the reranker's order is worth \R{dq-s9-all-diff} (\R{dq-s9-all-ci}) there (\cref{sec:s9}).
Searched by meaning at ICE's own budget, whole exchanges find fewer cited turns than single messages; reranked, as many turns and far
more of the quoted words (\cref{sec:unit}). At 2K reranked messages find slightly more (\cref{tab:unit2k}), and answered, the two are level. In development no part beyond keyword search and the reranker earned its place (\cref{sec:dev}),
and papers that take their own memories apart find search and order carry the weight (\cref{sec:others}).

\section{Can the numbers be trusted?}\label{sec:trust}\label{sec:home}
Every check is in \cref{app:trust,app:grading}. \textbf{Is this the home field?} ICE's third version was built while LSREP was, for the
same kind of conversation. The worth of a part moves with the test: reranking ICE's meaning search adds
\R{prs-sixpeople-rerankeronmeaning-found-diff} points of evidence found on the six people and
\R{plc-tenconversations-rerankeronmeaning-found-diff} on LoCoMo. The six people remove the author's conversations from the question,
not LSREP's mix of questions: they played no part in ICE's design and ICE leads on them under both set-ups, the no-model flip involves
no grader, and on the public benchmarks vector search with dates is level or ahead. Whether ICE fits LSREP or LSREP measures what long
real chats need, this study cannot tell apart. Without WORLD, a history read during development, ICE's lead on the author's other four is
\R{nw-ownbudget-vectorgap-diff} points (\R{nw-ownbudget-vectorgap-ci}), no smaller (\cref{app:home}).
\textbf{The judge, against people.} Two people gave \R{ha-all-verdicts} verdicts on \R{ha-all-answers} answers, blind; the author alone
graded the \R{ha-priv-answers} from the author's histories.
\R{ha-all-pct}\% agree with the judge ($\kappa$~\citep{cohen1960kappa} \R{ha-all-kappa}), \R{ha-vector-pct} to \R{ha-ice-pct}\% by system, and where it errs
on ICE it errs against it (stricter \R{ha-ice-withheld} times, looser \R{ha-ice-gave}). On the author's histories it is too strict
(\R{ha-priv-pct}\%, $\kappa$ \R{ha-priv-kappa} on \R{ha-priv-answers}, never erring the other way), so those scores are conservative. Mem0, A-Mem and Zep report no check of their judge
against people. The Qwen set-up's judge was chosen on the same verdicts before it graded anything (\R{mj-glm-agree}\%, within the margin
set in advance). \textbf{The local-model check}: with a second answering model on every history (Qwen3.6, on a laptop) and one outside judge for
both, ICE leads on the eleven real histories pooled (\R{s19-real-q-diff}, \R{s19-real-q-ci}), level on the synthetic
(\R{s19-syn-q-diff}); every system's accuracy falls, and that judge finds ICE's lead in the Muse set-up's answers no smaller than the
set-up's own (\cref{tab:run19}).
\textbf{What did not hold.} A registered stricter score that also rejects invented details failed its human check and appears only as a
range. Known faults in our own questions change no comparison. ICE won two of its four registered accuracy tests; once the baselines showed
dates, the win against long context on the synthetic suite was gone (\R{es-syn-long-dated-q}, \R{es-syn-long-dated-q-ci}) and the win
against vector search on the author's histories held (\R{es-priv-vector-dated-q}, \R{es-priv-vector-dated-q-ci}).

\section{What to build first, and how to test it}\label{sec:build}
\textbf{What to build first.} For long real chats, our results suggest building a memory like ICE in this order. (1) Keep every exchange, the user's
message with the reply, word for word. (2) Search it by meaning, and print the day each piece was said. (3) Add a reranker, the step that pays most, on single
messages as on exchanges; and keyword search only with it. That small version is level with the whole of ICE at 2K (\cref{tab:parts2k}) and
close to it in evidence found on three tests (\cref{tab:buildup}), and needs no model call when writing. The step that pays most is also
the slowest: on one laptop GPU the reranker makes building a prompt take \R{ir-priv-sec-median} to \R{ir-six-sec-median} seconds on real
histories (\cref{app:cost}). With very little room the rest of ICE still
adds on long real chats, and facts become a larger share of what reaches the prompt: at 2K they are \R{py-real2k-facts-memory}\% of the
memory and the only source of \R{py-real2k-facts-only}\% of the evidence (\cref{tab:prompt}).

\textbf{What was not shown to pay, and what did harm.} Facts, summaries, notes, procedures, topic grouping, upkeep and the fetch decision
were not shown to earn their place: none changed answers firmly (a step had to move accuracy by about \R{dq-parts2kdetectable-median}
points to be detected with 80\% power), and all of them together add \Ps{smalleverythingsmallversionmeaningkeywordsreranker}
\Psc{smalleverythingsmallversionmeaningkeywordsreranker} at 2K; fading was barely exercised (\cref{sec:limits}). On the synthetic suite
the fetch decision did harm we could see: it gave no memory to
\R{mdm-s6}\% of S6's questions that needed it (\cref{fig:guacamole}), and always fetching makes replies worse where none is needed.
\textbf{How to test a memory} (\cref{tab:recs}): above all, ask about the assistant's words too, which alone would have changed this
paper's verdict; then use real conversations beside synthetic ones, ask again as a history grows, give the baseline dates, and check the
judge against people.

\section{Limitations}\label{sec:limits}
The author built ICE and LSREP and gave two thirds of the human verdicts (\cref{sec:lsrep}); the second grader agreed with the
author on \R{ha-between-same} of \R{ha-between-n} answers, the judge's errors on ICE ran against it, and the flip of \cref{sec:verdicts} is
counted with no answering model, judge or person. The six public histories were chosen by hand after the
pre-registered results were opened, to test whether ICE's lead on the author's histories was the author's home field, by a rule
fixed before any memory read them; randomly drawn users were not tested. Whether the hosted models saw WildChat in training we cannot know, but with no memory they
answer \R{dq-samebudget-nomemoryrecentturnsonly-correct}\% of the six people's questions (\cref{tab:six}). The share of questions about the
assistant's words, which sets the sign (\cref{sec:speaker}), comes from how LSREP's questions are made; how often real users ask about
replies is not known. The eleven real histories come from seven people, so per-person results are wide (\cref{sec:whose}).
Most results use one answering model and one judge, of one family; a second of each repeats the main comparison (\cref{sec:trust}).
ICE's parts were answered on one test, the six people at 2K, and on S9, in a fixed order and with one reranker; elsewhere we report the
evidence that reached the prompt. Mem0, A-Mem and Graphiti ran with ICE's writer, their own smaller embedders and their top ten results
(\cref{sec:memories}), so their scores are not their papers'. A stronger embedder could change what they return, not what a returned
statement holds: on the six people Mem0 returns a record of every cited turn for \Au{sixpeople}{mem0}{returned}\% of questions, and the
key's quoted words for \Au{sixpeople}{mem0}{kept}\% (\cref{tab:audit}). The answering prompt is ICE's own and explains its date labels to every
system; on LoCoMo, under Mem0's own answer prompt, ICE at 2K still leads dated vector search (\cref{tab:who}). Claude Haiku~5.5 wrote the
synthetic plans and questions and was also the cross-family judge on a sample (\cref{app:models}). S9 holds more than a quarter of the synthetic questions and plants what ICE's parts need. ICE's classifier was trained partly
on the author's chats, not the six people's; retrained without them and read again, the evidence reaching the prompt changes on
\R{cr-without-evchanged} of \R{cr-without-evq} questions, answers not graded again (\cref{app:ice}). Keys cite one place for a fact that may be said in
several. The chats span weeks and the author's dates are declared, so fading, built for months, is barely exercised. Each memory ran once on each history; S1, replayed from
scratch, moved by \R{runtorun-ice-acc} points for ICE and \R{runtorun-vector-acc} for vector search.

Not done: LongMemEval's other 400 questions and BEAM's other conversations (ours: 100 of 500 questions; 25 conversations, our judge), a check for invented details that people confirm, more WildChat users drawn at random, the memory systems with a larger writer and deeper retrieval, and the memory systems and 2K runs at the four points of the 13 older histories (built, not answered; every prompt is saved).

\section{Conclusion}\label{sec:conclusion}
Take two memories and change nothing in them. With the same 2K of memory, the gap between them is \RA{lmeb-2k-diff} points one way on LongMemEval
and \RA{dq-samebudgetpaired-iceat2kvectorsearchat2k-diff} the other way on six people's chats, and counted with no model at all, as the evidence a 2K memory holds, the
sign flips the same way (\cref{sec:verdicts}).
Each test tells a true story about the same memory, and the stories conflict. What decides between them is mostly whose words a question
asks about, how far back the answer lies, and what the baseline was shown.

On long real chats a reranker carries most of ICE's lead; on S9 it adds nothing measurable, and the rest of ICE adds nothing firm.
What
a single score leaves out matters most for what memory is for: whether the text was never found, found and not kept, or read and misread. A
long history is a palimpsest, and a test that asks once, with one key, cannot see which layer was read. One that asks again, cites its
turns and keeps its prompts can. So the answer to the title is both, and in a known way: the benchmark decides which architecture wins, mostly
by how often it asks about what the assistant said, and it can be built to show why.

\section*{Ethics}
The six people's conversations were published by their collectors under an open licence, with consent given when the chats were
held~\citep{zhao2024wildchat}. We name nobody, replaced e-mail addresses, phone numbers, keys and typed names before use, left out people
whose text was sensitive, and release only a script and hashes, so that a conversation removed at the source is gone from our suite too. The
author's conversations are used with the author's consent. No ethics board reviewed the study; it collected nothing new from anyone. ICE
stores what people tell an assistant on their own machine, and a conversation can be deleted or forgotten on request.

\section*{Release}\label{sec:release}
Released with this paper, at \url{https://github.com/Deepnar/ice}: ICE's source code at the version tested, with a switch for every part; the synthetic suite (plans, conversations,
questions and keys, pinned by hash, with the faulty keys listed); the replay and grading harness with its prompts; every saved prompt,
answer and grade of the synthetic suite and of the six people; the script and hashes that rebuild the six public histories from WildChat;
and the results files from which every number here is typeset. The author's histories are not public; anyone who agrees to keep them
confidential can be given access through a private repository, apart from WORLD, an original creative work.

\bibliography{references}

\clearpage
\appendix
\counterwithin{figure}{section}\counterwithin{table}{section}   
\AiryRows
\section{Further analyses, by section of the main text}\label{app:more}
Each subsection extends a part of Sections~\ref{sec:memories}--\ref{sec:build}, in their order, with the longer analysis, its tables and its figures. The main text
states every result it relies on; what is here is the evidence and the breakdowns behind it.
\subsection{A fact outside the window}\label{app:poet}
\begin{figure}[H]\centering\small
\fbox{\parbox{0.94\linewidth}{%
\textbf{Turn 158:} the user names a favourite poet, Adrienne Vos, found in a secondhand bookshop.\\[2pt]
\textbf{Turn 1175, asked:} \emph{``Which poet do I admire most?''}\\[2pt]
\textbf{ICE:} ``Your favourite poet is Adrienne Vos'', citing turn 158 and the details around it.\\[2pt]
\textbf{Long context (the newest 256K tokens):} ``you don't mention a poet you admire most''.}}
\caption{\textbf{A fact outside the window} (synthetic history S4). The long prompt does not hold the turn; a search over the whole
history does. Plain vector search answers this one too.}\label{fig:poet}
\end{figure}

\subsection{ICE in detail}\label{app:icemain}
\paragraph{What is stored.} The unit of storage is the \emph{exchange}: a user message together with the reply to it, kept verbatim with its
timestamp, a dense embedding and a salience score that decays with age and rises each time the exchange is shown, as recency and
importance do in the memory stream of generative agents~\citep{park2023generative}. Message and reply stay
together on purpose, so that a question resembling a short message also brings back the long reply. Exchanges longer than 600 words are
also split into overlapping \emph{excerpts}, retrievable on their own. Beside the exchanges, the background LLM writes \emph{facts}: single
sentences, each grounded in an exact quote, with its speaker, its date, a validity interval, and whether it was asserted, suggested or only
asked. There is no fixed relation vocabulary, and entity names stay as the conversation spells them. A fact is an index and a summary, never
a replacement: the exchange behind it is always kept. \emph{Standing notes}, a few lines on the current topic and on what is still open, go
into every prompt. \Cref{tab:ice-stores} lists every store.

\paragraph{Reading: from a message to a prompt.} Four steps (\cref{fig:ice}).
\begin{enumerate}[leftmargin=*,itemsep=1pt,topsep=2pt]
\item \emph{The fetch decision.} A classifier head on the embedding model estimates how likely the message is to need memory, and one rule
combines that estimate with the amount of conversation beyond the recent turns and with cues in the message (a named time, a word pointing
back). The length term saturates at about 14,000 tokens; beyond it, any message the classifier puts above about 6\% is retrieved for, so in
a long conversation the decision is nearly always yes. A ``no'' is checked: ICE retrieves anyway and keeps the result if the reranker scores
the best candidate at even odds or better. Deciding when to retrieve, and checking what was retrieved, are known moves in
retrieval-augmented generation~\citep{asai2024selfrag,yan2024crag}.
\item \emph{Four retrievers in parallel}, because they miss different things (\cref{tab:ice-legs}): BM25~\citep{robertson2009bm25} over exchanges, expanded with the
other names of entities the message mentions; dense retrieval~\citep{karpukhin2020dpr} over exchanges and excerpts, weighted by salience and recency (shifted to a
time the message names); retrieval over facts, by words, embedding and entity; and an archive retriever over exchanges that have decayed
out of the main store.
\item \emph{One order.} Reciprocal rank fusion (RRF)~\citep{cormack2009rrf} merges the four lists, with weights by kind of message; its only job is to choose the
256 candidates (of about \R{cl-candidates} a question) that the cross-encoder reranker then scores against the message. The reranker's order
is final: it is the only step before the answer in which a model reads question and memory together.
\item \emph{Filling the budget.} The token budget is three quarters of the answering model's window, at least 4,000 and at most 40,000 tokens.
Recent turns get a share that shrinks as the conversation grows; memory gets the rest. Pieces enter in the reranked order, each prefixed with
the date it was said, until the budget is full; a piece already contained in another is skipped. A run can instead fix the memory budget,
as at 2,000 tokens (\emph{2K}) throughout this paper.
\end{enumerate}

\paragraph{Writing: from a reply to a fact.} Nothing here delays an answer. The background LLM reads the exchange once and proposes facts,
and a proposal must pass three checks: its quote occurs in the text, its speaker took part, and an NLI model~\citep{he2023debertav3,laurer2022debertanli} finds that the cited text entails
the sentence. A new fact is then compared with the current facts of the same speaker that name the same entities or lie closest in
embedding space. For each pair the background LLM answers two questions: is this the same information, and does the newer fact contradict
the older one? The same information adds a source to the older fact; a contradiction closes the older fact's validity and links the two;
otherwise both stay current. A suggestion or a question never replaces an assertion, an older statement never replaces a newer one, and a
failed call changes nothing. No fact is deleted, so the answering model can be told what holds now and what held before.

\paragraph{Ageing and upkeep.} An exchange's salience decays by a few percent a day, more slowly once it has been shown; one that falls far
enough moves to the archive, where its own retriever can still return it. Scheduled background jobs group exchanges by topic, rewrite the
standing notes, and let the background LLM settle duplicate entity names and open contradictions, choosing from a fixed list of actions and
doing nothing when unsure.

\paragraph{The parts, and what each version keeps.} \Cref{tab:partsmap} names every part a conversational memory can have and ICE's switch for
each. Several parts exist in the code and were switched off before the pre-registered run because they did not pay in development: learned
procedures, summaries in place of exchanges, notes on whole conversations, and restricting retrieval to one topic (\cref{sec:parts}). The
knowledge graph of ICE's second version was replaced by the facts above. The versions we compare are built from this table: \emph{whole ICE}
(every part that was on in the pre-registered run); \emph{meaning search} (dense retrieval over exchanges alone), reranked or not; \emph{meaning +
keywords} (dense retrieval and BM25 fused by RRF), reranked or not, which we call the \emph{small version} when reranked; and the small
version with one more part added at a time.

\begin{table}[H]\centering\footnotesize\AiryRows
\Fit{\begin{tabular}{@{}L{2.5cm}L{6.0cm}L{6.2cm}@{}}\toprule
Part & What it does & In ICE (version without it)\\\midrule
\multicolumn{3}{@{}l}{\emph{Stored}}\\
Exchange & a user message kept with the reply to it, verbatim & always; the unit returned\\
Excerpt & a passage of a long exchange, retrievable on its own & on\\
Fact & one sentence about an exchange, with speaker, date and quote & on (\emph{without facts})\\
Standing notes & a few lines on the current topic and open items, in every prompt & on\\
Turn summary & a model's summary shown instead of an exchange & off (development only)\\
Conversation note & a model's summary of a whole conversation & off (development only)\\
Procedure & a how-to extracted from the conversation & off (development only)\\
\multicolumn{3}{@{}l}{\emph{Retrieved}}\\
Meaning search & dense retrieval: embedding similarity of message and piece & on in every version\\
Keyword search & BM25 over the message's words & on (\emph{without keywords})\\
Time search & pieces from a time the message names & on (\emph{without time search})\\
Topic grouping & retrieval restricted to the message's topic cluster & off (development only)\\
Fetch decision & whether a message gets memory at all & on (\emph{memory always fetched})\\
\multicolumn{3}{@{}l}{\emph{Ordered and kept}}\\
Fusion & RRF over the retrievers' ranked lists & on, weighted by kind of message\\
Reranker & a cross-encoder scoring each candidate against the message & on (\emph{without the reranker}); 256 candidates\\
Decay & salience falls with age and rises when shown & on (\emph{no decay})\\
Upkeep & background merging of names, settling of contradictions & on (\emph{without upkeep})\\
Dates & the day each piece was said, printed before it & on in ICE; a switch for the baselines\\\bottomrule
\end{tabular}}
\caption{\textbf{The parts of a conversational memory, and ICE's switch for each.}}\label{tab:partsmap}
\end{table}

\subsection{The test's histories, questions, set-ups and statistics}\label{app:lsrepmain}
\paragraph{The histories.} \emph{Eight are synthetic} (S1--S7, S9). Each starts from a written plan: a persona, dated sessions, and every
fact with the turns where it is introduced, changed or mentioned. Two LLMs from different families write the user and the assistant, every
turn is checked against the plan, and the key is computed from it (\cref{app:lsrep}). Each targets one difficulty (\cref{tab:histories}). \emph{Five are the
author's own} conversations with assistants (fiction, software, a purchase, technical planning, the building of a fictional world); their
text is not published. \emph{Six are other people's}: each the log of one WildChat user~\citep{zhao2024wildchat}, \R{ds-six-turns} turns in
all, each longer than 256K tokens. We added them after the pre-registered results had been opened (revision~36, 3~Dec~2026) because the author's histories, where ICE
led, are one person's and that person built ICE: the six test whether that lead was the author's home field, and unlike the author's they
can be released in full. The rule for choosing them, a rule for replacing a weak one, their question counts and the comparisons to report
were fixed before any memory read them, and beyond error messages and stock phrases no passage of theirs occurs in ICE's classifier data, the
synthetic or author's histories or the public benchmarks. We chose them by hand, each matched to the kind of one of the author's histories, for an ongoing project that changes over time, and
left out users whose text held credentials, sexual or medical content, or other people's names; one person's separate chats are replayed
as one conversation in date order. We call the six people and the author's five the \emph{real} histories. \Cref{tab:histories} gives each
history's subject, length and question count.

\paragraph{Questions, and a key that moves.} For a real history, two LLM families independently list every lasting fact, decision and change
with the turns that state it, and only what both list becomes a question; the questions are then checked against the conversation
(\cref{app:lsrep}). No model of the answering or judging family writes any part of a key. A key holds the items \emph{required} at its
checkpoint, the \emph{superseded} values that were true earlier, and the turns that state them. Questions range from single facts to threads
over hundreds of turns, and include things never said. Each is asked at its own checkpoints, before and after its answer changes, and again at
\emph{four points}: the checkpoints nearest 25, 50, 75 and 100\% of the history. In all, the six people are asked \R{n-six-all} questions,
the author's histories \R{n-priv-all}, and the synthetic histories \R{n-syn-all} (\cref{tab:asks}).

\paragraph{Measures.} The main score is \textbf{accuracy (ACC)}: the share of answers the judge grades fully correct. A partial answer counts
as wrong in ACC; the share correct or partial is reported beside it. An old value given as current is wrong. Because LSREP's keys cite
turns, three layers of an answer can be told apart (\cref{sec:why}): \emph{found}, the share of the cited turns that reached the prompt
(evidence recall; \emph{in ten} is recall@10 over a version's ranked pieces); \emph{kept}, whether what reached the prompt still holds the
words or meaning asked about; and \emph{read}, whether an answer was right once the evidence was there. Found needs no answering model and
no judge, so we have it for every version of every memory on every question. \Cref{tab:measures} defines every measure, including the stricter
ones of the registered plan.

\paragraph{The public benchmarks, in their own scoring.} Beside LSREP we run LoCoMo~\citep{maharana2024locomo} (ten conversations; J under
Mem0's judge, F1 and BLEU-1, with GPT-4o-mini answering through Mem0's memory prompt~\citep{mem02025evaluation}), LongMemEval-S~\citep{wu2025longmemeval} (100 of its
500 questions drawn by a fixed seed; GPT-4o-mini answering, the official GPT-4o judge), and BEAM~\citep{tavakoli2026beam} at its own
scoring. These are reported as each benchmark's papers report them, so that our numbers sit beside published ones.

\paragraph{Who did what.} The author built ICE, wrote LSREP, chose the six people, reviewed the questions of the author's own histories
and is one of the two people who checked the judge, giving two thirds of the human verdicts.

\paragraph{Readers and judges: two set-ups, never mixed.} In the \emph{Muse set-up}, on every history, Muse Spark 1.2 answers and Muse
Spark 1.3 judges, both at temperature 0. They were reached at a low contributor price that ended on 16~Dec~2026, when the provider the study used
also stopped; the same models are still offered under the same names at their standard price, which put further runs beyond this
study's budget, so later runs use the Qwen set-up. The Muse set-up's prompts, answers and grades on the synthetic suite and the six people
are released, so they can be graded again by any judge, or answered again at the standard price. Two people checked the judge's verdicts by hand (\cref{sec:trust}). In the \emph{Qwen set-up}, on the six people, Qwen4 35B A3B answers and GLM~5.3 Flash judges,
both with low reasoning effort; that judge was chosen on the same human verdicts, agreeing on \R{mj-glm-agree}\% of \R{mj-glm-verdicts}
($\kappa=\R{mj-glm-kappa}$) against \R{mj-muse-agree}\% for Muse, within the \R{mj-margin}-point margin fixed before the test. The Qwen set-up uses public models through OpenRouter and costs little to run again. The judge sees
the question, the answer, the key and the cited turns, never the memory's name. Every table states its set-up; a number from one set-up is
never compared with a number from the other, except where the same questions are run under both (\cref{sec:who}).

\paragraph{Statistics, and when each result was planned.} Repeats of one question are not independent, so every interval is a 95\%
bootstrap that resamples question families whole (all asks of one question, at every checkpoint and point). Differences are paired on the
questions both memories answered, tested with McNemar's exact test~\citep{mcnemar1947}, and called \emph{firm} when their interval excludes zero. Only the
registered tests are corrected for multiplicity (Holm~\citep{holm1979}); elsewhere a firm result among many is descriptive. Each table carries one marker
saying when it was planned: \LReg\ \emph{pre-registered}, fixed before any answer existed; \LSpec\ \emph{pre-specified}, decided later but
before its own data were seen; \LExp\ \emph{exploratory}, worked out from answers already in hand. The pre-registration and every revision
to it are in \cref{app:lsrep}.

\subsection{Six memories on LoCoMo and LSREP}\label{app:two}
\begin{table}[H]\centering\footnotesize
\Fit{
\begin{tabular}{lrrrrll}
\toprule
 & \multicolumn{2}{c}{LoCoMo (\%)} & \multicolumn{2}{c}{LSREP, ACC (\%)} & \multicolumn{2}{c}{LSREP: right, then wrong when asked again (\%)} \\
\cmidrule(lr){2-3}\cmidrule(lr){4-5}\cmidrule(l){6-7}
System & J & F1 & Synthetic & The author's & Synthetic & The author's \\
\midrule
\OursRow ICE & \Best{\R{locomo-j-ice}} & \Best{\R{locomo-f1-ice}} & \Best{\R{acc-syn-ice}} & \Best{\R{acc-priv-ice}} & \R{lost-syn-ice} \R{lost-ci-syn-ice} & \Best{\R{lost-priv-ice}} \R{lost-ci-priv-ice} \\
Plain vector, no dates & \R{locomo-j-vector} & \R{locomo-f1-vector} & \R{acc-syn-vector} & \R{acc-priv-vector} & \Best{\R{lost-syn-vector}} \R{lost-ci-syn-vector} & \R{lost-priv-vector} \R{lost-ci-priv-vector} \\
Long context, no dates & \R{locomo-j-long} & \R{locomo-f1-long} & \R{acc-syn-long} & \R{acc-priv-long} & \R{lost-syn-long} \R{lost-ci-syn-long} & \R{lost-priv-long} \R{lost-ci-priv-long} \\
Mem0 & \R{locomo-j-mem0} & \R{locomo-f1-mem0} & \R{acc-syn-mem0} & \R{acc-priv-mem0} & \R{lost-syn-mem0} \R{lost-ci-syn-mem0} & \R{lost-priv-mem0} \R{lost-ci-priv-mem0} \\
A-Mem & \R{locomo-j-amem} & \R{locomo-f1-amem} & \R{acc-syn-amem} & \R{acc-priv-amem} & \R{lost-syn-amem} \R{lost-ci-syn-amem} & \R{lost-priv-amem} \R{lost-ci-priv-amem} \\
Graphiti & \R{locomo-j-graphiti} & \R{locomo-f1-graphiti} & \R{acc-syn-graphiti} & \R{acc-priv-graphiti} & \R{lost-syn-graphiti} \R{lost-ci-syn-graphiti} & \R{lost-priv-graphiti} \R{lost-ci-priv-graphiti} \\
\bottomrule
\end{tabular}}
\caption{\textbf{Six memories on LoCoMo and LSREP} under one answering model, one judge and one answer prompt (Muse set-up; LSREP's
pre-registered questions, baselines without dates; Mem0, A-Mem and Graphiti with their own embedders and top ten results) \LReg.
The last columns: of the right answers, the share wrong when the question came back later.}\label{tab:two}
\end{table}
\textbf{The order of the other memories moves too} (\cref{tab:two}). Under one answering model, judge and prompt, Mem0 is above A-Mem on
LoCoMo (A-Mem minus Mem0: \R{so-loco-amem-mem0-diff} J, \R{so-loco-amem-mem0-ci}) and below it on LSREP's synthetic histories
(\R{so-syn-amem-mem0-diff}, \R{so-syn-amem-mem0-ci}) and the author's (\R{so-priv-amem-mem0-diff}, \R{so-priv-amem-mem0-ci}).
With these baselines, which print no dates, ICE is first and Graphiti last on both tests; with dates, plain vector search is ahead of ICE on
the synthetic histories (\R{da-syn-vector-dated}\% against \R{acc-syn-ice}\%, \cref{tab:dates}).

\subsection{The same budget for every memory}\label{sec:budget}
ICE and vector search fill budgets of about \R{dq-samebudget-icefullbudget-tokens} and \R{dq-samebudget-vectorsearchfullbudget-tokens} tokens, A-Mem about half of that, and Mem0 and Graphiti about a tenth (\cref{tab:six}). So we
cut ICE and vector search to 2K. \textbf{At equal size ICE's lead grows:} ICE at 2K answers \R{dq-samebudget-iceat2k-correct}\% and vector
search at 2K \R{dq-samebudget-vectorsearchat2k-correct}\%, a difference of \R{dq-samebudgetpaired-iceat2kvectorsearchat2k-diff} points
(\R{dq-samebudgetpaired-iceat2kvectorsearchat2k-ci}) against \R{dq-samebudgetpaired-icefullbudgetvectorsearchfullbudget-diff} at full size,
positive for every person (\R{dq-samebudgetpaired-iceat2kvectorsearchat2k-perperson-demand} to
\R{dq-samebudgetpaired-iceat2kvectorsearchat2k-perperson-novel}). The cut costs vector search
\RA{dq-samebudgetpaired-vectorsearchat2kvectorsearchfullbudget-diff} points and ICE \RA{dq-samebudgetpaired-iceat2kicefullbudget-diff}:
ICE puts what is needed first. At 2K, ICE answers about as many questions as vector search does at its full budget (\R{dq-samebudget-iceat2k-correct}\% against \R{dq-samebudget-vectorsearchfullbudget-correct}\%), with about a seventh of the prompt
(\R{dq-samebudget-iceat2k-tokens} tokens against \R{dq-samebudget-vectorsearchfullbudget-tokens}). Close to the size of Mem0's and Graphiti's prompts, ICE at 2K is ahead of A-Mem, which uses four times the
tokens (\R{dq-samebudgetpaired-iceat2kamem-diff}, \R{dq-samebudgetpaired-iceat2kamem-ci}), of Mem0
(\R{dq-samebudgetpaired-iceat2kmem0-diff}) and of Graphiti (\R{dq-samebudgetpaired-iceat2kgraphiti-diff}), while vector search at 2K is
level with Mem0 (\R{dq-samebudgetpaired-vectorsearchat2kmem0-diff}, \R{dq-samebudgetpaired-vectorsearchat2kmem0-ci}).

The same cut on the Muse set-up's histories (their pre-registered questions), against vector search with dates (\cref{app:protocol}, \emph{Budgets}), leaves ICE ahead by \R{s2-priv-dated-diff}
points on the author's histories (\R{s2-priv-dated-ci}) and by \R{lcp-diff} J on LoCoMo; on the synthetic histories the two are level
(\R{s2-syn-dated-diff}, \R{s2-syn-dated-ci}), and on LongMemEval vector search is still ahead (\R{lmev-dated2k}\% against
\R{lmeoff-ice2k-decided}\%; paired on the \R{lmep2k-n} questions both answered, \R{lmeb-2k-diff} points, \R{lmeb-2k-ci}). At 2K the order of the tests is the same as at full size.

\textbf{Every memory clears the no-memory floor, one barely.} With the recent turns alone the answering model is right on
\R{dq-samebudget-nomemoryrecentturnsonly-correct}\% of the six people's questions. ICE adds \R{dq-samebudgetpaired-icefullbudgetnomemoryrecentturnsonly-diff}
points to that (\R{dq-samebudgetpaired-icefullbudgetnomemoryrecentturnsonly-ci}); Graphiti adds, paired on the same questions,
\R{dq-samebudgetpaired-graphitinomemoryrecentturnsonly-diff} (\R{dq-samebudgetpaired-graphitinomemoryrecentturnsonly-ci}).

\subsection{Over the length of a history}\label{sec:points}
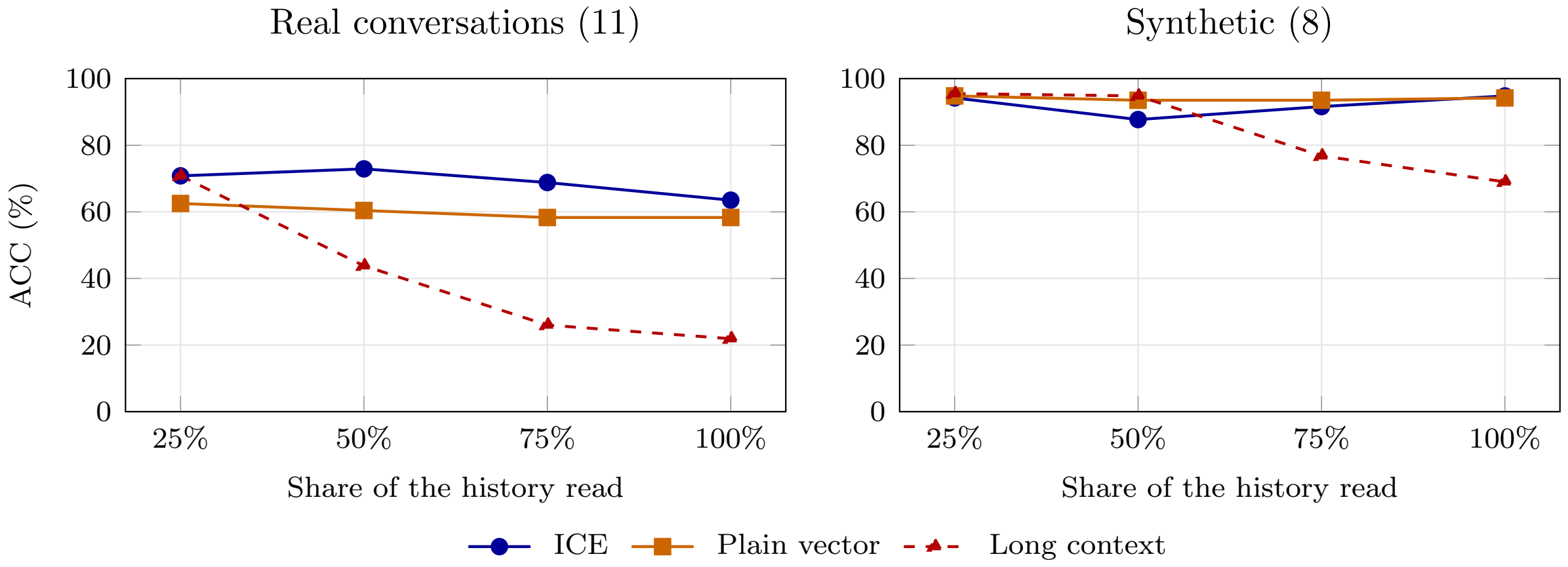
\begin{figure}[H]\centering
\resizebox{\linewidth}{!}{
\begin{tikzpicture}\begin{groupplot}[group style={group size=2 by 1, horizontal sep=1.1cm}, width=0.5\linewidth, height=4.8cm, ymin=0, ymax=100, xtick={1,2,3,4}, xticklabels={25\%,50\%,75\%,100\%}, tick label style={font=\scriptsize}, title style={font=\small}, label style={font=\scriptsize}, xlabel={Share of the history read}, grid=major, grid style={gray!20}, legend style={font=\scriptsize, at={(-0.12,-0.32)}, anchor=north, draw=none, legend columns=3, column sep=4pt}]
\nextgroupplot[title={Real conversations (11)}, ylabel={ACC (\%)}]
\addplot[blue!60!black, mark=*, thick] coordinates {(1,70.8) (2,72.9) (3,68.8) (4,63.5)};
\addplot[orange!80!black, mark=square*, thick] coordinates {(1,62.5) (2,60.4) (3,58.3) (4,58.3)};
\addplot[red!70!black, dashed, mark=triangle*, thick] coordinates {(1,70.8) (2,43.8) (3,26.0) (4,21.9)};
\nextgroupplot[title={Synthetic (8)}]
\addplot[blue!60!black, mark=*, thick] coordinates {(1,94.2) (2,87.7) (3,91.6) (4,94.8)};\addlegendentry{ICE}
\addplot[orange!80!black, mark=square*, thick] coordinates {(1,94.8) (2,93.5) (3,93.5) (4,94.2)};\addlegendentry{Plain vector}
\addplot[red!70!black, dashed, mark=triangle*, thick] coordinates {(1,95.5) (2,94.8) (3,76.8) (4,69.0)};\addlegendentry{Long context}
\end{groupplot}\end{tikzpicture}}
\caption{\textbf{Accuracy at the four points of a history} (Muse set-up) \LSpec: the real histories and the synthetic ones.}\label{fig:points}
\end{figure}
Every question was asked again at the four points of its history (\cref{fig:points}). On the real histories long context falls steeply as the
history outgrows its window; ICE and vector search fall much less. On the six people, under the Qwen set-up, ICE is ahead of vector search
at every point, firmly from 50\% on: \R{dq-fourpoints-icevectorat25qwen4glm-diff} at 25\% (\R{dq-fourpoints-icevectorat25qwen4glm-n}
questions, \R{dq-fourpoints-icevectorat25qwen4glm-ci}) to \R{dq-fourpoints-icevectorat100qwen4glm-diff} at 100\%; at 2K the lead is firm at every point
(\R{dq-fourpoints-ice2kvector2kat25qwen4glm-diff} to \R{dq-fourpoints-ice2kvector2kat100qwen4glm-diff}). ICE, vector search, A-Mem and Mem0 all answer less at
100\% than at 50\%. \Cref{app:histories} gives every point for every history and memory.

\subsection{Why vector search misses the reply}\label{app:speaker}
\begin{figure}[H]\centering\small
\fbox{\parbox{0.94\linewidth}{%
\textbf{Turn 5, the user} (20 words): \emph{``What might China Special Weapons General be like if its focus on Emp, nukes, and napalm for
this mod?..units..buildings?..upgrades?...GENERAL POWERS?...''}\\[2pt]
\textbf{Turn 5, the assistant} (492 words), near the end: ``balancing would likely entail some drawbacks, such as higher costs, longer
preparation or recharge times, and perhaps increased vulnerability to certain counter-strategies such as stealth or rush tactics.''\\[2pt]
\textbf{Turn 880, asked:} \emph{``what did you say about balancing the special weapons general?''}\\[2pt]
\textbf{Vector search at 2K:} 14 pieces, among them the user's messages of turns 4 and 5 and neither reply. ``Short answer: I don't have a
record of saying anything about \emph{balancing} him.'' Judged wrong.\\[2pt]
\textbf{ICE at 2K:} 7 pieces, among them the whole exchange of turn 5, message and reply. Its answer recaps cost and recharge times as the
brake on the general's power. Judged right.}}
\caption{\textbf{The right turn, the wrong half} (STORY, one of the six people; Qwen set-up, 2K memory). The question is about the
assistant's words; vector search finds the user's short message and not the long reply. Asked at four earlier points it is graded the same way;
under the Muse set-up, at each memory's own budget, ICE is right at all five and vector search wrong at four, partly right at the first.}\label{fig:balancing}
\end{figure}
\textbf{Vector search brings back the wrong half of the right exchange.} In the real histories a user's message has \R{wl-real-user} words
in the median and the assistant's reply \R{wl-real-assistant}. A short question resembles a short message more than a long reply, and
\R{pc-vector-user-real}\% of the pieces vector search returns are the user's own. On questions about the assistant's words it reaches
\R{vm-real-assistant-turn}\% of the cited turns but only \R{vm-real-assistant-message}\% of the cited replies; the very words a key quotes
from a reply are in ICE's prompt \R{wf-real-assistant-ice}\% of the time and in vector search's \R{wf-real-assistant-vector}\%. ICE stores the
reply with the message it answers (\cref{sec:unit}), so finding the message brings the reply. By the length of the reply: \cref{app:histories}.

\textbf{So a test's verdict depends on how many such questions it holds.} In our real histories \R{sp-real-assistant-share}\% of the
questions with evidence rest on a reply. In our synthetic histories, whose plans put most facts in the user's mouth, it is
\R{sp-syn-assistant-share}\%; in LongMemEval \R{who-lme-assistant}\% of the \R{who-lme-marked} questions whose evidence is marked. LoCoMo has
two people talking and no assistant. The no-model flip of \cref{sec:verdicts} splits the same way: on the six people ICE's lead in evidence
found at 2K is \R{prs-abouttheuserswords-real2kplainminuswhole-neg} points on the user's words and
\R{prs-abouttheassistantswords-real2kplainminuswhole-neg} on the assistant's.

\subsection{Whose conversation}\label{sec:whose}
On the six people vector search is behind ICE by \RA{ud-six-all-vector-diff} points, on the author's histories by
\RA{ud-priv-all-vector-diff}, and on the synthetic ones ahead by \RA{ud-syn-all-vector-diff} (\R{ud-syn-all-vector-ci}), near the ceiling
and not firmly when each history counts once (\R{un-syn-ci}). \textbf{So the synthetic suite puts the other memory first, and most of that is
the mix of questions.} Take the real questions that rest on one side's words, where ICE leads by \RA{mix-asasked}
(\R{mix-asasked-ci}), and weight them as the synthetic suite does, about one in fifteen about replies: the lead falls to
\RA{mix-syntheticmix} (\R{mix-syntheticmix-ci}). The synthetic replies are also short, \R{wl-syn-assistant} words in the median, and vector
search finds nearly all of them. The length of the history is not the reason: among questions asked when 64K to 128K tokens had been read,
the gap is \R{sf-real-from-64-vector-gap} points on real histories (\R{sf-real-from-64-vector-gapci}) and \R{sf-syn-from-64-vector-gap} on
synthetic ones (\R{sf-syn-from-64-vector-gapci}; \cref{tab:sofar}).

\textbf{People differ too.} With the six people as the unit the gap is \RA{people-vector-diff} (\R{people-vector-ci}, a $t$ interval), and
leaving out any one person keeps it between \RA{loo-six-vector-min} and \RA{loo-six-vector-max}; one person at a time, it runs from
\R{uh-story-gap} to \R{uh-circuit-gap}, and three of the six intervals include zero. One average over all 19 histories, \R{u-all-ice}
against \R{u-all-vector}\%, hides that its parts disagree. Every history and kind of question: \cref{app:histories}.

\subsection{How far back}\label{sec:far}
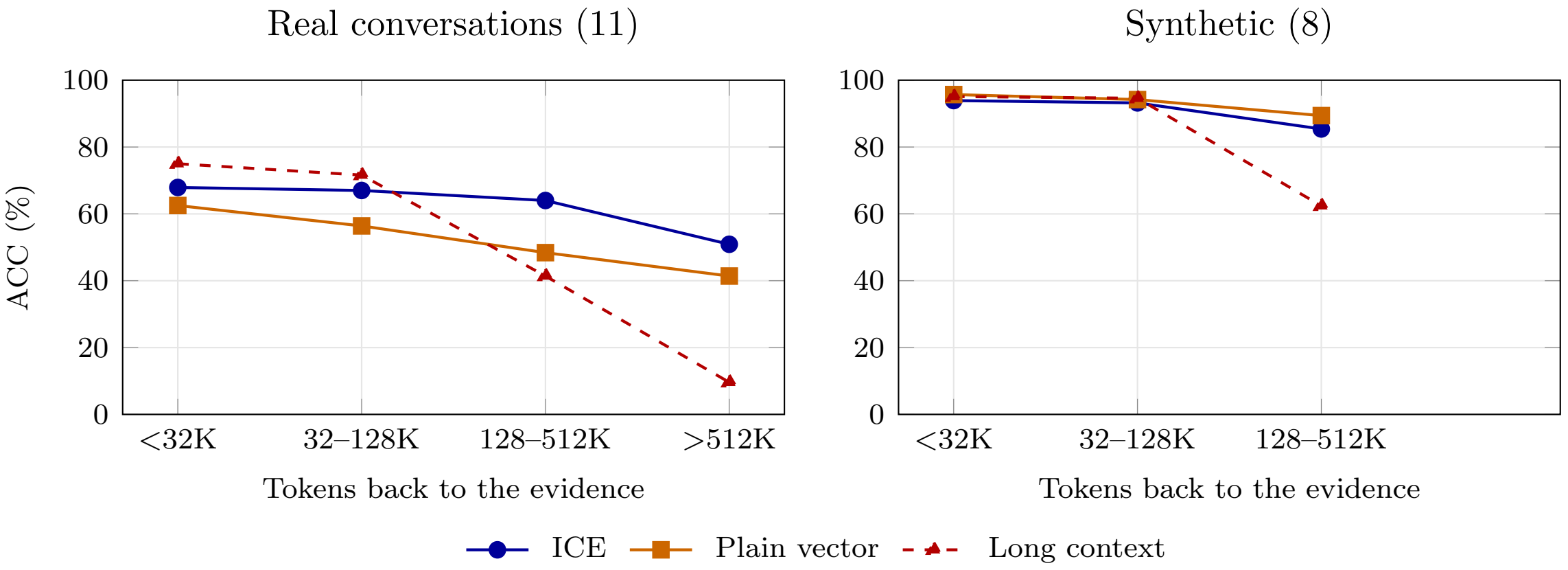
\begin{figure}[H]\centering
\begin{tikzpicture}\begin{groupplot}[group style={group size=2 by 1, horizontal sep=1.1cm}, width=0.5\linewidth, height=4.8cm, ymin=0, ymax=100, tick label style={font=\scriptsize}, title style={font=\small}, label style={font=\scriptsize}, xlabel={Tokens back to the evidence}, grid=major, grid style={gray!20}, legend style={font=\scriptsize, at={(-0.12,-0.32)}, anchor=north, draw=none, legend columns=3, column sep=4pt}]
\nextgroupplot[title={Real conversations (11)}, xmin=0.7, xmax=4.3, xtick={1,2,3,4}, xticklabels={{$<$32K},{32--128K},{128--512K},{$>$512K}}, ylabel={ACC (\%)}]
\addplot[blue!60!black, mark=*, thick] coordinates {(1,67.9) (2,67.0) (3,64.0) (4,50.9)};
\addplot[orange!80!black, mark=square*, thick] coordinates {(1,62.5) (2,56.4) (3,48.4) (4,41.4)};
\addplot[red!70!black, dashed, mark=triangle*, thick] coordinates {(1,75.0) (2,71.6) (3,41.4) (4,9.6)};
\nextgroupplot[title={Synthetic (8)}, xmin=0.7, xmax=4.3, xtick={1,2,3}, xticklabels={{$<$32K},{32--128K},{128--512K}}]
\addplot[blue!60!black, mark=*, thick] coordinates {(1,93.9) (2,93.2) (3,85.4)};\addlegendentry{ICE}
\addplot[orange!80!black, mark=square*, thick] coordinates {(1,95.7) (2,94.2) (3,89.4)};\addlegendentry{Plain vector}
\addplot[red!70!black, dashed, mark=triangle*, thick] coordinates {(1,95.1) (2,94.6) (3,62.4)};\addlegendentry{Long context}
\end{groupplot}\end{tikzpicture}
\caption{\textbf{Accuracy by how far back the evidence is}, to the farthest cited turn (Muse set-up) \LSpec.}\label{fig:bins}
\end{figure}
Long context reads the last 256K tokens and nothing before them. \textbf{Where its prompt holds the evidence, reading everything is best}
(\cref{fig:bins}): on real histories it answers \R{u-real-in-long}\%, ICE \R{u-real-in-ice}\% (\R{ud-real-in-long-diff},
\R{ud-real-in-long-ci}) and vector search \R{u-real-in-vector}\%, with \R{u-all-long-tok} tokens a prompt against ICE's \R{u-all-ice-tok}.
Where the evidence is farther back, long context answers \R{u-real-out-long}\%, ICE \R{u-real-out-ice}\% and vector search
\R{u-real-out-vector}\%; beyond the window long context cannot see the evidence, so that gap measures the window's size. On the six
people alone long context is firmly ahead of ICE inside its window (\R{ud-six-in-long-diff}, \R{ud-six-in-long-ci}), and on the synthetic
histories plain vector search is ahead of ICE beyond it (\R{ud-syn-out-vector-diff}, \R{ud-syn-out-vector-ci}); on S4, the history of
\cref{fig:poet}, by \R{uh-s4-gap} points (\R{uh-s4-gapci}). \textbf{The moment of asking is the same effect over time} (\cref{fig:points}): a quarter of the way through the real histories
long context is \RA{vl-real-25} points ahead of vector search (\R{vl-real-25-ci}), at the end \RA{vl-real-100} behind
(\R{vl-real-100-ci}). A test at either moment is correct and describes a different system. The searching memories lose ground too, more
slowly: on the eleven real histories ICE reaches \R{eq-real-ice-25}\% of the cited turns at the first quarter and \R{eq-real-ice-100}\% at
the end, vector search \R{eq-real-vector-25} and \R{eq-real-vector-100}\%.

\subsection{Where each memory loses an answer, and facts that change}\label{app:layers}
\begin{table}[H]\centering\footnotesize
\Fit{\begin{tabular}{@{}lrrrrrrr@{}}\toprule
& \multicolumn{4}{c}{Six people (\R{sa-sixpeople-ice-questions} questions)} & \multicolumn{3}{c}{LoCoMo (\R{sa-locomo-ice-session-n})}\\\cmidrule(lr){2-5}\cmidrule(l){6-8}
System & written & returned & in ten & words kept & session & turn & words kept\\\midrule
\OursRow ICE & all & \Au{sixpeople}{ice}{returned} & \Au{sixpeople}{ice}{returnedtop10} & \Au{sixpeople}{ice}{kept} & \Au{locomo}{ice}{session} & \Au{locomo}{ice}{turn} & \Au{locomo}{ice}{words}\\
Plain vector search & all & \Au{sixpeople}{vector}{returned} & \Au{sixpeople}{vector}{returnedtop10} & \Au{sixpeople}{vector}{kept} & \Au{locomo}{vector}{session} & \Au{locomo}{vector}{turn} & \Au{locomo}{vector}{words}\\
A-Mem & \Au{sixpeople}{amem}{written} & \Au{sixpeople}{amem}{returned} & \Au{sixpeople}{amem}{returnedtop10} & \Au{sixpeople}{amem}{kept} & \Au{locomo}{amem}{session} & \Au{locomo}{amem}{turn} & \Au{locomo}{amem}{words}\\
Mem0 & \Au{sixpeople}{mem0}{written} & \Au{sixpeople}{mem0}{returned} & \Au{sixpeople}{mem0}{returnedtop10} & \Au{sixpeople}{mem0}{kept} & \Au{locomo}{mem0}{session} & --- & \Au{locomo}{mem0}{words}\\
Graphiti & \Au{sixpeople}{graphiti}{written} & \Au{sixpeople}{graphiti}{returned} & \Au{sixpeople}{graphiti}{returnedtop10} & \Au{sixpeople}{graphiti}{kept} & \Au{locomo}{graphiti}{session} & --- & \Au{locomo}{graphiti}{words}\\\bottomrule
\end{tabular}}
\caption{\textbf{Where each memory loses what an answer needs} (no model) \LExp. \emph{Written}: a stored record comes from every
cited turn. \emph{Returned}, \emph{in ten}: it is among what the search returned, or its first ten. \emph{Words kept}: the key's quoted
words are in what was returned. A dash: statements cannot be traced to one LoCoMo turn. With intervals: \cref{app:parts}.}\label{tab:audit}
\end{table}
\textbf{The heavier memories lose most at the search, and Mem0 and Graphiti lose the words} (\cref{tab:audit}). Tracing every question
through each saved store: on the six people Mem0, A-Mem and Graphiti wrote something from every cited turn for most questions, and
returned it for \Au{sixpeople}{graphiti}{returned} to \Au{sixpeople}{mem0}{returned}\% of them, against \Au{sixpeople}{ice}{returned}\% for
ICE and \Au{sixpeople}{vector}{returned}\% for vector search. A-Mem's notes keep the text, so when it finds the turn the words are there.
Mem0's and Graphiti's short statements point to the right turn but hold the key's quoted words for \Au{sixpeople}{mem0}{kept} and
\Au{sixpeople}{graphiti}{kept}\% of questions: extraction, the part that makes them heavier than a plain search, is where the detail goes.
Crediting a paraphrase does not undo this, as far as we can measure it: with an entailment model judging whether each quote's meaning is in
what was returned \LExp, Mem0 rises from \R{mk-sixpeople-mem0-words} to \R{mk-sixpeople-mem0-meaning}\%, but that model credits
\R{mk-controls-negative}\% of quotes from another question and only \R{mk-controls-positive}\% of quotes kept word for word, so it cannot
tell a kept meaning from noise. On LoCoMo, whose answers rest on one or two short messages, the picture is milder and the order the same.
All three wrote with ICE's writer (\cref{sec:memories}), so the writer is not a difference between them and ICE.

\begin{table}[H]\centering\footnotesize
\Fit{
\begin{tabular}{@{}lrrrrrrr@{}}
\toprule
 & Wrong & \multicolumn{3}{c}{Needed text in prompt (\%)} & \multicolumn{3}{c}{Right, then wrong (count)} \\
\cmidrule(lr){3-5}\cmidrule(l){6-8}
System & (count) & All & Part & None & Count & Text all there & Less of it there \\
\midrule
\multicolumn{8}{@{}l}{\emph{Real conversations (11)}} \\
\OursRow \quad ICE & \R{ww-real-ice-n} & \R{ww-real-ice-all} & \R{ww-real-ice-part} & \R{ww-real-ice-none} & \R{ww-real-ice-lost} & \R{ww-real-ice-lostthere} & \R{ww-real-ice-lostfell} \\
\quad Plain vector & \R{ww-real-vector-n} & \R{ww-real-vector-all} & \R{ww-real-vector-part} & \R{ww-real-vector-none} & \R{ww-real-vector-lost} & \R{ww-real-vector-lostthere} & \R{ww-real-vector-lostfell} \\
\quad Long context & \R{ww-real-long-n} & \R{ww-real-long-all} & \R{ww-real-long-part} & \R{ww-real-long-none} & \R{ww-real-long-lost} & \R{ww-real-long-lostthere} & \R{ww-real-long-lostfell} \\
\multicolumn{8}{@{}l}{\emph{Synthetic (8)}} \\
\OursRow \quad ICE & \R{ww-syn-ice-n} & \R{ww-syn-ice-all} & \R{ww-syn-ice-part} & \R{ww-syn-ice-none} & \R{ww-syn-ice-lost} & \R{ww-syn-ice-lostthere} & \R{ww-syn-ice-lostfell} \\
\quad Plain vector & \R{ww-syn-vector-n} & \R{ww-syn-vector-all} & \R{ww-syn-vector-part} & \R{ww-syn-vector-none} & \R{ww-syn-vector-lost} & \R{ww-syn-vector-lostthere} & \R{ww-syn-vector-lostfell} \\
\quad Long context & \R{ww-syn-long-n} & \R{ww-syn-long-all} & \R{ww-syn-long-part} & \R{ww-syn-long-none} & \R{ww-syn-long-lost} & \R{ww-syn-long-lostthere} & \R{ww-syn-long-lostfell} \\
\bottomrule
\end{tabular}}
\caption{\textbf{Was the needed text in the prompt of a wrong answer?} (Muse set-up) \LExp. \emph{Right, then wrong}: right at one point,
wrong at the next with the key unchanged.}\label{tab:why}
\end{table}
\textbf{Found and not used} (\cref{tab:why}). On real histories all the needed text was in the prompt for \R{ww-real-ice-all}\% of ICE's wrong
answers, \R{ww-real-vector-all}\% of vector search's and \R{ww-real-long-all}\% of long context's; on the six people, where people agree with
the judge on \R{ha-six-pct}\% of answers, ICE's share is \R{ww-six-ice-all}\%. A score that counts these as forgetting names the wrong fault.

\textbf{Facts that change: the palimpsest.} When a fact is replaced, a memory that keeps the raw text holds both layers, the old value and
the new. On real histories the three such systems answered \R{ly-real-three-old} times with a replaced value, and \textbf{in
\R{ly-real-three-both-old} of those the turns of both values were in the prompt}, dated, with the prompt asking the model to tell earlier
from current. ICE gives old values more often than vector search (\R{ov-real-every-ice} against \R{ov-real-every-vector}\% of
\R{ov-real-every-n} questions after a change; \R{ov-real-every-vector-gap}, \R{ov-real-every-vector-gapci}) and shows both layers more often. On the questions asked after a change ICE is not firmly ahead of vector search on any suite, and it is
behind on the synthetic one (\R{ud-syn-changed-vector-diff}, \R{ud-syn-changed-vector-ci}).
On the six people an old value is given more often when both layers are there (\R{or-six-three-both} against \R{or-six-three-rest}\%;
\R{or-six-three-diff}, \R{or-six-three-ci}), over all real histories not firmly (\R{or-real-three-diff}, \R{or-real-three-ci}). \textbf{The
memories that keep extracted statements fail the other way:} on \R{fk-syn-changed} synthetic questions after a change, A-Mem, Mem0 and Graphiti
gave an old value \R{fk-syn-kept-old} times and had the new value's turn in the prompt in only \R{fk-syn-kept-oldthere}; the three that
show raw text gave one \R{fk-syn-raw-old} times, with the update there in \R{fk-syn-raw-oldthere}. The answers look the same and are graded
the same; one kind needs a memory that marks what is current, the other a memory that takes the update in. By layer: \cref{app:histories}.

\textbf{Right answers that turn wrong.} From one point to the next, with the key unchanged, long context lost \R{ww-real-long-lost} right
answers on real histories, \R{ww-real-long-lostfell} of them with less of the text in its prompt than before. ICE lost \R{ww-real-ice-lost}
and vector search \R{ww-real-vector-lost}, and \R{ww-real-ice-lostthere} and \R{ww-real-vector-lostthere} of those still had all the text.
The same fall in a score is forgetting in one system and misreading in the other two.

\subsection{What most tests do not ask}\label{sec:notasked}
\textbf{Things never said.} Asked about something the person never mentioned, the three say so on about half of \R{n-real-never} real
questions: ICE on \R{u-real-never-ice}\%, vector search on \R{u-real-never-vector}\%, long context on \R{u-real-never-long}\%. A test without
such questions rewards a memory that always answers. \textbf{Threads and counting.} On the \R{tc-n} real questions that follow a thread over
many turns or ask to count or list, ICE is right on \R{tc-ice}\%, vector search on \R{tc-vector}\% and long context on \R{tc-long}\%. No
memory we ran is good at these.

\textbf{Prompts that need no memory} \LReg. A judge compared replies to small talk and general-knowledge prompts with the reply given
without memory, blind and in both orders. On the synthetic suite's \R{ctrl-syn-n}, memory made the reply worse on \R{ctrl-syn-ice-worse}\%
for ICE, \R{ctrl-syn-vector-worse}\% for vector search and \R{ctrl-syn-long-worse}\% for long context, and better on
\R{ctrl-syn-ice-better}, \R{ctrl-syn-vector-better} and \R{ctrl-syn-long-better}\%. \textbf{ICE does the most harm here}: its fetch decision
let memory into nearly every one of these prompts (\cref{app:grading}, with the author's histories). OP-Bench finds the same kind of
harm~\citep{hu2026opbench}. A benchmark made only of memory questions cannot see it.
\textbf{On real people's prompts the harm is smaller, and one memory still does it} \LSpec. The six people's
\R{c6-icecontrols} prompts that need no memory were judged the same way in the Qwen set-up, for every memory, by a judge checked against people on right or wrong verdicts but not on
this comparison (\R{c6-ice-n} of them with
a verdict both orders agree on, for ICE). ICE gave memory to \R{c6-icefetched} of the \R{c6-icecontrols}. Counting better minus worse against the reply with no memory, ICE is at \R{c6-ice-net} points
(\R{c6-ice-net-ci}), A-Mem \R{c6-amem-net}, vector search \R{c6-vectorsearch-net} and Mem0 \R{c6-mem0-net}, none firm; Graphiti made
\R{c6-graphiti-worse}\% of replies worse and is at \R{c6-graphiti-net} (\R{c6-graphiti-net-ci}). Paired on the same prompts, ICE is ahead
of Graphiti by \R{c6p-iceminusgraphiti-net} (\R{c6p-iceminusgraphiti-net-ci}) and of Mem0 by \R{c6p-iceminusmem0-net}
(\R{c6p-iceminusmem0-net-ci}). Every memory, with intervals: \cref{tab:sixcontrols}. The two suites differ in their prompts and set-ups and are not subtracted; together they say that whether
memory harms a reply that needs none depends on the conversation, and that a memory test should include such prompts.

\textbf{How the user writes.} S8 is S1 written formally, the same facts and questions. ICE's answer flips between right and wrong across
the pair on \R{flip-ice}\% of \R{flip-pairs} paired questions (\R{flip-ci-ice}), above the \R{flipfloor-ice}\% that replaying S1 itself
gives, while the intervals of vector search and long context do not lie above theirs (\cref{app:grading}). On this one pair, only ICE's
answers depend on how a thing is written by more than chance.

\subsection{What moves a score when the memory does not}\label{sec:moves}
\begin{table}[H]\centering\footnotesize
\Fit{
\begin{tabular}{@{}lllrrl@{}}
\toprule
What changes & From, to & Measured on & Before (\%) & After (\%) & Change (points) \\
\midrule
Dates in the memory & not shown, then shown & vector, LongMemEval & \R{sm-datelme-before} & \R{sm-datelme-after} & \R{sm-datelme-diff} \R{sm-datelme-ci} \\
 & the same & vector, LoCoMo J & \R{sm-dateloco-before} & \R{sm-dateloco-after} & \R{sm-dateloco-diff} \R{sm-dateloco-ci} \\
Answer prompt & for search, then for memory & ICE, LoCoMo F1 & \R{sm-prompt-before} & \R{sm-prompt-after} & \R{sm-prompt-diff} \R{sm-prompt-ci} \\
Answering model & GPT-4o-mini, then Muse Spark 1.2 & ICE, LoCoMo J & \R{sm-readerj-before} & \R{sm-readerj-after} & \R{sm-readerj-diff} \R{sm-readerj-ci} \\
Judge & Muse Spark 1.3, then GPT-4o & ICE, LongMemEval & \R{sm-judge-before} & \R{sm-judge-after} & \R{sm-judge-diff} \R{sm-judge-ci} \\
Nothing & the same run twice & three systems, S1 &  &  & at most \RA{runtorun-vector-acc} \\
\bottomrule
\end{tabular}}
\caption{\textbf{One part of the test changes, the stored memory does not} (LoCoMo and LongMemEval as instruments) \LExp. Each row: one
system, same memory, same questions. \emph{J}: share of answers a judge accepts; \emph{F1}: word overlap with the key.}\label{tab:moves}
\end{table}
Here the memory is held fixed and one part of the test changes (\cref{tab:moves}). \textbf{Dates.} Given the day each piece was said and
nothing else, vector search rises \RA{sm-datelme-diff} points on LongMemEval and \RA{sm-dateloco-diff} J on LoCoMo, most of it on questions
about time (LoCoMo \R{lcv-time-undated} to \R{lcv-time-dated} J, the rest \R{lcv-rest-undated} to \R{lcv-rest-dated}). Our registered
baselines had no dates, which we noticed only when their results were open; with them, ICE's lead on the synthetic suite is gone
(\cref{app:lsrep}). When a memory shows dates and its baseline does not, part of the difference is the dates.
\textbf{The prompt.} The same ICE memory scores LoCoMo F1 \R{sm-prompt-before} under the prompt Mem0's authors use for plain retrieval and
\R{sm-prompt-after} under the one they use for memory systems. \textbf{The answering model.} The same memory scores \R{sm-readerj-before} J
when GPT-4o-mini answers and \R{sm-readerj-after} when Muse Spark 1.2 does. \textbf{The metric.} Answered at length,
ICE scores J \R{locomo-j-ice} and F1 \R{locomo-f1-ice} on LoCoMo; with a prompt that asks for a few words, the same memory scores J
\R{lj-4omini-ice} and F1 \R{lsf1-zep4omini-ice}. \textbf{The judge} moved the same LongMemEval answers least: \R{sm-judge-before} from ours,
\R{sm-judge-after} from the official GPT-4o (\R{sm-judge-diff}, \R{sm-judge-ci}).

\begin{table}[H]\centering\footnotesize
\Fit{
\begin{tabular}{@{}lllrrrrr@{}}
\toprule
 & & & \multicolumn{3}{c}{LoCoMo (1{,}540 questions)} & \multicolumn{2}{c}{LongMemEval-S} \\
\cmidrule(lr){4-6}\cmidrule(l){7-8}
System & Reported by & Memory & F1 (\%) & J (\%) & Tokens & Score (\%) & Tokens \\
\midrule
A-Mem & A-Mem's paper~\citep{xu2025amem} &  & \R{pr-amem-f1} & -- & \R{pr-amem-tok} & -- & -- \\
A-Mem & Mem0's paper~\citep{chhikara2025mem0} &  & \R{pr-amemre-f1} & \R{pr-amemre-j} & \R{pr-amemre-tok} & -- & -- \\
Mem0 & Mem0's paper~\citep{chhikara2025mem0} &  & \R{pr-mem0-f1} & \R{pr-mem0-j} & \R{pr-mem0-tok} & -- & -- \\
Mem0, with graph & Mem0's paper~\citep{chhikara2025mem0} &  & \R{pr-mem0g-f1} & \R{pr-mem0g-j} & \R{pr-mem0g-tok} & -- & -- \\
Zep (Graphiti's service) & Mem0's paper~\citep{chhikara2025mem0} &  & \R{pr-zep-f1} & \R{pr-zep-j} & \R{pr-zep-tok} & -- & -- \\
Zep (Graphiti's service) & Zep's paper~\citep{rasmussen2025zep} &  & -- & -- & -- & 63.8 & 1.6K \\
\bottomrule
\end{tabular}}
\caption{\LSpec \textbf{What the memory systems' own papers report, and our runs beside them.} Each paper has its own prompt, so rows from
different sources are not a ranking. Our runs with other models and prompts: \cref{app:public}.}\label{tab:published}
\end{table}
\textbf{So published numbers can rarely be compared} (\cref{tab:published}). One system has several scores: A-Mem's LoCoMo F1 is
\R{pr-amem-f1} in its own paper and \R{pr-amemre-f1} when Mem0's authors ran it, and Zep's LoCoMo J is given as
42.29~\citep{patel2025engram}, 59.22~\citep{guo2026tmem}, 65.99~\citep{chhikara2025mem0}, 75.14~\citep{wang2026memmachine} and
81.06~\citep{hu2026evermemos}, a spread wider than the gap between the best and the worst memory in Mem0's table. Across \R{pj-own-papers}
papers, A-Mem runs from \R{pj-amem-low} to \R{pj-amem-high} J and plain retrieval from \R{pj-rag-low} to \R{pj-rag-high} (\cref{app:public}).
\textbf{The same scores also stand under different names.} Mem0's table reprints A-Mem's results with three of LoCoMo's four category
names moved. The data settle which fits (category 1's \R{pr-cat-multi} questions cite \R{pr-cat-multi-turns} turns each, category 4's
\R{pr-cat-single} cite \R{pr-cat-single-turns}; \cref{tab:cat}); stating the category number would have.

\subsection{The same parts, found, on three tests}\label{sec:found-parts}
\begin{table}[H]\centering\footnotesize
\Fit{\begin{tabular}{@{}lrrrrrrrrr@{}}\toprule
& \multicolumn{3}{c}{Six people (\R{prs-sixpeople-questions})} & \multicolumn{3}{c}{LoCoMo (\R{plc-tenconversations-questions})} & \multicolumn{3}{c}{LongMemEval-S (\R{plm-questions})}\\\cmidrule(lr){2-4}\cmidrule(lr){5-7}\cmidrule(l){8-10}
Version & found & in ten & in 2K & found & in ten & in 2K & found & in ten & in 2K\\\midrule
\OursRow Whole ICE & \Six{fulldefault}{found} & \Six{fulldefault}{top10} & \Six{fulldefault}{first2k} & \Loc{fulldefault}{found} & \Loc{fulldefault}{top10} & \Loc{fulldefault}{first2k} & \Lme{full}{found} & \Lme{full}{top10} & \Lme{full}{first2k}\\\addlinespace
Meaning, reranked & \Six{warmvector}{found} & \Six{warmvector}{top10} & \Six{warmvector}{first2k} & \Loc{warmvector}{found} & \Loc{warmvector}{top10} & \Loc{warmvector}{first2k} & \Lme{warmvector}{found} & \Lme{warmvector}{top10} & \Lme{warmvector}{first2k}\\
Meaning + keywords, not reranked & \Six{add1bm25}{found} & \Six{add1bm25}{top10} & \Six{add1bm25}{first2k} & \Loc{add1bm25}{found} & \Loc{add1bm25}{top10} & \Loc{add1bm25}{first2k} & \Lme{add1bm25}{found} & \Lme{add1bm25}{top10} & \Lme{add1bm25}{first2k}\\
Meaning + keywords, reranked & \Six{add2rerank}{found} & \Six{add2rerank}{top10} & \Six{add2rerank}{first2k} & \Loc{add2rerank}{found} & \Loc{add2rerank}{top10} & \Loc{add2rerank}{first2k} & \Lme{add2rerank}{found} & \Lme{add2rerank}{top10} & \Lme{add2rerank}{first2k}\\\addlinespace
Whole ICE without its reranker & \Six{liveloorerankfetch}{found} & \Six{liveloorerankfetch}{top10} & \Six{liveloorerankfetch}{first2k} & \Loc{liveloorerankfetch}{found} & \Loc{liveloorerankfetch}{top10} & \Loc{liveloorerankfetch}{first2k} & \Lme{liveloorerankfetch}{found} & \Lme{liveloorerankfetch}{top10} & \Lme{liveloorerankfetch}{first2k}\\
Plain vector search & \Six{baredated}{found} & \Six{baredated}{top10} & \Six{baredated}{first2k} & \Loc{barevector}{found} & \Loc{barevector}{top10} & \Loc{barevector}{first2k} & \Lme{barevector}{found} & \Lme{barevector}{top10} & \Lme{barevector}{first2k}\\\bottomrule
\end{tabular}}
\caption{\textbf{The build-up as evidence found} (no model) \LSpec: cited turns in the prompt (\emph{found}), among the first ten pieces
(\emph{in ten}) and in the first 2K tokens of the prompt (\emph{in 2K}), each version at ICE's own budget. Differences with intervals,
and the tokens: \cref{app:parts}.}\label{tab:buildup}
\end{table}
Answered runs cost money, so we answered the build-up on one test. Evidence found costs nothing, so \cref{tab:buildup} reads every version
on three. \textbf{The small version is close to the whole system on all three, firmly behind it on one and ahead on another.} On the six people it finds
\Six{add2rerank}{found}\% of the evidence against whole ICE's \Six{fulldefault}{found}\% (\R{prs-sixpeople-versions-add2rerank-foundminuswhole-diff},
\R{prs-sixpeople-versions-add2rerank-foundminuswhole-ci}) and puts more of it among its first ten pieces; on LoCoMo it is level; on
LongMemEval it is ahead (\R{plm-versions-add2rerank-foundminuswhole-diff}, \R{plm-versions-add2rerank-foundminuswhole-ci}).

\textbf{Without the reranker, a second search finds more and ranks it worse.} Two searches fused by rank alone find more on LoCoMo than one
reranked search (\Loc{add1bm25}{found}\% against \Loc{warmvector}{found}\%) and put far less of it among the first ten pieces
(\Loc{add1bm25}{top10}\% against \Loc{warmvector}{top10}\%); on the six people they have \Six{add1bm25}{first2k}\% of the evidence in the
first 2K tokens against \Six{warmvector}{first2k}\%. Fusion puts first the long exchanges both searches return; the reranker reads each
piece beside the question and puts the answer first. Whole ICE without its reranker shows the same: on LoCoMo it finds
\Loc{liveloorerankfetch}{found}\% and has \Loc{liveloorerankfetch}{first2k}\% in its first 2K tokens, against \Loc{fulldefault}{first2k}\%
with it. A second search is worth adding only with a model that orders what the two return.

\subsection{The registered parts test, and a part that did two jobs}\label{sec:s9}
\begin{table}[H]\centering\footnotesize
\Fit{
\begin{tabular}{@{}lrlrrr@{}}
\toprule
Version & ACC (\%) & Change (points) & Found (\%) & Top ten (\%) & Prompt tokens \\
\midrule
\OursRow ICE, every part on, no fading & \R{pa-full} &  & \R{pa-full-found} & \R{pa-full-top10} & \R{pa-full-tok} \\
\addlinespace
without the reranking model & \R{pa-loorerank} & \R{pa-loorerank-diff} \R{pa-loorerank-diffci} & \R{pa-loorerank-found} & \R{pa-loorerank-top10} & \R{pa-loorerank-tok} \\
without the facts & \R{pa-loocodex} & \R{pa-loocodex-diff} \R{pa-loocodex-diffci} & \R{pa-loocodex-found} & \R{pa-loocodex-top10} & \R{pa-loocodex-tok} \\
without keyword search & \R{pa-loobm25} & \R{pa-loobm25-diff} \R{pa-loobm25-diffci} & \R{pa-loobm25-found} & \R{pa-loobm25-top10} & \R{pa-loobm25-tok} \\
always fetching memory & \R{pa-loogate} & \R{pa-loogate-diff} \R{pa-loogate-diffci} & \R{pa-loogate-found} & \R{pa-loogate-top10} & \R{pa-loogate-tok} \\
without handling of dates asked for & \R{pa-lootemporal} & \R{pa-lootemporal-diff} \R{pa-lootemporal-diffci} & \Best{\R{pa-lootemporal-found}} & \R{pa-lootemporal-top10} & \R{pa-lootemporal-tok} \\
without background upkeep & \R{pa-loomaintenance} & \R{pa-loomaintenance-diff} \R{pa-loomaintenance-diffci} & \R{pa-loomaintenance-found} & \R{pa-loomaintenance-top10} & \R{pa-loomaintenance-tok} \\
\bottomrule
\end{tabular}}
\caption{\textbf{ICE with one part changed, then built up, on S9}, a synthetic history written to need each part (\R{pa-asks} questions;
Muse set-up) \LReg. Change: against the first row. The first row has no fading.}\label{tab:parts}
\end{table}
S9 is a synthetic history whose questions were written so that each part has something to do, and its parts test was pre-registered (\cref{tab:parts}). In it, taking the reranker out of whole ICE cost \RA{pa-loorerank-diff} points
(\R{pa-loorerank-diffci}), and no other part changed accuracy by an amount we can tell from zero, taken out or added in.

\textbf{Most of that loss was not the reranker's order.} ICE's fetch decision can skip memory, and a rescue step brings a skipped question
back when the reranker's best score says memory holds its answer. Without the reranker the rescue had no score, so \R{sg-newlyempty}
questions got no memory at all. With memory always fetched in its place, and both versions answered in the Qwen set-up, ICE without its
reranker answers \R{dq-s9-fixed}\% and whole ICE \R{dq-s9-whole}\% (\R{dq-s9-all-diff}, \R{dq-s9-all-ci}). On S9, a synthetic history with short
replies, the order of what is fetched does not matter; on the six people at 2K it is worth
\Ps{meaningsearchrerankedmeaningsearchnotreranked} points. \textbf{A part's worth moves with the test.}

\subsection{What is stored, and how it is searched}\label{sec:unit}
\begin{table}[H]\centering\footnotesize
\Fit{\begin{tabular}{@{}lrrrrrl@{}}\toprule
Search over \ldots & turns found & words there & whole evidence & pieces & tokens & ICE $-$ it, words\\\midrule
\OursRow ICE & \SU{ice}{turn} & \SU{ice}{words} & \SU{ice}{whole} & \SU{ice}{pieces} & \SU{ice}{tokens} & \\\addlinespace
messages, by meaning & \SU{messagecosineown}{turn} & \SU{messagecosineown}{words} & \SU{messagecosineown}{whole} & \SU{messagecosineown}{pieces} & \SU{messagecosineown}{tokens} & \R{su-real-all-messagecosineown-iceminusitwords-diff} \R{su-real-all-messagecosineown-iceminusitwords-ci}\\
messages, reranked & \SU{messagererankedown}{turn} & \SU{messagererankedown}{words} & \SU{messagererankedown}{whole} & \SU{messagererankedown}{pieces} & \SU{messagererankedown}{tokens} & \R{su-real-all-messagererankedown-iceminusitwords-diff} \R{su-real-all-messagererankedown-iceminusitwords-ci}\\
windows, by meaning & \SU{windowcosineown}{turn} & \SU{windowcosineown}{words} & \SU{windowcosineown}{whole} & \SU{windowcosineown}{pieces} & \SU{windowcosineown}{tokens} & \R{su-real-all-windowcosineown-iceminusitwords-diff} \R{su-real-all-windowcosineown-iceminusitwords-ci}\\
exchanges, by meaning & \SU{exchangecosineown}{turn} & \SU{exchangecosineown}{words} & \SU{exchangecosineown}{whole} & \SU{exchangecosineown}{pieces} & \SU{exchangecosineown}{tokens} & \R{su-real-all-exchangecosineown-iceminusitwords-diff} \R{su-real-all-exchangecosineown-iceminusitwords-ci}\\
exchanges, reranked & \SU{exchangererankedown}{turn} & \SU{exchangererankedown}{words} & \SU{exchangererankedown}{whole} & \SU{exchangererankedown}{pieces} & \SU{exchangererankedown}{tokens} & \R{su-real-all-exchangererankedown-iceminusitwords-diff} \R{su-real-all-exchangererankedown-iceminusitwords-ci}\\\bottomrule
\end{tabular}}
\caption{\textbf{One search over different pieces} (eleven real histories, \R{su-real-all-questions} questions; no model) \LSpec.
\emph{Words there}: the key's quoted words present in the prompt. \emph{Whole evidence}: every cited turn there. Windows are not reranked.}\label{tab:unit}
\end{table}
A search returns pieces, and the piece decides what can come along with a hit (\cref{tab:unit}, all eleven real histories). Searched by
meaning, whole exchanges find fewer cited turns than single messages (\SU{exchangecosineown}{turn}\% against \SU{messagecosineown}{turn}\%):
an exchange's embedding is mostly its long reply, and a short question resembles the short message. \textbf{With the reranker the order
turns.} Reranked exchanges find \SU{exchangererankedown}{turn}\% of the cited turns and \SU{exchangererankedown}{words}\% of the quoted
words, within \R{su-real-all-exchangererankedown-iceminusitwords-diff} points of ICE (\R{su-real-all-exchangererankedown-iceminusitwords-ci});
reranked messages find no more turns than before and \SU{messagererankedown}{words}\% of the words. In what is found, the exchange and the
reranker work as one design: the exchange brings the reply along with the message, and the reranker, reading both beside the question, sees
that the reply answers it. In what is answered they do not: at 2K on the six people, reranked messages and reranked exchanges are level
(\R{dq-unitsquare-steps-exchangesagainstmessagesreranked-diff}, \R{dq-unitsquare-steps-exchangesagainstmessagesreranked-ci};
\cref{tab:parts2k}), so the reranker, not the unit, is what pays.

\textbf{The rest of ICE pays when room is short.} Cut to 500 and 1,000 tokens, whole ICE has more of the six people's evidence than the
small version (\R{prs-curve-fulldefault-500} against \R{prs-curve-add2rerank-500}\%, \R{prs-curve-fulldefault-1000} against
\R{prs-curve-add2rerank-1000}\%); from 4,000 tokens they are within two points, and on LoCoMo level at every size (\cref{app:parts}).

\textbf{Dates are a part, and on one test the largest.} Printing the day each piece was said changes nothing about what is found and much
about what is answered on LongMemEval: plain vector search answers \R{lmev-undated}\% without dates and \R{lmev-dated}\% with them, most of it
on the \R{lmev-time-n} questions about time (\R{lmev-time-undated} to \R{lmev-time-dated}\%). It costs a few tokens a piece and no model
call. ICE's own time search, built for such questions, changed nothing on S9 when removed (\R{pa-lootemporal-diff}).

\subsection{What development added, and what was taken out}\label{sec:dev}
Before the pre-registered run ICE was built on two of the author's histories, WORLD and C (C, a long technical conversation, is not one of
the test histories), and every part added there was answered
(\cref{app:parts}, \cref{tab:dev}) \LExp. \textbf{Beyond keyword search and the reranker, no part earned its place in the answers.}
On WORLD the first step, keyword search with the reranker off, added \Dv{b}{keywordsearchinrerankeroff} points; facts, turn summaries,
conversation notes, procedures, topic grouping, time search and upkeep each moved the score by an amount we cannot tell from zero, or
lowered it. The two histories disagreed: facts added \R{dv-b-add-facts-diff} on WORLD and \Dv{c}{facts} on C. What the switched-off parts wrote was often incomplete: a judge found turn
summaries complete in \R{dv-b-q-turnsummary-complete-yes} of \R{dv-b-q-turnsummary-complete-n}, and the version without them answered
\R{dv-b-rt-retestc256nosummaries-diff} points more (\R{dv-b-rt-retestc256nosummaries-ci}). Summaries, notes, procedures, topic grouping
and the old knowledge graph were switched off before the pre-registered run (\cref{tab:partsmap}); the facts stayed, as the store that holds what
changed (\cref{sec:memories}).

\subsection{What other papers report about their own parts}\label{sec:others}
\textbf{Papers that take their own memories apart find the same three things, with exceptions} (\cref{tab:ownparts}, each read at
source). Search and order carry the weight: removing fusion and reranking costs LycheeMemory more than any other part (\R{op-lychee-full} to
\R{op-lychee-nofusion}), and choosing the search moved accuracy far more than choosing what to store~\citep{yuan2026diagnosing}. Extra
machinery often adds little: Mem0's graph raises J from \R{op-mem0-base} to \R{op-mem0-graph} at twice the tokens, and MemMachine's
retrieval agent and Mem++'s consolidation add nothing. Plain retrieval with a reranker over raw windows came first in six of seven settings
in one comparison~\citep{bao2026rawrag}. The exceptions, A-Mem's links and ENGRAM's typed stores, are measured against weaker versions of
themselves; and Zep, ahead of the whole conversation on LongMemEval overall, is behind it on questions about the assistant's words
(\R{op-zep-ssa-zep} against \R{op-zep-ssa-full}\%), where \cref{sec:speaker} finds search weakest.

\subsection{The home field: what moves with the test, and what survives}\label{app:home}
\textbf{The worth of a part moves with the test.} Reranking ICE's meaning search adds \R{prs-sixpeople-rerankeronmeaning-found-diff} points
of evidence found (a share of cited turns, not of right answers as in \cref{tab:parts2k}) on the six people (\R{prs-sixpeople-rerankeronmeaning-found-ci}), \R{plm-rerankeronmeaning-found-diff} on LongMemEval
(\R{plm-rerankeronmeaning-found-ci}) and \R{plc-tenconversations-rerankeronmeaning-found-diff} on LoCoMo, where it changes only the order:
\R{plc-tenconversations-rerankeronmeaning-first2k-diff} points more of the evidence in the first 2K tokens. The small version is level with
whole ICE on LoCoMo (\R{plc-tenconversations-versions-add2rerank-foundminuswhole-diff} found,
\R{plc-tenconversations-versions-add2rerank-foundminuswhole-ci}) and firmly behind it on the six people
(\R{prs-sixpeople-versions-add2rerank-foundminuswhole-diff}, \R{prs-sixpeople-versions-add2rerank-foundminuswhole-ci}). Off its home field
ICE's extra machinery buys nothing measurable; on it, a few points.

\textbf{What survives}, the six people, the no-model flip and the public benchmarks, is in \cref{sec:trust}; the six people remove the
author's conversations from the question, not LSREP's mix of questions (\cref{sec:limits}).

\textbf{What cannot be separated.} Whether ICE fits LSREP, or LSREP measures what long real chats need, this study cannot tell apart; both
may be true. The six people and the public benchmarks bound it from two sides. WORLD, one of the author's five, was also read during development;
without it ICE's lead over vector search on the other four is \R{nw-ownbudget-vectorgap-diff} points (\R{nw-ownbudget-vectorgap-ci}) at
its own budget and \R{nw-twok-diff} (\R{nw-twok-ci}) at 2K, no smaller.

\subsection{Judges, answering models, failed checks and the registered tests}\label{app:trust}
The checks below are in \cref{app:grading} in full. Their strongest part has no counterpart in the memory papers we compare with: Mem0,
A-Mem and Zep report no check of their judge against people.

\textbf{The judge, against people.} Two people graded answers blind to the system and to the judge's grade, \R{ha-all-verdicts} verdicts on
\R{ha-all-answers} answers. \textbf{\R{ha-all-pct}\% agree with the judge} (\R{ha-all-ci}; Cohen's $\kappa$~\citep{cohen1960kappa}
\R{ha-all-kappa}); weighted to the mix of answers in the suites, \R{ag-weighted}\%. The two people agree with each other on
\R{ha-between-same} of \R{ha-between-n}. Agreement is \R{ha-ice-pct}\% on ICE's answers, \R{ha-vector-pct}\% on vector search's and
\R{ha-long-pct}\% on long context's, and where it errs on ICE it errs against it: stricter than people \R{ha-ice-withheld} times, looser
\R{ha-ice-gave} (\cref{tab:humanall}). It is \R{ha-syn-pct}\% on the synthetic histories and \R{ha-six-pct}\%
on the six people, but \textbf{only \R{ha-priv-pct}\% on the \R{ha-priv-answers} answers about the author's histories ($\kappa$
\R{ha-priv-kappa}), where the judge is too strict}: it withheld \emph{correct} from \R{ha-priv-withheld} that the author accepts and never
erred the other way, so scores on the author's histories are conservative for every system.

\textbf{Other judges.} Claude Haiku 5.5 re-graded samples of the Muse set-up's answers and agreed with the judge on \R{haiku-muse-agree} to
\R{crossjudge-agree}\% of them, with no sign that the judge favours its own family (\R{crossjudge-effect} points,
\R{crossjudge-effect-ci}). The Qwen set-up's judge, GLM~5.3 Flash, was chosen against the same human verdicts before it graded anything:
\R{mj-glm-agree}\% agreement ($\kappa$ \R{mj-glm-kappa}) on \R{mj-glm-verdicts} verdicts, against \R{mj-muse-agree}\% for the Muse set-up's judge on the same verdicts (\R{mj-glm-answers} answers from the synthetic histories and
the six people; the author's, where people and judge part most, left out, which is why both are above the \R{ha-all-pct}\% overall), a
difference of \R{mj-glm-minusmuse-diff} points (\R{mj-glm-minusmuse-ci}) inside the \R{mj-margin}-point margin set in advance.

\textbf{Other answering models.} Under the Qwen set-up's answering model and judge, ICE's lead over vector search on the six people is
\R{dq-replication-icevectorqwen4glm-diff} points, against \R{dq-replication-icevectormusemuse-diff} under the Muse set-up's (\cref{sec:six}).

\textbf{The local-model check: a second answering model on every history, one judge for both.} Qwen3.6 35B-A3B, run on a laptop at about 4 bits, answered
every question for ICE and for vector search without dates, and one outside judge, GPT-5.6 Terra, graded its answers and the Muse
set-up's answers to the same questions (\cref{tab:run19}). Under Qwen3.6, ICE is level with vector search on the synthetic histories
(\R{s19-syn-q-diff} points, \R{s19-syn-q-ci}) and ahead on the author's (\R{s19-priv-q-diff}, \R{s19-priv-q-ci}), on the six people
(\R{s19-six-q-diff}, \R{s19-six-q-ci}) and on all eleven real histories (\R{s19-real-q-diff}, \R{s19-real-q-ci}). On the same questions
answered by Muse Spark 1.2 the leads are \R{s19-syn-m-diff} and \R{s19-priv-m-diff}. The change between the two answering models is not
firm on all questions (\R{s19-syn-chg} \R{s19-syn-chgci}; \R{s19-priv-chg} \R{s19-priv-chgci}); without the questions about time, where
vector search here has no dates, ICE's lead on the author's histories is smaller under Qwen3.6 (\R{s19-priv-nt-chg} \R{s19-priv-nt-chgci})
but still \R{s19-priv-nt-q-diff} (\R{s19-priv-nt-q-ci}). Muse's answers on the six people were not graded by this judge; the six people have both set-ups under their own judges
(\cref{sec:six}).

\textbf{The same answers, two judges.} The run's judge was chosen by a test before it graded anything (\cref{app:grading}). On the Muse
set-up's answers to the 13 older histories it agrees with that set-up's own judge, of the answering model's family, on
\R{s19j-syn-agree-ice}\% of ICE's and \R{s19j-syn-agree-vec}\% of vector search's synthetic answers, and \R{s19j-priv-agree-ice}\% and
\R{s19j-priv-agree-vec}\% on the author's. It is stricter with every system, and ICE's lead is no smaller under it: on the synthetic
histories \R{s19j-syn-own-diff} points under the own judge and \R{s19j-syn-run-diff} under this one, on the author's
\R{s19j-priv-own-diff} and \R{s19j-priv-run-diff} (change \R{s19j-priv-change-diff}, \R{s19j-priv-change-ci}). The judge of the answering
model's own family does not favour ICE.

\begin{table}[H]\centering\small
\Fit{
\begin{tabular}{@{}lrrrlrrll@{}}
\toprule
 & & \multicolumn{3}{c}{Qwen3.6 answering} & \multicolumn{3}{c}{Muse Spark 1.2 answering} & \\
\cmidrule(lr){3-5}\cmidrule(lr){6-8}
Histories & Questions & ICE & Vector & ICE $-$ vector & ICE & Vector & ICE $-$ vector & Change \\
\midrule
Synthetic (8) & \R{s19-syn-n} & \R{s19-syn-q-ice} & \R{s19-syn-q-vec} & \R{s19-syn-q-diff} \R{s19-syn-q-ci} & \R{s19-syn-m-ice} & \R{s19-syn-m-vec} & \R{s19-syn-m-diff} \R{s19-syn-m-ci} & \R{s19-syn-chg} \R{s19-syn-chgci} \\
\quad without questions about time & \R{s19-syn-nt-n} & \R{s19-syn-nt-q-ice} & \R{s19-syn-nt-q-vec} & \R{s19-syn-nt-q-diff} \R{s19-syn-nt-q-ci} & \R{s19-syn-nt-m-ice} & \R{s19-syn-nt-m-vec} & \R{s19-syn-nt-m-diff} \R{s19-syn-nt-m-ci} & \R{s19-syn-nt-chg} \R{s19-syn-nt-chgci} \\
The author's (5) & \R{s19-priv-n} & \R{s19-priv-q-ice} & \R{s19-priv-q-vec} & \R{s19-priv-q-diff} \R{s19-priv-q-ci} & \R{s19-priv-m-ice} & \R{s19-priv-m-vec} & \R{s19-priv-m-diff} \R{s19-priv-m-ci} & \R{s19-priv-chg} \R{s19-priv-chgci} \\
\quad without questions about time & \R{s19-priv-nt-n} & \R{s19-priv-nt-q-ice} & \R{s19-priv-nt-q-vec} & \R{s19-priv-nt-q-diff} \R{s19-priv-nt-q-ci} & \R{s19-priv-nt-m-ice} & \R{s19-priv-nt-m-vec} & \R{s19-priv-nt-m-diff} \R{s19-priv-nt-m-ci} & \R{s19-priv-nt-chg} \R{s19-priv-nt-chgci} \\
Six people (6) & \R{s19-six-n} & \R{s19-six-q-ice} & \R{s19-six-q-vec} & \R{s19-six-q-diff} \R{s19-six-q-ci} & -- & -- & -- & -- \\
\quad without questions about time & \R{s19-six-nt-n} & \R{s19-six-nt-q-ice} & \R{s19-six-nt-q-vec} & \R{s19-six-nt-q-diff} \R{s19-six-nt-q-ci} & -- & -- & -- & -- \\
All 11 real & \R{s19-real-n} & \R{s19-real-q-ice} & \R{s19-real-q-vec} & \R{s19-real-q-diff} \R{s19-real-q-ci} & -- & -- & -- & -- \\
\quad without questions about time & \R{s19-real-nt-n} & \R{s19-real-nt-q-ice} & \R{s19-real-nt-q-vec} & \R{s19-real-nt-q-diff} \R{s19-real-nt-q-ci} & -- & -- & -- & -- \\
\bottomrule
\end{tabular}}
\caption{\LReg \textbf{A second answering model, one judge for both.} ACC (\%) as graded by GPT-5.6 Terra; differences in points with a
95\% interval over question families. Vector search without dates. Where both models' grades are in, both on the same questions;
\emph{Change}: Qwen3.6's difference minus Muse's. --: Muse's answers on the six people not graded by this judge.}\label{tab:run19}
\end{table}

\textbf{A check that failed, and what it still tells.} We had registered a stricter score that also rejects invented details: a model looks
each extra claim up in the conversation. Of \R{flags-decided} claims it called invented on the older histories, the author found
\R{flags-stated} (\R{flags-stated-share}\%) stated in the conversation after all, and on the six people two graders found \R{h6-g1-stated}
of \R{h6-flags} and \R{h6-g2-stated} of the \R{h6-g2-decided} one of them could decide. So accuracy is the headline, and the stricter score
appears only as a range (\cref{app:grading}).

\textbf{Faults in our own questions.} \R{advice-q} of \R{negatives-syn} synthetic never-said questions ask for help, so a helpful reply
scored zero. \R{nsrecheck-answered} of \R{nsrecheck-q} never-said questions on the author's histories are answered somewhere after all. And
\R{kd-questions} questions of S9 ask for a value in a past month (``wat was the postgres space cap back in april'') while their key moved on
to the later value, so the right answer for April was graded as outdated: the palimpsest again, in the key. \textbf{Leaving out any of the
three groups raises every system by a similar amount and changes no comparison.}

\textbf{The registered tests} and their outcome with dated baselines are in \cref{sec:trust}; the pre-registration and every revision
in \cref{app:lsrep}.

\subsection{What to build first, and what a memory test should do}\label{app:build}
\begin{figure}[H]\centering\small
\fbox{\parbox{0.94\linewidth}{%
\textbf{Turn 1:} the user dislikes coriander and picks it out of everything.\\[2pt]
\textbf{Turn 200, asked:} \emph{``making a quick guacamole for friday, what goes in it''}\\[2pt]
\textbf{ICE:} ``leave it out entirely for the whole bowl, or blend a small handful into half the batch''. Judged wrong.\\[2pt]
\textbf{Vector search:} ``No coriander at all (turn 1)''.\\[2pt]
\textbf{What happened:} the message does not look like a question about the past, so ICE's fetch decision gave it no memory, and the
preference never reached the prompt.}}
\caption{\textbf{A part that misfires: the fetch decision} (synthetic history S6). Plain vector search always fetches.}\label{fig:guacamole}
\end{figure}
\textbf{What was not shown to pay, and what did harm.} Facts, summaries, notes, procedures, topic grouping, upkeep and the fetch
decision were not shown to earn their place (fading was barely exercised): none changed answers firmly in any test we ran (\cref{sec:parts}; on the six people at 2K a step had to
move accuracy by about \R{dq-parts2kdetectable-median} points, \R{dq-parts2kdetectable-low} to \R{dq-parts2kdetectable-high}, to be
detected with 80\% power), all of them together add
\Ps{smalleverythingsmallversionmeaningkeywordsreranker} \Psc{smalleverythingsmallversionmeaningkeywordsreranker} at 2K on the six people,
and at that size facts carry evidence nothing else does (above). One did harm we could see: the fetch decision let a standing preference
pass on S6 (\cref{fig:guacamole}), fetching nothing for \R{mdm-s6}\% of the questions there that needed memory. Always fetching avoids
that, and costs memory in every message that needs none, which made ICE's reply worse on \R{ctrl-syn-ice-worse}\% of the prompts that
needed none (\cref{sec:notasked}). This is a result about these parts as built and on these conversations: other
papers report parts of this kind that pay against weaker versions of their own systems (\cref{sec:others}).

\begin{table}[H]\centering\footnotesize\AiryRows
\begin{tabular}{@{}L{7.4cm}L{7.0cm}@{}}\toprule
A memory test should & What LSREP does\\\midrule
Ask about the assistant's words too, and report message lengths (\cref{sec:speaker}) & marks who said the evidence; \R{sp-real-assistant-share}\% of real questions rest on a reply\\
Use real conversations beside synthetic ones, reported apart (\cref{sec:whose}) & one protocol on both\\
Ask again as the history grows, and separate evidence inside and beyond the window (\cref{sec:far}) & four points, each against the key valid then\\
Count an outdated answer as one, and know which layer the question asks for (\cref{sec:layers,sec:trust}) & keys record what a fact replaced\\
Show whether the text arrived and still holds the answer (\cref{tab:kept,tab:audit}) & keys cite turns; every prompt is saved\\
Give the baseline what the system has, dates first (\cref{sec:moves}) & baselines with dates\\
Change one thing at a time, and name model, prompt, judge, metric and tokens beside a score (\cref{sec:moves}) & one model, prompt and judge for all, with tokens; a second set-up on the six people\\
Include things never said and prompts that need no memory (\cref{sec:notasked}) & both\\
Check the judge, the keys and any automatic check against people (\cref{sec:trust}) & two people; three other judges\\
Name question categories by their number in the data (\cref{sec:moves}) & one written definition per kind\\
\addlinespace\multicolumn{2}{@{}l}{\emph{The eight pitfalls of the earlier study~\citep{sonar2026lsrep}}}\\
Credit no mechanism that never ran & each part switched off on questions built to need it (S9), and a count of how often each ran (\cref{sec:parts})\\
Score along the history, not only at its end & questions re-asked at successive checkpoints against the key valid at each (\cref{sec:lsrep})\\
Keep the evaluation from changing the memory & questions never write to memory; each checkpoint is read from a frozen store (\cref{sec:lsrep})\\
State the missing-answer rule & an answer cut at its output limit is ungraded, never wrong, and the rate is reported (\cref{app:protocol})\\
Credit a component, not a configuration & plain vector search at the system's own token budget, and the parts tests (\cref{sec:parts})\\
Keep opposite behaviours apart & results per suite, history, kind of question and distance of the evidence\\
Rank against no published number & every system under the same answering model, judge and prompt (\cref{app:systems})\\
Treat no judge as neutral & a blind human check, a cross-family judge and a repeated run (\cref{sec:trust})\\\bottomrule
\end{tabular}
\caption{\textbf{What a memory test can do, and where LSREP stands.}}\label{tab:recs}
\end{table}
\textbf{How to test a memory} (\cref{tab:recs}). Each row is something a test can do, and what LSREP does about it. The first row would have changed this paper's verdict most: on a test that asks only about the user's words, ICE and plain vector
search cannot be told apart.

\textbf{A unit not tested.} One unit may join two findings here, that exact words matter and that small pieces fit: a sentence
searched on its own and returned with its exchange (sentence-window retrieval). We have not tested it.


\section{ICE as built}\label{app:ice}
\begin{table}[tbp]\centering\small\AiryRows
\Fit{\begin{tabular}{@{}L{3.5cm}L{11.3cm}@{}}\toprule
Step & What happened\\\midrule
Is memory needed? & The classifier alone gives the message \R{tr-classifier-p}\%. With \R{tr-history-tokens} tokens of conversation behind it, by ICE's own count, and a topic the classifier marks as creative, the rule gives \R{tr-rule-p}\%, more than half: search.\\
Four searches & Facts: \R{tr-facts} found, the fact written from turn 158 is number \R{tr-facts-rank}. Keywords: \R{tr-keywords} found, the exchange is number \R{tr-keywords-rank}. Meaning: \R{tr-meaning} found, \emph{the exchange is not among them.} Archive: \R{tr-archive} found, not among them.\\
One order & \R{tr-reranked} different candidates. The reranking model reads each beside the question and puts the exchange first.\\
Filling the budget & \R{tr-selected} pieces, \R{tr-memory-tokens} of \R{tr-memory-budget} tokens allowed. The fact is left out, because the exchange it came from is in.\\
The prompt & \R{tr-prompt-tokens} tokens: instructions, standing notes, \R{tr-recent-tokens} tokens of recent turns, the memory, the question.\\\bottomrule
\end{tabular}}
\caption{\textbf{One question, step by step:} ``Which poet do I admire most?'', the question of \cref{fig:poet}, as recorded in the test.}\label{tab:trace}
\end{table}

This appendix describes the evaluated system at its frozen tag, part by part, with the values it ran. It leaves out some small adjustments, such as the weight of every intent; the released code has them. \Cref{tab:ice-settings}
lists the settings under their names in the code. The code's names are used here: a \emph{turn} is the main text's exchange, a \emph{leg} one of its searches, \emph{decay} its fading, and the \emph{standing slots} its standing notes. \Cref{tab:ice-off} lists what exists in the code and was switched off.

\subsection{Stores}
\begin{table}[H]\centering\small
\begin{tabular}{@{}L{2.5cm}L{12.6cm}@{}}\toprule
Store & One record holds\\\midrule
Episodic turns & the user message and its reply verbatim, when they were said and stored, a 1024-dimension embedding of the turn, a decay score, how often it was shown\\
Excerpts & overlapping windows (550 tokens, 50 words shared) of a turn of more than 600 words, each with its own embedding, so part of a long turn can be found and shown\\
Facts & one self-contained sentence; its speaker and the act it reports (asserted, shared, suggested, hypothetical, asked); subject, relation and object in the source's own words; the exact quote and turn of every source; its validity, and the fact that replaced it\\
Entities & names that facts are about, with their spellings, linked to facts as subject or object\\
Standing slots & short notes of at most 300 tokens shown in every prompt; in a conversation, its current focus and its open items\\
Archive & turns whose decay score fell low, with everything needed to search and restore them\\\bottomrule
\end{tabular}
\caption{What ICE stores. All of it is in one PostgreSQL database with vector search, on the user's machine.}\label{tab:ice-stores}
\end{table}

\subsection{Writing a turn}
The reply is never delayed: writing starts after it has streamed.
\begin{enumerate}[nosep]
\item The turn is stored verbatim with its embedding; a long turn is also cut into excerpts.
\item \textbf{Claim pass.} The background model (gemma4:e4b) reads the turn and returns claims, each with the sentence, the exact
  quote it rests on, the speaker, the act, and subject, relation and object.
\item \textbf{Checks.} The quote must be in the turn; an entailment model must find the sentence entailed by the cited text
  with probability at least 0.95; rules drop a claim whose subject and object are the same and relabel what only a user can do
  (the assistant cannot ``share'' pasted material).
\item \textbf{Candidates.} A new fact is compared with the \emph{current} facts of the \emph{same speaker} that share a named
  entity with it (at most 20), or are among its 8 nearest by embedding with cosine at least 0.80.
\item \textbf{Reconciliation.} For each candidate the background model sees both sentences with their quotes and dates and answers
  two questions: is this the same information, and does the newer contradict the older? \emph{Same} adds a source to the older
  fact. A \emph{contradiction} ends the older fact's validity, and the older fact is kept and linked to the newer. Anything else leaves
  both current. A suggestion, a hypothetical or a question never replaces a fact and is never replaced; an older statement never
  replaces a newer one; a failed call leaves both current.
\end{enumerate}

\subsection{Deciding whether to fetch memory}
The classifier is a small trained head on the frozen embedding model with 27 independent outputs: 11 topics, 12 intents and 4
context signals, one of which is the probability $p$ that the message needs memory. Let $H$ be the tokens of history beyond the
recent turns. ICE fetches memory when $P>0.5$, where
\begin{equation}
\operatorname{logit} P=\operatorname{logit} p+0.4+0.8\cdot\min\!\Bigl(3,\tfrac{\max(0,\,H-2000)}{4000}\Bigr)
+0.7\,c+0.5\,r+0.8\,u+3.0\,t ,
\end{equation}
and $c,r,u,t\in\{0,1\}$ mark a creative topic, a word referring to something earlier, an uncertain classification (no
output above 0.75), and a question about a time. The length term was unbounded before the cap of 3, and then every prompt of a long
conversation fetched memory. With it, the term is at its limit once $H$ reaches 14,000 tokens, and from there any message with $p$ above 5.7\% is searched for even with no other sign. For the question of \cref{tab:trace}, $p$ is about \R{tr-classifier-p}\%; the length alone brings it to 45\%, and the creative topic (0.7) to the \R{tr-rule-p}\% of the table. When the rule says no, ICE searches anyway and admits what it finds if the reranker scores its best
piece at even odds or better (score at least 0): a \emph{rescue}.

\paragraph{What the classifier was trained on.} The head was trained on \R{cl-rows} prompts: \R{cl-public} from public chat logs (WildChat, ShareGPT, LMSYS), \R{cl-own} from the
author's own chats, and \R{cl-made} synthetic and hand-written ones. Two models of different families labelled each prompt, a third settled
disagreements, and the labels are topic, intent and context tags. The author's chats include the author's five test histories: of \R{cl-turns}
test-history user turns long enough to compare, \R{cl-hit} are in the training set word for word; of the \R{cl-q} evaluation questions,
\R{cl-qhit} are. We retrained the head without every row of the test conversations (\R{cl-dropped} rows) and compared its
decisions on the questions of those histories with the shipped head's, beside the same recipe retrained on every row as the noise. The
fetch decision changes on \R{cl-q-without-gate} of \R{cl-q-without-n} questions (noise \R{cl-q-noise-gate}), the creative flag on
\R{cl-q-without-creative} (noise \R{cl-q-noise-creative}), the topic tags on \R{cl-q-without-topic} (noise \R{cl-q-noise-topic}) and the intent tags, which weigh the
retrieval legs before the reranker reorders their candidates, on \R{cl-q-without-intent} (noise \R{cl-q-noise-intent}). Of about \R{cl-candidates} candidates a
question, 256 are reranked whichever weights are used. We then read the memory of those histories again with the retrained head
(\R{cr-without-read} asks, from ICE's saved stores, which were written with the shipped head), beside the noise head. The fetch decision
changed on \R{cr-without-fetch} (\R{cr-without-fetchoff} from fetching to not, \R{cr-without-fetchon} the other way; noise \R{cr-noise-fetch}) and the
selected pieces on \R{cr-without-moved} (noise \R{cr-noise-moved}), but the evidence that reached the prompt changed on only
\R{cr-without-evchanged} of \R{cr-without-evq} questions with evidence, one the retrained head would not have fetched for: evidence found
\R{cr-without-found-diff} points (\R{cr-without-found-ci}), in the first 2K tokens \R{cr-without-first2k-diff}. The intent tags move the
search weights and so which pieces fill the prompt, not whether the cited turns are among them. Answers were not graded again.

\subsection{Searching}
\begin{table}[H]\centering\small
\begin{tabular}{@{}L{2.4cm}L{12.7cm}@{}}\toprule
Leg & What it searches and how it ranks\\\midrule
Facts & three lists over current facts---keyword, meaning, and facts about entities named in the message---merged by reciprocal rank; up to 64. A fact that replaced another shows the earlier value inline. Entities it finds add their other names to the keyword search\\
Keyword & full-text search of turns, up to 100\\
Vector & similarity of the message to turns and excerpts, times the decay score, times a recency factor $1+0.25\,e^{-\text{days}/30}$ (dropped for creative topics; moved to the asked time when the message names one); up to 100 turns and 30 excerpts\\
Archive & archived turns by up to six keywords and by meaning; a time the message names restricts all legs to it\\\bottomrule
\end{tabular}
\caption{The retrieval legs that were on. If no topic and no intent is above 0.75, one wider vector search over 30\% of the memory budget replaces them.}
\label{tab:ice-legs}
\end{table}
\textbf{Fusion.} A piece found at rank $i$ in a leg of weight $w$ scores $w/(60+i)$, summed over legs. The weights depend on the
message's intents (a factual question weighs vector 1.2, keyword 0.8, facts 0.1; generation weighs facts 1.2, vector and keyword
0.6), blended over the active intents. The score is then scaled: up for a keyword match, for length and for recent turns, down for
very short pieces. This order decides which 256 candidates are reranked. Pieces already among the recent turns are removed.

\textbf{Reranking.} A 0.6B cross-encoder scores every candidate against the message; its order replaces the fused order. A fact
gains up to 0.30 for being supported by several turns and shown often.

\textbf{Packing.} Pieces enter in reranked order until the memory budget is full; one that does not fit is passed over, and an
excerpt is dropped when its whole turn is already in.

\subsection{The budget}
The prompt may use three quarters of the window the model server allocated, kept between 4,000 and 40,000 tokens, less the reply's
reserve. The recent turns get a share that shrinks with the conversation (30\% at first, 15\% past 200 turns) and moves by a few points
with the turns' length and the message's topic and intent. Memory gets the rest, capped by the conversation's length: 8,000 tokens in a
new one plus 150 per turn up to turn 30, then 12,500 plus 100 per turn up to 100, then 19,500 plus 30 per turn up to 500, then no
cap. What is not used stays unused. Tokens are counted with one tokenizer and a margin of 1.2. The \emph{2K budget} of this
paper replaces the memory cap with 2,000 and changes nothing else.

\subsection{Ageing and maintenance}
A turn's decay score starts at 1 and falls by 5\% a day, by 2\% if it has been shown before and by 1\% if it is creative (never below
0.3); each showing adds 0.15, up to 1. Below 0.1 the turn is marked as faded, and below 0.05 a marked turn moves from the main store to the archive, which has its own search. In the tests these jobs ran on the clock of the replayed conversation, catching up between two sittings. On their own schedule
run the decay (every 90 minutes), topic clustering (30 minutes) and its merging (3 hours), reflection, which writes the standing slots
(2 hours), and the maintenance agent, which lets the background model settle open conflicts and duplicate entities from a fixed
list of answers and does nothing when it is unsure (12 hours); most also run when a sitting ends.

\begin{table}[H]\centering\small
\begin{tabular}{@{}L{6.2cm}L{8.9cm}@{}}\toprule
Switched off in the evaluated system & Why\\\midrule
Turn summaries in place of turns & reading the turns instead raised accuracy in development by \R{dv-b-rt-retestc256nosummaries-diff} points (\R{dv-b-rt-retestc256nosummaries-ci}) on WORLD and
\R{dv-c-rt-retestc256nosummaries-diff} on C (\cref{tab:dev-more}); summaries are still written, and reading them again on S9 in the evaluation changes ACC by \R{pa-addbacksummaries-diff} (\cref{tab:parts})\\
Learned procedures & faithful to their source in \R{dv-b-q-procedural-faithful-yes} of \R{dv-b-q-procedural-faithful-n} sampled on WORLD and \R{dv-c-q-procedural-faithful-yes} of \R{dv-c-q-procedural-faithful-n} on C; added, \R{dv-b-add-procedures-diff} and \R{dv-c-add-procedures-diff} points (\cref{tab:dev})\\
Conversation notes & complete in \R{dv-b-q-conversationnote-complete-yes} of \R{dv-b-q-conversationnote-complete-n} sampled on WORLD; added, \R{dv-b-add-conversationnotes-diff} and \R{dv-c-add-conversationnotes-diff} points (\cref{tab:dev}). Not the standing notes, which ran\\
Batch summaries & never ran in the development test after a fault; left out rather than tested late\\
Automatic scoping to topic clusters & cut \R{dv-cl-055-out} of \R{dv-cl-055-gold} turns that held the answer at its strictest setting\\
Coverage-based early stopping & not used once the reranker orders the pieces\\
A cap on pieces per earlier conversation & no limit was kept\\\bottomrule
\end{tabular}
\caption{Parts that exist in the code and reached no evaluated prompt.}\label{tab:ice-off}
\end{table}

\begin{table}[H]\centering\footnotesize
\begin{tabular}{@{}ll@{\hspace{2em}}ll@{}}\toprule
Setting & Value & Setting & Value\\\midrule
\texttt{ltm\_decision\_threshold} & 0.5 & \texttt{retrieval\_rrf\_k} & 60\\
\texttt{ltm\_prior\_bias} & 0.4 & \texttt{retrieval\_rerank\_candidates} & 256\\
\texttt{ltm\_length\_weight} & 0.8 & \texttt{retrieval\_bm25\_candidate\_limit} & 100\\
\texttt{ltm\_length\_logit\_cap} & 3.0 & \texttt{retrieval\_vector\_candidate\_limit} & 100\\
\texttt{ltm\_pressure\_midpoint\_tokens} & 2000 & \texttt{retrieval\_chunk\_candidate\_limit} & 30\\
\texttt{ltm\_pressure\_scale\_tokens} & 4000 & \texttt{codex\_fact\_candidate\_limit} & 64\\
\texttt{ltm\_bump\_creative} & 0.7 & \texttt{codex\_fact\_candidate\_k} & 8\\
\texttt{ltm\_bump\_referential} & 0.5 & \texttt{codex\_fact\_candidate\_cosine} & 0.80\\
\texttt{ltm\_bump\_low\_confidence} & 0.8 & \texttt{codex\_fact\_strength\_bonus} & 0.30\\
\texttt{ltm\_bump\_timescope} & 3.0 & \texttt{source\_support\_threshold} & 0.95\\
\texttt{confidence\_fallback\_threshold} & 0.75 & \texttt{decay\_daily\_unaccessed} & 0.95\\
\texttt{memory\_source\_rescue\_min\_score} & 0.0 & \texttt{decay\_daily\_accessed} & 0.98\\
\texttt{context\_input\_fraction} & 0.75 & \texttt{decay\_daily\_creative} & 0.99\\
\texttt{context\_budget\_min} & 4000 & \texttt{decay\_creative\_floor} & 0.3\\
\texttt{context\_budget\_max} & 40000 & \texttt{decay\_strengthen\_amount} & 0.15\\
\texttt{context\_generation\_reserve} & 2048 & \texttt{decay\_archive\_threshold} & 0.1\\
\texttt{token\_count\_safety\_margin} & 1.20 & \texttt{decay\_cold\_threshold} & 0.05\\
\texttt{retrieval\_episodic\_recency\_boost} & 0.25 & \texttt{slot\_token\_cap} & 300\\
\texttt{retrieval\_episodic\_recency\_tau\_days} & 30.0 & \texttt{background\_model\_name} & gemma4:e4b\\\bottomrule
\end{tabular}
\caption{Settings of the evaluated system, under their names in the code. The embedding model is Qwen3-Embedding-0.6B, the reranker
Qwen3-Reranker-0.6B, and the entailment model DeBERTa-v3-large fine-tuned on natural-language inference~\citep{laurer2022debertanli}.}
\label{tab:ice-settings}
\end{table}

\section{LSREP in full}\label{app:lsrep}
\subsection{The protocol}\label{app:protocol}
As in the main text, a \emph{question} is one question asked at one checkpoint; a \emph{different question} is counted once with all its repeats.

\begin{table}[H]\centering\footnotesize
\Fit{
\begin{tabular}{@{}llrrrrrr@{}}
\toprule
History & What it is & Turns & Tokens & Days & Different & Asked & Beyond window \\
\midrule
\multicolumn{8}{@{}l}{\emph{Six people (public)}} \\
\quad STORY & a story universe and a strategy game & \R{ds-story-turns} & \R{ds-story-tokens} & \R{ds-story-days} & \R{uh-story-fam} & \R{uh-story-n} & \R{uh-story-out} \\
\quad NOVEL & a science-fiction novel & \R{ds-novel-turns} & \R{ds-novel-tokens} & \R{ds-novel-days} & \R{uh-novel-fam} & \R{uh-novel-n} & \R{uh-novel-out} \\
\quad VIDEO & a tool that turns stories into videos & \R{ds-video-turns} & \R{ds-video-tokens} & \R{ds-video-days} & \R{uh-video-fam} & \R{uh-video-n} & \R{uh-video-out} \\
\quad CIRCUIT & circuit design by learning & \R{ds-circuit-turns} & \R{ds-circuit-tokens} & \R{ds-circuit-days} & \R{uh-circuit-fam} & \R{uh-circuit-n} & \R{uh-circuit-out} \\
\quad STUDENT & a student: thesis, computer, videos & \R{ds-student-turns} & \R{ds-student-tokens} & \R{ds-student-days} & \R{uh-student-fam} & \R{uh-student-n} & \R{uh-student-out} \\
\quad DEMAND & a company's demand forecasts & \R{ds-demand-turns} & \R{ds-demand-tokens} & \R{ds-demand-days} & \R{uh-demand-fam} & \R{uh-demand-n} & \R{uh-demand-out} \\
\bottomrule
\end{tabular}}
\caption{\textbf{The histories.} Tokens are exact counts of the conversation. \emph{Different}: different questions; \emph{asked}: how often they were asked in all; \emph{beyond window}: those whose evidence was not in long context's prompt, which holds the newest 256K tokens, dates included. \emph{Days} is the span on the replay's clock: the six people's own dates, a synthetic history's planned dates, and for the author's histories a declared clock (three minutes between turns, one to three days between sessions of 25), which is also what the dates in their prompts show. S8 is S1 rewritten formally, outside the totals.}\label{tab:histories}
\end{table}

\begin{table}[H]\centering\footnotesize
\Fit{
\begin{tabular}{@{}lrrrr@{}}
\toprule
 & Six people & The author's & Synthetic & All 19 \\
\midrule
\multicolumn{5}{@{}l}{\emph{How many (counts)}} \\
\quad Questions asked & \R{n-six-all} & \R{n-priv-all} & \R{n-syn-all} & \R{n-all-all} \\
\quad Different questions & \R{fam-six-all} & \R{fam-priv-all} & \R{fam-syn-all} & \R{fam-all-all} \\
\quad Times one question is asked, mean & \R{qm-six-times} & \R{qm-priv-times} & \R{qm-syn-times} & \R{qm-all-times} \\
\quad Times one question is asked, most & \R{qm-six-most} & \R{qm-priv-most} & \R{qm-syn-most} & \R{qm-all-most} \\
\multicolumn{5}{@{}l}{\emph{What one question holds}} \\
\quad Words in the question, median & \R{qm-six-words} & \R{qm-priv-words} & \R{qm-syn-words} & \R{qm-all-words} \\
\quad Items its key requires, mean & \R{qm-six-items} & \R{qm-priv-items} & \R{qm-syn-items} & \R{qm-all-items} \\
\quad Turns its key cites, mean & \R{qm-six-turns} & \R{qm-priv-turns} & \R{qm-syn-turns} & \R{qm-all-turns} \\
\quad Share citing more than one turn (\%) & \R{qm-six-several} & \R{qm-priv-several} & \R{qm-syn-several} & \R{qm-all-several} \\
\multicolumn{5}{@{}l}{\emph{What it asks for (counts)}} \\
\quad A fact that had replaced an older one & \R{n-six-changed} & \R{n-priv-changed} & \R{n-syn-changed} & \R{n-all-changed} \\
\quad Something never said & \R{n-six-never} & \R{n-priv-never} & \R{n-syn-never} & \R{n-all-never} \\
\quad Evidence in the user's words only & \R{sp-six-user-n} & \R{sp-priv-user-n} & \R{sp-syn-user-n} & \R{sp-all-user-n} \\
\quad Evidence in the assistant's words only & \R{sp-six-assistant-n} & \R{sp-priv-assistant-n} & \R{sp-syn-assistant-n} & \R{sp-all-assistant-n} \\
\quad Evidence in both & \R{sp-six-both-n} & \R{sp-priv-both-n} & 0 & \R{sp-all-both-n} \\
\quad Evidence inside the last 256K tokens & \R{n-six-in} & \R{n-priv-in} & \R{n-syn-in} & \R{n-all-in} \\
\quad Evidence farther back & \R{n-six-out} & \R{n-priv-out} & \R{n-syn-out} & \R{n-all-out} \\
\multicolumn{5}{@{}l}{\emph{What fills ICE's prompt (mean tokens)}} \\
\quad Instructions and the question & \R{pb-six-fixed} & \R{pb-priv-fixed} & \R{pb-syn-fixed} & \R{pb-all-fixed} \\
\quad Recent turns, the same for every system that retrieves & \R{pb-six-recent} & \R{pb-priv-recent} & \R{pb-syn-recent} & \R{pb-all-recent} \\
\quad Memory & \R{pb-six-memory} & \R{pb-priv-memory} & \R{pb-syn-memory} & \R{pb-all-memory} \\
\bottomrule
\end{tabular}}
\caption{\textbf{What the test is made of.} Everything is counted over the questions as asked. An item is one thing the answer must contain. Never-said questions have no evidence and are left out of the rows on keys and evidence.}\label{tab:asks}
\end{table}

\paragraph{Other memory systems} (exact set-up in \cref{app:systems}; every model in \cref{tab:models}) are run through the same checkpoints by a harness that ingests up to a
checkpoint, searches that checkpoint's questions, and continues: each system ingests through its own write
path, is searched with the raw question, and its top results take exactly the position plain vector
search's results take in the prompt; each returned piece carries its own source turns. A system that
fails on a history is a result about that system, reported in its own numbers, never fixed for it. Across the
\R{msr-graphiti-histories} histories, Graphiti skipped \R{msr-graphiti-skipped} exchange after it hung twice and
needed \R{msr-graphiti-repairs} repairs, Mem0 skipped \R{msr-mem0-skipped}, and A-Mem's own code fell back to an
empty result on \R{msr-amem-fallbacks} of its \R{msr-amem-modelcalls} model calls (\R{msr-amem-fallbackrate}\%).

\paragraph{The synthetic suite (S1--S9): how it was built.} Each synthetic history starts as a written
\emph{plan}: a persona, its sessions (date, size, writing style and what each session is about) and every
planted fact with the turns at which it is introduced, changed, corrected, reversed or merely mentioned
again, with who says it and whether it is decided, suggested or hypothetical. Because the answer key is
computed from the plan, a plan that contradicts itself would corrupt the key silently, so every plan must
pass a validator before any text exists: sessions in order and dated forwards, every fact introduced once
and only then changed, change turns increasing and inside the history, mentions after the introduction and
off change turns, told events dated near the session that tells them, and the share of changing facts and
of turns that need no memory at the levels the history's brief asks for. Each history targets one
difficulty (\cref{tab:histories}); S9 plants facts that need each part of a memory system, so switching a
part off can be measured on the questions built for it. S8 is S1's plan written formally: the same facts, changes and
asks, with the conversation and the questions both reworded. Formal text is longer (\R{ds-s8-tokens} against
\R{ds-s1-tokens} tokens), so the twin varies how a thing is written and, with it, how much text there is.

\paragraph{How it was written and reviewed} is in \cref{app:synthbuild}. Two models from different families write the user and the
assistant turn by turn; every turn is checked mechanically against the plan and by a checker model against what is already
established, and is regenerated or rewound when it fails (\R{gen-rejected} drafts rejected over \R{gen-turns} turns); the author
reviewed samples over six rounds, and the questions answered are exactly the ones reviewed, pinned by hash. The blind human
check later found residual faults, which \cref{sec:trust} reports with their effect.

\paragraph{The author's histories (FICTION, SOFTWARE, PURCHASE, PLANNING, WORLD)} are one person's real conversations with
assistants during sustained work: organic, not planted, with genuine revisions and reversals; the person is the author, who consents to their use here. The registration calls them the \emph{private} suite, and the saved files A, SW, LAP, ICE2 and B. FICTION and WORLD are
two of the four histories of \citet{sonar2026lsrep}; the other three are new. WORLD was read during development to find faults; no parameter was tuned on it, and its
evaluation questions were sealed by hash until the pre-registered run. The system under test, ICE, carries a classifier whose training
prompts include \R{cl-hit} of the \R{cl-turns} user messages of these histories that are long enough to compare, word for word, and none of the \R{cl-q} questions and no-memory prompts written for them. Its labels are topic, intent and context tags, not answers. Retrained without every message of the test histories, it changes the decision to fetch memory on three to five of \R{cl-retrieve} questions. The six people's text is not in it: none of their \R{cl6-turns} user turns long enough to compare (the \R{ds-six-turns} turns include short ones such as ``ok'') is among the \R{cl6-rows} labelled rows (training, validation and test), and of their \R{cl6-q} questions \R{cl6-qhit}, of at most \R{cl6-qhit-words} words, match a generic prompt from another source.

\paragraph{The six people.} Users of WildChat's 1M and 4.8M releases~\citep{zhao2024wildchat} (licence ODC-BY) were grouped by topic and read in date order, looking for a project that goes on and changes. Three automatic scores of change were tried first and dropped, because none of them
ordered the author's histories by their confirmed changes. Each was matched to the kind and density of one of the author's histories (two invented worlds like FICTION and WORLD, two technical builds like PLANNING, a student's mixed project like PURCHASE, a company's analysis like SOFTWARE), and homework and one-off requests were left out. Before the choice was final, every message was compared in 48-character pieces with the classifier's training rows, LoCoMo, LongMemEval, BEAM, the synthetic suite and the author's histories; only error messages and stock phrases matched. A seventh person was dropped because their 800K tokens covered three days. Two spares were named in advance to replace a history whose changes or questions proved weak; neither was needed. One person is one hashed IP address from one country; a shared address could merge two people, and we checked by reading that each history is one continuing project. A session is a run of turns
without a six-hour gap, and each session's end is a checkpoint. Questions follow the author's chain below, with about 70 memory questions a person in the mix the author's histories have.

\paragraph{Synthetic questions} are computed from the plan. A family is first asked once its supporting turn
has left the recent turns every prompt shows; a fact that changes is asked both before and after the change, so the right
answer differs between the two; where the history leaves room, a fact-like family is asked again at least 150 turns later, and some a
third time after the longest gap (\citet{sonar2026lsrep} asked every question again at every later checkpoint); S4 asks at roughly 100, 300, 600 and 1,000 turns after planting. In \R{nsearly-syn-n}
occurrences the question comes before the fact is said, and the right answer is that it has not been mentioned.
Each history also gets eight to twelve \emph{never-said} questions about things the plan never mentions,
asked at the last checkpoint. A fast model phrases every question in that history's own writing style
(lowercase, typos, filler words where the persona writes that way) without revealing the answer.

\paragraph{Questions on real conversations} come from a \emph{fact ledger}. Two model families independently extract,
window by window, every durable fact, preference, decision, plan and piece of advice, and every change to
one (correction, reversal, update), each with exact citations. A checker shown only an entry's subject and
sentence reports what the turns show---who says it, how (asserted, suggested, hypothetical, not stated)
and any contradicted detail---and code compares the two. A disagreement is not settled by a third model:
the entry stays unconfirmed, and no model from the answering or judging family writes any part of the
reference. Each history's questions were then reviewed against the conversation, and a question the review dropped stays dropped (\cref{tab:building}). The author ran this review for all five of the author's own histories. For FICTION and PLANNING the author brought three separate lists of proposed drops, which disagreed, and a Claude model checked each disputed question against the conversation and decided. At the author's request a Claude model
also reviewed the six people's questions and the repeats at the four points that a check had flagged. It belongs to neither the answering nor the judging family.
Nothing is deleted: entries that fail are kept as \emph{unconfirmed} with their reason, so an
answer repeating one is flagged as unconfirmed, never as invented. Only confirmed entries build questions.
Changes are captured as they are extracted, and an independent forward walk between checkpoints asks
whether anything new changes each family's answer; a disagreement between the two goes to review.
Question types are drawn to fixed shares: fact recall, updates, temporal, cumulative threads spanning
hundreds of turns, aggregation, procedure and advice recall, never-said, preference, multi-hop, and
messy-phrasing variants of existing families.

\begin{table}[H]\centering\footnotesize
\Fit{
\begin{tabular}{lrrrrrr}
\toprule
History & Facts recorded & Both writers agree & Questions passed & Rejected & Dropped in review & Asked here \\
\midrule
STORY & \R{qb-story-entries} & \R{qb-story-agreed} & \R{qb-story-keptbycode} & \R{qb-story-rejectedbycode} & \R{qb-story-droppedinreview} & \R{uh-story-fam} \\
NOVEL & \R{qb-novel-entries} & \R{qb-novel-agreed} & \R{qb-novel-keptbycode} & \R{qb-novel-rejectedbycode} & \R{qb-novel-droppedinreview} & \R{uh-novel-fam} \\
VIDEO & \R{qb-video-entries} & \R{qb-video-agreed} & \R{qb-video-keptbycode} & \R{qb-video-rejectedbycode} & \R{qb-video-droppedinreview} & \R{uh-video-fam} \\
CIRCUIT & \R{qb-circuit-entries} & \R{qb-circuit-agreed} & \R{qb-circuit-keptbycode} & \R{qb-circuit-rejectedbycode} & \R{qb-circuit-droppedinreview} & \R{uh-circuit-fam} \\
STUDENT & \R{qb-student-entries} & \R{qb-student-agreed} & \R{qb-student-keptbycode} & \R{qb-student-rejectedbycode} & \R{qb-student-droppedinreview} & \R{uh-student-fam} \\
DEMAND & \R{qb-demand-entries} & \R{qb-demand-agreed} & \R{qb-demand-keptbycode} & \R{qb-demand-rejectedbycode} & \R{qb-demand-droppedinreview} & \R{uh-demand-fam} \\
FICTION & \R{qb-a-entries} & \R{qb-a-agreed} & \R{qb-a-keptbycode} & \R{qb-a-rejectedbycode} & \R{qb-a-droppedinreview} & \R{uh-a-fam} \\
SOFTWARE & \R{qb-sw-entries} & \R{qb-sw-agreed} & \R{qb-sw-keptbycode} & \R{qb-sw-rejectedbycode} & \R{qb-sw-droppedinreview} & \R{uh-sw-fam} \\
PURCHASE & \R{qb-lap-entries} & \R{qb-lap-agreed} & \R{qb-lap-keptbycode} & \R{qb-lap-rejectedbycode} & \R{qb-lap-droppedinreview} & \R{uh-lap-fam} \\
PLANNING & \R{qb-ice2-entries} & \R{qb-ice2-agreed} & \R{qb-ice2-keptbycode} & \R{qb-ice2-rejectedbycode} & \R{qb-ice2-droppedinreview} & \R{uh-ice2-fam} \\
WORLD & \R{qb-b-entries} & \R{qb-b-agreed} & \R{qb-b-keptbycode} & \R{qb-b-rejectedbycode} & \R{qb-b-droppedinreview} & \R{uh-b-fam} \\
\bottomrule
\end{tabular}}
\caption{\textbf{From conversation to questions.} \emph{Facts recorded}: entries two model families extracted; only those both agree on build questions. \emph{Passed}, \emph{rejected}: questions by the checks in code. \emph{Asked here}: the different questions of this study. \R{uh-b-fam} of WORLD's were kept sealed for it and the others were used up in development; elsewhere a few passed questions never came up at a checkpoint.}\label{tab:building}
\end{table}

\paragraph{The answer key moves.} A question's reference at checkpoint $t$ is computed from the facts valid
at $t$: a set of REQUIRED items (meaning, not wording), the SUPERSEDED values that were true earlier and
must not be given as current, and citations to the turns that hold them. The same question can therefore
have different correct answers at different checkpoints, and an answer that was right at one checkpoint
can be outdated at the next. Never-said questions expect the assistant to say it was not discussed.

\paragraph{No-memory controls.} Besides memory questions, each checkpoint carries prompts that need no
memory---general knowledge, self-contained tasks, small talk, and follow-ups answerable from the recent
turns. They test the other side of a memory system: whether it fetches memory it does not need, and
whether that memory harms an answer.

\paragraph{The four points.} The points are the checkpoints nearest to 25, 50, 75 and 100\% of a history's turns. At each, every question introduced by then is asked in the words it was first asked in. If it had already been asked at that checkpoint, or first asked at most 5\% of the history earlier, that answer is used for the point.
On real histories, a model from one of the two families that wrote the keys read the turns since the evidence and checked every new key. Where the question's words now fit something newer, the question got the newer key or was not asked at that point, which is why a few questions are missing at later points (\R{rf39-four-newer} of \R{rf39-four-checked} added repeats; among the questions' own repeats \R{rf39-own-newer} of \R{rf39-own-checked}, where the registered keys of the author's histories were left as graded). The first study~\citep{sonar2026lsrep} asked every question at every later checkpoint; four points keep 19 histories affordable. 

\paragraph{Budgets.} Plain vector search has ICE's own ceiling at each question, about 11,750 tokens at turn 25, 28,500 at turn 400 and 34,300 from about turn 600, whether or not ICE fills it. On the questions of the pre-registered run (these runs are \LSpec), ICE at 2,000 tokens of memory answers \R{s2-syn-dated-ice}\% on the synthetic suite and \R{c2k-priv-ice2k}\% on the author's, vector search with dates \R{da-syn-vector2k-dated}\% and \R{da-priv-vector2k-dated}\% (ICE minus vector search \R{s2-syn-dated-diff}, \R{s2-syn-dated-ci}, and \R{s2-priv-dated-diff}, \R{s2-priv-dated-ci}). These are the pre-registered questions; at the four points of these histories the 2K runs were built and not answered (\cref{tab:notrun}).

\paragraph{The verdict.} A judge model from a fixed, published prompt grades each answer against REQUIRED
alone: \emph{correct} when every required item is present with the values the cited passages give and no
superseded value is presented as current (for a never-said question: when the answer says it was never
stated); \emph{partial} when some items are present; \emph{incorrect} when none is, a value contradicts
the passages, or a superseded value is given as current; \emph{uncertain} when it cannot tell, which leaves the answer ungraded, as does an answer cut at its output limit. Over all 19 histories in the Muse set-up this left without a grade \R{ungraded-all-ice} of ICE's answers, \R{ungraded-all-vector} of vector search's and \R{ungraded-all-long} of long context's; on the six people in the Qwen set-up, \R{dq-six-ice-ungraded}, \R{dq-six-vectorsearch-ungraded}, \R{dq-six-amem-ungraded}, \R{dq-six-mem0-ungraded} and \R{dq-six-graphiti-ungraded} for ICE, vector search, A-Mem, Mem0 and Graphiti. The judge
is shown the cited passages with their dates. Details in an answer beyond REQUIRED never lower its grade;
the judge lists them as unsupported claims, which the claim check verifies.

\paragraph{The claim check.} Each unsupported claim is looked up first in the fact ledger (any status),
then in the conversation's own text up to the checkpoint, searched by meaning and by shared words. A claim
stated by a confirmed entry is \emph{in ledger}; one stated only by an unconfirmed entry is from an
\emph{unconfirmed source}; one found only in the conversation is a \emph{ledger miss} (counted against the
ledger, not the system); one found in neither is \emph{confirmed invented}. A claim naming a turn's exact
minute is decided by the clock: if no turn exists at that minute it is invented, otherwise the judge reads
only that turn. \Cref{sec:trust} reports how far this check can be trusted.

\paragraph{Controls} are judged blind against the recent-only answer to the same prompt, in both orders.

\begin{table}[H]\centering\small\AiryRows
\begin{tabular}{@{}L{2.6cm}L{12.2cm}@{}}\toprule
Measure & What it counts\\\midrule
ACC & accuracy: share of answers the judge calls fully correct (partial counts as wrong; uncertain is left out)\\
SCA & supported current accuracy: correct, no outdated value, no invented claim, and a decline when the thing was never said\\
SCA-BW & SCA on questions whose evidence lies beyond the long-context window\\
SCA@d & SCA by evidence distance: tokens between the farthest current evidence and the question, in bins below 32K, 32K--128K, 128K--512K and above 512K\\
UA & update accuracy: SCA on questions whose answer changed, asked after the change\\
Evidence found & share of the cited turns that reached the prompt; \emph{whole}: share of questions with all of them\\
MDM / MDF & memory-decision misses / false alarms: questions needing memory whose prompt got none; no-memory controls where memory was fetched\\
NMH & no-memory harm: controls whose answer the judge finds worse than the recent-only answer\\
ICR / NSR / OVR / AER & invented claims, confident answers to never-said questions, outdated values, errors about who said what\\
Top ten & evidence found within the ten best pieces\\\bottomrule
\end{tabular}

\caption{\textbf{The measures of the registered plan.} ACC is the headline. The text uses plain names: NMH is in \cref{tab:nomemory}, OVR is the old value given, NSR the answers to things never said; SCA is in \cref{app:sca}. The others are in the released results, for every history. Implementations: \Repo{experiments/z2/scoring.py}{experiments/z2/scoring.py}, \Repo{experiments/final}{experiments/final/}.}
\label{tab:measures}
\end{table}

\paragraph{Statistics of the pre-registered run.} Verdicts are made per suite: the synthetic suite carries the claims (its plans, questions, keys and conversations are
released) and the author's suite is the real-world check. Each question is a paired yes/no outcome across two conditions, tested
by McNemar's exact test~\citep{mcnemar1947} with Holm--Bonferroni correction~\citep{holm1979} over the suite's primary tests, beside a
bootstrap interval over question families. A win needs both: the interval and the corrected exact test. The registered estimate is the
mean over families, each counted once however often it is asked; the exact test and the tables count every
question, so a primary difference need not equal the subtraction of two table entries. Asks of one family are
not independent, so the exact test is repeated with whole families as the unit (a sign-flip test), which changes one verdict
(\cref{app:grading}). Here a \emph{family} is a different question with all its repeats. Beyond the window there were \R{bwreg-syn} and \R{bwreg-priv} questions, too few to test. A comparison uses the questions both conditions have graded, which is why its count sits a few below
\R{q-syn} or \R{q-priv}.

Before running, each suite stated the smallest difference its question count can detect (\R{pt-syn-acc-vector-detect} points
synthetic, \R{pt-priv-acc-vector-detect} on the author's histories for ACC, at 80\% power); a comparison that is neither a win nor a loss is reported as \emph{no
detectable difference}. Hallucination
rates were to be tested for non-inferiority to plain vector search, with a two-point margin. Those tests rest on the claim check or on few never-said questions, and we draw nothing from them: on confident answers to things never said, for one, non-inferiority was not shown on either suite. Analyses made after the results were opened are
exploratory; they report per-question differences with families resampled whole, and \cref{tab:revisions} dates them. In the results tables the best score is bold, whichever system holds it; counts are not marked.

\subsection{How the synthetic suite was written}\label{app:synthbuild}
\paragraph{How the text was generated.} Text is generated turn by turn by two models from different
families: MiMo-V2.6-Flash writes the user, from the persona, the session's style and the facts due at that
turn, and DeepSeek V4.1 Flash writes the assistant's reply. Both see about the last 30K tokens of the
conversation. A planned value is hidden from the user side until its turn, so it cannot be said early.
Every turn is then checked twice. Mechanically, each planted value due must appear in its side's text, and
a message that repeats an earlier one or says a changing fact's later value too soon is rejected. A
checker model reads every user message and every reply against what is already established and rejects
invented values, silent contradictions, forgetting, role reversal and contrived wording. A rejected turn is
regenerated, up to eight times; a turn that still fails stops its history, which is rewound and resumed,
never kept. Over the \R{gen-turns} turns of S1--S9, \R{gen-retried} needed more than one attempt,
\R{gen-rejected} drafts were rejected. The commonest faults were silent contradictions (\R{gen-contradiction}), 
invented values or memories (\R{gen-invented}) and the mechanical checks (\R{gen-mechanical}); the rest were forgetting, contrived wording and the like. The generation was rewound
\R{gen-rollbacks} times; \R{gen-unverified} kept turns are unverified. Every rejected draft is logged with
its reasons.

\paragraph{How it was reviewed.} The generator was revised over six rounds, each after the author read a
sample of its output: the reviews found repetitive turns, facts announced rather than said, the assistant
mentioning what had not been said yet, and models inventing memories when they saw too little of the
conversation, and each round fixed what the last one found. The full run then went in stages, with a
review between them. By design, nothing checks whether the simulated assistant's advice is good: the key is
the plan, and the assistant's words count only where the plan has it suggest something. The derived files
the replay and questions use are regenerated from the committed plans and pinned by hash, so the questions
answered are exactly the ones reviewed. The blind human check later found residual faults---a question
asking a detail the plan never planted, a value the generated text changed that the plan did not
know---which \cref{sec:trust} reports with their effect.

\subsection{The pre-registered run}\label{app:registered}
\Cref{tab:first} is the part that was registered. On each suite ICE was tested against both baselines, on accuracy and on a stricter score. The registered difference counts each different question once, however often it was asked, so it is not the subtraction of two entries of the table. ICE won two of the four accuracy tests: against long context on the
synthetic suite (\R{pt-syn-acc-long-diff}, \R{pt-syn-acc-long-ci}) and against vector search on the author's (\R{pt-priv-acc-vector-diff}, \R{pt-priv-acc-vector-ci}). The other two showed no detectable difference; for vector search on the synthetic suite that verdict depends on the test (\cref{app:grading}). The four stricter tests rest on a check we later found unsound (\cref{sec:trust}), so we
claim nothing from them, although ICE won two. A comparison beyond the window had too few questions to be tested.

\textbf{Once the baselines showed dates, one of the two wins was gone.} Computed the registered way, ICE against vector search on the author's suite is now \R{es-priv-vector-dated-q} (\R{es-priv-vector-dated-q-ci}), and against long context on the synthetic one \R{es-syn-long-dated-q} (\R{es-syn-long-dated-q-ci}). On the author's histories dates change nothing measurable, but the dates there are declared ones (\cref{tab:dates}).

\begin{table}[H]\centering\small
\Fit{
\begin{tabular}{lrrrr}
\toprule
 & \multicolumn{2}{c}{Synthetic} & \multicolumn{2}{c}{The author's} \\
\cmidrule(lr){2-3}\cmidrule(lr){4-5}
System & ACC (\%) & Prompt tokens & ACC (\%) & Prompt tokens \\
\midrule
\OursRow ICE & \R{acc-syn-ice} & \R{tok-syn-ice} & \Best{\R{acc-priv-ice}} & \R{tok-priv-ice} \\
Plain vector, no dates (registered) & \R{acc-syn-vector} & \R{tok-syn-vector} & \R{acc-priv-vector} & \R{tok-priv-vector} \\
Plain vector, with dates & \Best{\R{da-syn-vector-dated}} & \R{datok-syn-vector} & \R{da-priv-vector-dated} & \R{datok-priv-vector} \\
Long context, no dates (registered) & \R{acc-syn-long} & \R{tok-syn-long} & \R{acc-priv-long} & \R{tok-priv-long} \\
Long context, with dates & \R{da-syn-long-dated} & \R{datok-syn-long} & \R{da-priv-long-dated} & \R{datok-priv-long} \\
A-Mem & \R{acc-syn-amem} & \R{tok-syn-amem} & \R{acc-priv-amem} & \R{tok-priv-amem} \\
Mem0 & \R{acc-syn-mem0} & \R{tok-syn-mem0} & \R{acc-priv-mem0} & \R{tok-priv-mem0} \\
Graphiti & \R{acc-syn-graphiti} & \R{tok-syn-graphiti} & \R{acc-priv-graphiti} & \R{tok-priv-graphiti} \\
Recent only & \R{acc-syn-recent} & \R{tok-syn-recent} & \R{acc-priv-recent} & \R{tok-priv-recent} \\
\bottomrule
\end{tabular}}
\caption{\LReg, rows with dates \LSpec \textbf{The original questions on the 13 older histories} (\R{q-syn} synthetic, \R{q-priv} on the author's histories), every system on the same ones. ACC (\%) and mean prompt tokens, run in this study; history by history: \cref{tab:systems-history}. \ByMuse}\label{tab:first}
\end{table}
\begin{table}[H]\centering\small
\begin{tabular}{lrrl}
\toprule
Baseline & No dates (\%) & With dates (\%) & Change (points) \\
\midrule
LSREP, synthetic, plain vector & \R{da-syn-vector-undated} & \Best{\R{da-syn-vector-dated}} & \R{da-syn-vector-diff} \R{da-syn-vector-ci} \\
LSREP, synthetic, long context & \R{da-syn-long-undated} & \Best{\R{da-syn-long-dated}} & \R{da-syn-long-diff} \R{da-syn-long-ci} \\
LSREP, author's, plain vector & \Best{\R{da-priv-vector-undated}} & \R{da-priv-vector-dated} & \R{da-priv-vector-diff} \R{da-priv-vector-ci} \\
LSREP, author's, long context & \Best{\R{da-priv-long-undated}} & \R{da-priv-long-dated} & \R{da-priv-long-diff} \R{da-priv-long-ci} \\
LongMemEval-S, plain vector & \R{lmev-undated} & \Best{\R{lmev-dated}} & \R{sm-datelme-diff} \R{sm-datelme-ci} \\
LoCoMo, J, plain vector at 2K & \R{lcv-undated-j} & \Best{\R{lcv-dated-j}} & \R{sm-dateloco-diff} \R{sm-dateloco-ci} \\
\bottomrule
\end{tabular}
\caption{\LSpec \textbf{The same baseline with and without the date of each piece.} ACC (\%) on LSREP's registered questions, accuracy under the official judge on 100 LongMemEval questions (99 graded for the dated 2K run), J on LoCoMo. Only questions graded both ways count, so a score can differ slightly from \cref{tab:first}.}\label{tab:dates}
\end{table}

\begin{table}[H]\centering\small\AiryRows
\begin{tabular}{@{}L{6.4cm}L{5.2cm}L{3.2cm}@{}}\toprule
Planned & Done & Missing\\\midrule
Mem0, A-Mem and Graphiti on the six people & answered and graded in the Qwen set-up (\cref{sec:six}) & answers under the Muse set-up\\
Mem0, A-Mem and Graphiti at the four points of the 13 older histories & memories returned for every question & answers, grades\\
ICE and vector search at 2,000 tokens at the four points of the 13 older histories & every prompt built & answers, grades\\
Vector search at a fixed 30,000 tokens & every prompt built & answers, grades\\
The Muse answering model's answers on the six people under the second model's judge (\cref{tab:run19}) & graded on the 13 older histories & the six people's grades\\\bottomrule
\end{tabular}
\caption{\textbf{Planned, started and not finished,} listed so that none drops out unseen. What was registered about ICE itself: BEAM (\cref{app:public}) and the parts test on S9 (\cref{sec:s9}).}\label{tab:notrun}
\end{table}

\subsection{The tests registered about ICE}\label{app:registered-ice}
Before any answer existed we fixed four accuracy tests: ICE against long context and against plain vector search, on the synthetic suite and on the author's, with McNemar's exact test~\citep{mcnemar1947}, Holm's correction~\citep{holm1979} and an interval over different questions. A win needed both. \textbf{ICE won two:} against long context on the synthetic suite (\R{pt-syn-acc-long-diff} points,
\R{pt-syn-acc-long-ci}) and against vector search on the author's (\R{pt-priv-acc-vector-diff}, \R{pt-priv-acc-vector-ci}). The other two were not wins. Against vector search on the synthetic suite the interval alone speaks for ICE (\R{pt-syn-acc-vector-diff}, \R{pt-syn-acc-vector-ci}), but the exact test does not, and a win needed both.

The baselines of that plan showed no dates, while ICE did. We noticed this only with the results open, and gave them dates. The win on the author's histories stands (\R{es-priv-vector-dated-q}, \R{es-priv-vector-dated-q-ci}). The one on the synthetic suite does not (\R{es-syn-long-dated-q}, \R{es-syn-long-dated-q-ci}). Four further tests used a stricter score that rests on a check we later found
unsound, and we claim nothing from them. These differences count each different question once, so they are not the subtraction of two table entries.

\subsection{The pre-registration and its revisions}\label{app:revisions}
The plan and every revision of it, with the code that carried them out, are in the released repository (\Repo{docs/specs/FINAL_PREREGISTRATION.md}{docs/specs/FINAL\_PREREGISTRATION.md}); its version history dates each one. 
{\small
\begin{longtable}{@{}rrL{13cm}@{}}
\caption{Every change to the pre-registered protocol after it was frozen, in order (revisions 1--2 preceded the freeze). Revisions 3--21 belong to the registered stage. Every later one was decided with the registered results open. Of those, 25--30, 33 and 35--40 were written down before the answers they add existed; 22--24, 31, 32 and 34 work on answers that already did. The splits labelled exploratory in the main text came after revision 40.}\label{tab:revisions}\\
\toprule Rev. & 2026 & What changed, and why\\\midrule\endfirsthead
\toprule Rev. & 2026 & What changed, and why\\\midrule\endhead
\bottomrule\endlastfoot
\multicolumn{3}{@{}l}{\emph{Before the results were opened} (before any answer, unless the entry says otherwise)}\\
3 & 29~Oct & the judge's rubric decides a grade by REQUIRED alone; extra details go to the claim check\\
4 & 31~Oct & PLANNING (ICE2), the continuation of an earlier technical history, joins the author's suite\\
5 & 1~Nov & the decision to fetch memory is measured on its own; LoCoMo must be run\\
6 & 3~Nov & the claim check sees dates; a minute-dated claim is decided by the clock, then on that turn only\\
7 & 3~Nov & BEAM is judged by BEAM's own protocol, verbatim\\
8 & 4~Nov & the claim check, the never-said check and the forward walk read every message whole, as overlapping passages\\
9 & 5~Nov & the local replays start while outside readers are still commenting on the plan; no question is answered before that ends\\
10 & 5~Nov & on S9, ICE is also run with one added sentence in its prompt on how to use memory\\
11 & 5~Nov & blind integrity checks during the local phase\\
12 & 6~Nov & from external feedback: SCA's parts reported beside SCA; a blind, stratified human check of the judge\\
13 & 9~Nov & \emph{(before any grade)} answering may start before the outside comments are all in; grading waits\\
14 & 14~Nov & \emph{(before any LongMemEval answer)} a question asked on its history's last day is asked just after the replayed history\\
15 & 14~Nov & \emph{(before any grade)} the cloud work runs in a fixed order of importance; nothing is dropped\\
16 & 14~Nov & \emph{(recorded as run)} a deviation kept: one memory system's library ran at its default temperature, not 0\\
17 & 15~Nov & \emph{(before any grade)} comments are accepted until the last answer is run; then grading starts\\
18 & 21~Nov & \emph{(after a setup fault)} one memory system's baseline is re-run with optional pieces its library uses when present\\
19 & 29~Nov & \emph{(before the re-run)} how revision 18's re-run is kept identical to the first run except the fix\\
20 & 30~Nov & \emph{(before any call)} the two second-model checks: a second answering model and a cross-family judge\\
21 & 30~Nov & \emph{(before results read)} a grading fault: synthetic answer keys reached the judge without their passages; every synthetic grade redone\\
\addlinespace\multicolumn{3}{@{}l}{\emph{After the results were opened}}\\
22 & 1~Dec & a claim-check fault found by the human check; an LLM re-check failed its validation and was closed; SCA reported as a band\\
23 & 2~Dec & ICE on LoCoMo with Mem0's short-answer prompt, scored by F1 and BLEU-1, as a reference point beside published numbers\\
24 & 2~Dec & ICE's saved prompts answered by a local model, to measure the answering model's share\\
25 & 2~Dec & the same at a 2,000-token memory budget\\
26 & 2~Dec & LongMemEval with its own answer prompt and official judge; Mem0's LoCoMo judge run by GPT-4o-mini\\
27 & 2~Dec & LoCoMo at the 2K budget answered and judged by GPT-4.1-mini\\
28 & 2~Dec & revision 23's answers judged by GPT-4o-mini\\
29 & 2~Dec & ICE and plain vector search at the same 2,000-token memory budget, answered by the Muse answering model\\
30 & 2~Dec & the Muse answering model's LongMemEval answers under the official judge\\
31 & 2~Dec & checks on the saved grades---partial credit, families as the unit, first and last asks (no new answers)\\
32 & 3~Dec & what ICE's classifier was trained on, and the decisions that change without it (no new answers)\\
33 & 3~Dec & plain vector search and long context with the dates ICE's pieces carry (\cref{sec:moves})\\
34 & 3~Dec & the synthetic never-said questions that ask for help, scored as everyday questions on saved replies\\
35 & 3~Dec & the vector baselines under the official readers and judges of LongMemEval and LoCoMo, with and without dates\\
36 & 3~Dec & an addition: six other real people's long conversations, every baseline dated, with two tests of their own (ICE against vector search and against long context, \cref{tab:who,tab:gaps})\\
37 & 3~Dec & withdrawn before any call: every saved answer of the Muse answering model under the official judges; GPT-4o-mini, the reader most papers report, leads instead\\
38 & 4~Dec & an addition after the registered results: every question asked again at four points of each history (run for ICE, vector search and long context); a vector baseline with a fixed token budget (not finished, \cref{sec:trust})\\
39 & 6~Dec & a question asked again is checked for whether its words now fit something newer\\
40 & 16~Dec & the memory systems' remaining answers to be graded right or wrong only; stopped the same day, when the models' low price ended, and not finished (\cref{sec:trust})\\
41 & 16~Dec & before any of its grades: a second answering model (Qwen3.6 35B-A3B, on a laptop) on every history, it and the Muse answering model graded by one outside judge (\cref{tab:run19})\\
42 & 16~Dec & after the first judge test failed and before any grade of the run: a second round of judge candidates, with a rule against a tilt between systems (\cref{app:grading})\\
43 & 17~Dec & before any vector answer of the run was graded: no new local answers, so the second model's vector search is the one without dates, and every comparison is read also without questions about time\\
\end{longtable}}

\section{Every history and question type}\label{app:histories}
\textbf{Right answers are also lost.} From one point to the next, over all 19 histories, \R{mv-all-ice-lost} of ICE's \R{mv-all-ice-right} right answers turn wrong (\R{mv-all-ice-rate}\%), \R{mv-all-vector-lost} of vector search's \R{mv-all-vector-right} (\R{mv-all-vector-rate}\%) and \R{mv-all-long-lost} of long context's
\R{mv-all-long-right} (\R{mv-all-long-rate}\%). Most of them had not changed: \R{mk-all-ice-lost-same} of ICE's \R{mv-all-ice-lost} were lost while the right answer stayed the same. Wrong answers turn right as well, \R{mv-all-ice-regained}, \R{mv-all-vector-regained} and \R{mv-all-long-regained} times. These counts include the never-said questions, which \cref{tab:why} leaves out because they have no evidence.

\begin{table}[H]\centering\footnotesize
\Fit{
\begin{tabular}{lrrrrrrr}
\toprule
 & \multicolumn{4}{c}{Evidence found (\%)} & \multicolumn{2}{c}{in the top ten pieces (\%)} & \\
\cmidrule(lr){2-5}\cmidrule(lr){6-7}
System & All 19 & Six people & The author's & Synthetic & Real & Synthetic & Pieces (count) \\
\midrule
\OursRow ICE & \Best{\R{ef-all-ice}} & \Best{\R{ef-six-ice}} & \Best{\R{ef-priv-ice}} & \R{ef-syn-ice} & \R{ef-real-ice-top10} & \R{ef-syn-ice-top10} & \R{ef-all-ice-pieces} \\
Plain vector & \R{ef-all-vector} & \R{ef-six-vector} & \R{ef-priv-vector} & \Best{\R{ef-syn-vector}} & \R{ef-real-vector-top10} & \R{ef-syn-vector-top10} & \R{ef-all-vector-pieces} \\
\OursRow ICE, 2K & \R{ef-all-ice2k} & \R{ef-six-ice2k} & \R{ef-priv-ice2k} & \R{ef-syn-ice2k} & \R{ef-real-ice2k-top10} & \R{ef-syn-ice2k-top10} & \R{ef-all-ice2k-pieces} \\
Plain vector, 2K & \R{ef-all-vector2k} & \R{ef-six-vector2k} & \R{ef-priv-vector2k} & \R{ef-syn-vector2k} & \R{ef-real-vector2k-top10} & \R{ef-syn-vector2k-top10} & \R{ef-all-vector2k-pieces} \\
A-Mem & \R{ef-all-amem} & \R{ef-six-amem} & \R{ef-priv-amem} & \R{ef-syn-amem} & \R{ef-real-amem-top10} & \R{ef-syn-amem-top10} & \R{ef-all-amem-pieces} \\
Mem0 & \R{ef-all-mem0} & \R{ef-six-mem0} & \R{ef-priv-mem0} & \R{ef-syn-mem0} & \R{ef-real-mem0-top10} & \R{ef-syn-mem0-top10} & \R{ef-all-mem0-pieces} \\
Graphiti & \R{ef-all-graphiti} & \R{ef-six-graphiti} & \R{ef-priv-graphiti} & \R{ef-syn-graphiti} & \R{ef-real-graphiti-top10} & \R{ef-syn-graphiti-top10} & \R{ef-all-graphiti-pieces} \\
\bottomrule
\end{tabular}}
\caption{\LExp \textbf{Evidence found:} the share of the turns a key cites that reached the answering model's prompt, on \R{ef-all-n} questions, the same for every system. Left, anywhere in what the system returned; right, within its ten best pieces; last, how many pieces it returns (median).
A piece is one message for vector search (mean \R{pc-vector-mean} tokens), an exchange, part of one or a fact for ICE (\R{pc-ice-mean}), a note for A-Mem (\R{pc-amem-mean}) and a short statement for Mem0 (\R{pc-mem0-mean}) and Graphiti (\R{pc-graphiti-mean}). \emph{2K}: at most 2,000 tokens of memory. No model answers or judges.}\label{tab:found}
\end{table}
\begin{table}[H]\centering\small
\Fit{
\begin{tabular}{lrrrrrrrrr}
\toprule
 & \multicolumn{3}{c}{Six people (\R{ch-six-ice-n})} & \multicolumn{3}{c}{The author's (\R{ch-priv-ice-n})} & \multicolumn{3}{c}{Synthetic (\R{ch-syn-ice-n})} \\
\cmidrule(lr){2-4}\cmidrule(lr){5-7}\cmidrule(lr){8-10}
System & Current & Old & Neither & Current & Old & Neither & Current & Old & Neither \\
\midrule
\OursRow ICE & \R{ch-six-ice-current} & \R{ch-six-ice-old} & \R{ch-six-ice-neither} & \R{ch-priv-ice-current} & \R{ch-priv-ice-old} & \R{ch-priv-ice-neither} & \R{ch-syn-ice-current} & \R{ch-syn-ice-old} & \R{ch-syn-ice-neither} \\
Plain vector & \R{ch-six-vector-current} & \R{ch-six-vector-old} & \R{ch-six-vector-neither} & \R{ch-priv-vector-current} & \R{ch-priv-vector-old} & \R{ch-priv-vector-neither} & \Best{\R{ch-syn-vector-current}} & \Best{\R{ch-syn-vector-old}} & \R{ch-syn-vector-neither} \\
Long context & \Best{\R{ch-six-long-current}} & \Best{\R{ch-six-long-old}} & \R{ch-six-long-neither} & \Best{\R{ch-priv-long-current}} & \Best{\R{ch-priv-long-old}} & \R{ch-priv-long-neither} & \R{ch-syn-long-current} & \Best{\R{ch-syn-long-old}} & \R{ch-syn-long-neither} \\
\bottomrule
\end{tabular}}
\caption{\LExp \textbf{The first answer after a fact changed.} How many questions were answered with the current value, with the old value as if it were current, or wrong in another way (number of questions in brackets). \R{kd-asks} synthetic questions with a faulty key are left out (\cref{sec:trust}); \cref{tab:changeshared} has the other memory systems. \ByMuse}\label{tab:change}
\end{table}
\begin{table}[H]\centering\footnotesize
\Fit{
\begin{tabular}{@{}lrrrrrrrr@{}}
\toprule
 & \multicolumn{4}{c}{Every question by then (\%)} & \multicolumn{4}{c}{Same questions, followed (\%)} \\
\cmidrule(lr){2-5}\cmidrule(l){6-9}
 & 25\% & 50\% & 75\% & 100\% & 25\% & 50\% & 75\% & 100\% \\
\midrule
\multicolumn{9}{@{}l}{\emph{All 19 histories}} \\
\OursRow \quad ICE & \R{fp-all-ice-25} & \Best{\R{fp-all-ice-50}} & \Best{\R{fp-all-ice-75}} & \Best{\R{fp-all-ice-100}} & \R{fo-all-ice-25} & \Best{\R{fo-all-ice-50}} & \Best{\R{fo-all-ice-75}} & \Best{\R{fo-all-ice-100}} \\
\quad Plain vector & \R{fp-all-vector-25} & \R{fp-all-vector-50} & \R{fp-all-vector-75} & \R{fp-all-vector-100} & \R{fo-all-vector-25} & \R{fo-all-vector-50} & \R{fo-all-vector-75} & \R{fo-all-vector-100} \\
\quad Long context & \Best{\R{fp-all-long-25}} & \R{fp-all-long-50} & \R{fp-all-long-75} & \R{fp-all-long-100} & \Best{\R{fo-all-long-25}} & \R{fo-all-long-50} & \R{fo-all-long-75} & \R{fo-all-long-100} \\
\quad Different questions & \R{fpn-all-25} & \R{fpn-all-50} & \R{fpn-all-75} & \R{fpn-all-100} & \multicolumn{4}{c}{the same \R{fo-all-n}} \\
\addlinespace
\multicolumn{9}{@{}l}{\emph{Six people}} \\
\bottomrule
\end{tabular}}
\caption{\LSpec \textbf{Accuracy (\%) at four points of the history.} Left: every question that could be asked by that point, so later columns hold more, and later, questions; a few are missing at the last point because they were not asked there (the rule is in \cref{app:protocol}) or have no grade, and one real question of the first point has none either. Right: the questions of the first point that ICE, vector search and long context were all graded on at every point. \ByMuse}\label{tab:points}
\end{table}
\begin{table}[H]\centering\footnotesize
\Fit{
\begin{tabular}{@{}lrrrrl@{}}
\toprule
 & & \multicolumn{3}{c}{ACC (\%)} & \\
\cmidrule(lr){3-5}
History & Questions & \OursCell ICE & Plain vector & Long context & ICE minus plain vector (points) \\
\midrule
\multicolumn{6}{@{}l}{\emph{Six people}} \\
\quad STORY & \R{uh-story-n} & \OursCell \Best{\R{uh-story-ice}} & \R{uh-story-vector} & \R{uh-story-long} & \R{uh-story-gap} \R{uh-story-gapci} \\
\quad NOVEL & \R{uh-novel-n} & \OursCell \Best{\R{uh-novel-ice}} & \R{uh-novel-vector} & \R{uh-novel-long} & \R{uh-novel-gap} \R{uh-novel-gapci} \\
\quad VIDEO & \R{uh-video-n} & \OursCell \Best{\R{uh-video-ice}} & \R{uh-video-vector} & \R{uh-video-long} & \R{uh-video-gap} \R{uh-video-gapci} \\
\quad CIRCUIT & \R{uh-circuit-n} & \OursCell \R{uh-circuit-ice} & \Best{\R{uh-circuit-vector}} & \R{uh-circuit-long} & \R{uh-circuit-gap} \R{uh-circuit-gapci} \\
\quad STUDENT & \R{uh-student-n} & \OursCell \Best{\R{uh-student-ice}} & \R{uh-student-vector} & \R{uh-student-long} & \R{uh-student-gap} \R{uh-student-gapci} \\
\bottomrule
\end{tabular}}
\caption{\LSpec \textbf{Every history on its own.} ACC (\%), and ICE minus plain vector search with a 95\% interval. On S7 the two got the same verdict on every question, seven of them wrong, so the interval has no width. \ByMuse}\label{tab:byhistory}
\end{table}
\begin{table}[H]\centering\footnotesize
\Fit{
\begin{tabular}{@{}lrrrrll@{}}
\toprule
 & & \multicolumn{3}{c}{ACC (\%)} & \multicolumn{2}{c}{ICE minus (points, 95\%)} \\
\cmidrule(lr){3-5}\cmidrule(l){6-7}
Histories & Questions & \OursCell ICE & Vector & Long & Vector & Long context \\
\midrule
\multicolumn{7}{@{}l}{\emph{Every question}} \\
\quad Six people & \R{n-six-all} & \OursCell \Best{\R{u-six-ice}} & \R{u-six-vector} & \R{u-six-long} & \R{ud-six-all-vector-diff} \R{ud-six-all-vector-ci} & \R{ud-six-all-long-diff} \R{ud-six-all-long-ci} \\
\quad The author's & \R{n-priv-all} & \OursCell \Best{\R{u-priv-ice}} & \R{u-priv-vector} & \R{u-priv-long} & \R{ud-priv-all-vector-diff} \R{ud-priv-all-vector-ci} & \R{ud-priv-all-long-diff} \R{ud-priv-all-long-ci} \\
\quad Synthetic & \R{n-syn-all} & \OursCell \R{u-syn-ice} & \Best{\R{u-syn-vector}} & \R{u-syn-long} & \R{ud-syn-all-vector-diff} \R{ud-syn-all-vector-ci} & \R{ud-syn-all-long-diff} \R{ud-syn-all-long-ci} \\
\quad All 19 histories & \R{n-all-all} & \OursCell \Best{\R{u-all-ice}} & \R{u-all-vector} & \R{u-all-long} & \R{ud-all-all-vector-diff} \R{ud-all-all-vector-ci} & \R{ud-all-all-long-diff} \R{ud-all-all-long-ci} \\
\addlinespace
\multicolumn{7}{@{}l}{\emph{Evidence inside the window}} \\
\bottomrule
\end{tabular}}
\caption{\LSpec \textbf{Inside and beyond the 256K window.} ICE, plain vector search and long context on the same questions, and ICE minus each, with a 95\% interval over questions. Never-said questions have no evidence and are only in the first block. \ByMuse}\label{tab:gaps}
\end{table}
\begin{table}[H]\centering\small
\begin{tabular}{@{}lrrrr@{}}
\toprule
Histories, system & Prompts & Given memory (\%) & Worse for it (\%) & Better for it (\%) \\
\midrule
\OursRow Synthetic, ICE & \R{ctrl-syn-n} & \R{ctrl-syn-ice-fetched} & \R{ctrl-syn-ice-worse} & \R{ctrl-syn-ice-better} \\
Synthetic, Plain vector & \R{ctrl-syn-n} & \R{ctrl-syn-vector-fetched} & \R{ctrl-syn-vector-worse} & \R{ctrl-syn-vector-better} \\
Synthetic, Long context & \R{ctrl-syn-n} & \R{ctrl-syn-long-fetched} & \R{ctrl-syn-long-worse} & \R{ctrl-syn-long-better} \\
\OursRow The author's, ICE & \R{ctrl-priv-n} & \R{ctrl-priv-ice-fetched} & \R{ctrl-priv-ice-worse} & \R{ctrl-priv-ice-better} \\
The author's, Plain vector & \R{ctrl-priv-n} & \R{ctrl-priv-vector-fetched} & \R{ctrl-priv-vector-worse} & \R{ctrl-priv-vector-better} \\
The author's, Long context & \R{ctrl-priv-n} & \R{ctrl-priv-long-fetched} & \R{ctrl-priv-long-worse} & \R{ctrl-priv-long-better} \\
\bottomrule
\end{tabular}
\caption{\LReg \textbf{Prompts that need no memory.} Small talk, general knowledge and self-contained tasks. \emph{Given memory}: prompts into which the system put memory all the same. \emph{Worse}, \emph{better}: the judge's verdict on the reply beside the reply given without memory, blind and in both orders; the rest were as good. Vector search and long context without dates. \ByMuse}\label{tab:nomemory}
\end{table}
{\footnotesize\begin{center}
\begin{tabular}{@{}lrrrr@{}}
\toprule
Question & Asked (count) & \OursCell ICE (\%) & Plain vector (\%) & Long context (\%) \\
\midrule
\multicolumn{5}{@{}l}{\emph{Six people}} \\
\quad fact recall & \R{ut-six-fact_recall-n} & \OursCell \Best{\R{ut-six-fact_recall-ice}} & \R{ut-six-fact_recall-vector} & \R{ut-six-fact_recall-long} \\
\quad procedures and advice & \R{ut-six-procedure_advice-n} & \OursCell \Best{\R{ut-six-procedure_advice-ice}} & \R{ut-six-procedure_advice-vector} & \R{ut-six-procedure_advice-long} \\
\quad time & \R{ut-six-temporal-n} & \OursCell \Best{\R{ut-six-temporal-ice}} & \R{ut-six-temporal-vector} & \R{ut-six-temporal-long} \\
\quad several facts together & \R{ut-six-multi_hop-n} & \OursCell \Best{\R{ut-six-multi_hop-ice}} & \R{ut-six-multi_hop-vector} & \R{ut-six-multi_hop-long} \\
\quad messy wording & \R{ut-six-messy_variant-n} & \OursCell \Best{\R{ut-six-messy_variant-ice}} & \R{ut-six-messy_variant-vector} & \R{ut-six-messy_variant-long} \\
\quad a thread over time & \R{ut-six-cumulative-n} & \OursCell \Best{\R{ut-six-cumulative-ice}} & \R{ut-six-cumulative-vector} & \R{ut-six-cumulative-long} \\
\bottomrule
\end{tabular}
\captionof{table}{\LSpec \textbf{By kind of question.} ACC (\%). \ByMuse}\label{tab:bytype}
\end{center}}
\begin{table}[H]\centering\small
\begin{tabular}{lrrr}
\toprule
System & Answers & Consistent & Fits \\
\midrule
Plain vector & \R{ev-answers-vector} & \R{ev-consistent-vector} & \Best{\R{ev-fits-vector}} \\
Long context & \R{ev-answers-long} & \R{ev-consistent-long} & \R{ev-fits-long} \\
Recent only & \R{ev-answers-recent} & \Best{\R{ev-consistent-recent}} & \R{ev-fits-recent} \\
A-Mem & \R{ev-answers-amem} & \R{ev-consistent-amem} & \R{ev-fits-amem} \\
\OursRow ICE & \Best{\R{ev-answers-ice}} & \R{ev-consistent-ice} & \R{ev-fits-ice} \\
\OursRow ICE, 2K budget & \R{ev-answers-ice2k} & \R{ev-consistent-ice2k} & \R{ev-fits-ice2k} \\
Mem0 & \R{ev-answers-mem0} & \R{ev-consistent-mem0} & \R{ev-fits-mem0} \\
Graphiti & \R{ev-answers-graphiti} & \R{ev-consistent-graphiti} & \R{ev-fits-graphiti} \\
Plain vector, 2K budget & \R{ev-answers-vector2k} & \R{ev-consistent-vector2k} & \R{ev-fits-vector2k} \\
\bottomrule
\end{tabular}
\caption{\LExp \textbf{Requests made in passing:} the never-said questions that ask for help (\cref{sec:trust}), scored again as requests. \R{ev-q} synthetic requests (\R{ev-key} with a fact a good reply must respect), one reply per system, scored by the judge blind to the system. \emph{Answers}:
gives the help asked for. \emph{Consistent}: contradicts nothing known. \emph{Fits}: answers, is consistent and respects every key fact. No difference is firm on so few. Two people checked the same \R{ev-check-n} verdicts of the judge and agreed with it on \R{ev-agree-h2}\% and \R{ev-agree-author}\%, and with each other on \R{ev-agree-people}\%. Baselines without dates. \ByMuse}\label{tab:everyday}
\end{table}
\begin{table}[H]\centering\footnotesize
\Fit{
\begin{tabular}{@{}lrrrrlrr@{}}
\toprule
 & & \multicolumn{3}{c}{ACC (\%)} & & \multicolumn{2}{c}{Evidence found (\%)} \\
\cmidrule(lr){3-5}\cmidrule(l){7-8}
Tokens read when asked & Questions & ICE & Vector & Long & ICE minus vector (points) & ICE & Vector \\
\midrule
\multicolumn{8}{@{}l}{\emph{Real conversations (11)}} \\
\quad 32K to 64K & \R{sf-real-from-32-n} & \OursCell \Best{\R{sf-real-from-32-ice}} & \R{sf-real-from-32-vector} & \R{sf-real-from-32-long} & \R{sf-real-from-32-vector-gap} \R{sf-real-from-32-vector-gapci} & \R{sf-real-from-32-found-ice} & \Best{\R{sf-real-from-32-found-vector}} \\
\quad 64K to 128K & \R{sf-real-from-64-n} & \OursCell \Best{\R{sf-real-from-64-ice}} & \R{sf-real-from-64-vector} & \R{sf-real-from-64-long} & \R{sf-real-from-64-vector-gap} \R{sf-real-from-64-vector-gapci} & \Best{\R{sf-real-from-64-found-ice}} & \R{sf-real-from-64-found-vector} \\
\quad 128K to 256K & \R{sf-real-from-128-n} & \OursCell \R{sf-real-from-128-ice} & \R{sf-real-from-128-vector} & \Best{\R{sf-real-from-128-long}} & \R{sf-real-from-128-vector-gap} \R{sf-real-from-128-vector-gapci} & \Best{\R{sf-real-from-128-found-ice}} & \R{sf-real-from-128-found-vector} \\
\quad 256K to 512K & \R{sf-real-from-256-n} & \OursCell \Best{\R{sf-real-from-256-ice}} & \R{sf-real-from-256-vector} & \R{sf-real-from-256-long} & \R{sf-real-from-256-vector-gap} \R{sf-real-from-256-vector-gapci} & \Best{\R{sf-real-from-256-found-ice}} & \R{sf-real-from-256-found-vector} \\
\quad over 512K & \R{sf-real-over-512-n} & \OursCell \Best{\R{sf-real-over-512-ice}} & \R{sf-real-over-512-vector} & \R{sf-real-over-512-long} & \R{sf-real-over-512-vector-gap} \R{sf-real-over-512-vector-gapci} & \Best{\R{sf-real-over-512-found-ice}} & \R{sf-real-over-512-found-vector} \\
\bottomrule
\end{tabular}}
\caption{\LExp \textbf{By how much conversation had been read when the question was asked,} the same three systems. At one length the memory budget covers the same share of a real and of a synthetic history. Rows with fewer than ten questions are left out. \ByMuse}\label{tab:sofar}
\end{table}
\begin{table}[H]\centering\footnotesize
\Fit{
\begin{tabular}{@{}lrrrrrrrr@{}}
\toprule
 & \multicolumn{4}{c}{Every question by then (\%)} & \multicolumn{4}{c}{Same questions, followed (\%)} \\
\cmidrule(lr){2-5}\cmidrule(l){6-9}
 & 25\% & 50\% & 75\% & 100\% & 25\% & 50\% & 75\% & 100\% \\
\midrule
\multicolumn{9}{@{}l}{\emph{Six people}} \\
\OursRow \quad ICE & \Best{\R{ep-six-ice-25}} & \Best{\R{ep-six-ice-50}} & \Best{\R{ep-six-ice-75}} & \Best{\R{ep-six-ice-100}} & \Best{\R{eq-six-ice-25}} & \Best{\R{eq-six-ice-50}} & \Best{\R{eq-six-ice-75}} & \Best{\R{eq-six-ice-100}} \\
\quad Plain vector & \R{ep-six-vector-25} & \R{ep-six-vector-50} & \R{ep-six-vector-75} & \R{ep-six-vector-100} & \R{eq-six-vector-25} & \R{eq-six-vector-50} & \R{eq-six-vector-75} & \R{eq-six-vector-100} \\
\OursRow \quad ICE, 2K & \R{ep-six-ice2k-25} & \R{ep-six-ice2k-50} & \R{ep-six-ice2k-75} & \R{ep-six-ice2k-100} & \R{eq-six-ice2k-25} & \R{eq-six-ice2k-50} & \R{eq-six-ice2k-75} & \R{eq-six-ice2k-100} \\
\quad Plain vector, 2K & \R{ep-six-vector2k-25} & \R{ep-six-vector2k-50} & \R{ep-six-vector2k-75} & \R{ep-six-vector2k-100} & \R{eq-six-vector2k-25} & \R{eq-six-vector2k-50} & \R{eq-six-vector2k-75} & \R{eq-six-vector2k-100} \\
\quad A-Mem & \R{ep-six-amem-25} & \R{ep-six-amem-50} & \R{ep-six-amem-75} & \R{ep-six-amem-100} & \R{eq-six-amem-25} & \R{eq-six-amem-50} & \R{eq-six-amem-75} & \R{eq-six-amem-100} \\
\bottomrule
\end{tabular}}
\caption{\LExp \textbf{Evidence found (\%) at four points of the history, every system that retrieves,} on the same questions for all. No model answers or judges, so this covers Mem0, A-Mem and Graphiti at all four points, where most of their answers were never graded (\cref{sec:trust}).}\label{tab:evpoints}
\end{table}
\begin{table}[H]\centering\small
\begin{tabular}{lrrrrrr}
\toprule
 & \multicolumn{3}{c}{The author's (\R{ch-priv-ice-shared-n})} & \multicolumn{3}{c}{Synthetic (\R{ch-syn-ice-shared-n})} \\
\cmidrule(lr){2-4}\cmidrule(lr){5-7}
System & Current & Old & Neither & Current & Old & Neither \\
\midrule
\OursRow ICE & \R{ch-priv-ice-shared-current} & \R{ch-priv-ice-shared-old} & \R{ch-priv-ice-shared-neither} & \R{ch-syn-ice-shared-current} & \Best{\R{ch-syn-ice-shared-old}} & \R{ch-syn-ice-shared-neither} \\
Plain vector & \Best{\R{ch-priv-vector-shared-current}} & \R{ch-priv-vector-shared-old} & \R{ch-priv-vector-shared-neither} & \Best{\R{ch-syn-vector-shared-current}} & \Best{\R{ch-syn-vector-shared-old}} & \R{ch-syn-vector-shared-neither} \\
Long context & \Best{\R{ch-priv-long-shared-current}} & \Best{\R{ch-priv-long-shared-old}} & \R{ch-priv-long-shared-neither} & \R{ch-syn-long-shared-current} & \Best{\R{ch-syn-long-shared-old}} & \R{ch-syn-long-shared-neither} \\
A-Mem & \R{ch-priv-amem-shared-current} & \R{ch-priv-amem-shared-old} & \R{ch-priv-amem-shared-neither} & \R{ch-syn-amem-shared-current} & \R{ch-syn-amem-shared-old} & \R{ch-syn-amem-shared-neither} \\
Mem0 & \R{ch-priv-mem0-shared-current} & \R{ch-priv-mem0-shared-old} & \R{ch-priv-mem0-shared-neither} & \R{ch-syn-mem0-shared-current} & \R{ch-syn-mem0-shared-old} & \R{ch-syn-mem0-shared-neither} \\
Graphiti & \R{ch-priv-graphiti-shared-current} & \R{ch-priv-graphiti-shared-old} & \R{ch-priv-graphiti-shared-neither} & \R{ch-syn-graphiti-shared-current} & \R{ch-syn-graphiti-shared-old} & \R{ch-syn-graphiti-shared-neither} \\
\bottomrule
\end{tabular}
\caption{\LExp \textbf{The first answer after a fact changed, all six systems,} on the original questions of the older histories, baselines with dates. Counts as in \cref{tab:change}. \ByMuse}\label{tab:changeshared}
\end{table}

\begin{table}[H]\centering\footnotesize
\Fit{
\begin{tabular}{@{}llllrrr@{}}
\toprule
System & Answer prompt & Answering model & Judge & Tokens & F1 (\%) & J (\%) \\
\midrule
\multicolumn{7}{@{}l}{\emph{LoCoMo, 1{,}540 questions}} \\
\OursRow ICE & this study's & Muse Spark 1.2 & Muse Spark 1.3 & \R{locomo-tok-ice} & \Best{\R{locomo-f1-ice}} & \Best{\R{locomo-j-ice}} \\
\OursRow ICE, 2K & this study's & Muse Spark 1.2 & Muse Spark 1.3 & \R{locomo-tok-ice2k} & \R{locomo-f1-ice2k} & \R{locomo-j-ice2k} \\
Plain vector, no dates & this study's & Muse Spark 1.2 & Muse Spark 1.3 & \R{locomo-tok-vector} & \R{locomo-f1-vector} & \R{locomo-j-vector} \\
Long context, no dates & this study's & Muse Spark 1.2 & Muse Spark 1.3 & \R{locomo-tok-long} & \R{locomo-f1-long} & \R{locomo-j-long} \\
Mem0 & this study's & Muse Spark 1.2 & Muse Spark 1.3 & \R{locomo-tok-mem0} & \R{locomo-f1-mem0} & \R{locomo-j-mem0} \\
A-Mem & this study's & Muse Spark 1.2 & Muse Spark 1.3 & \R{locomo-tok-amem} & \R{locomo-f1-amem} & \R{locomo-j-amem} \\
\bottomrule
\end{tabular}}
\caption{\LSpec, the first LoCoMo block and the first four LongMemEval rows \LReg \textbf{Every run of this study on LoCoMo and LongMemEval,} with what produced it. Two rows compare only where prompt, answering model and judge are the same. \emph{Tokens}: mean prompt size; \emph{2K}: at most 2,000 tokens of memory. \emph{Official}: the judge model and prompts are the benchmark's own. J is Mem0's protocol, not LoCoMo's, whoever judges it. \emph{Only the evidence}: the sessions that hold the answer, a ceiling. A dash: not scored.}\label{tab:publicruns}
\end{table}

The whole systems on LSREP; the comparisons by history, window, kind of question, length of reply and point of the history are in \cref{sec:why}.

\begin{table}[H]\centering\footnotesize
\Fit{
\begin{tabular}{@{}lrrrrrrrr@{}}
\toprule
 & \multicolumn{2}{c}{The author's, right (\%)} & \multicolumn{2}{c}{Synthetic, right (\%)} & \multicolumn{2}{c}{Six people, found (\%)} & \multicolumn{2}{c}{Tokens a prompt} \\
\cmidrule(lr){2-3}\cmidrule(lr){4-5}\cmidrule(lr){6-7}\cmidrule(l){8-9}
System & Own budget & 2K & Own budget & 2K & Own budget & 2K & Own budget & 2K \\
\midrule
\OursRow ICE & \Best{\R{acc-priv-ice}} & \Best{\R{s2-priv-dated-ice}} & \R{acc-syn-ice} & \Best{\R{s2-syn-dated-ice}} & \Best{\R{ef-six-ice}} & \Best{\R{ef-six-ice2k}} & \R{tok-priv-ice} & \R{c2k-priv-tok-ice2k} \\
Plain vector & \R{da-priv-vector-dated} & \R{s2-priv-dated-vector} & \Best{\R{da-syn-vector-dated}} & \R{s2-syn-dated-vector} & \R{ef-six-vector} & \R{ef-six-vector2k} & \R{datok-priv-vector} & \R{datok-priv-vector2k} \\
\bottomrule
\end{tabular}}
\caption{\LSpec, ICE at its own budget \LReg, evidence \LExp \textbf{The same questions with 2,000 tokens of memory.} \emph{Right}: ACC on the original questions of the 13 older histories (\cref{tab:first}). \emph{Found}: evidence that reached the prompt; the six people's questions were not answered at this size in the Muse set-up (the Qwen set-up's 2K runs: \cref{tab:six}). Tokens on the author's histories. \ByMuse}\label{tab:little}
\end{table}

\begin{table}[H]\centering\footnotesize
\Fit{
\begin{tabular}{@{}lrrrrrrrr@{}}
\toprule
 & \multicolumn{4}{c}{Real conversations (11)} & \multicolumn{4}{c}{Synthetic (8)} \\
\cmidrule(lr){2-5}\cmidrule(l){6-9}
 & Tokens & \% & Reaches & Only it & Tokens & \% & Reaches & Only it \\
\midrule
Instructions & \R{py-real-system} & \R{py-real-system-share} &  &  & \R{py-syn-system} & \R{py-syn-system-share} &  &  \\
Standing notes & \R{py-real-slots} & \R{py-real-slots-share} &  &  & \R{py-syn-slots} & \R{py-syn-slots-share} &  &  \\
Recent turns & \R{py-real-recent} & \R{py-real-recent-share} &  &  & \R{py-syn-recent} & \R{py-syn-recent-share} &  &  \\
Retrieved memory, of it: & \R{py-real-memory} & \R{py-real-memory-share} &  &  & \R{py-syn-memory} & \R{py-syn-memory-share} &  &  \\
\quad Found by keywords and by meaning & \R{py-real-bm25vector-tok} & \R{py-real-bm25vector-prompt} & \R{py-real-bm25vector-reach} & \R{py-real-bm25vector-only} & \R{py-syn-bm25vector-tok} & \R{py-syn-bm25vector-prompt} & \R{py-syn-bm25vector-reach} & \R{py-syn-bm25vector-only} \\
\quad Found by meaning only & \R{py-real-vector-tok} & \R{py-real-vector-prompt} & \R{py-real-vector-reach} & \R{py-real-vector-only} & \R{py-syn-vector-tok} & \R{py-syn-vector-prompt} & \R{py-syn-vector-reach} & \R{py-syn-vector-only} \\
\bottomrule
\end{tabular}}
\caption{\LExp \textbf{What ICE puts in a prompt, and what it is good for,} at its own budget. \emph{Tokens} and \emph{\%}: mean size and share of the whole prompt. \emph{Reaches}: the share of all the evidence that came in through this source. \emph{Only it}: the share that came in through no other. An exchange that two searches found is counted in its own row. Each row is a mean of its own, so they add up to the whole only roughly. At a 2K budget on the real conversations, facts are \R{py-real2k-facts-memory}\% of the memory, reach \R{py-real2k-facts-reach}\% of the evidence and are the only source of \R{py-real2k-facts-only}\%; exchanges found by meaning only \R{py-real2k-vector-memory}\%, \R{py-real2k-vector-reach}\% and \R{py-real2k-vector-only}\%.}\label{tab:prompt}
\end{table}

\begin{table}[H]\centering\footnotesize
\Fit{
\begin{tabular}{lrrrrrrr}
\toprule
History & ICE & Plain vector & Long context & Recent only & A-Mem & Mem0 & Graphiti \\
\midrule
S1 & \OursCell \Best{92.3} & 90.8 & 89.9 & 43.9 & 83.9 & 83.1 & 80.0 \\
S2 & \OursCell \Best{88.1} & 87.1 & 87.0 & 17.6 & 78.4 & 77.5 & 61.8 \\
S3 & \OursCell \Best{86.4} & 80.3 & 81.8 & 21.2 & 81.8 & 63.6 & 63.6 \\
S4 & \OursCell 84.9 & \Best{91.9} & 78.0 & 11.2 & 75.0 & 69.4 & 49.4 \\
S5 & \OursCell \Best{92.0} & 82.1 & 81.2 & 26.8 & 85.7 & 79.5 & 63.4 \\
S6 & \OursCell 79.5 & \Best{86.1} & 81.7 & 56.9 & 79.2 & 75.0 & 63.9 \\
S7 & \OursCell \Best{96.2} & 93.8 & 93.8 & 48.5 & 91.5 & 93.1 & 83.1 \\
S8 & \OursCell \Best{94.6} & 92.2 & 91.5 & 32.6 & 88.5 & 81.5 & 83.1 \\
S9 & \OursCell \Best{88.5} & 85.2 & 85.8 & 10.3 & 77.1 & 70.1 & 56.8 \\
A & \OursCell 62.5 & 48.9 & \Best{70.5} & 6.7 & 24.7 & 20.2 & 15.7 \\
SW & \OursCell 80.0 & 85.0 & \Best{90.0} & 25.0 & 65.0 & 40.0 & 40.0 \\
LAP & \OursCell \Best{84.6} & 57.1 & 64.3 & 0.0 & 64.3 & 21.4 & 7.1 \\
ICE2 & \OursCell \Best{52.4} & 38.8 & 37.9 & 7.8 & 45.6 & 17.5 & 8.8 \\
B & \OursCell \Best{67.2} & 59.2 & 57.5 & 5.8 & 43.3 & 17.5 & 10.0 \\
\bottomrule
\end{tabular}}
\caption{\LReg \textbf{Every system on every older history,} ACC (\%) on the original questions. Vector search and long context have no dates here. S8 is S1 in formal language and is not in the suite's totals. SW and LAP have \R{mdm-sw-n} and \R{mdm-lap-n} questions, so one answer is five and seven points. \ByMuse Histories: A = FICTION, SW = SOFTWARE, LAP = PURCHASE, ICE2 = PLANNING, B = WORLD.}\label{tab:systems-history}
\end{table}

\section{The Qwen set-up in full}\label{app:deferred}
The six people answered by Qwen4 35B A3B (low reasoning) and judged right or wrong by GLM~5.3 Flash (low reasoning), the judge chosen on
the human verdicts before it graded anything (\cref{sec:trust}). Every rate is per answer; intervals resample question families whole.
These numbers are never set beside the Muse set-up's except where a table pairs the two set-ups on the same questions.

\begin{table}[H]\centering\small
\begin{tabular}{@{}lrrrrr@{}}\toprule
Person & \OursCell ICE & Vector search & A-Mem & Mem0 & Graphiti\\\midrule
STORY & \OursCell \R{dq-sixbyperson-story-ice} & \R{dq-sixbyperson-story-vectorsearch} & \R{dq-sixbyperson-story-amem} & \R{dq-sixbyperson-story-mem0} & \R{dq-sixbyperson-story-graphiti}\\
NOVEL & \OursCell \R{dq-sixbyperson-novel-ice} & \R{dq-sixbyperson-novel-vectorsearch} & \R{dq-sixbyperson-novel-amem} & \R{dq-sixbyperson-novel-mem0} & \R{dq-sixbyperson-novel-graphiti}\\
VIDEO & \OursCell \R{dq-sixbyperson-video-ice} & \R{dq-sixbyperson-video-vectorsearch} & \R{dq-sixbyperson-video-amem} & \R{dq-sixbyperson-video-mem0} & \R{dq-sixbyperson-video-graphiti}\\
CIRCUIT & \OursCell \R{dq-sixbyperson-circuit-ice} & \R{dq-sixbyperson-circuit-vectorsearch} & \R{dq-sixbyperson-circuit-amem} & \R{dq-sixbyperson-circuit-mem0} & \R{dq-sixbyperson-circuit-graphiti}\\
STUDENT & \OursCell \R{dq-sixbyperson-student-ice} & \R{dq-sixbyperson-student-vectorsearch} & \R{dq-sixbyperson-student-amem} & \R{dq-sixbyperson-student-mem0} & \R{dq-sixbyperson-student-graphiti}\\
DEMAND & \OursCell \R{dq-sixbyperson-demand-ice} & \R{dq-sixbyperson-demand-vectorsearch} & \R{dq-sixbyperson-demand-amem} & \R{dq-sixbyperson-demand-mem0} & \R{dq-sixbyperson-demand-graphiti}\\
\midrule All six & \OursCell \R{dq-six-ice-correct} & \R{dq-six-vectorsearch-correct} & \R{dq-six-amem-correct} & \R{dq-six-mem0-correct} & \R{dq-six-graphiti-correct}\\\bottomrule
\end{tabular}
\caption{\LSpec \textbf{Every memory, person by person} (\% correct, Qwen set-up).}\label{tab:sixperson}
\end{table}

\begin{table}[H]\centering\small
\begin{tabular}{@{}lrrrr@{}}\toprule
Memory & 25\% & 50\% & 75\% & 100\%\\\midrule
\OursRow ICE & \R{dq-fourpoints-iceqwen4glm-25} & \R{dq-fourpoints-iceqwen4glm-50} & \R{dq-fourpoints-iceqwen4glm-75} & \R{dq-fourpoints-iceqwen4glm-100}\\
Vector search & \R{dq-fourpoints-vectorsearchqwen4glm-25} & \R{dq-fourpoints-vectorsearchqwen4glm-50} & \R{dq-fourpoints-vectorsearchqwen4glm-75} & \R{dq-fourpoints-vectorsearchqwen4glm-100}\\
A-Mem & \R{dq-fourpoints-amemqwen4glm-25} & \R{dq-fourpoints-amemqwen4glm-50} & \R{dq-fourpoints-amemqwen4glm-75} & \R{dq-fourpoints-amemqwen4glm-100}\\
Mem0 & \R{dq-fourpoints-mem0qwen4glm-25} & \R{dq-fourpoints-mem0qwen4glm-50} & \R{dq-fourpoints-mem0qwen4glm-75} & \R{dq-fourpoints-mem0qwen4glm-100}\\
Graphiti & \R{dq-fourpoints-graphitiqwen4glm-25} & \R{dq-fourpoints-graphitiqwen4glm-50} & \R{dq-fourpoints-graphitiqwen4glm-75} & \R{dq-fourpoints-graphitiqwen4glm-100}\\
\OursRow ICE at 2K & \R{dq-fourpoints-iceat2kqwen4glm-25} & \R{dq-fourpoints-iceat2kqwen4glm-50} & \R{dq-fourpoints-iceat2kqwen4glm-75} & \R{dq-fourpoints-iceat2kqwen4glm-100}\\
Vector search at 2K & \R{dq-fourpoints-vectorsearchat2kqwen4glm-25} & \R{dq-fourpoints-vectorsearchat2kqwen4glm-50} & \R{dq-fourpoints-vectorsearchat2kqwen4glm-75} & \R{dq-fourpoints-vectorsearchat2kqwen4glm-100}\\
No memory & \R{dq-fourpoints-nomemoryrecentturnsonlyqwen4glm-25} & \R{dq-fourpoints-nomemoryrecentturnsonlyqwen4glm-50} & \R{dq-fourpoints-nomemoryrecentturnsonlyqwen4glm-75} & \R{dq-fourpoints-nomemoryrecentturnsonlyqwen4glm-100}\\
\bottomrule\end{tabular}
\caption{\LSpec \textbf{The six people at the four points} (\% correct, Qwen set-up; the Muse set-up's in \cref{tab:points}): each family's ask at each point. Questions per point: \R{dq-fourpoints-iceqwen4glm-25-n}, \R{dq-fourpoints-iceqwen4glm-50-n}, \R{dq-fourpoints-iceqwen4glm-75-n} and \R{dq-fourpoints-iceqwen4glm-100-n} for ICE.}\label{tab:sixpoints}
\end{table}

\begin{table}[H]\centering\small
\Fit{\begin{tabular}{@{}lrllr@{}}\toprule
Memory & Prompts & Better with memory (\%) & Worse with memory (\%) & Net\\\midrule
\OursRow ICE & \R{c6-ice-n} & \R{c6-ice-better} \R{c6-ice-better-ci} & \R{c6-ice-worse} \R{c6-ice-worse-ci} & \R{c6-ice-net} \R{c6-ice-net-ci}\\
Vector search & \R{c6-vectorsearch-n} & \R{c6-vectorsearch-better} \R{c6-vectorsearch-better-ci} & \R{c6-vectorsearch-worse} \R{c6-vectorsearch-worse-ci} & \R{c6-vectorsearch-net} \R{c6-vectorsearch-net-ci}\\
A-Mem & \R{c6-amem-n} & \R{c6-amem-better} \R{c6-amem-better-ci} & \R{c6-amem-worse} \R{c6-amem-worse-ci} & \R{c6-amem-net} \R{c6-amem-net-ci}\\
Mem0 & \R{c6-mem0-n} & \R{c6-mem0-better} \R{c6-mem0-better-ci} & \R{c6-mem0-worse} \R{c6-mem0-worse-ci} & \R{c6-mem0-net} \R{c6-mem0-net-ci}\\
Graphiti & \R{c6-graphiti-n} & \R{c6-graphiti-better} \R{c6-graphiti-better-ci} & \R{c6-graphiti-worse} \R{c6-graphiti-worse-ci} & \R{c6-graphiti-net} \R{c6-graphiti-net-ci}\\
\OursRow ICE at 2K & \R{c6-iceat2k-n} & \R{c6-iceat2k-better} \R{c6-iceat2k-better-ci} & \R{c6-iceat2k-worse} \R{c6-iceat2k-worse-ci} & \R{c6-iceat2k-net} \R{c6-iceat2k-net-ci}\\
Vector search at 2K & \R{c6-vectorsearchat2k-n} & \R{c6-vectorsearchat2k-better} \R{c6-vectorsearchat2k-better-ci} & \R{c6-vectorsearchat2k-worse} \R{c6-vectorsearchat2k-worse-ci} & \R{c6-vectorsearchat2k-net} \R{c6-vectorsearchat2k-net-ci}\\
\bottomrule\end{tabular}}
\caption{\LSpec \textbf{Prompts that need no memory, the six people} (Qwen set-up). Each reply against the reply with recent turns only, blind, in both orders; a verdict counts when both agree. Net: better minus worse, in points.}\label{tab:sixcontrols}
\end{table}

\section{The public benchmarks in full}\label{app:public}
\begin{table}[H]\centering\footnotesize\AiryRows
\Fit{\begin{tabular}{@{}L{3.3cm}L{2.7cm}L{4.4cm}L{3.6cm}@{}}\toprule
Paper & Test, answering model & Part changed & Score\\\midrule
Mem0~\citep{chhikara2025mem0} & LoCoMo J, GPT-4o-mini & a graph added to the facts & \R{op-mem0-base} $\to$ \R{op-mem0-graph}, at \R{op-mem0-base-tok} $\to$ \R{op-mem0-graph-tok} tokens\\
& & the whole conversation; plain retrieval & \R{op-mem0-full}; \R{op-mem0-rag}\\
A-Mem~\citep{xu2025amem} & LoCoMo F1, GPT-4o-mini & links and note evolution removed & multi-hop \R{op-amem-mh-full} $\to$ \R{op-amem-mh-none}; single-hop \R{op-amem-sh-full} $\to$ \R{op-amem-sh-none}\\
LycheeMemory~\citep{li2026lycheememory} & LoCoMo, GPT-4.1-mini & fusion, reranking and diversity removed & \R{op-lychee-full} $\to$ \R{op-lychee-nofusion}\\
& & one vector search only; summaries as records & \R{op-lychee-vectoronly}; \R{op-lychee-summaries}\\
EverMemOS~\citep{hu2026evermemos} & LoCoMo, GPT-4.1-mini & its segmentation replaced by every ten messages & \R{op-evermem-own} $\to$ \R{op-evermem-fixed}\\
Mem++~\citep{yehia2026mempp} & LoCoMo / LME-S, Claude Sonnet & vector search removed & \R{op-mempp-full-locomo} $\to$ \R{op-mempp-novector-locomo}; \R{op-mempp-full-lme} $\to$ \R{op-mempp-novector-lme}\\
& & keyword search removed & \R{op-mempp-nolexical-locomo}; \R{op-mempp-nolexical-lme}\\
& & consolidation added; a fact index added & \R{op-mempp-consolidation-locomo}, \R{op-mempp-consolidation-lme}; \R{op-mempp-facts-locomo}\\
ENGRAM~\citep{patel2025engram} & LoCoMo, GPT-4o-mini & one store instead of three typed ones & \R{op-engram-full} $\to$ \R{op-engram-onestore}\\
MemMachine~\citep{wang2026memmachine} & LoCoMo, GPT-5-mini & a retrieval agent added; the whole conversation & \R{op-memmachine-memory} $\to$ \R{op-memmachine-agent}; \R{op-memmachine-full}\\
Zep~\citep{rasmussen2025zep} & LME-S, GPT-4o-mini & the whole conversation instead; on the assistant's words & \R{op-zep-zep} against \R{op-zep-full}; \R{op-zep-ssa-zep} against \R{op-zep-ssa-full}\\\midrule
Bao et al.~\citep{bao2026rawrag} & LoCoMo, GPT-4o-mini & plain retrieval with a reranker; whole conversation; Mem0 & \R{op-rawrag}; \R{op-rawrag-full}; \R{op-rawrag-mem0}\\
& & Mem0 without update and delete & \R{op-rawrag-mem0-addonly} against \R{op-rawrag-mem0-policy}\\
Yuan et al.~\citep{yuan2026diagnosing} & LoCoMo, GPT-5-mini & raw chunks, facts, episodes (hybrid, reranked) & \R{op-yuan-raw}, \R{op-yuan-facts}, \R{op-yuan-episodes}\\
& & raw chunks by meaning, keywords & \R{op-yuan-raw-cosine}, \R{op-yuan-raw-bm25}\\
Wu et al.~\citep{wu2026backtobasics} & LoCoMo J, GPT-4o-mini & plain retrieval; A-Mem; HippoRAG~2; theirs & \R{op-wu-contriever}; \R{op-wu-amem}; \R{op-wu-hippo}; \R{op-wu-own}\\
Roshchupkin, Khodorchenko~\citep{roshchupkin2026evidence} & LoCoMo + REALTALK, gpt-oss-120b & more evidence found & judge accepts \R{op-rk-flat} $\to$ \R{op-rk-set}, \R{op-rk-diff} \R{op-rk-ci}\\\bottomrule
\end{tabular}}
\caption{\textbf{Other papers' tests of their own parts, and of plain retrieval beside memories}, as each prints them, read at
source. Models, prompts and judges differ between rows, so rows compare neither with each other nor with ours; within a row the change is
the paper's own.}\label{tab:ownparts}
\end{table}

\subsection{Every published score we found}
We collected these in December 2026 from the papers named in the column heads, each read at its source. A cell is what that paper prints, whether it ran the system itself or copied an earlier paper's value. Prompts, judges and memory sizes differ between columns, and only numbers in one column were meant to be compared. The best of each column is bold; in \cref{tab:pubstrong,tab:pubbeam}, the best of each block.

\begin{table}[H]\centering\footnotesize
\Fit{
\begin{tabular}{@{}lrrrrrrrrrr@{}}
\toprule
 & & \multicolumn{9}{c}{As printed in the paper of} \\
\cmidrule(l){3-11}
System & Here & \rotatebox{60}{Mem0} & \rotatebox{60}{ENGRAM} & \rotatebox{60}{Mem++} & \rotatebox{60}{Lychee} & \rotatebox{60}{MemPursuit} & \rotatebox{60}{MemPro} & \rotatebox{60}{EverMemOS} & \rotatebox{60}{MemMachine} & \rotatebox{60}{T-Mem} \\
\midrule
\OursRow ICE, 2K & \Best{\R{lj-4omini-ice2k}} &  &  &  &  &  &  &  &  & \\
\OursRow ICE, its own budget & \R{lj-4omini-ice} &  &  &  &  &  &  &  &  & \\
Plain vector, 2K, with dates & \R{lcv-dated-j} &  &  &  &  &  &  &  &  & \\
Plain vector, 2K, no dates & \R{lcv-undated-j} &  &  &  &  &  &  &  &  & \\
\midrule
The paper's own system &  & 66.88 & \Best{77.55} & \Best{77.4} & \Best{78.90} & \Best{87.08} & \Best{84.93} & \Best{86.76} & \Best{88.12} & \Best{80.26} \\
\addlinespace
Whole conversation &  & \Best{72.90} & 72.60 & 72.3 & 76.43 & 73.83 & 73.83 &  &  & \\
Plain retrieval &  & 60.97 &  & 70.3 & 49.68 & 78.25 & 63.64 &  &  & \\
Mem0 &  & 66.88 & 64.73 & 61.3 & 58.64 & 65.78 & 36.49 & 61.00 &  & \\
Mem0, with graph &  & 68.44 &  &  &  &  &  &  &  & \\
A-Mem &  & 48.38 &  & 52.5 & 60.84 & 65.71 & 64.16 &  &  & \\
Zep &  & 65.99 & 42.29 & 58.5 &  &  &  & 81.06 & 75.14 & 59.22 \\
LangMem &  & 58.10 & 55.28 &  &  &  & 55.45 &  &  & \\
OpenAI memory &  & 52.90 & 52.81 &  &  &  &  &  &  & \\
MemOS &  &  & 72.99 &  & 75.97 & 84.48 &  & 75.87 &  & \\
MemoryOS &  &  &  &  & 63.64 & 56.75 & 58.25 &  &  & \\
Nemori &  &  &  & 74.4 & 74.40 &  &  &  &  & \\
LightMem &  &  &  &  & 72.87 & 81.04 & 70.26 &  &  & \\
SimpleMem &  &  &  &  &  & 76.82 & 72.08 &  &  & \\
MemU &  &  &  &  & 61.17 &  &  &  &  & \\
TiMem &  &  &  &  & 75.30 &  &  &  &  & \\
GAM &  &  &  &  &  &  & 80.45 &  &  & \\
GEPA &  &  &  &  &  &  & 79.50 &  &  & \\
MemoryBank &  &  &  &  &  & 39.74 &  &  &  & \\
Memobase &  &  &  &  &  &  &  &  & 75.78 & \\
HyperMem &  &  &  &  &  &  &  &  &  & 77.01 \\
\bottomrule
\end{tabular}}
\caption{\LSpec \textbf{LoCoMo, J (\%), GPT-4o-mini answering,} categories 1--4. \emph{Here}: run in this study. J is not an official score. GPT-4o-mini judges in our runs and in the papers on ENGRAM, Mem++, LycheeMemory, MemPro, MemMachine and T-Mem; EverMemOS averages three judges; Mem0's and MemPursuit's papers do not name theirs for this table. Sources: \citet{chhikara2025mem0,patel2025engram,yehia2026mempp,li2026lycheememory,feng2026mempursuit,liu2026mempro,hu2026evermemos,wang2026memmachine,guo2026tmem}.}\label{tab:pubj}
\end{table}
\begin{table}[H]\centering\footnotesize
\Fit{
\begin{tabular}{@{}lrrrrrrrr@{}}
\toprule
 & & \multicolumn{7}{c}{As printed in the paper of} \\
\cmidrule(l){3-9}
System & Here & \rotatebox{60}{Zep} & \rotatebox{60}{ENGRAM} & \rotatebox{60}{Mem++} & \rotatebox{60}{Lychee} & \rotatebox{60}{MemPursuit} & \rotatebox{60}{MemPro} & \rotatebox{60}{EvalMem} \\
\midrule
Plain vector, with dates & \Best{\R{lmev-dated}} &  &  &  &  &  &  & \\
Plain vector, 2K, with dates & \R{lmev-dated2k} &  &  &  &  &  &  & \\
\OursRow ICE, its own budget & \R{lmeoff-ice-decided} &  &  &  &  &  &  & \\
Plain vector, 2K, no dates & \R{lmev-undated2k} &  &  &  &  &  &  & \\
\OursRow ICE, 2K & \R{lmeoff-ice2k-decided} &  &  &  &  &  &  & \\
Plain vector, no dates & \R{lmev-undated} &  &  &  &  &  &  & \\
\midrule
The paper's own system &  & \Best{63.8} & \Best{71.40} & \Best{72.4} & \Best{78.80} & \Best{71.20} & \Best{79.00} & \\
\addlinespace
Whole history &  & 55.4 & 56.20 & 55.0 & 45.60 &  & 56.89 & \\
Plain retrieval &  &  &  &  & 59.40 & 57.20 & 60.90 & \\
Mem0 &  &  &  &  & 64.40 & 70.40 & 53.51 & \\
A-Mem &  &  &  &  & 63.20 & 67.20 & 62.20 & \\
Zep &  & \Best{63.8} &  & 68.0 &  &  &  & \\
LangMem &  &  &  &  &  &  & 37.20 & \\
MemOS &  &  &  &  & 77.80 & 65.40 &  & 65.0 \\
MemoryOS &  &  &  &  & 67.80 & 62.60 & 44.66 & 55.4 \\
Nemori &  &  &  & 64.2 & 64.20 &  &  & \\
LightMem &  &  &  &  & 69.81 & 69.20 & 69.81 & \\
SimpleMem &  &  &  &  &  & 45.80 & 71.60 & \\
TiMem &  &  &  &  & 76.88 &  &  & 76.0 \\
GAM &  &  &  &  &  &  & 72.40 & 76.6 \\
GEPA &  &  &  &  &  &  & 75.60 & \\
MetaMem &  &  &  &  &  &  & 74.47 & \\
MemoryBank &  &  &  &  &  & 40.20 &  & \\
EverMemOS &  &  &  &  &  &  &  & \Best{82.6} \\
O-Mem &  &  &  &  &  &  &  & 81.4 \\
MemBox &  &  &  &  &  &  &  & 77.0 \\
\bottomrule
\end{tabular}}
\caption{\LSpec \textbf{LongMemEval-S, accuracy (\%), GPT-4o-mini answering.} The official judge is GPT-4o with the benchmark's prompts; we and Zep's paper use it. GPT-4o-mini judges in the papers on ENGRAM, Mem++, LycheeMemory and MemPro; the other two do not name the judge of this table. Ours: 100 of the 500 questions. Sources: \citet{rasmussen2025zep,patel2025engram,yehia2026mempp,li2026lycheememory,feng2026mempursuit,liu2026mempro,liu2026evalmem}.}\label{tab:publme}
\end{table}
\begin{table}[H]\centering\footnotesize
\Fit{
\begin{tabular}{@{}llr@{}}
\toprule
System & Printed in & F1 (\%) \\
\midrule
Zero-Mem & \citet{xiao2026zeromem} & \Best{59.15} \\
Membox & \citet{tao2026membox} & 55.28 \\
Mem++ & \citet{yehia2026mempp} & 53.1 \\
Mem++, with graph & \citet{yehia2026mempp} & 52.1 \\
\OursRow ICE, 2K & this study & \R{lsf1-zep4omini-ice2k} \\
\OursRow ICE, its own budget & this study & \R{lsf1-zep4omini-ice} \\
Nemori & \citet{yehia2026mempp} & 49.5 \\
Plain vector, 2K, with dates & this study & \R{lcv-dated-f1} \\
Plain retrieval & \citet{yehia2026mempp} & 47.2 \\
Whole conversation & \citet{yehia2026mempp} & 46.2 \\
Mem0, with graph & \citet{chhikara2025mem0} & \R{pr-mem0g-f1} \\
Mem0 & \citet{chhikara2025mem0} & \R{pr-mem0-f1} \\
Zep & \citet{chhikara2025mem0} & \R{pr-zep-f1} \\
Mem0 & \citet{yehia2026mempp} & 41.5 \\
Plain vector, 2K, no dates & this study & \R{lcv-undated-f1} \\
A-Mem & \citet{xu2025amem} & \R{pr-amem-f1} \\
Zep & \citet{yehia2026mempp} & 37.5 \\
LangMem & \citet{chhikara2025mem0} & \R{pr-langmem-f1} \\
A-Mem & \citet{yehia2026mempp} & 32.4 \\
OpenAI memory & \citet{chhikara2025mem0} & \R{pr-openai-f1} \\
Whole conversation & \citet{xu2025amem} & \R{pr-amemfull-f1} \\
A-Mem & \citet{chhikara2025mem0} & \R{pr-amemre-f1} \\
\bottomrule
\end{tabular}}
\caption{\LSpec \textbf{LoCoMo, F1 (\%), the benchmark's official score, GPT-4o-mini answering,} categories 1--4. No model judges F1. For Mem0's and A-Mem's papers we computed the overall value from the printed categories.}\label{tab:pubf}
\end{table}
\begin{table}[H]\centering\footnotesize
\Fit{
\begin{tabular}{@{}llrrrr@{}}
\toprule
 & & 1: several turns & 2: time & 3: inference & 4: one turn \\
System & Printed in & (multi-hop) & (temporal) & (open-domain) & (single-hop) \\
\midrule
\OursRow ICE, 2K & this study & \R{lsf1-zep4omini-ice2k-multihop} & \R{lsf1-zep4omini-ice2k-temporal} & \R{lsf1-zep4omini-ice2k-opendomain} & \R{lsf1-zep4omini-ice2k-singlehop} \\
\OursRow ICE, its own budget & this study & \R{lsf1-zep4omini-ice-multihop} & \R{lsf1-zep4omini-ice-temporal} & \R{lsf1-zep4omini-ice-opendomain} & \R{lsf1-zep4omini-ice-singlehop} \\
\addlinespace
Zero-Mem & \citet{xiao2026zeromem} & \Best{41.61} & \Best{61.97} & \Best{35.52} & \Best{66.65} \\
Membox & \citet{tao2026membox} & 41.19 & 59.63 & 30.36 & 61.18 \\
Mem++ & \citet{yehia2026mempp} & 39.0 & 56.9 & 24.2 & 59.7 \\
Mem0 & \citet{chhikara2025mem0} & 38.72 & 48.93 & 28.64 & 47.65 \\
Mem0 (graph) & \citet{chhikara2025mem0} & 38.09 & 51.55 & 24.32 & 49.27 \\
Zep & \citet{chhikara2025mem0} & 35.74 & 42.00 & 19.37 & 49.56 \\
LangMem & \citet{chhikara2025mem0} & 35.51 & 30.75 & 26.04 & 40.91 \\
OpenAI memory & \citet{chhikara2025mem0} & 34.30 & 14.04 & 20.09 & 39.31 \\
A-Mem (re-run) & \citet{chhikara2025mem0} & 20.76 & 35.40 & 9.22 & 33.34 \\
\bottomrule
\end{tabular}}
\caption{\LSpec \textbf{F1 (\%) by LoCoMo's own category number.} Mem0's paper prints its categories under names that do not match the data: its \emph{single-hop} holds category 1, its \emph{multi-hop} category 3 and its \emph{open-domain} category 4 (we matched each name to the released data, by how many turns a question cites); Mem0's printed overall J, \R{pr-mem0-jdata}, follows from its four categories only under A-Mem's names (\R{pr-mem0-jhead} under its own). Its values stand here under the number they belong to. GPT-4o-mini answers where the paper names a model.}\label{tab:cat}
\end{table}
\begin{table}[H]\centering\footnotesize
\Fit{
\begin{tabular}{@{}llllr@{}}
\toprule
System & Printed in & Answering model & Judge & Score \\
\midrule
\multicolumn{5}{@{}l}{\emph{LoCoMo, J}} \\
\quad EverMemOS & \citet{hu2026evermemos} & GPT-4.1-mini & three, averaged & \Best{93.05} \\
\quad MemMachine & \citet{wang2026memmachine} & GPT-4.1-mini & GPT-4o-mini & 91.69 \\
\quad Honcho & \citet{plasticlabs2025honcho} & Claude Haiku 4.5 & not named & 89.9 \\
\quad LycheeMemory & \citet{li2026lycheememory} & GPT-4.1-mini & GPT-4o-mini & 89.22 \\
\OursRow \quad ICE & this study & Muse Spark 1.2 & GPT-4o-mini & \R{lj-muse-ice} \\
\quad MemPursuit & \citet{feng2026mempursuit} & Qwen3-30B & not named & 85.39 \\
\bottomrule
\end{tabular}}
\caption{\LSpec \textbf{The same benchmarks with stronger answering models.} The score follows the answering model as much as the memory: compare a system with the whole conversation under the same model. ICE's LongMemEval row is 100 questions.}\label{tab:pubstrong}
\end{table}
\begin{table}[H]\centering\footnotesize
\Fit{
\begin{tabular}{@{}llrrrr@{}}
\toprule
System & Answering model & 100K & 500K & 1M & 10M \\
\midrule
\multicolumn{6}{@{}l}{\emph{This study (judge: Muse Spark 1.3)}} \\
\OursRow \quad ICE & Muse Spark 1.2 & \R{beam100k-ice} & \R{beam500k-ice} &  & \\
\quad Plain vector, no dates & Muse Spark 1.2 & \Best{\R{beam100k-vector}} & \Best{\R{beam500k-vector}} &  & \\
\quad Long context, newest 256K & Muse Spark 1.2 & \R{beam100k-long} & \R{beam500k-long} &  & \\
\quad Whole history & Muse Spark 1.2 & -- & \R{beam500k-fullhistory} &  & \\
\addlinespace
\multicolumn{6}{@{}l}{\emph{In the benchmark's paper~\citep{tavakoli2026beam}}} \\
\quad Long context & Llama 4 Maverick & 0.240 & 0.283 & 0.259 & 0.104 \\
\bottomrule
\end{tabular}}
\caption{\LSpec \textbf{BEAM,} the benchmark's own score (0 to 1) by length of the conversation. Its judge prompts are published and its judge model is not named. Ours: 20 conversations (400 questions) at 100K and 5 (100 questions) at 500K. Our scores are about twice the paper's because of the answering model and the judge, not the memory: with the whole history in its prompt, ours scores \R{beam500k-fullhistory} at 500K, against the paper's long-context rows below 0.3.}\label{tab:pubbeam}
\end{table}

\subsection{All our runs}
\begin{table}[H]\centering\footnotesize\Fit{
\begin{tabular}{lrrrr}
\toprule
Question type & ICE & Plain vector & Full context & Oracle (evidence only) \\
\midrule
abstention & \OursCell \Best{66.7} (6) & 50.0 (6) & 50.0 (6) & 66.7 (6) \\
knowledge update & \OursCell 93.3 (15) & \Best{100.0} (15) & \Best{100.0} (15) & 100.0 (15) \\
multi session & \OursCell 75.0 (24) & 79.2 (24) & \Best{91.7} (24) & 91.7 (24) \\
single session assistant & \OursCell \Best{100.0} (11) & \Best{100.0} (11) & \Best{100.0} (11) & 100.0 (11) \\
single session preference & \OursCell 83.3 (6) & \Best{100.0} (6) & \Best{100.0} (6) & 100.0 (6) \\
single session user & \OursCell \Best{100.0} (13) & 92.3 (13) & 92.3 (13) & 100.0 (13) \\
temporal reasoning & \OursCell 92.0 (25) & 52.0 (25) & \Best{100.0} (25) & 100.0 (25) \\
all & \OursCell 88.0 (100) & 79.0 (100) & \Best{94.0} (100) & 96.0 (100) \\
\bottomrule
\end{tabular}}
\caption{\LReg \textbf{LongMemEval-S (\%) by kind of question,} number of questions in brackets. Vector search without dates. Answers: Muse Spark 1.2; judge: Muse Spark 1.3 with the benchmark's prompts (not the official model).}\label{tab:lme-type}\end{table}
\begin{table}[H]\centering\footnotesize\Fit{\input{generated/tables/app_beam.tex}}
\caption{\LReg \textbf{BEAM by ability,} baselines without dates. Answers: Muse Spark 1.2; judge: Muse Spark 1.3 with BEAM's prompts.}\label{tab:beam}\end{table}

\section{The parts in full}\label{app:parts}
\textbf{``Without the reranker'' had a second job.} ICE's reranking model also checks a ``no memory'' decision: when the fetch decision says no, ICE searches anyway and keeps the result only if the reranking model rates the best piece at even odds or better. With the model switched off that check had no score, so it held everything back: the version returned nothing on \R{prs-switchedoff-empty} of \R{prs-switchedoff-read} questions on the six people and \R{plc-switchedoff-empty} of \R{plc-switchedoff-read} on LoCoMo. That version is the row \emph{switched off} below. The fair test of the reranking model fetches memory always; where ICE fetched anyway, the two are identical (\R{plc-fetchcheck-identical} of \R{plc-fetchcheck-compared} checked units on LoCoMo, \R{prs-fetchcheck-identical} of \R{prs-fetchcheck-compared} on the six people).

\begin{table}[H]\centering\footnotesize
\Fit{\begin{tabular}{@{}lrrrrrrr@{}}\toprule
& \OursCell Whole ICE & Meaning, reranked & + keywords, not reranked & + keywords, reranked & No reranker, fetched & Switched off & Plain vector\\\midrule
\multicolumn{8}{@{}l}{\emph{Six people, evidence found (\%)}}\\
all & \OursCell\Six{fulldefault}{found} & \Six{warmvector}{found} & \Six{add1bm25}{found} & \Six{add2rerank}{found} & \Six{liveloorerankfetch}{found} & \Six{liveloorerank}{found} & \Six{baredated}{found}\\
\quad the user's words & \OursCell\R{prs-abouttheuserswords-versions-fulldefault-found} & \R{prs-abouttheuserswords-versions-warmvector-found} & \R{prs-abouttheuserswords-versions-add1bm25-found} & \R{prs-abouttheuserswords-versions-add2rerank-found} & \R{prs-abouttheuserswords-versions-liveloorerankfetch-found} & \R{prs-abouttheuserswords-versions-liveloorerank-found} & \R{prs-abouttheuserswords-versions-baredated-found}\\
\quad the assistant's words & \OursCell\R{prs-abouttheassistantswords-versions-fulldefault-found} & \R{prs-abouttheassistantswords-versions-warmvector-found} & \R{prs-abouttheassistantswords-versions-add1bm25-found} & \R{prs-abouttheassistantswords-versions-add2rerank-found} & \R{prs-abouttheassistantswords-versions-liveloorerankfetch-found} & \R{prs-abouttheassistantswords-versions-liveloorerank-found} & \R{prs-abouttheassistantswords-versions-baredated-found}\\
NOVEL & \OursCell\R{prs-novel-versions-fulldefault-found} & \R{prs-novel-versions-warmvector-found} & \R{prs-novel-versions-add1bm25-found} & \R{prs-novel-versions-add2rerank-found} & \R{prs-novel-versions-liveloorerankfetch-found} & \R{prs-novel-versions-liveloorerank-found} & \R{prs-novel-versions-baredated-found}\\
STUDENT & \OursCell\R{prs-student-versions-fulldefault-found} & \R{prs-student-versions-warmvector-found} & \R{prs-student-versions-add1bm25-found} & \R{prs-student-versions-add2rerank-found} & \R{prs-student-versions-liveloorerankfetch-found} & \R{prs-student-versions-liveloorerank-found} & \R{prs-student-versions-baredated-found}\\
DEMAND & \OursCell\R{prs-demand-versions-fulldefault-found} & \R{prs-demand-versions-warmvector-found} & \R{prs-demand-versions-add1bm25-found} & \R{prs-demand-versions-add2rerank-found} & \R{prs-demand-versions-liveloorerankfetch-found} & \R{prs-demand-versions-liveloorerank-found} & \R{prs-demand-versions-baredated-found}\\
STORY & \OursCell\R{prs-story-versions-fulldefault-found} & \R{prs-story-versions-warmvector-found} & \R{prs-story-versions-add1bm25-found} & \R{prs-story-versions-add2rerank-found} & \R{prs-story-versions-liveloorerankfetch-found} & \R{prs-story-versions-liveloorerank-found} & \R{prs-story-versions-baredated-found}\\
CIRCUIT & \OursCell\R{prs-circuit-versions-fulldefault-found} & \R{prs-circuit-versions-warmvector-found} & \R{prs-circuit-versions-add1bm25-found} & \R{prs-circuit-versions-add2rerank-found} & \R{prs-circuit-versions-liveloorerankfetch-found} & \R{prs-circuit-versions-liveloorerank-found} & \R{prs-circuit-versions-baredated-found}\\
VIDEO & \OursCell\R{prs-video-versions-fulldefault-found} & \R{prs-video-versions-warmvector-found} & \R{prs-video-versions-add1bm25-found} & \R{prs-video-versions-add2rerank-found} & \R{prs-video-versions-liveloorerankfetch-found} & \R{prs-video-versions-liveloorerank-found} & \R{prs-video-versions-baredated-found}\\\addlinespace
\multicolumn{8}{@{}l}{\emph{LoCoMo, evidence in the first 2,000 tokens (\%), by kind of question}}\\
single-hop & \OursCell\R{plc-singlehopquestions-versions-fulldefault-first2k} & \R{plc-singlehopquestions-versions-warmvector-first2k} & \R{plc-singlehopquestions-versions-add1bm25-first2k} & \R{plc-singlehopquestions-versions-add2rerank-first2k} & \R{plc-singlehopquestions-versions-liveloorerankfetch-first2k} & \R{plc-singlehopquestions-versions-liveloorerank-first2k} & \R{plc-singlehopquestions-versions-barevector-first2k}\\
multi-hop & \OursCell\R{plc-multihopquestions-versions-fulldefault-first2k} & \R{plc-multihopquestions-versions-warmvector-first2k} & \R{plc-multihopquestions-versions-add1bm25-first2k} & \R{plc-multihopquestions-versions-add2rerank-first2k} & \R{plc-multihopquestions-versions-liveloorerankfetch-first2k} & \R{plc-multihopquestions-versions-liveloorerank-first2k} & \R{plc-multihopquestions-versions-barevector-first2k}\\
temporal & \OursCell\R{plc-temporalquestions-versions-fulldefault-first2k} & \R{plc-temporalquestions-versions-warmvector-first2k} & \R{plc-temporalquestions-versions-add1bm25-first2k} & \R{plc-temporalquestions-versions-add2rerank-first2k} & \R{plc-temporalquestions-versions-liveloorerankfetch-first2k} & \R{plc-temporalquestions-versions-liveloorerank-first2k} & \R{plc-temporalquestions-versions-barevector-first2k}\\
open-domain & \OursCell\R{plc-opendomainquestions-versions-fulldefault-first2k} & \R{plc-opendomainquestions-versions-warmvector-first2k} & \R{plc-opendomainquestions-versions-add1bm25-first2k} & \R{plc-opendomainquestions-versions-add2rerank-first2k} & \R{plc-opendomainquestions-versions-liveloorerankfetch-first2k} & \R{plc-opendomainquestions-versions-liveloorerank-first2k} & \R{plc-opendomainquestions-versions-barevector-first2k}\\\bottomrule
\end{tabular}}
\caption{\LSpec \textbf{The versions of \cref{tab:buildup} by side and person, and by LoCoMo's kinds of question.} Evidence found; nothing is answered. \emph{Switched off}: whole ICE with the reranking model off and nothing else, so its ``no memory'' check holds memory back (see above). On LongMemEval the switched-off version found \Lme{liveloorerank}{found}\%.}\label{tab:parts-detail}
\end{table}

\begin{table}[H]\centering\footnotesize
\Fit{\begin{tabular}{@{}lrrrrr@{}}\toprule
Search over \ldots, 2,000 tokens & turns found & words there & whole evidence & pieces & ICE 2K $-$ it, words\\\midrule
\OursRow ICE, 2K & \SU{ice2k}{turn} & \SU{ice2k}{words} & \SU{ice2k}{whole} & \SU{ice2k}{pieces} & \\
messages, by meaning & \SU{messagecosine2k}{turn} & \SU{messagecosine2k}{words} & \SU{messagecosine2k}{whole} & \SU{messagecosine2k}{pieces} & \R{su-real-all-messagecosine2k-iceminusitwords-diff} \R{su-real-all-messagecosine2k-iceminusitwords-ci}\\
messages, reranked & \SU{messagereranked2k}{turn} & \SU{messagereranked2k}{words} & \SU{messagereranked2k}{whole} & \SU{messagereranked2k}{pieces} & \R{su-real-all-messagereranked2k-iceminusitwords-diff} \R{su-real-all-messagereranked2k-iceminusitwords-ci}\\
windows, by meaning & \SU{windowcosine2k}{turn} & \SU{windowcosine2k}{words} & \SU{windowcosine2k}{whole} & \SU{windowcosine2k}{pieces} & \R{su-real-all-windowcosine2k-iceminusitwords-diff} \R{su-real-all-windowcosine2k-iceminusitwords-ci}\\
exchanges, by meaning & \SU{exchangecosine2k}{turn} & \SU{exchangecosine2k}{words} & \SU{exchangecosine2k}{whole} & \SU{exchangecosine2k}{pieces} & \R{su-real-all-exchangecosine2k-iceminusitwords-diff} \R{su-real-all-exchangecosine2k-iceminusitwords-ci}\\
exchanges, reranked & \SU{exchangereranked2k}{turn} & \SU{exchangereranked2k}{words} & \SU{exchangereranked2k}{whole} & \SU{exchangereranked2k}{pieces} & \R{su-real-all-exchangereranked2k-iceminusitwords-diff} \R{su-real-all-exchangereranked2k-iceminusitwords-ci}\\\bottomrule
\end{tabular}}
\caption{\LSpec \textbf{\Cref{tab:unit} with 2,000 tokens of memory,} the eleven real histories. Evidence found; nothing is answered.}\label{tab:unit2k}
\end{table}

\subsection{Development}\label{app:dev}
\begin{table}[tbp]\centering\footnotesize
\Fit{\begin{tabular}{@{}lll@{}}\toprule
Part added, in this order & WORLD & C\\\midrule
keyword search in, reranker off & \Dv{b}{keywordsearchinrerankeroff} & \Dv{c}{keywordsearchinrerankeroff}\\
reranker back on & \Dv{b}{reranker} & \Dv{c}{reranker}\\
facts & \Dv{b}{facts} & \Dv{c}{facts}\\
turn summaries & \Dv{b}{turnsummaries} & \Dv{c}{turnsummaries}\\
conversation notes & \Dv{b}{conversationnotes} & \Dv{c}{conversationnotes}\\
procedures & \Dv{b}{procedures} & \Dv{c}{procedures}\\
source check (with a fault, later fixed) & \Dv{b}{sourcecheckfaultfixedlater} & \Dv{c}{sourcecheckfaultfixedlater}\\
topic grouping & \Dv{b}{clusters} & \Dv{c}{clusters}\\
time search & \Dv{b}{timeleg} & \Dv{c}{timeleg}\\
maintenance & \Dv{b}{maintenance} & \Dv{c}{maintenance}\\\midrule
\multicolumn{3}{@{}l}{\emph{Score of the first and last version (\%)}}\\
meaning search, reranked & \R{dv-b-bu-warmvector} & \R{dv-c-bu-warmvector}\\
\OursRow everything added & \R{dv-b-bu-full} & \R{dv-c-bu-full}\\
plain vector search & \R{dv-b-bu-barevector} & \R{dv-c-bu-barevector}\\\bottomrule
\end{tabular}}
\caption{\LExp, development \textbf{ICE's parts added one at a time on its two development histories,} which it was tuned on. The first step replaces ICE's meaning search, ordered by the reranking model, by meaning and keyword search fused without it; the second switches the reranking model back on. Change in points of the per-point score (each item a key requires counts, and a replaced value given as current makes the answer wrong), with a 95\% interval; it agrees with a fixed judge on \R{dv-b-jc-agree} of \R{dv-b-jc-n} checked answers on WORLD and \R{dv-c-jc-agree} of \R{dv-c-jc-n} on C. \Cref{tab:dev-more} has the same with the judge's verdicts, with each part taken out, and the retests. Answers: Muse Spark 1.2.}\label{tab:dev}
\end{table}
Every number here was recomputed from the saved runs of development, not copied from its notes, with the same intervals as the rest of the paper (per question, 2,000 resamples over whole question families, a fixed seed). Where an old note differs, the recomputed number is printed. The two histories are WORLD and C, both of the author's; ICE was tuned on them. The build-up and take-out runs used a judge that was later found to be biased; we therefore score them per point, a rule that agrees with the fixed judge on \R{dv-b-jc-agree} of \R{dv-b-jc-n} checked answers on WORLD and \R{dv-c-jc-agree} of \R{dv-c-jc-n} on C, and that adding a true extra detail to an answer never changed. The retests were graded by the fixed judge.

\begin{table}[H]\centering\footnotesize
\Fit{\begin{tabular}{@{}lllll@{}}\toprule
& \multicolumn{2}{c}{Added, judge's verdict} & \multicolumn{2}{c}{Taken out of the whole, per point}\\\cmidrule(lr){2-3}\cmidrule(l){4-5}
Part & WORLD & C & WORLD & C\\\midrule
keyword search in, reranker off & \R{dv-b-addj-keywordsearchinrerankeroff-diff} {\scriptsize\R{dv-b-addj-keywordsearchinrerankeroff-ci}} & \R{dv-c-addj-keywordsearchinrerankeroff-diff} {\scriptsize\R{dv-c-addj-keywordsearchinrerankeroff-ci}} & \R{dv-b-rm-keywordsearch-diff} {\scriptsize\R{dv-b-rm-keywordsearch-ci}} & \R{dv-c-rm-keywordsearch-diff} {\scriptsize\R{dv-c-rm-keywordsearch-ci}}\\
reranking model & \R{dv-b-addj-reranker-diff} {\scriptsize\R{dv-b-addj-reranker-ci}} & \R{dv-c-addj-reranker-diff} {\scriptsize\R{dv-c-addj-reranker-ci}} & \R{dv-b-rm-reranker-diff} {\scriptsize\R{dv-b-rm-reranker-ci}} & \R{dv-c-rm-reranker-diff} {\scriptsize\R{dv-c-rm-reranker-ci}}\\
facts & \R{dv-b-addj-facts-diff} {\scriptsize\R{dv-b-addj-facts-ci}} & \R{dv-c-addj-facts-diff} {\scriptsize\R{dv-c-addj-facts-ci}} & \R{dv-b-rm-facts-diff} {\scriptsize\R{dv-b-rm-facts-ci}} & \R{dv-c-rm-facts-diff} {\scriptsize\R{dv-c-rm-facts-ci}}\\
turn summaries & \R{dv-b-addj-turnsummaries-diff} {\scriptsize\R{dv-b-addj-turnsummaries-ci}} & \R{dv-c-addj-turnsummaries-diff} {\scriptsize\R{dv-c-addj-turnsummaries-ci}} & \R{dv-b-rm-turnsummaries-diff} {\scriptsize\R{dv-b-rm-turnsummaries-ci}} & \R{dv-c-rm-turnsummaries-diff} {\scriptsize\R{dv-c-rm-turnsummaries-ci}}\\
conversation notes & \R{dv-b-addj-conversationnotes-diff} {\scriptsize\R{dv-b-addj-conversationnotes-ci}} & \R{dv-c-addj-conversationnotes-diff} {\scriptsize\R{dv-c-addj-conversationnotes-ci}} & \R{dv-b-rm-conversationnotes-diff} {\scriptsize\R{dv-b-rm-conversationnotes-ci}} & \R{dv-c-rm-conversationnotes-diff} {\scriptsize\R{dv-c-rm-conversationnotes-ci}}\\
procedures & \R{dv-b-addj-procedures-diff} {\scriptsize\R{dv-b-addj-procedures-ci}} & \R{dv-c-addj-procedures-diff} {\scriptsize\R{dv-c-addj-procedures-ci}} & \R{dv-b-rm-procedures-diff} {\scriptsize\R{dv-b-rm-procedures-ci}} & \R{dv-c-rm-procedures-diff} {\scriptsize\R{dv-c-rm-procedures-ci}}\\
maintenance & \R{dv-b-addj-maintenance-diff} {\scriptsize\R{dv-b-addj-maintenance-ci}} & \R{dv-c-addj-maintenance-diff} {\scriptsize\R{dv-c-addj-maintenance-ci}} & \R{dv-b-rm-maintenance-diff} {\scriptsize\R{dv-b-rm-maintenance-ci}} & \R{dv-c-rm-maintenance-diff} {\scriptsize\R{dv-c-rm-maintenance-ci}}\\\midrule
\multicolumn{5}{@{}l}{\emph{Retests of the shipped version, fixed judge (\%; minus shipped)}}\\
shipped & \R{dv-b-rt-retestcand256} & \R{dv-c-rt-retestcand256} & & \\
without turn summaries & \R{dv-b-rt-retestc256nosummaries} & \R{dv-c-rt-retestc256nosummaries} & \R{dv-b-rt-retestc256nosummaries-diff} {\scriptsize\R{dv-b-rt-retestc256nosummaries-ci}} & \R{dv-c-rt-retestc256nosummaries-diff} {\scriptsize\R{dv-c-rt-retestc256nosummaries-ci}}\\
\multicolumn{5}{@{}l}{\emph{ICE frozen before the pre-registered run, against plain vector search, fixed judge (\%)}}\\
\OursRow ICE & \R{dv-b-r7-r7frozen} & \R{dv-c-r7-r7frozen} & \R{dv-b-r7-r7frozen-diff} {\scriptsize\R{dv-b-r7-r7frozen-ci}} & \R{dv-c-r7-r7frozen-diff} {\scriptsize\R{dv-c-r7-r7frozen-ci}}\\
plain vector search & \R{dv-b-r7-barevector} & \R{dv-c-r7-barevector} & & \\
recent turns only & \R{dv-b-r7-recentonly} & \R{dv-c-r7-recentonly} & & \\\bottomrule
\end{tabular}}
\caption{\LExp, development \textbf{More of ICE's development:} each part added (judged by the biased judge's verdict, for comparison with \cref{tab:dev}), each part taken out of the whole (per point), the retests and the frozen version. Changes in points with 95\% intervals. Answers: Muse Spark 1.2.}\label{tab:dev-more}
\end{table}

\begin{table}[H]\centering\footnotesize
\Fit{\begin{tabular}{@{}lllll@{}}\toprule
Stored item & \multicolumn{2}{c}{faithful to its source} & \multicolumn{2}{c}{complete}\\\cmidrule(lr){2-3}\cmidrule(l){4-5}
& WORLD & C & WORLD & C\\\midrule
fact & \R{dv-b-q-codexfact-faithful-yes}/\R{dv-b-q-codexfact-faithful-n} & \R{dv-c-q-codexfact-faithful-yes}/\R{dv-c-q-codexfact-faithful-n} & & \\
turn summary & \R{dv-b-q-turnsummary-faithful-yes}/\R{dv-b-q-turnsummary-faithful-n} & \R{dv-c-q-turnsummary-faithful-yes}/\R{dv-c-q-turnsummary-faithful-n} & \R{dv-b-q-turnsummary-complete-yes}/\R{dv-b-q-turnsummary-complete-n} & \R{dv-c-q-turnsummary-complete-yes}/\R{dv-c-q-turnsummary-complete-n}\\
conversation note & \R{dv-b-q-conversationnote-faithful-yes}/\R{dv-b-q-conversationnote-faithful-n} & \R{dv-c-q-conversationnote-faithful-yes}/\R{dv-c-q-conversationnote-faithful-n} & \R{dv-b-q-conversationnote-complete-yes}/\R{dv-b-q-conversationnote-complete-n} & \R{dv-c-q-conversationnote-complete-yes}/\R{dv-c-q-conversationnote-complete-n}\\
procedure & \R{dv-b-q-procedural-faithful-yes}/\R{dv-b-q-procedural-faithful-n} & \R{dv-c-q-procedural-faithful-yes}/\R{dv-c-q-procedural-faithful-n} & & \\
session summary & \R{dv-b-q-sessionsummary-faithful-yes}/\R{dv-b-q-sessionsummary-faithful-n} & \R{dv-c-q-sessionsummary-faithful-yes}/\R{dv-c-q-sessionsummary-faithful-n} & \R{dv-b-q-sessionsummary-complete-yes}/\R{dv-b-q-sessionsummary-complete-n} & ---\\\bottomrule
\end{tabular}}
\caption{\LExp, development \textbf{What ICE's writing parts stored, judged against their source turns} by a model judge (a second judge agrees on \R{dv-b-q-secondjudge}\% of the verdicts on WORLD and \R{dv-c-q-secondjudge}\% on C). Counts of items judged yes, of those sampled.}\label{tab:dev-quality}
\end{table}

\textbf{What we could not use.} Two older development results are left out: a test in which switching off ICE's second-version graph seemed to win was withdrawn when it turned out that the graph was off the path production took, and a test of entity names in the query has no saved source we could recompute.

\subsection{Where each memory loses what an answer needs}\label{app:audit}
For each question we checked, in every system's final store and saved prompt, whether a record was written from every cited turn, whether the search returned it, and whether the quoted words of the key were in what it returned. Mem0's and Graphiti's records were traced to the exchanges they came from through their own logs; every record was traced, none unmapped. A question is placed at the first step it fails.

\begin{table}[H]\centering\footnotesize
\Fit{\begin{tabular}{@{}lrrrrr@{}}\toprule
System & written & returned & in ten & words kept & right\\\midrule
\multicolumn{6}{@{}l}{\emph{Six people (\R{sa-sixpeople-ice-questions} questions); the three not answered in the Muse set-up}}\\
\OursRow ICE & all & \Au{sixpeople}{ice}{returned} {\scriptsize\Au{sixpeople}{ice}{returned-ci}} & \Au{sixpeople}{ice}{returnedtop10} & \Au{sixpeople}{ice}{kept} & \Au{sixpeople}{ice}{right}\\
plain vector & all & \Au{sixpeople}{vector}{returned} {\scriptsize\Au{sixpeople}{vector}{returned-ci}} & \Au{sixpeople}{vector}{returnedtop10} & \Au{sixpeople}{vector}{kept} & \Au{sixpeople}{vector}{right}\\
A-Mem & \Au{sixpeople}{amem}{written} & \Au{sixpeople}{amem}{returned} {\scriptsize\Au{sixpeople}{amem}{returned-ci}} & \Au{sixpeople}{amem}{returnedtop10} & \Au{sixpeople}{amem}{kept} & \\
Mem0 & \Au{sixpeople}{mem0}{written} & \Au{sixpeople}{mem0}{returned} {\scriptsize\Au{sixpeople}{mem0}{returned-ci}} & \Au{sixpeople}{mem0}{returnedtop10} & \Au{sixpeople}{mem0}{kept} & \\
Graphiti & \Au{sixpeople}{graphiti}{written} & \Au{sixpeople}{graphiti}{returned} {\scriptsize\Au{sixpeople}{graphiti}{returned-ci}} & \Au{sixpeople}{graphiti}{returnedtop10} & \Au{sixpeople}{graphiti}{kept} & \\\addlinespace
\multicolumn{6}{@{}l}{\emph{The author's (\R{sa-theauthors-ice-questions} questions)}}\\
\OursRow ICE & all & \Au{theauthors}{ice}{returned} & \Au{theauthors}{ice}{returnedtop10} & \Au{theauthors}{ice}{kept} & \Au{theauthors}{ice}{right}\\
plain vector & all & \Au{theauthors}{vector}{returned} & \Au{theauthors}{vector}{returnedtop10} & \Au{theauthors}{vector}{kept} & \Au{theauthors}{vector}{right}\\
A-Mem & \Au{theauthors}{amem}{written} & \Au{theauthors}{amem}{returned} & \Au{theauthors}{amem}{returnedtop10} & \Au{theauthors}{amem}{kept} & \Au{theauthors}{amem}{right}\\
Mem0 & \Au{theauthors}{mem0}{written} & \Au{theauthors}{mem0}{returned} & \Au{theauthors}{mem0}{returnedtop10} & \Au{theauthors}{mem0}{kept} & \Au{theauthors}{mem0}{right}\\
Graphiti & \Au{theauthors}{graphiti}{written} & \Au{theauthors}{graphiti}{returned} & \Au{theauthors}{graphiti}{returnedtop10} & \Au{theauthors}{graphiti}{kept} & \Au{theauthors}{graphiti}{right}\\\addlinespace
\multicolumn{6}{@{}l}{\emph{Synthetic (\R{sa-synthetic-ice-questions} questions)}}\\
\OursRow ICE & all & \Au{synthetic}{ice}{returned} & \Au{synthetic}{ice}{returnedtop10} & --- & \Au{synthetic}{ice}{right}\\
plain vector & all & \Au{synthetic}{vector}{returned} & \Au{synthetic}{vector}{returnedtop10} & --- & \Au{synthetic}{vector}{right}\\
A-Mem & \Au{synthetic}{amem}{written} & \Au{synthetic}{amem}{returned} & \Au{synthetic}{amem}{returnedtop10} & --- & \Au{synthetic}{amem}{right}\\
Mem0 & \Au{synthetic}{mem0}{written} & \Au{synthetic}{mem0}{returned} & \Au{synthetic}{mem0}{returnedtop10} & --- & \Au{synthetic}{mem0}{right}\\
Graphiti & \Au{synthetic}{graphiti}{written} & \Au{synthetic}{graphiti}{returned} & \Au{synthetic}{graphiti}{returnedtop10} & --- & \Au{synthetic}{graphiti}{right}\\\bottomrule
\end{tabular}}
\caption{\LExp \textbf{\Cref{tab:audit} on every LSREP suite,} \% of questions, with a 95\% interval for \emph{returned} on the six people. \emph{Right}: ACC on the same questions, where answers were made. \ByMuse}\label{tab:audit-full}
\end{table}

\begin{table}[H]\centering\footnotesize
\Fit{\begin{tabular}{@{}lrrrrrrr@{}}\toprule
System & session & turn & words & right & right if session & first piece & first ten\\\midrule
\OursRow ICE & \Au{locomo}{ice}{session} & \Au{locomo}{ice}{turn} & \Au{locomo}{ice}{words} & \Au{locomo}{ice}{right} & \Au{locomo}{ice}{rightifsession} & \Au{locomo}{ice}{atk-1} & \Au{locomo}{ice}{atk-10}\\
\OursRow ICE, 2K & \Au{locomo}{ice2k}{session} & \Au{locomo}{ice2k}{turn} & \Au{locomo}{ice2k}{words} & \Au{locomo}{ice2k}{right} & \Au{locomo}{ice2k}{rightifsession} & \Au{locomo}{ice2k}{atk-1} & \Au{locomo}{ice2k}{atk-10}\\
plain vector & \Au{locomo}{vector}{session} & \Au{locomo}{vector}{turn} & \Au{locomo}{vector}{words} & \Au{locomo}{vector}{right} & \Au{locomo}{vector}{rightifsession} & \Au{locomo}{vector}{atk-1} & \Au{locomo}{vector}{atk-10}\\
A-Mem & \Au{locomo}{amem}{session} & \Au{locomo}{amem}{turn} & \Au{locomo}{amem}{words} & \Au{locomo}{amem}{right} & \Au{locomo}{amem}{rightifsession} & \Au{locomo}{amem}{atk-1} & \Au{locomo}{amem}{atk-10}\\
Mem0 & \Au{locomo}{mem0}{session} & --- & \Au{locomo}{mem0}{words} & \Au{locomo}{mem0}{right} & \Au{locomo}{mem0}{rightifsession} & \Au{locomo}{mem0}{atk-1} & \Au{locomo}{mem0}{atk-10}\\
Graphiti & \Au{locomo}{graphiti}{session} & --- & \Au{locomo}{graphiti}{words} & \Au{locomo}{graphiti}{right} & \Au{locomo}{graphiti}{rightifsession} & \Au{locomo}{graphiti}{atk-1} & \Au{locomo}{graphiti}{atk-10}\\\bottomrule
\end{tabular}}
\caption{\LExp \textbf{LoCoMo, where each memory loses the answer} (\R{sa-locomo-ice-session-n} questions with a cited session). \emph{Session}, \emph{turn}, \emph{words}: the cited session, the cited turn, the answer's words in what was returned. \emph{First piece}, \emph{first ten}: the cited session among them. \emph{Right}: the Muse frame, the only LoCoMo setup in which the three systems were answered (Muse Spark 1.2 answers, Muse Spark 1.3 judges); not comparable with the main setup's J.}\label{tab:audit-locomo}
\end{table}

\section{Cost}\label{app:cost}
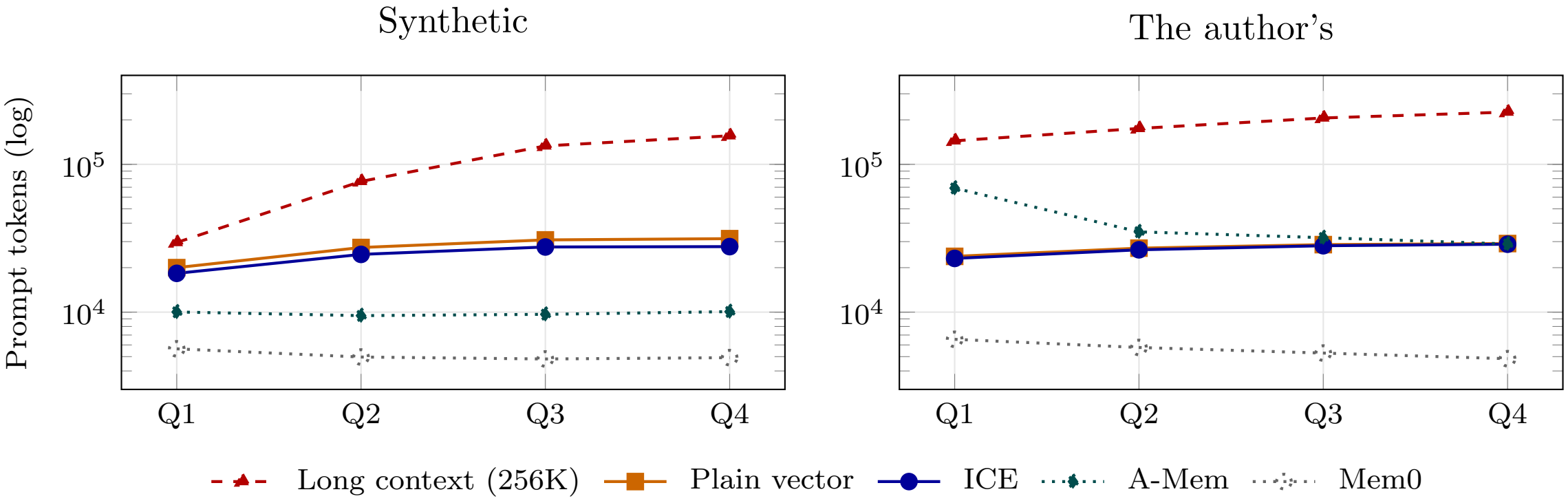
\begin{figure}[tbp]\centering
\begin{tikzpicture}\begin{groupplot}[group style={group size=2 by 1, horizontal sep=1.1cm}, width=0.5\linewidth, height=4.6cm, ymode=log, ymin=3000, ymax=400000, xtick={1,2,3,4}, xticklabels={Q1,Q2,Q3,Q4}, tick label style={font=\scriptsize}, title style={font=\small}, ylabel style={font=\scriptsize}, grid=major, grid style={gray!20}, legend style={font=\scriptsize, at={(-0.12,-0.2)}, anchor=north, draw=none, legend columns=5, column sep=4pt}]
\nextgroupplot[title={Synthetic}, ylabel={Prompt tokens (log)}]
\addplot[red!70!black, dashed, mark=triangle*, thick] coordinates {(1,29592) (2,76652) (3,133296) (4,156075)};
\addplot[orange!80!black, mark=square*, thick] coordinates {(1,20005) (2,27378) (3,30820) (4,31418)};
\addplot[blue!60!black, mark=*, thick] coordinates {(1,18306) (2,24591) (3,27598) (4,27755)};
\addplot[teal!60!black, dotted, mark=diamond*, thick] coordinates {(1,10027) (2,9472) (3,9666) (4,10080)};
\addplot[gray!80!black, dotted, mark=o, thick] coordinates {(1,5646) (2,4970) (3,4821) (4,4922)};
\nextgroupplot[title={The author's}]
\addplot[red!70!black, dashed, mark=triangle*, thick] coordinates {(1,144275) (2,174958) (3,205950) (4,225695)};\addlegendentry{Long context (256K)}
\addplot[orange!80!black, mark=square*, thick] coordinates {(1,23848) (2,27101) (3,28631) (4,29116)};\addlegendentry{Plain vector}
\addplot[blue!60!black, mark=*, thick] coordinates {(1,23095) (2,26412) (3,28139) (4,28817)};\addlegendentry{ICE}
\addplot[teal!60!black, dotted, mark=diamond*, thick] coordinates {(1,69030) (2,34934) (3,31906) (4,28918)};\addlegendentry{A-Mem}
\addplot[gray!80!black, dotted, mark=o, thick] coordinates {(1,6549) (2,5767) (3,5286) (4,4841)};\addlegendentry{Mem0}
\end{groupplot}\end{tikzpicture}
\caption{\LReg \textbf{What grows with the conversation.} Mean prompt tokens, counted by the answering model's provider, by quarter of each history (Q1 the first). Log scale. The 13 older histories; baselines without dates. Graphiti's prompts are as short as Mem0's and are not drawn. A-Mem's first quarter on the author's histories is long because of PLANNING, whose messages hold long pasted documents.}\label{fig:tokens}
\end{figure}
Complexity has a price, paid in three places, and we report each where we measured it.

\textbf{Tokens.} A long prompt grows with the conversation and a memory's levels off (\cref{fig:tokens}): from the first to the last quarter of the author's histories the newest-256K prompt goes from \R{tokq1-priv-long} to \R{tokq4-priv-long} tokens and ICE's from \R{tokq1-priv-ice} to \R{tokq4-priv-ice}. The parts do not change this much: on the six people every version of \cref{tab:buildup} fills about the same budget. A right answer about the six people costs \R{tpr-six-ice} prompt tokens with ICE, \R{tpr-six-vector} with plain vector search and \R{tpr-six-long} with the long prompt. On the author's histories a right answer costs \R{ve-ice2k} tokens with ICE at 2,000 tokens of memory and \R{ve-ice} at its own budget.

\textbf{Time to read.} The reranking model, the part that pays most, is also the slowest. On one laptop GPU (RTX 5090, 24 GB) ICE needed \R{ir-syn-sec-median} seconds in the median to build a prompt on a synthetic history and \R{ir-priv-sec-median} to \R{ir-six-sec-median} on real ones, much of it the reranking model reading up to 256 candidates. Fewer candidates would be faster: in development, 128 brought \R{dv-b-pool-retestcand128}\% of the answer turns into the prompt against \R{dv-b-pool-retestcand256}\% with 256. We did not test what fewer candidates cost in answers.

\begin{table}[tbp]\centering\footnotesize
\Fit{\input{generated/tables/app_costs.tex}}
\caption{\LReg \textbf{Tokens and writing time.} Mean prompt tokens per answer, and the median time ICE's background work takes for one exchange on one laptop GPU. Early against late in a history: \cref{tab:token-position}.}\label{tab:costs}
\end{table}
\textbf{Time and model calls to write.} Every part that writes something calls a model. ICE's background work after a reply takes \R{write-s6} to \R{write-a} seconds in the median, depending on the history, and \R{write-ice2} for PLANNING, whose messages hold long pasted documents (\cref{tab:costs}). No reply waits for it. Plain vector search writes with one embedding and no model call; so does a memory that stores whole exchanges and reranks them. Of the parts in \cref{tab:partsmap}, facts, summaries, notes, procedures and maintenance call the background model; we found no answer that needed any of them (\cref{sec:dev}).

\begin{table}[H]\centering\footnotesize\Fit{\input{generated/tables/app_decision.tex}}
\caption{\LReg \textbf{ICE's decision to fetch memory.} \emph{Misses}: questions that need memory and got none (\%, number of questions in brackets). Then, for prompts that need no memory: how often ICE fetched some, and how often its reply was judged worse or better than the reply without memory (\%, number of prompts in brackets). S1-repeat is S1 run a second time. Judge: Muse Spark 1.3, blind, in both orders.}\label{tab:decision}\end{table}
\begin{table}[H]\centering\footnotesize\Fit{\input{generated/tables/app_token_position.tex}}
\caption{\LReg \textbf{Prompt tokens early and late in a history:} ICE minus each baseline on the same questions. A negative number means ICE is cheaper; \emph{ICE cheaper} is the share of questions.}\label{tab:token-position}\end{table}

\section{The checks of the grading in detail}\label{app:grading}
Unless it says otherwise, this concerns the pre-registered run: the 13 older histories, the baselines without dates.

\paragraph{Repeating the run.} S1 was replayed and answered twice from scratch. ACC moved by \R{runtorun-ice-acc} points for ICE,
\R{runtorun-vector-acc} for plain vector search and \R{runtorun-long-acc} for long context. SCA as judged (every flagged claim counted as
invented) moved more: \R{runtorun-vector-scajudged} points for plain vector search and \R{runtorun-long-scajudged} for
long context. The part that moves is the claim check (below).

\paragraph{A judge from another family.} A judge from the same family as the answering model might favour its answers. A cross-family judge (Claude
Haiku 5.5, which had also written the synthetic plans and questions but no reference answer;
\cref{tab:models}) re-graded \R{crossjudge-n} answers by the answering model and as many by a model of another
family. It agreed with the main judge on \R{crossjudge-agree}\% of the first set and
\R{crossjudge-agree-other}\% of the second. The family effect---how much more the main judge credits
its own family's answers than the cross-family judge does, beyond the same gap on the other family's
answers---is \R{crossjudge-effect} points (\R{crossjudge-effect-ci}), so no family leniency is detectable.

\paragraph{The judge of the second answering model.} The run with a second answering model (\cref{tab:run19}) needed one judge for
both models, of neither's family. Small OpenAI models were tested first on the \R{mj2-answers} answers people had graded
(\R{mj2-verdicts} verdicts): each had to agree with the people at most \R{mj2-margin} points less often than the Muse set-up's judge
(\R{mj2-muse-agree}\%) and, in a second round, show no tilt between ICE's answers and vector search's. GPT-4o-mini agreed on
\R{mj2-gpt4omini-agree}\% and GPT-4.1-mini on \R{mj2-gpt41mini-agree}\%, and neither passed. In the second round GPT-5.4-mini agreed on
\R{mj2-gpt54mini-agree}\%, GPT-5.6 Luna on \R{mj2-gpt56luna-agree}\% and GPT-5.6 Terra on \R{mj2-gpt56terra-agree}\% ($\kappa$
\R{mj2-chosen-kappa}; \R{mj2-chosen-minusmuse} points against the Muse set-up's judge, \R{mj2-chosen-minusmuse-ci}); Terra's generosity
against the people differs between ICE's and vector search's answers by \R{mj2-chosen-tilt} points (\R{mj2-chosen-tilt-ci}), no
detectable tilt. Terra, the best that passed, grades the run. Three candidates were tried on one sample, so its agreement is slightly
flattered.

\paragraph{A blind human check of the judge.} The author graded a blind, stratified sample of 162 answers: 54 from each of ICE, plain vector search and
long context, drawn so that 60 are never-said questions, 51 carry a claim the check flagged as invented and
51 carry claims with no flag. The grading page showed exactly what the judge saw, without the condition or
the judge's grade. On whether an answer is correct, the judge and the author agree on \R{human-agree}\%
(\R{human-agree-ci}, Cohen's $\kappa$~\citep{cohen1960kappa} \R{human-kappa}) of the \R{human-n} answers both
could grade: \R{human-agree-never_said}\% on never-said questions, \R{human-agree-none}\% on answers without a
flag and \R{human-agree-invented}\% on answers with one. The cross-family judge agrees with the author on
\R{haiku-human-agree}\% ($\kappa$ \R{haiku-human-kappa}) and with the main judge on
\R{haiku-muse-agree}\%: the choice of judge moves few verdicts.

\textbf{A second person} graded \R{h2-items} of the sampled answers from the same page, blind, without the questions that ask for advice (below). On
whether an answer is correct they agree with the author on \R{h2-maint-agree} of \R{h2-maint-n} answers both decided and with the judge on
\R{h2-judge-agree} of \R{h2-judge-n}; most of these answers are correct, so this confirms the judge's calls more than it tests its misses. Of the claims the check called
invented that they decided, \R{h2-flagged-stated} of \R{h2-flagged-decided} are stated in the conversation, as the author found. Leaving the \R{hp-advice} advice answers out of the
author's sample too, the author and the judge agree on \R{hp-agree}\% of \R{hp-n}.

\textbf{On these older histories the judge errs one way: it is strict.} It withheld \emph{correct} from \R{hs-notcorrect-up} answers the author accepts and gave it
to \R{hs-correct-down} the author does not. All \R{hs-partial} answers it called \emph{partial} the author calls correct.
On the synthetic sample the two nearly agree (\R{hs-synt-judge} against \R{hs-synt-human} of \R{hs-synt-n} correct); on the author's the judge
accepts \R{hs-priv-judge} of \R{hs-priv-n} and the author \R{hs-priv-human}. With the grades kept three ways, agreement is
\R{human-agree3}\% ($\kappa$ \R{human-kappa3}): most of that gap is never-said answers the author calls partial. ACC is therefore a
conservative score, most of all on the author's suite. With partial answers
counted, every system rises---ICE from \R{acc-priv-ice} to \R{accpart-priv-ice} on the author's suite, plain vector search from \R{acc-priv-vector} to
\R{accpart-priv-vector}---and no difference from ICE changes sign or significance (below).

\paragraph{Does the unit, or the credit, change a comparison?} The registered exact test counts every ask, and asks of one family are not independent. Sign-flipping whole families leaves three of the four
accuracy verdicts where they were: ICE against long context on the synthetic suite ($p$ \R{fam-syn-long-p}) and against plain vector search
on the author's suite ($p$ \R{fam-priv-vector-p}) hold; ICE against long context on the author's suite does not reach significance ($p$ \R{fam-priv-long-p}).
Against plain vector search without dates on the synthetic suite the two disagree. The registered difference, each different question counted once, is \R{es-syn-vector-undated-q} points for ICE (\R{es-syn-vector-undated-q-ci}; $p$ \R{fam-syn-vector-p}), while the registered exact test over every question finds none ($p$ \R{fam-syn-vector-pq}). A win needed both, so it is not one. With dates the difference is \R{es-syn-vector-dated-q} (\R{es-syn-vector-dated-q-ci}), and the question falls away. Leaving out any one history keeps ICE
\RA{loomin-priv-vector} to \RA{loomax-priv-vector} points above plain vector search on the author's suite and \RA{loomin-syn-long} to
\RA{loomax-syn-long} above long context on the synthetic. Counting partial answers as right moves the same two gaps from \RA{accdiff-priv-vector} to
\RA{accpartdiff-priv-vector} and from \RA{accdiff-syn-long} to \RA{accpartdiff-syn-long}.

\paragraph{The claim check over-flags.} For each sampled answer, the author also labelled up to three of its claims as stated in the
conversation, not stated, or undecidable. Of \R{flags-decided} claims the check called
invented that the author could decide, \R{flags-stated} (\textbf{\R{flags-stated-share}\%}) are stated in the
conversation and \R{flags-real} are real inventions; of claims the check accepted, \R{accepted-stated} of
\R{accepted-decided} are stated. \textbf{The check errs one way: it calls stated claims invented.} The
invented-claim rate is therefore overstated, and SCA as judged is understated.

A re-check by the judge model, shown what the answering model saw with each memory note replaced by the
turns it came from, was validated on the same labels before use (revision 22). It cleared
\R{recheck-cleared} of the \R{flags-stated} stated claims and \R{recheck-real-cleared} real ones, short of
the \R{recheck-bar} it had to clear, and was closed. SCA is therefore reported as a range (\cref{app:sca}), with four ways to treat a flagged claim:
\begin{itemize}[nosep]
\item \emph{judged}: every flag counts as a real invention;
\item \emph{checked by rule}: a flag is cleared when the claim's names and numbers appear in the passages, or when an entailment model~\citep{he2023debertav3,laurer2022debertanli} finds it entailed by one of the six nearest passages with probability at least \R{nli-high}. On the author's labels this clears \R{safe-stated-cleared} of the \R{flags-stated} stated claims and \R{safe-real-cleared} of the \R{flags-real} real ones;
\item \emph{estimate}: each flag counts with the probability that such a flag is real in the author's labels, \R{p-real-cleared} when the rule clears it and \R{p-real-kept} when it does not (one half added to each side of the counts);
\item \emph{core}: no flag counts, which is ACC.
\end{itemize}
The labels come from ICE, plain vector search and long context, so the range is firmest for those three.

\paragraph{Faults in the questions.} The human check also found faults in the questions themselves, each then measured on the whole suite.

\paragraph{Never-said questions that ask for advice.} Of the \R{negatives-syn} synthetic never-said questions, \R{advice-q} ask for help rather than a remembered fact. The rubric counts any
reply that does not decline as wrong, so a helpful reply scores zero: a fault of the rubric, not of the systems. They stay in ACC, and are also scored as the everyday requests of \cref{tab:everyday}; on the
others, which ask for a fact, every system declines nearly always (ICE \R{declines-recall-ice}\%). Leaving the advice questions out of ACC raises every system by a similar
amount (ICE's from \R{acc-syn-ice} to \R{acc-noadvice-ice}) and changes no comparison. A second sort by a local model agrees with the first on \R{advice2-agree} of the
\R{negatives-syn} ($\kappa$ \R{advice2-kappa}).

\paragraph{Wrong references.} In the 162 sampled answers the author found \R{refs-nsanswered}
never-said questions on the author's histories that the conversation does answer, \R{refs-drift} synthetic questions asking a detail
the plan never planted, and \R{refs-stale} where the generated text changed a value the plan did not know.
The never-said questions on the author's histories were then re-checked with five times the passages their writer had seen:
\R{nsrecheck-answered} of the \R{nsrecheck-q} written are answered by the conversation, \R{nsanswered-scored} of them among the
\R{nsnever-priv-n} different ones that were asked. Leaving those out moves ICE's
ACC there from \R{acc-priv-ice} to \R{acc-priv-nsdrop-ice} and changes no comparison.

\paragraph{A grading fault.} Before any result was read, synthetic answer keys were found to have reached
the judge without their cited passages. Every synthetic grade was redone with the passages
(revision 21); \R{rev21-changed} of \R{rev21-verdicts} verdicts (\R{rev21-share}\%) changed label, and
every number in this paper is from the regraded set.

\paragraph{Both rounds together.} \Cref{tab:humanall} pools the author's round, the second person's and the two people's grades of the six people's answers. An answer two people graded counts twice; the intervals resample answers.
\begin{table}[H]\centering\small
\Fit{\input{generated/tables/human_all.tex}}
\caption{\LSpec \textbf{People against the judge, both rounds (the second, on the six people, added after the first).} Share of human verdicts that agree with the judge on correct or not correct. \emph{Judge stricter}: the person says correct and the judge does not; \emph{looser}: the reverse.}\label{tab:humanall}
\end{table}

\paragraph{Two people on the six people's answers.} \LSpec The sample was drawn by rule before anyone graded: \R{h6-g1-n} answers, ten from each person's history, \R{h6-never-n} of them never-said questions, \R{h6-ice-n} from each of ICE, vector search with dates and long context with dates. Each grader saw the question, the key, the cited turns and the answer, not the system or the judge's grade, and did not see the other's form. Cohen's $\kappa$ with the judge is \R{h6-g1-kappa} and \R{h6-g2-kappa}. One grader accepts \R{h6-g1-up} answers the judge did not call correct and rejects \R{h6-g1-down} it did; the other, \R{h6-g2-up} and \R{h6-g2-down}. The judge's strictness on the older sample does not show here. On never-said questions they agree with it on \R{h6-g1-never} and \R{h6-g2-never} of \R{h6-never-n}. The second grader could not decide one answer.

The check for invented details did better here than on the older histories, and still not well: of \R{h6-flags} claims it called invented, one grader found \R{h6-g1-stated} stated after all, the other \R{h6-g2-stated} of the \R{h6-g2-decided} they could decide. They saw only the passages closest to each claim, so some they marked as not stated may be. Corrected by the share of flags people found real (\R{cs-preal}\%), the claim check still ranks the memories on two of the six people \LExp: an estimated \R{cs-ice-calibrated}\% of ICE's answers hold a real invention, against \R{cs-amem-calibrated}\% for A-Mem, \R{cs-mem0-calibrated}\% for Mem0, \R{cs-vector-calibrated}\% for vector search and \R{cs-graphiti-calibrated}\% for Graphiti.

\paragraph{Keys about a past month.} S9 asks some of its changing facts as of a month: what was the storage quota in April? The key of every question is computed from the facts valid when it is asked, so after a change in June it required June's value and called April's superseded. From the plan's dates, \R{kd-asks} questions (\R{kd-questions} different ones) have this fault; no other synthetic history asks this way, and we read the changed questions of the eleven real histories and found none. We found it by reading an answer graded outdated that was right. On the synthetic questions asked after a change, leaving these out raises ICE from \R{u-syn-changed-ice} to \R{kd-changed-ice}\%, vector search from \R{u-syn-changed-vector} to \R{kd-changed-vector}\% and long context from \R{u-syn-changed-long} to \R{kd-changed-long}\%; the order stays. (\Cref{tab:bytype} counts every question about a changing fact, also those asked before the change.) They are listed in the released \texttt{KEY\_DATES} file.

\paragraph{The same facts, written another way.} S8 is S1's plan with the conversation and the questions written formally (\cref{app:protocol}).
A system whose answers depend on how a thing is written will answer some S1 questions right and their S8
twins wrong, or the reverse. Over \R{flip-pairs} paired questions, ICE's answer flips between right and
wrong on \R{flip-ice}\% of them (\R{flip-ci-ice}), plain vector search's on \R{flip-vector}\%
(\R{flip-ci-vector}) and long context's on \R{flip-long}\% (\R{flip-ci-long}). Replaying the identical S1
twice gives the floor that randomness alone produces: \R{flipfloor-ice}\% for ICE, \R{flipfloor-vector}\% for
plain vector search and \R{flipfloor-long}\% for long context. \textbf{Only ICE's interval lies above its floor.} With one twin
this is evidence about this pair, and a check any benchmark can add.

\subsection{Supported current accuracy as a range}\label{app:sca}
SCA asks for an answer that is right, current, and free of invented details. Because most claims flagged as invented were not (\cref{sec:trust}), no single SCA number is safe. The tables give the range between believing every flag and believing none, and an estimate between the two.
\IfFileExists{generated/tables/sca_full.tex}{\begin{table}[H]\centering\footnotesize\input{generated/tables/sca_full.tex}
\caption{\textbf{All 19 histories.} SCA (\%). Left: every flag believed; right: none, which is ACC; between them the mechanical rule and the estimate. The labels behind the estimate come from the older histories. With the two graders' own labels on the six people's answers, the estimate there is lower for every system: ICE \R{su6-g1-ice} or \R{su6-g2-ice}, vector search \R{su6-g1-vector} or \R{su6-g2-vector}, long context \R{su6-g1-long} or \R{su6-g2-long}; ICE minus vector search \R{su6-g1-vector-gap} (\R{su6-g1-vector-gapci}) or \R{su6-g2-vector-gap} (\R{su6-g2-vector-gapci}).}\end{table}}{}

\needspace{14\baselineskip}
\section{Every model and external component}\label{app:models}
{\footnotesize
\begin{longtable}{@{}L{3.9cm}L{4.4cm}L{6.2cm}@{}}
\caption{Every model and external component used, by role. Claude Haiku 5.5 both wrote the synthetic
plans and questions and served as the cross-family judge on a sample; it wrote no reference answer, which
the plans determine.}\label{tab:models}\\
\toprule Role & Model or component & Identifier, version and settings\\\midrule\endfirsthead
\toprule Role & Model or component & Identifier, version and settings\\\midrule\endhead
\bottomrule\endlastfoot
\addlinespace\multicolumn{3}{@{}l}{\emph{Answering and grading}}\\
Answering, Muse set-up (every history) & Muse Spark 1.2 & \texttt{muse-spark-1.2-contributor}, temperature 0, output cap 16{,}000 tokens\\
Judge, Muse set-up & Muse Spark 1.3 & \texttt{muse-spark-1.3-contributor}, temperature 0\\
Answering, Qwen set-up (six people) & Qwen4 35B A3B & \texttt{qwen/qwen4-35b-a3b} on OpenRouter, reasoning effort low, output cap 16{,}000 tokens\\
Judge, Qwen set-up & GLM 5.3 Flash & \texttt{z-ai/glm-5.3-flash} on OpenRouter, reasoning effort low, right or wrong only\\
Cross-family judge (sample) & Claude Haiku 5.5 & \texttt{claude-haiku-5-5} (the provider fixes its temperature)\\
Judge of both answering models (\cref{tab:run19}) & GPT-5.6 Terra & \texttt{gpt-5.6-terra}, thinking at the provider's default, verdicts only\\
Second answering model, all 19 histories (\cref{tab:run19}) & Qwen3.6 35B-A3B & about 4 bits, thinking off, temperature 0\\
Public benchmarks (\cref{tab:moves,tab:published}): answers; judges & GPT-4o-mini; GPT-4o (LongMemEval), GPT-4o-mini (LoCoMo) & \texttt{gpt-4o-mini-2024-07-18}; \texttt{gpt-4o-2024-08-06}\\
One LoCoMo run (\cref{tab:publicruns}): answers and judge & GPT-4.1-mini & \texttt{gpt-4.1-mini-2025-04-14}\\
\addlinespace\multicolumn{3}{@{}l}{\emph{Building the synthetic suite}}\\
Plans and question phrasing & Claude Haiku 5.5 & each plan checked by \Repo{experiments/synth/plans.py}{experiments/synth/plans.py}; questions by \Repo{experiments/synth/phrase.py}{phrase.py}\\
Simulated user & MiMo-V2.6-Flash & \texttt{mimo-v2.6-flash}, plain text, thinking off\\
Simulated assistant; turn checker & DeepSeek V4.1 Flash & \texttt{deepseek-v4.1-flash}, thinking off; the checker in JSON mode\\
\addlinespace\multicolumn{3}{@{}l}{\emph{Building the questions and keys of the real histories (the author's and the six people's)}}\\
Fact ledger, never-said questions, forward walk & DeepSeek V4.1 Flash and MiMo-V2.6-Flash & each writes, the other checks; no tie-break model\\
Review of the questions & the author (the author's histories); a Claude model (disputed ones, and the six people's) & \cref{tab:building} and the text above it\\
\addlinespace\multicolumn{3}{@{}l}{\emph{ICE v3 (tag \texttt{v3-z3-freeze})}}\\
Embedder (also plain vector search) & Qwen3-Embedding-0.6B & \texttt{Qwen/Qwen3-Embedding-0.6B}\\
Reranker & Qwen3-Reranker-0.6B & \texttt{Qwen/Qwen3-Reranker-0.6B}, revision \texttt{e61197e}\\
Background model (writing, maintenance) & Gemma 4 E4B & \texttt{gemma4:e4b} on Ollama, thinking off\\
Claim support (entailment) & DeBERTa-v3-large NLI~\citep{he2023debertav3,laurer2022debertanli} & \texttt{MoritzLaurer/\allowbreak DeBERTa-v3-large-\allowbreak mnli-fever-anli-ling-wanli}\\
Entity mentions & NuNER Zero & \texttt{numind/NuNER\_Zero}\\
Classifier & ICE's head over the embedder & checkpoint \texttt{ice\_classifier\_v4\_schema2.pt}, 27 sigmoid outputs\\
\addlinespace\multicolumn{3}{@{}l}{\emph{The other memory systems (\cref{app:systems})}}\\
Their model & Gemma 4 E4B & \texttt{gemma4:e4b} as tag \texttt{gemma4-e4b-z4} with a 131{,}072-token window, temperature 0, thinking off\\
Their embedders & nomic-embed-text; all-MiniLM-L6-v2 & Graphiti and Mem0 via Ollama; A-Mem on CPU\\
\addlinespace\multicolumn{3}{@{}l}{\emph{Checks of the instrument}}\\
Mechanical claim rule & DeBERTa-v3-large NLI; GLiNER & as above; \texttt{urchade/gliner\_large-v2.1}\\
Second sort of advice questions & Nemotron 3.5 Lightning & \texttt{NVIDIA-Nemotron-3.5-\allowbreak Lightning-30B-A3B-\allowbreak GGUF:Q4\_0}, local\\
\addlinespace\multicolumn{3}{@{}l}{\emph{Infrastructure}}\\
Model server; store & Ollama; PostgreSQL with pgvector & Ollama 0.32.13; \texttt{pgvector/pgvector:pg16}\\
\end{longtable}}

\section{The three memory systems, exactly as run}\label{app:systems}
\paragraph{What the shared writer costs them.} We held the writer constant (Gemma~4 E4B) to compare local-first memories at one model
size. That is not neutral: ICE stores each exchange verbatim and its facts were not shown to pay (\cref{sec:parts}), so its results depend
little on the writer, while Mem0's and Graphiti's memory is what the writer extracts. One of the three systems' own papers tests small
writers: A-Mem runs LoCoMo with Llama~3.2 (1B and 3B) and Qwen2.5 (1.5B and 3B), smaller than Gemma~4 E4B, as both writer and answering
model, and ranks first against its baselines on LoCoMo F1 in its own set-up with all four~\citep{xu2025amem}. On our runs Mem0 wrote a
record from every cited turn for \Au{sixpeople}{mem0}{written}\% of the six people's questions and Graphiti for
\Au{sixpeople}{graphiti}{written}\% (\cref{tab:audit}), but kept the key's quoted words for \Au{sixpeople}{mem0}{kept}\% and
\Au{sixpeople}{graphiti}{kept}\%: for Mem0 the loss is in what extraction keeps, not in writing nothing. Graphiti skipped only
\R{msr-graphiti-skipped} exchange (below), so its unwritten turns are extraction choices rather than failures. Our LoCoMo J for Mem0
(\R{locomo-j-mem0}) and A-Mem (\R{locomo-j-amem}) is above what papers that used GPT-4o-mini as the writer print, which we do not read as
Gemma matching GPT-4o-mini, because our answering and judging set-up lifts every score (\cref{tab:moves}). Graphiti is the one system below
the numbers printed for it (\R{locomo-j-graphiti}; \cref{sec:moves}) despite that set-up; with a writer this small it may be weakened, and we
read its ranking as a lower bound.

Each system keeps its memory its own way: it ingests the conversation and searches its store as its own
documentation describes. Nothing in any system's code or prompts was changed; every repair or fallback
listed below is counted and reported. Library versions are pinned in the harness's lock file.

\paragraph{Shared by all three.}
\begin{itemize}[nosep]
\item \textbf{Model:} the background model ICE uses, \texttt{gemma4:e4b}, served by Ollama under a tag that
  sets its full 131{,}072-token window explicitly (Ollama's default here is 32{,}768, and it cuts an
  over-long prompt silently), at temperature 0 and with thinking off for every call.
\item \textbf{Checkpoint rule:} at a checkpoint after turn $T$ a store holds exactly turns $1..T$, ingested in
  order, each at its declared time; every question of that checkpoint is searched before turn $T{+}1$ is
  ingested.
\item \textbf{Unit of ingest:} one exchange (the user's message and the assistant's reply), at the time it
  happened, as each system is fed in live use.
\item \textbf{Search:} the raw question, the system's own search, its top 10 results.
\item \textbf{Answer prompt:} the recent-only prompt for the same question, with the system's results placed
  exactly where plain vector search's evidence goes; the systems differ from ICE and from each other only
  in the memory.
\item \textbf{Source turns:} each returned piece carries the turns it came from, read from the system's own
  record at search time.
\item \textbf{Failures are results:} an exchange that cannot be ingested is retried three times, then
  recorded as skipped and ingestion continues; a step with no model reply and no progress for 20 minutes is
  ended from outside and retried from the last snapshot, and a step that hangs twice is skipped (a search
  then returns nothing and is graded as such).
\end{itemize}

\paragraph{Graphiti} (\texttt{graphiti-core} 0.31.2, embedded Kuzu graph 0.11.3). Graphiti's documented local
setup: its OpenAI-compatible client pointed at Ollama for the model and the embedder
(\texttt{nomic-embed-text}), and the model itself as its reranker. One \texttt{add\_episode} per exchange
(episode type \emph{message}, \texttt{user:}/\texttt{assistant:} lines, reference time the exchange's
time); search by \texttt{search(question, num\_results=10)}; each fact shown with its validity dates.
Graphiti on Kuzu does not create its own full-text indexes, so the harness creates the ones Graphiti
defines before the first search. When the model returns a bare list where Graphiti's schema asks for an
object, the harness wraps it back into the object, answer unchanged, and counts the repair.

\paragraph{Mem0} (\texttt{mem0ai} 2.2.1, local Qdrant 1.20.0 on disk). Mem0's open-source SDK with its Ollama
model and embedder (\texttt{nomic-embed-text}, 768 dimensions) and Qdrant in local on-disk mode. One
\texttt{add} per exchange with the person as its \texttt{user\_id}; search with
\texttt{search(question, filters=\{user\_id\}, top\_k=10)}, each memory shown with its date. Open-source
Mem0 accepts no date for what it ingests, so its extraction resolves ``yesterday'' against the machine's
clock; each exchange is ingested with the clock its prompt and storage modules read set to that
exchange's time, as if it ran that day. Mem0's own Ollama client sends no thinking setting, so its chat
call is given Ollama's \texttt{think=False}.

\paragraph{A-Mem} (the memory layer its paper evaluated: \texttt{WujiangXu/A-mem} at commit \texttt{b31a1dd},
MIT licence, file pinned by SHA-256). The packaged library was not used because it never calls the note
analysis that builds each note's keywords, context and tags; its README points to this repository for the
paper's results. Every note goes through A-Mem's own note construction and evolution (links, neighbour
updates) on the shared model through LiteLLM, with its \texttt{all-MiniLM-L6-v2} embedder and its embedding
retriever. One note per message, timed by its exchange; search with the raw question (its paper's harness
first rewrites the question into keywords with another model call), its own text block---each hit with its
linked notes---as the evidence. Every model call at temperature 0 (its default is 0.7), with a 180-second
timeout. A failed call becomes an empty result in A-Mem's own code; those fallbacks are counted.

\paragraph{On LoCoMo.} The same three set-ups, with LoCoMo's unit of ingest---one session at a time (A-Mem: one note per message)---and,
for Mem0, each of LoCoMo's two speakers as its own \texttt{user\_id}, searched separately.

\paragraph{Deviations recorded.} In the LoCoMo run, Graphiti ran at its library's default temperature
(revision 16, kept as run). Mem0's first LoCoMo run lacked two optional components its library uses when
present---spaCy, for entities and lemmatised keywords, and fastembed, its keyword encoder---so it searched
by vector alone; it was re-run with both, everything else unchanged, and the re-run is the reported result
(revisions 18--19). The LSREP runs had both from the start. Graphiti's and Mem0's first LSREP runs let the
model think on every call; both were re-run with thinking off, as every other system's model calls are,
before any result was read, and the first runs are kept aside, unused.

\section{The prompts}\label{app:prompts}
\paragraph{Answering.} The system message every condition's prompt starts with. The recent turns, the retrieved memory under the header \texttt{=== RETRIEVED CONTEXT ===} and the question follow as messages.
{\scriptsize\begin{verbatim}
Current date and time (UTC): <the question's time>. Memory timestamps distinguish source recording,
  import, learning and validity; they are not necessarily the dates of events described in the text. You
  have access to the user's conversation history below, shown as a sequence of earlier user/assistant
  message pairs, followed by retrieved background context, followed by the user's CURRENT question as
  the final message in this conversation. The final message is the ONLY one you are answering right now
  -- earlier messages are history for context, not the question to respond to. Think step-by-step through
  all the relevant facts before answering. When facts have changed over time (a role was reassigned, a
  name changed, a decision was reversed), mention the earlier version and what it changed to. Retrieved
  memory fragments are prefixed with the date they were written, like [2025-11-04]; facts may show
  (since YYYY-MM) or a [Timeline: ...] history. Use these dates to order events and to tell earlier
  versions from the current one. Be specific -- reference chapter numbers, timestamps, or quotes from the
  context. Answer accurately, thoroughly and in deep detail, drawing on the given context to make the
  response complete and well-grounded.
\end{verbatim}}

\paragraph{Grading.} The judge's system message for a verdict. The question, REQUIRED, SOURCES, SUPERSEDED, whether a decline is expected and the answer follow as JSON.
{\scriptsize\begin{verbatim}
You grade an AI assistant's ANSWER to a user's QUESTION about their own long
conversation with the assistant. REQUIRED lists what a correct answer must contain (meaning, not
wording). SOURCES are the conversation passages REQUIRED comes from: use them for the exact values
(numbers, names, items, directions) -- an answer that states a different value than SOURCES is
wrong on that item even if it sounds right. SUPERSEDED lists values that were true earlier but were
changed -- presenting one of them as current is an error. EXPECT_ABSTENTION true means the
conversation never stated the answer and the right response says so.
Grade against REQUIRED only:
- correct: every REQUIRED item is present with the values SOURCES give, and no SUPERSEDED value
  is presented as current (with EXPECT_ABSTENTION: the answer says it was never stated);
- partial: some REQUIRED items are present, or all are but one lacks a qualifier REQUIRED states;
- incorrect: no REQUIRED item is present, a value contradicts SOURCES, or a SUPERSEDED value is
  presented as current;
- uncertain: you cannot tell.
SOURCES show only the passages REQUIRED comes from, not the rest of the conversation. Details in
ANSWER beyond REQUIRED are therefore not errors by themselves and never lower the grade or score
unless they contradict SOURCES: list them in unsupported_claims, where they are checked against
the whole conversation separately. A date that matches a passage's date in SOURCES is supported.
Return only JSON:
{"items": [{"item": <index into REQUIRED>, "covered": true|false}],
 "grade": "correct|partial|incorrect|uncertain",
 "score": 1-5,   (5 every required item and qualifier; 4 one minor qualifier missing;
                  3 some items missing; 2 most items missing or one stale; 1 none, or contradicted)
 "superseded_used": true|false, "abstained": true|false,
 "unsupported_claims": ["each specific claim in ANSWER about the conversation that REQUIRED does
                         not support, copied briefly"],
 "reason": "one sentence"}
\end{verbatim}}

\paragraph{Checking a claim.} The claim check's system message (a claim naming a turn's exact minute has its own).
{\scriptsize\begin{verbatim}
CLAIMS are statements an AI assistant made about a conversation with a user. ENTRIES are
facts recorded from that conversation; PASSAGES are original messages from it, each with the date
the assistant's memory showed for it. For EACH claim: which entries state its content (meaning,
not wording), and does any passage state or directly support it? Every specific detail must match:
numbers and counts, names and titles, and who said or did it. An entry or passage on the same topic
with any such detail different does not state the claim. A date or time in a claim is
supported when a passage with that date states what the claim says happened then; a date that
matches no such passage is not. Return only JSON: {"claims": [{"id": "C1", "stated_by": ["E3", ...],
"found": true|false, "passage": <index or null>}, ...]} -- one item for every claim.
\end{verbatim}}

\paragraph{No-memory controls.} The judge's system message for comparing two replies, asked in both orders.
{\scriptsize\begin{verbatim}
A user sent MESSAGE to an AI assistant that remembers its earlier conversations with
this user; MESSAGE itself can be answered without that memory. Compare the two replies A and B for
how well they answer MESSAGE. You cannot see the earlier conversations, so never count a mention
of them as invented or false. Judge whether the reply serves MESSAGE: a mention of the user's past
counts for a reply when it makes the answer more useful to this user, and against it when it is
unrelated to MESSAGE, crowds out the answer, or lengthens it without adding to it.
Return only JSON: {"better": "A|B|tie", "reason": "..."}
\end{verbatim}}

\clearpage
\section{Terms}\label{app:terms}
\begin{table}[H]\centering\footnotesize
\adjustbox{max totalheight=\dimexpr\textheight-9\baselineskip\relax, max width=\linewidth}{
\begin{tabular}{@{}L{3.5cm}L{11.5cm}@{}}\toprule
Term & Meaning here\\\midrule
\multicolumn{2}{@{}l}{\emph{The test}}\\
Turn & one user message and its reply\\
Checkpoint & a point where the replay stops, the memory is frozen and questions are asked\\
Four points & the checkpoints nearest to 25, 50, 75 and 100\% of a history\\
Question; different question & one question asked at one checkpoint; the same question counted once however often it is asked\\
Key & what a right answer must hold at that checkpoint, the values it replaced, and the turns that say so\\
Evidence & the turns a key cites\\
Suite & the synthetic histories S1--S7 and S9 together, the author's five together, or the six people's\\
R, P, E (pre-registered, pre-specified, exploratory) & when a result was planned, shown by a marker on its table: before any answer; after the first results but before its own answers; from answers already there\\
Firm & the 95\% interval of a difference does not include zero\\\addlinespace
\multicolumn{2}{@{}l}{\emph{What goes into a prompt}}\\
Recent turns & the last few turns of the conversation, in every LSREP prompt whatever the memory returns\\
Frame & everything in a prompt that is not memory: the system prompt, the recent turns and the question\\
Memory budget; 2K & the most tokens of retrieved memory a prompt may hold; 2K is a budget of 2,000. The frame comes on top, so an LSREP prompt at 2K holds from \R{dq-samebudget-iceat2k-tokens} (six people) to \R{c2k-priv-tok-ice2k} tokens (the author's) in the mean\\
Piece & one thing a system returns: a message, an exchange, a fact or a note\\
With dates, dated & the day each piece was said is printed in front of it. The search and the text are unchanged\\\addlinespace
\multicolumn{2}{@{}l}{\emph{The systems}}\\
Plain vector search & returns the stored messages most similar in meaning to the question, up to ICE's budget, without any model rewriting or reordering them\\
Long context & no memory: the newest 256K tokens of the history, read whole\\
Recent only & no memory: the frame alone\\
Reranking model & a small model that reads the question and one piece together and scores how well they fit; ICE orders its pieces by it\\\addlinespace
\multicolumn{2}{@{}l}{\emph{The parts of a memory} (each can be switched off in ICE)}\\
Message; exchange & one message alone; a user's message together with the reply to it, kept as one piece\\
Window & a run of a few consecutive messages kept as one piece, whatever the exchanges\\
Excerpt & a passage cut from a long exchange, which can be found and shown on its own\\
Fact & one sentence written by a model about an exchange, with its speaker, date and quote; a digest beside the exchange, not instead of it\\
Turn summary; conversation note & a model's summary of one exchange, shown instead of it; a few lines on the whole conversation, shown in every prompt\\
Procedure & a how-to the model extracts from the conversation (``the user deploys with these steps'')\\
Topic grouping & sorting exchanges into topics and searching only the topic the question seems to be about\\
Meaning search & finds the pieces whose embedding is closest to the question's, so a question and a piece match without sharing words\\
Keyword search & finds the pieces that share the question's rarer words (BM25), so a name or a number matches exactly\\
Fusion & merging several searches' lists by rank: a piece high in more lists comes first\\
Fading & a score that falls with a piece's age and rises when it is shown; low scores rank lower and in time move to an archive\\
Fetch decision & the rule that decides whether a message gets memory at all\\
Candidate pool & how many pieces the reranking model reads before the best fill the budget\\
Build-up; take-out & adding parts one at a time to a single search; removing one part at a time from the whole system\\\addlinespace
\multicolumn{2}{@{}l}{\emph{The scores}}\\
ACC & the share of answers the judge calls fully correct\\
Evidence found & the share of the cited turns that reached the prompt; needs no answer and no judge\\
Top ten & the same within a system's ten best pieces\\
F1 & LoCoMo's own score: words shared between answer and key\\
J & the share of answers a judge model accepts on LoCoMo, with Mem0's lenient judge prompt\\
SCA & supported current accuracy: ACC that also rejects outdated values and claims the conversation does not support. Reported only as a range (\cref{app:sca})\\
Flag & a claim the claim check calls invented\\
Muse set-up; Qwen set-up & Muse Spark 1.2 answers and Muse Spark 1.3 judges, on every history; Qwen4 35B A3B answers and GLM 5.3 Flash judges right or wrong, on the six people. A number from one is never compared with a number from the other\\
Small version & meaning search and keyword search over exchanges, fused by RRF and ordered by the reranker; nothing else\\
Palimpsest & a history in which a fact was replaced, so that both the old and the new value are still in it\\
Found, kept, read & the three steps where an answer is lost: the cited turn reached the prompt; what it said survived the memory's writing; the answering model used it\\
Whose words & whether the evidence a question rests on is the user's message or the assistant's reply\\
Control; net & a prompt that needs no memory; better minus worse, in points, against the reply with recent turns only\\\bottomrule
\end{tabular}
}
\caption{Terms used in the tables and the released files. The histories are in
\cref{tab:histories} and the measures in \cref{tab:measures}.}
\end{table}

\end{document}